\pdfoutput=1
\documentclass[11pt,a4paper]{article}
\usepackage[T1]{fontenc}
\usepackage[utf8]{inputenc}
\usepackage{lmodern}
\usepackage[margin=25mm,headheight=14pt]{geometry}
\usepackage{amsmath,amssymb,amsthm,mathtools,mathrsfs}
\usepackage{enumitem,booktabs,longtable,array,tabularx}
\usepackage{microtype,needspace}
\usepackage{algorithm,algpseudocode}
\algrenewcommand{\algorithmicrequire}{\textbf{Input}}
\algrenewcommand{\algorithmicensure}{\textbf{Output}}
\usepackage{graphicx}
\usepackage{tikz}
\usetikzlibrary{arrows.meta,calc}
\usepackage{placeins}
\usepackage{subcaption}
\definecolor{ruleblue}{RGB}{0,90,156}
\definecolor{assumered}{RGB}{214,38,38}
\definecolor{bkpurple}{RGB}{208,78,172}
\definecolor{pathgreen}{RGB}{218,239,215}
\tikzset{
  magvertex/.style={font=\small,inner sep=2.2pt,outer sep=2pt},
  magedge/.style={line width=.65pt},
  cc/.style={magedge,{Circle[open,length=3.4pt,width=3.4pt]}-{Circle[open,length=3.4pt,width=3.4pt]}},
  ch/.style={magedge,{Circle[open,length=3.4pt,width=3.4pt]}-{Latex[length=4.4pt,width=4.1pt]}},
  hc/.style={magedge,{Latex[length=4.4pt,width=4.1pt]}-{Circle[open,length=3.4pt,width=3.4pt]}},
  hh/.style={magedge,{Latex[length=4.4pt,width=4.1pt]}-{Latex[length=4.4pt,width=4.1pt]}},
  th/.style={magedge,-{Latex[length=4.4pt,width=4.1pt]}},
  ht/.style={magedge,{Latex[length=4.4pt,width=4.1pt]}-},
  tc/.style={magedge,-{Circle[open,length=3.4pt,width=3.4pt]}},
  ct/.style={magedge,{Circle[open,length=3.4pt,width=3.4pt]}-},
  tt/.style={magedge},
  newmark/.style={ruleblue,line width=.95pt},
  tested/.style={assumered,line width=.95pt}
}
\usepackage[round,authoryear]{natbib}
\usepackage[hidelinks,bookmarksnumbered,bookmarksdepth=2]{hyperref}
\usepackage{fancyhdr}
\hypersetup{pdftitle={Complete Causal Structure Identification with Background Knowledge is NP-hard in the Presence of Latent Variables},pdfsubject={Orientation rules, soundness, restricted completeness, and NP-hardness}}
\setlist{itemsep=1pt,topsep=3pt}
\allowdisplaybreaks[2]
\theoremstyle{plain}
\newtheorem{myThm}{Theorem}
\newtheorem{lemma}{Lemma}
\newtheorem{bkCorollary}{Corollary}
\newtheorem{proposition}{Proposition}
\theoremstyle{definition}
\newtheorem{myDef}{Definition}
\newtheorem{myRem}{Remark}
\newcommand{\rightarrowast}{\mathrel{\ast\!\to}}
\newcommand{\leftarrowast}{\mathrel{\leftarrow\!\ast}}
\newcommand{\rightarrowcircle}{\mathrel{\circ\!\to}}

\newcommand{\leftrightcircle}{\mathrel{\circ\!-\!\circ}}
\newcommand{\leftrightast}{\mathrel{\ast\!-\!\ast}}
\newcommand{\rightcircleast}{\mathrel{\ast\!-\!\circ}}
\newcommand{\leftcircleast}{\mathrel{\circ\!-\!\ast}}
\newcommand{\rightcircle}{\mathrel{-\!\circ}}
\newcommand{\leftcircle}{\mathrel{\circ\!-}}
\newcommand{\rightast}{\mathrel{-\!\ast}}

\title{\Large Complete Causal Structure Identification with Background Knowledge\\ is NP-hard in the Presence of Latent Variables}
\author{
   Tian-Zuo Wang \quad Zhi-Hua Zhou\\[6pt]
    \small School of Artificial Intelligence, Nanjing University, Nanjing, China\\
    \small National Key Laboratory for Novel Software Technology, Nanjing University, Nanjing, China
    \\[3pt]
\small \texttt{\{wangtz,zhouzh\}@lamda.nju.edu.cn}
}
\date{}

\providecommand{\De}{\mathbf{De}}
\providecommand{\Pa}{\mathbf{Pa}}
\providecommand{\SP}{\mathbf{SP}}
\providecommand{\Anc}{\mathbf{Anc}}
\providecommand{\M}{\mathbf{M}}

\newcommand{\PossDe}{\mathbf{PossDe}}
\newcommand{\Mark}{\operatorname{mark}}
\newcommand{\Adj}{\mathbf{Adj}}

\begin{document}
\maketitle

\begin{abstract}
\emph{Maximal ancestral graphs (MAGs)} characterize causal relations in the presence of latent and selection variables, and a \emph{partial ancestral graph (PAG)} represents a Markov equivalence class of MAGs identifiable from observational data. \emph{Background knowledge (BK)} can further resolve causal uncertainty by fixing additional marks (tails or arrowheads) in a PAG. Whether all invariant marks determined by a PAG and BK can be identified in polynomial time has remained a long-standing open problem, despite many orientation rules proposed towards it. We resolve this problem by proving that complete identification is NP-hard even for one BK arrowhead. Thus, unless $\mathrm P=\mathrm{NP}$, no sound and complete polynomial-time orientation rules exist for general BK. We also introduce two polynomial-time orientation rules that, together with existing rules, provide identification guarantees on \emph{partial mixed graphs compatible with local transformations}, a class that includes all PAGs. With tail-only BK at any number of vertices, we can identify every invariant mark. With BK at one vertex, we can identify every invariant arrowhead in the graph and every invariant mark on edges containing that vertex. However, once BK specifies two arrowheads at two vertices (one at each vertex), deciding whether a circle at a BK vertex must be an arrowhead is coNP-hard. In computational experiments, the new rules recover additional arrowheads and tails on constructed examples, yet both rule sets still leave a remote invariant tail unresolved on the PAG constructed from the Fano hypergraph.
\end{abstract}

\section{Introduction}\label{sec:introduction}
Causality plays an important role in artificial intelligence. A causal graph characterizes the causal relations among variables, through which we can understand the underlying mechanisms and estimate the effects of interventions \citep{books/2009causality,books/spirtes2000causation}. Directed acyclic graphs (DAGs) are widely used when all relevant variables are observable. In practical applications, however, an unmeasured variable may influence several observed variables, and data collection may be restricted to a selected subpopulation. Such latent variables and selection variables generally cannot be represented adequately by a DAG over the observed variables alone.

Maximal ancestral graphs (MAGs) accommodate latent variables and selection variables when characterizing causal relations among observed variables \citep{richardson2002ancestral}. In addition to directed edges, a MAG may contain bi-directed and undirected edges. By exploiting conditional independence from observational data, we can generally identify a Markov equivalence class (MEC) of MAGs that encode the same conditional independences. This MEC is represented by a partial ancestral graph (PAG)~\citep{books/spirtes2000causation,ali2009markov,journals/ai/Zhang08}, which generally contains uncertainty, denoted by circles ($\circ$), representing an endpoint that is a tail in some MAGs in the class and an arrowhead in others.

A common approach to further identifying the uncertain causal relations is to incorporate background knowledge (BK). Such knowledge can come from domain experts or structural information obtained through interventions \citep{conf/uai/Meek95,journals/jmlr/MooijMC20,journals/aij/WangQZ2022}. We consider BK that fixes some of the circles. Once we incorporate BK, we may be able to identify other marks in the graph. For example, suppose a PAG contains $A\leftrightcircle B\leftrightcircle C$ and $A$ and $C$ are nonadjacent. If BK specifies an arrowhead at $B$ on $AB$, then $B\to C$ follows according to the orientation rules of~\citet{journals/ai/Zhang08}.

Without latent variables or selection variables,~\citet{conf/uai/Meek95} proposed sound and complete orientation rules to incorporate BK, which ensures that all additional invariant marks can be identified in polynomial time. The rules are crucial for understanding causal identification with BK and adequately exploiting extra structural knowledge, hence Meek rules have been a fundamental tool in causality and are widely useful in many downstream tasks such as DAG listing~\citep{conf/aaai/WienobstLBL23}, causal discovery with interventional data~\citep{conf/icml/GhassamiSKB18,conf/aistats/ChooSU24} or expert knowledge~\citep{conf/uai/BangD23}, estimating possible causal effects from observational data with BK~\citep{conf/uai/PerkovicKM17}, and so on. When latent variables may be present, can we likewise identify all marks determined by a PAG and BK in polynomial time? This problem has remained open for a long time~\citep{journals/ai/Zhang08}.

Existing results answer parts of this problem under particular restrictions. The rules of \citet{journals/ai/Zhang08} identify all invariant marks from observational conditional independence. For incorporating BK, identification guarantees have been established when the knowledge exactly orders variables into tiers or determines all marks at selected vertices \citep{conf/aistats/Andrews20,journals/aij/WangQZ2022,conf/icml/WangDZ24}. Other work recovers all invariant marks at one knowledge vertex \citep{conf/icml/WangDZ25} or derives further orientations under specified graphical conditions \citep{wang2025effects,arxiv/emilijaexpertknowledge}. Recursive search can incorporate broader ancestral constraints between vertices, but may require exponentially many branches \citep{borboudakis2012}. \citet{arxiv/emilijaexpertknowledge} established completeness under several graphical conditions and explicitly left the general completeness problem open. It remains unclear whether all invariant marks implied by a PAG and BK can be identified in polynomial time.

In this paper, we resolve this open problem by proving that complete identification from a PAG with BK is NP-hard. We establish the central result through a restricted subproblem: even with a single additional arrowhead, deciding whether a remote circle can be an arrowhead in some consistent MAG is NP-hard, while deciding whether it is a tail in every consistent MAG is coNP-hard. Here a remote circle lies on an edge not containing the vertex where the BK is incorporated. This special case suffices to establish hardness for incorporating BK. It also holds without selection variables. Consequently, in the presence of latent variables, there are no sound and complete methods for incorporating BK in polynomial time unless $\mathrm P=\mathrm{NP}$.

The NP-hardness result does not rule out polynomial-time identification of all invariant marks in some special cases. We develop two novel orientation rules for incorporating BK. On a family of PAGs with a single BK arrowhead, the number of additional tails identified by the new rules can grow linearly with the number of vertices. Under some conditions, we can get complete results when we apply our novel rules together with existing rules to \emph{partial mixed graphs (PMGs) compatible with local transformations}, a class that contains PAGs. 

For \emph{tail-only} BK on the same class of graphs, we identify every invariant mark, even when BK specifies tails at several vertices. For \emph{singleton BK}, which specifies marks only at one vertex $X$, we can identify every invariant arrowhead throughout the graph and every invariant mark at either end of each edge containing $X$, even though deciding whether a remote circle must be a tail is coNP-complete. This extends the local guarantee of~\citet{conf/icml/WangDZ25}. Once BK specifies two arrowheads at two vertices (one at each vertex), however, even deciding whether a circle at one of these vertices must be an arrowhead becomes coNP-hard. In our computational experiments, we show that the new rules can recover additional marks on PAGs generated from constructed examples compared to existing rules, and the combined rules can still miss an invariant tail on a PAG constructed from the Fano hypergraph.

The remainder of the paper is organized as follows. Sec.~\ref{sec:preliminaries} introduces some notation and existing orientation rules. In Sec.~\ref{sec:hardness}, we present the main NP-hard result and an exact search procedure for achieving complete causal identification. In Sec.~\ref{sec:all rules}, we introduce two novel rules along with their identification guarantees, and discuss the hardness for incorporating BK at multiple vertices. Related works, computational experiments, and the conclusion are given in Secs.~\ref{sec:related-work}-\ref{sec:conclusion}. All the proofs and implementation details are provided in the Appendices.

\section{Preliminaries}\label{sec:preliminaries}
We introduce some graphical notation and Markov equivalence in Sec.~\ref{sec:graph-preliminaries}, define BK and identifiability in Sec.~\ref{sec:bk-preliminaries}, and present the orientation rules on which we build in Sec.~\ref{sec:existing-rules}.

\subsection{Graphs and Markov equivalence}\label{sec:graph-preliminaries}
For a graph $H$, $\mathbf{V}(H)$/$\mathbf{E}(H)$ denote the set of vertices/edges in $H$, with $n=|\mathbf{V}(H)|$ and $m=|\mathbf{E}(H)|$. For $\mathbf{S}\subseteq\mathbf{V}(H)$, the \emph{induced subgraph} $H[\mathbf{S}]$ consists of the vertices of $\mathbf{S}$ and all edges of $H$ between them. Denote $H[\mathbf{V}(H)\setminus\mathbf{S}]$ by $H[-\mathbf{S}]$, denote $A\sim B$ for adjacency, and $\mathbf{Adj}(A,H)$ for the set of vertices adjacent to $A$. When the graph is clear from context, we may write it as a subscript or omit it, as in $\mathbf{Adj}_H(A)$ or $\mathbf{Adj}(A)$ for the neighbors of $A$.

A \emph{mixed graph} consists of undirected, directed, and bi-directed edges. Each edge has a mark at each endpoint. In a \emph{partial mixed graph (PMG)}, a mark can be an arrowhead, a tail, or a circle, where a circle denotes a mark whose orientation is uncertain. We use $\ast$ as a wildcard for any of these three marks. An edge $A\leftrightcircle B$ is a \emph{circle edge}. A \emph{circle path} consists of circle edges. The \emph{circle component} is the subgraph that contains all vertices and only the circle edges. A graph is \emph{chordal} if every cycle with at least four vertices has a chord.

Consider a path $p=\langle V_1,\ldots,V_d\rangle$, where the vertices are distinct and consecutive vertices are adjacent. It is a \emph{directed path} if $V_i\to V_{i+1}$ for every $1\le i<d$. It is a \emph{possible directed path} if on each edge $V_iV_{i+1}$, there is no arrowhead at $V_i$ and no tail at $V_{i+1}$. $p$ is \emph{uncovered} if $V_i$ and $V_{i+2}$ are not adjacent for every $1\le i<d-1$, and \emph{minimal} if any two nonconsecutive vertices are nonadjacent. A walk is a sequence of adjacent vertices that may repeat vertices, including its first vertex. A walk is uncovered if each consecutive triple consists of three distinct vertices and its first and third vertices are nonadjacent.

Consider two vertices $A,B$ in $H$. $A$ is a \emph{parent} of $B$ if $A\to B$ and a \emph{spouse} of $B$ if $A\leftrightarrow B$. $A$ is an \emph{ancestor} of $B$, and $B$ is a \emph{descendant} of $A$, if $A=B$ or there is a directed path from $A$ to $B$ in $H$. If $A\ne B$ and there is a directed path from $A$ to $B$, then $A$ is a \emph{proper ancestor} of $B$ and $B$ is a \emph{proper descendant} of $A$. $B$ is a \emph{possible descendant} of $A$ if $A=B$ or there is a possible directed path from $A$ to $B$ in $H$. Denote the sets of vertices that are parents, spouses, ancestors, descendants, and possible descendants of $A$ in $H$ by $\Pa(A,H)$, $\SP(A,H)$, $\Anc(A,H)$, $\De(A,H)$, and $\PossDe(A,H)$, respectively. For a set of vertices $\mathbf{S}\subseteq\mathbf{V}(H)$, we say $V\in\Anc(\mathbf{S},H)$ if $V\in\Anc(A,H)$ for at least one $A\in\mathbf{S}$. We define $\Pa(\mathbf{S},H)$, $\SP(\mathbf{S},H)$, $\De(\mathbf{S},H)$, and $\PossDe(\mathbf{S},H)$ as the sets of vertices that are parents, spouses, descendants, and possible descendants of at least one vertex in $\mathbf{S}$, respectively.

A triple $V_i\rightarrowast V_j\leftarrowast V_k$ is a \emph{collider}. It is \emph{unshielded} if $V_i$ and $V_k$ are nonadjacent. If this triple appears on a path $p$, then $V_j$ is a collider on $p$. A path is \emph{$m$-connecting given} $\mathbf{S}$ if every noncollider is outside $\mathbf{S}$ and every collider is an ancestor of a vertex in $\mathbf{S}$. Two vertices $A$ and $B$ are \emph{m-separated} given $\mathbf S$, denoted $A \perp_m B \mid \mathbf S$, if there is no m-connecting path between them given $\mathbf S$.

A directed path from $A$ to $B$ together with $B\leftrightarrow A$ forms an \emph{almost directed cycle}. A mixed graph is \emph{ancestral} if it has no directed or almost directed cycle and no arrowhead at either endpoint of an undirected edge. It is \emph{maximal} if every pair of nonadjacent vertices can be $m$-separated. A graph that is both maximal and ancestral is a \emph{maximal ancestral graph} (MAG), denoted by $\mathcal{M}$ \citep{richardson2002ancestral}. A \emph{directed MAG (DMAG)} is a MAG without undirected edges.

Two MAGs are \emph{Markov equivalent} if they have the same $m$-separations. A \emph{partial ancestral graph} (PAG), denoted by $\mathcal{P}$, represents a Markov equivalence class (MEC) of MAGs. A mark in $\mathcal{P}$ is an arrowhead or a tail if all MAGs in the MEC have that mark there. It is a circle if both an arrowhead and a tail can occur there.

The \emph{skeleton} of a graph consists of its vertices and adjacencies. By orienting some circles in $\mathcal{P}$, we obtain a PMG $H$ with the same skeleton and all the arrowheads and tails of $\mathcal P$. We call such $H$ a \emph{refinement} of $\mathcal{P}$, and a \emph{strict refinement} if at least one circle of $\mathcal P$ is oriented in $H$. The input and all intermediate graphs in this paper are refinements of the underlying PAG. A MAG $\mathcal{M}$ is \emph{consistent with $H$} if it belongs to the MEC of $\mathcal{P}$ and contains every non-circle mark of $H$. Denote the set of consistent MAGs by $\mathbf{M}(H)$. We call a refinement $H$ \emph{consistent} if $\mathbf{M}(H)\ne\varnothing$, \emph{i.e.}, if at least one MAG in the original MEC agrees with all its non-circle marks. If $\mathcal{M}_0$ is a MAG in the MEC, we can also write $\mathbf{M}(H;\mathcal{M}_0)$ to specify $\mathbf{M}(H)$.

Since every unshielded collider has appeared in the PAG, a MAG consistent with a refinement cannot introduce a new one. We also use the characterization of MAG equivalence by the skeleton and minimal collider paths \citep{zhao2005markov}, with the paths defined in App.~\ref{app:graphical-definitions}.

Consider a path $\langle K,\ldots,A,B,R\rangle$ with at least four vertices. It is a \emph{discriminating path for $B$} if $K\not\sim R$ and every vertex between $K$ and $B$ is both a collider on the path and a parent of $R$. Next, we recall the definition of an unbridged path~\citep{conf/icml/WangDZ25}.
\begin{myDef}[Unbridged path]\label{def:unbridged path}
Let $H$ be a PMG and let $\mathbf{S}\subseteq\mathbf{V}(H)$. A circle path $\langle F_1,\ldots,F_m\rangle$ in $H$, with $m\ge2$ and all $F_i$ outside $\mathbf{S}$, is \emph{unbridged relative to $\mathbf{S}$} if there are distinct $C_1,C_2\in\mathbf{S}$ such that $H$ contains
\[
 C_1\leftarrow\!\circ F_1\circ\!-\!\circ\cdots\circ\!-\!\circ F_m
       \circ\!\to C_2,\qquad C_1\leftrightarrow C_2,
\]
and $C_1C_2$ is the only adjacency between nonconsecutive vertices on $\langle C_1,F_1,\ldots,F_m,C_2\rangle$. We call $C_1$ and $C_2$ the \emph{outer vertices} of the unbridged path.
\end{myDef}
\subsection{Background knowledge}\label{sec:bk-preliminaries}
Let $H_0$ be the input PMG. We define \emph{background knowledge} in Def.~\ref{def:bk-and-identification}. Orienting a circle specified by BK may also determine the orientations of some other circles.

\begin{myDef}[Background knowledge]\label{def:bk-and-identification}
Given an input PMG $H_0$, background knowledge $\mathbf{BK}$ specifies an arrowhead or a tail at a subset of the circles of $H_0$. We assume that BK is correct, so at least one MAG consistent with $H_0$ has all the marks specified by BK. We denote the set of such MAGs by
\[
\mathbf{M}(H_0,\mathbf{BK})
=\{\mathcal{M}\in\mathbf{M}(H_0):\mathcal{M}\text{ has all marks specified by }\mathbf{BK}\}
\ne\varnothing.
\]
We allow BK at any number of vertices. Further, $\mathbf{BK}$ is \emph{singleton BK regarding $X$}, denoted by $\mathbf{BK}_X$, if every specified mark is at $X$. $\mathbf{BK}$ is \emph{local BK} if it specifies all circles at each vertex to which the knowledge is involved. Note local BK can be at several vertices.
\end{myDef}
Singleton BK regarding $X$ can specify any subset of the circles at $X$, including just one arrowhead. For example, if there are three circles at $X$, specifying the marks at two of them is singleton BK at $X$, while local BK at $X$ would specify the marks at all three circles.

A mark is \emph{identifiable} or \emph{invariant} given $H_0,\mathbf{BK}$ if every MAG in $\mathbf{M}(H_0,\mathbf{BK})$ has an arrowhead there or every such MAG has a tail there. A set of orientation rules is \emph{sound} if every arrowhead or tail it introduces occurs in all these MAGs. It is \emph{complete} if it identifies every invariant mark. Equivalently, for each circle left after applying complete rules, there can be one consistent MAG with an arrowhead there and another with a tail there.

For each vertex $X$ in a PMG $H$, we classify its neighbors based on the mark at $X$ on its edge to that neighbor. Put
\[
\begin{aligned}
\mathcal{A}_X(H)&=\{V:X\leftarrowast V\text{ in }H\},\\
\mathcal{C}_X(H)&=\{V:X\leftcircleast V\text{ in }H\},\\
\mathcal{T}_X(H)&=\{V:X\rightast V\text{ in }H\}.
\end{aligned}
\]
The sets $\mathcal{A}_X(H)$, $\mathcal{C}_X(H)$, and $\mathcal{T}_X(H)$ correspond to arrowheads, circles, and tails at $X$, respectively. For example, if there is $V\to X$ or $V\leftrightarrow X$, there is $V\in\mathcal{A}_X(H)$, while $V\in\mathcal{T}_X(H)$ if $V\leftarrow X$. Therefore, in a MAG $\mathcal M$, $\mathcal{A}_X(\mathcal M)$ is the set of parents and spouses of $X$. $\mathbf{S}\subseteq \mathcal{A}_X(\mathcal{M})$ implies that in $\mathcal{M}$ there is an arrowhead at $X$ on every edge from $X$ to a vertex in $\mathbf{S}$.

We use the following definition of the input class introduced by \citet{conf/icml/WangDZ24}.
\begin{myDef}
\label{def: partial mixed graph adaptive}
A PMG $\mathbb M$ is called a PMG \emph{compatible with local transformations} if it satisfies the following four conditions:
\begin{itemize}[left = 1pt]
\item[]\textbf{(Chordal)}  The circle component in $\mathbb M$ is chordal.
\item[]\textbf{(Balance)}  For any three vertices $A,B,C$ in $\mathbb M$, if $A\rightarrowast B \leftcircleast C$, then there is an edge between $A$ and $C$ with an arrowhead at $C$, namely, $A\rightarrowast C$. Furthermore, if the edge between $A$ and $B$ is $A\rightarrow B$, then the edge between $A$ and $C$ is either $A\rightarrow C$ or $A\rightarrowcircle C$ (i.e., it is not $A\leftrightarrow C$). And if $A\rightcircle B\leftcircleast C$, then $A$ is adjacent to $C$. Furthermore, if $A\rightcircle B\leftrightcircle C$, then $A\rightcircle C$. If $A\rightcircle B\rightarrowcircle C$, then $A\rightarrow C$ or $A\rightarrowcircle C$.
\item[]\textbf{(Complete)} For each circle at $A$ on $A\leftcircleast B$ in $\mathbb M$, there exist MAGs $\mathcal{M}_1$ and $\mathcal{M}_2$ consistent with $\mathbb M$ with $A\leftarrowast B\in \mathbf{E}(\mathcal{M}_1)$ and $A\rightast B\in \mathbf{E}(\mathcal{M}_2)$.
\item[]\textbf{(Constructive)} We can always obtain a MAG consistent with $\mathbb M$ by transforming $\rightcircle/\rightarrowcircle$ to $\rightarrow$ and transforming the circle component into a DAG without new unshielded colliders.
\end{itemize}
\end{myDef}
These conditions ensure that a complete local structure can be checked and incorporated while keeping the resulting graph in the same class. Under the completeness condition, each remaining circle can take either mark in a consistent MAG, although different circles need not be independently orientable. We obtain a \emph{canonical completion} by turning each circle-arrowhead or tail-circle edge into a directed edge and orienting the circle component as a DAG without introducing new unshielded colliders. The constructive condition ensures that the resulting graph is a consistent MAG. A PAG satisfies all four conditions, whereas a PMG obtained by fixing arbitrary circles need not satisfy them.

A complete local structure at a vertex specifies all the marks at the vertex. On a PMG compatible with local transformations, we can test in polynomial time whether a proposed complete local structure occurs in a consistent MAG. If so, we can incorporate the complete local structure to the PMG compatible with local transformations in polynomial time by the sound and complete orientation rules proposed by \citet{conf/icml/WangDZ24}, in which process all the invariant marks can be identified.

\subsection{Existing orientation rules}\label{sec:existing-rules}
To learn a PAG from observational data, \citet{journals/ai/Zhang08} presented sound and complete orientation rules, building on the completeness result for arrowheads of \citet{conf/uai/AliRSZ05}. We use their rules $\mathcal R_1$-$\mathcal R_{10}$, with the BK version of $\mathcal R_4$ established by \citet{journals/aij/WangQZ2022}.

We also use four rules $\mathcal R_{11}-\mathcal R_{14}$ for incorporating BK. Rules $\mathcal R_{11}$ and $\mathcal R_{14}$ were proposed by \citet{arxiv/emilijaexpertknowledge}. Rules $\mathcal R_{12}$ and $\mathcal R_{13}$ were proposed by \citet{conf/icml/WangDZ25}, with the first case of $\mathcal R_{12}$ already used by \citet{conf/icml/WangDZ24}.

We denote the earlier rules by $\mathbf R_{\mathrm{base}}$. They include the rules below and those described in App.~\ref{app:earlier-rules}. All conditions refer to the current PMG $H$.

\begin{enumerate}[wide=0pt,leftmargin=*]
\item[] $\mathcal R_1$. If $A\rightarrowast B\leftcircleast R$, and $A$ and $R$ are not adjacent, then orient the triple as $A\rightarrowast B\rightarrow R$.

\item[] $\mathcal R_2$. If $A\rightarrow B\rightarrowast R$ or $A\rightarrowast B\rightarrow R$, and $A\rightcircleast R$, then orient $A\rightcircleast R$ as $A\rightarrowast R$.

\item[] $\mathcal R_3$. If $A\rightarrowast B\leftarrowast R$, $A\rightcircleast D\leftcircleast R$, $A$ and $R$ are not adjacent, and $D\rightcircleast B$, then orient $D\rightcircleast B$ as $D\rightarrowast B$.

\item[] $\mathcal R_4$. If $\langle K,\dots,A,B,R\rangle$ is a discriminating path between $K$ and $R$ for $B$, and $B\leftcircleast R$, then orient $B\leftcircleast R$ as $B\rightarrow R$.

\item[] $\mathcal R_5$. For every (remaining) $A\leftrightcircle R$, if there is an uncovered circle path $p=\langle A,B,\cdots,D,R\rangle$ between $A$ and $R$ \emph{s.t.} $A,D$ are not adjacent and $B,R$ are not adjacent, then orient $A\leftrightcircle R$ and every edge on $p$ as undirected edges.

\item[] $\mathcal R_6$. If $A-B\leftcircleast R$ ($A$ and $R$ may or may not be adjacent), then orient $B\leftcircleast R$ as $B\rightast R$.

\item[] $\mathcal R_7$. If $A\rightcircle B\leftcircleast R$, and $A,R$ are not adjacent, then orient $B\leftcircleast R$ as $B\rightast R$.

\item[] $\mathcal R_8$. If $A\rightarrow B\rightarrow R$ or $A\rightcircle B\rightarrow R$, and $A\rightarrowcircle R$, then orient $A\rightarrowcircle R$ as $A\rightarrow R$.

\item[] $\mathcal R_9$. If $A\rightarrowcircle R$, and $p=\langle A,B,D,\dots,R\rangle$ is an uncovered possible directed path from $A$ to $R$ such that $R$ and $B$ are not adjacent, then orient $A\rightarrowcircle R$ as $A\rightarrow R$.

\item[] $\mathcal R_{10}$. Suppose $A\rightarrowcircle R$, $B\rightarrow R\leftarrow D$, $p_1$ is an uncovered possible directed path from $A$ to $B$, and $p_2$ is an uncovered possible directed path from $A$ to $D$. Let $U$ be the vertex adjacent to $A$ on $p_1$ ($U$ could be $B$), and $W$ be the vertex adjacent to $A$ on $p_2$ ($W$ could be $D$). If $U$ and $W$ are distinct, and are not adjacent, then orient $A\rightarrowcircle R$ as $A\rightarrow R$.

\item[] $\mathcal R_{11}$. Suppose $D\rightarrowast C\leftrightast A\leftrightast D$ and $C\rightast B\rightcircleast A$ in a PMG $H$. If $D$ is not adjacent to $B$, then orient $A\leftcircleast B$ as $A\rightarrow B$.

\item[] $\mathcal R_{12}$. If $A\rightarrowast B\rightcircle R$ or $A\rightarrowast B\leftcircle R$, then orient $B\rightcircle R$ or $B\leftcircle R$ as $B\rightarrow R$ or $B\leftarrow R$, respectively.

\item[] $\mathcal R_{13}$. Suppose $D\rightast C\leftrightast A\leftrightast D$ and $C\rightast B\rightcircleast A$ in a PMG $H$. If $D$ is not adjacent to $B$, then orient $A\leftcircleast B$ as $A\rightast B$.

\item[] $\mathcal R_{14}$. If $\langle Q_0,Q_1,\cdots,Q_k(=A),B \rangle$ is an almost discriminating path for $A$ in a PMG $H$ (App.~\ref{app:optional-r21}) and there is $A\leftcircleast B$ in $H$, then orient $A\leftcircleast B$ as $A\rightarrow B$.
\end{enumerate}

Although $\mathcal R_{11}$ and $\mathcal R_{14}$ were proposed in the absence of selection variables, they still apply when selection variables are present. See App.~\ref{app:optional-r21} for details.

\section{Complete Causal Structure Identification with BK is NP-hard}\label{sec:hardness}
In this section, we establish the NP-hardness of complete causal identification from a PAG with BK in Sec.~\ref{sec:hardness-singleton}, by reducing hypergraph two-colorability to an endpoint query under a single BK arrowhead. In light of the NP-hardness, we present an exact search procedure in Sec.~\ref{sec:exact-bk} to identify all invariant marks for incorporating general BK based on complete local transformations, and conduct a complexity analysis of the running time regarding the circles remaining at the vertices with BK.

\subsection{Complete identification from a PAG with BK}\label{sec:hardness-singleton}
To prove NP-hardness of complete identification for general BK, it suffices to consider a restricted subproblem in which BK specifies a single arrowhead. Specifically, we construct a PAG containing two disjoint edges $X\circ\rightarrow C$ and $A\circ\rightarrow B$, specify the arrowhead at $X$ on $XC$ as BK, and ask whether there is an arrowhead at $A$ on the queried edge $AB$ in some BK-consistent MAG. Since there are already arrowheads at $C$ and $B$ on the two edges in the PAG, this question is equivalent to whether $X\leftrightarrow C$ and $A\leftrightarrow B$ can occur together in a consistent MAG.

We show that answering this question is NP-hard by reducing from two-colorability of a simple $3$-uniform hypergraph. In the two-colorability problem of a $3$-uniform hypergraph, the vertices are $[r]=\{1,\dots,r\}$, and each hyperedge in $\mathbf{E}$ is a three-element subset of $[r]$. A valid coloring assigns red or blue to each vertex so that every hyperedge contains both colors. Deciding whether such a coloring exists is NP-complete \citep{Lovasz1973,Dinur2005}, and remains NP-complete when every vertex belongs to a hyperedge and there are at least two hyperedges in the graph (Lemma~\ref{pag:lem:source-restriction} in App.~\ref{app:exact-pag-hardness}). 

To encode a two-coloring in our PAG, we treat $A$ and $X$ as two sides and introduce two vertices $V_i, T_i$ for each $i\in[r]$, with $V_i$ on side $A$ and $T_i$ on side $X$. In a MAG containing both $X\leftrightarrow C$ and $A\leftrightarrow B$, let $\mathbf{P}=\{i : A\leftrightarrow V_i\}$ and $\mathbf{Q}=\{i : X\leftrightarrow T_i\}$ denote the subsets of $[r]$ selected on the side $A$ and side $X$, respectively, which play the role of the two color classes. We arrange the remaining edges so that neither $\mathbf{P}$ nor $\mathbf{Q}$ can contain an entire hyperedge, while $\mathbf{P}\cup\mathbf{Q}=[r]$ must hold. Coloring $\mathbf{P}$ red and $[r]\setminus\mathbf{P}\subseteq\mathbf{Q}$ blue is then a valid two-coloring.

\Needspace{4\baselineskip}
\begin{lemma}[Two-colorability and two simultaneous bi-directed edges]
\label{lem:coloring-bidirected}
Let $\mathbf E$ be a simple 3-uniform hypergraph on $[r]$ with no isolated vertices and $q\ge2$ hyperedges. In polynomial time we can construct a PAG $\mathcal P_{\mathbf E}$ with $X\rightarrowcircle C$ and $A\rightarrowcircle B$ on four distinct vertices, together with a MAG $\mathcal M_0$ in the MEC represented by this PAG, such that
\[
\mathbf E\text{ is two-colorable}
\quad\Longleftrightarrow\quad
\exists\mathcal M\in\mathbf M(\mathcal P_{\mathbf E}):
 X\leftrightarrow C\text{ and }A\leftrightarrow B\text{ in }\mathcal{M}.
\]
For every such hypergraph, we can also construct a MAG in this MEC with $X\leftrightarrow C$ and $A\to B$ in polynomial time. The PAG has $4+4r+12q$ vertices, and every MAG in its MEC has only directed and bi-directed edges.
\end{lemma}
\begin{figure}[!tb]
\centering
\begingroup
\tikzset{
  firsthead/.style={magedge,{Latex[length=5.2pt,width=4.8pt,color=#1,fill=#1]}-{Latex[length=4.4pt,width=4.1pt]}},
  pathshade/.style={draw=pathgreen,line width=6pt,line cap=round},
  givetail/.style={assumered,line width=1.05pt},
  smallnote/.style={font=\footnotesize,inner sep=1pt,align=center}
}
\begin{minipage}[t]{.53\linewidth}
\centering
{\small\textbf{(a)} All three vertices selected on side $Y$}\par\smallskip
\begin{tikzpicture}[x=1cm,y=.92cm,every node/.style={magvertex}]
\node (Y) at (0,3.35) {$Y$};
\node (K0) at (-1.55,2.22) {$K_0$};
\node (K1) at (1.55,2.22) {$K_1$};
\node (R0) at (-2.30,1.20) {$R_0$};
\node (S0) at (-.78,1.20) {$S_0$};
\node (R1) at (.78,1.20) {$R_1$};
\node (S1) at (2.30,1.20) {$S_1$};
\node (Zi) at (-3.10,.12) {$Z_i$};
\node (Zj) at (0,.12) {$Z_j$};
\node (Zk) at (3.10,.12) {$Z_k$};
\draw[firsthead=assumered] (Y) to[out=175,in=92] (Zi);
\draw[firsthead=assumered] (Y)--(Zj);
\draw[firsthead=assumered] (Y) to[out=5,in=88] (Zk);
\draw[firsthead=ruleblue] (Y)--(K0);
\draw[firsthead=ruleblue] (Y)--(K1);
\foreach \t in {0,1}{
  \draw[th] (K\t)--(R\t); \draw[th] (K\t)--(S\t);
  \draw[cc] (R\t)--(S\t);
}
\draw[ch] (R0)--(Zi); \draw[ch] (S0)--(Zj);
\draw[ch] (R1)--(Zj); \draw[ch] (S1)--(Zk);
\node[smallnote] at (0,-.36) {$K_0\not\sim K_1$: forbidden collider at $Y$};
\draw[gray!55,rounded corners=2pt,line width=.4pt] (-3.37,-.69) rectangle (3.37,-1.69);
\node[smallnote] at (0,-.93) {If $Y\to K_t$ for a selected pair $(u,v)$};
\node (Zu) at (-2.15,-1.39) {$Z_u$}; \node (Rt) at (-.65,-1.39) {$R_t$};
\node (St) at (.65,-1.39) {$S_t$}; \node (Zv) at (2.15,-1.39) {$Z_v$};
\draw[firsthead=ruleblue] (Rt)--(Zu); \draw[cc] (Rt)--(St);
\draw[firsthead=ruleblue] (St)--(Zv);
\end{tikzpicture}
\end{minipage}\hfill
\begin{minipage}[t]{.45\linewidth}
\centering
{\small\textbf{(b)} A vertex selected on neither side}\par\smallskip
\begin{tikzpicture}[x=1cm,y=.92cm,every node/.style={magvertex}]
\node (A) at (-2.27,3.35) {$A$}; \node (X) at (2.27,3.35) {$X$};
\node (V) at (-.82,1.94) {$V_i$}; \node (T) at (.82,1.94) {$T_i$};
\node (B) at (-2.27,.65) {$B$}; \node (U) at (-.82,.65) {$U_i$};
\node (F) at (.82,.65) {$F_i$}; \node (C) at (2.27,.65) {$C$};
\draw[pathshade] (B)--(U); \draw[pathshade] (U)--(F); \draw[pathshade] (F)--(C);
\draw[firsthead=assumered] (A)--(B); \draw[firsthead=bkpurple] (X)--(C);
\draw[th] (A)--(V); \draw[th] (X)--(T);
\draw[givetail] (A)--($(A)!.32!(V)$); \draw[givetail] (X)--($(X)!.32!(T)$);
\node[smallnote,text=assumered] at (-.95,2.96) {$i\notin\mathbf P$};
\node[smallnote,text=assumered] at (.95,2.96) {$i\notin\mathbf Q$};
\draw[th] (V)--(U); \draw[th] (T)--(F);
\draw[firsthead=ruleblue] (U)--(B); \draw[hh] (U)--(F); \draw[firsthead=ruleblue] (F)--(C);
\node[smallnote] at (0,-.19) {Active collider path given all other vertices};
\node[smallnote] at (0,-.85) {In $\mathcal M_0$, $B\perp_m C\mid\mathbf V\setminus\{B,C\}$};
\end{tikzpicture}
\end{minipage}
\endgroup
\caption{Two structural constraints in the reduction when $X\leftrightarrow C$ and $A\leftrightarrow B$ both hold. (a) Neither side $Y\in\{A,X\}$ can select all three vertices of a hyperedge $e=\{i,j,k\}$ (with $K_t, R_t, S_t$ abbreviating $K_{(e,t)}^Y, R_{(e,t)}^Y, S_{(e,t)}^Y$ and $Z_l$ denoting $V_l$ for $Y=A$ or $T_l$ for $Y=X$); the inset shows that a selected pair $(u,v)$ implies an arrowhead at $Y$ on $YK_t^Y$. (b) No vertex $i$ can be left unselected by both sides, as this activates a collider path between $B$ and $C$ that violates the $m$-separation in $\mathcal{M}_0$. Colored marks denote BK (purple), assumed marks (red), and implied marks (blue).}
\label{fig:reduction-mechanism}
\end{figure}
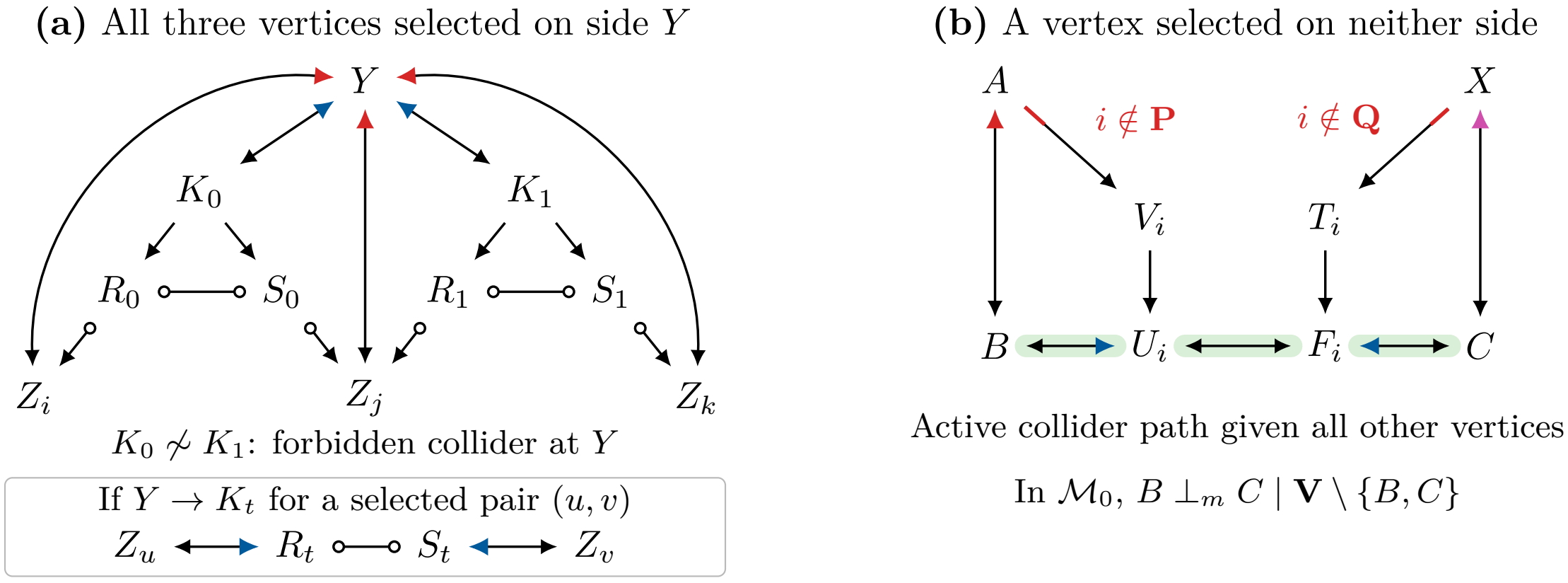

\begin{proof}[Proof sketch]
Suppose the two bi-directed edges occur together. We show that neither selected set can contain a whole hyperedge and that their union must cover $[r]$. These two properties yield a valid coloring. For the converse, we use a coloring to construct the two bi-directed edges by legitimate mark changes.

First consider a hyperedge $\mathbf e=\{i,j,k\}$ with $i<j<k$. On each side $Y\in\{A,X\}$ (writing $Z_l$ for $V_l$ when $Y=A$ and for $T_l$ when $Y=X$), we introduce two nonadjacent vertices $K_{(\mathbf e,0)}^Y$ and $K_{(\mathbf e,1)}^Y$, one for the pair $(i,j)$ and one for $(j,k)$. Write $g=(\mathbf e,t)$ for the index of either pair $(u,v)$, with fixed edges $K_g^Y\to R_g^Y$ and $K_g^Y\to S_g^Y$ as in Fig.~\ref{fig:reduction-mechanism}(a), and suppose both $u$ and $v$ are selected. As shown in the inset of Fig.~\ref{fig:reduction-mechanism}(a), we next check the remaining circle on $YK_g^Y$. If $Y\to K_g^Y$, then $R_g^Y$ and $S_g^Y$ are descendants of $Y$. Neither can point to the corresponding spouse of $Y$ ($Z_u$ or $Z_v$) according to the ancestral property. Hence both have incoming arrowheads from these spouses. To preserve the two unshielded noncolliders on $\langle Z_u,R_g^Y,S_g^Y,Z_v\rangle$, both marks on $R_g^YS_g^Y$ must be tails, forming an undirected edge whose endpoints have incoming arrowheads, which violates the ancestral property. Thus $Y\leftrightarrow K_g^Y$. Selecting all three vertices of the hyperedge would imply arrowheads at $Y$ from both nonadjacent $K$ vertices, creating the unshielded collider at $Y$ shown in Fig.~\ref{fig:reduction-mechanism}(a). This collider is absent from $\mathcal M_0$.

Suppose a consistent MAG $\mathcal M$ contains both bi-directed edges. Next, we prove that the sets must cover $[r]$. For each $i$, we introduce vertices $U_i$ and $F_i$ linked as in Fig.~\ref{fig:reduction-mechanism}(b). Suppose neither side selects $i$ for contradiction. Then $A\to V_i\to U_i$ and $X\to T_i\to F_i$. According to the ancestral property, there is neither $U_i\to B$ nor $F_i\to C$. These facts lead to the arrowheads in blue in Fig.~\ref{fig:reduction-mechanism}(b). The collider path $B\leftrightarrow U_i\leftrightarrow F_i\leftrightarrow C$ is then active given all other vertices. In $\mathcal M_0$, however, $B$ is nonadjacent to $C$ and every edge containing $C$ is directed into $C$. Thus every path from $B$ to $C$ is blocked given all other vertices, contradicting the Markov equivalence between $\mathcal M$ and $\mathcal M_0$. There is thus $\mathbf P\cup\mathbf Q=[r]$. If the sets overlap, we can color $\mathbf P$ red and the remaining vertices blue. Every blue vertex belongs to $\mathbf Q$, so neither color class contains a hyperedge.

Conversely, given a valid two-coloring with color classes $\mathbf P$ and $\mathbf Q$, neither class contains a hyperedge, so we can orient the edges at $A$ and $X$ according to $\mathbf P$ and $\mathbf Q$ in a DMAG Markov equivalent to $\mathcal{M}_0$ (App.~\ref{app:canonical-completions}). Since $\mathbf P\cup\mathbf Q=[r]$, we can then orient $X\leftrightarrow C$ and $A\leftrightarrow B$ via sequences of legitimate arrowhead additions into $C$ and $B$ without creating active collider paths between $B$ and $C$ (Apps.~\ref{app:two-head-construction} and~\ref{app:coloring-equivalence}).
\end{proof}

By Lemma~\ref{lem:coloring-bidirected}, there is always a MAG containing $A\rightarrow B$ consistent with the given BK. If the hypergraph is two-colorable, any sound and complete procedure must leave a circle at $A$ on $AB$, and otherwise it must orient that circle as a tail. Hence we can decide whether the hypergraph is two-colorable from the resulting mark at $A$ on $AB$. This leads to the following theorem.

\Needspace{4\baselineskip}
\begin{myThm}\label{hard:thm:hardness}
Given a PAG and BK, complete causal identification is NP-hard. Even when BK specifies a single arrowhead on an edge disjoint from the queried edge, deciding whether the queried circle can be an arrowhead in some consistent MAG is NP-hard, and deciding whether it is a tail in every consistent MAG is coNP-hard.
\end{myThm}

A natural question is whether complete identification becomes tractable in polynomial time when there are no selection variables. The construction in Lemma~\ref{lem:coloring-bidirected} still works in this setting because every MAG in its MEC has only directed and bi-directed edges. For each hypergraph in the reduction, we can construct a MAG consistent with BK that contains $A\to B$ in polynomial time, whether or not the hypergraph has a valid two-coloring. We can give this MAG to the algorithm as part of its input. The remaining question is whether there is another MAG consistent with BK containing an arrowhead at the same endpoint. We state this result in Corollary~\ref{cor:no-selection-hardness}.

\begin{bkCorollary}[No selection variables]
  \label{cor:no-selection-hardness}
Suppose selection variables are absent. Given a PAG with one BK arrowhead, deciding whether a remote circle can be an arrowhead in some consistent DMAG is NP-hard, and deciding whether it is a tail in every consistent DMAG is coNP-hard. Both results hold even if the input also includes a DMAG consistent with BK that contains $A\to B$ (\emph{i.e.}, a tail at the queried endpoint).
\end{bkCorollary}

Consequently, unless $\mathrm P=\mathrm{NP}$, sound and complete polynomial-time orientation rules do not exist for incorporating BK into PAGs. Since every PAG is a PMG compatible with local transformations, both hardness results also hold on this larger class, even when BK specifies a single arrowhead.

\subsection{Exact identification by local transformations}
\label{sec:exact-bk}
Since complete identification is NP-hard in general, no polynomial-time algorithm can identify all invariant marks in the worst case unless $\mathrm P=\mathrm{NP}$, so exact identification naturally relies on search. A direct search assigns a tail or an arrowhead to each remaining circle in the PAG and checks whether the resulting graph is a MAG consistent with BK. The number of assignments is exponential in the number of remaining circles. When BK specifies marks at only a few vertices of a large PAG, we can restrict branching to the complete local structures at those vertices. For each valid local structure, we apply the complete local transformation before moving to the next vertex.

Let $\mathbf S(\mathbf{BK})$ be the set of vertices at which BK specifies marks. Given an input PMG $\mathbb M_0$ compatible with local transformations, orient the circles specified by BK and apply sound orientation rules. In the resulting graph $H$, let $k$ count the circles still present at these vertices,
\[
k=\sum_{X\in\mathbf S(\mathbf{BK})}|\mathcal C_X(H)|.
\]
We propose Algorithm~\ref{alg:exact-identification} for exact identification, which uses the non-circle marks of $H$ to restrict the search. Since $H$ need not be a PMG compatible with local transformations, we apply the first transformation to $\mathbb M_0$. At each subsequent step, we retain the non-circle marks of both $H$ and the current PMG, assigning a mark only where both graphs have a circle. Each branch that processes all vertices in $\mathbf S(\mathbf{BK})$ without conflict ends at a terminal PMG $G$ in which all marks at $\mathbf S(\mathbf{BK})$ are fixed. For each endpoint $e$, Algorithm~\ref{alg:exact-identification} maintains a set $\operatorname{Rec}(e)$ of possible marks (arrowhead and/or tail) collected across all terminal PMGs.

\begin{algorithm}[!t]
\caption{Exact identification by complete local transformations}
\label{alg:exact-identification}
\small
\begin{algorithmic}[1]
\Require A PMG $\mathbb M_0$ compatible with local transformations, BK, and $H$ as above
\Ensure A graph containing exactly the invariant marks given $\mathbb M_0$ and BK
\State Order $\mathbf S(\mathbf{BK})$ as $X_1,\ldots,X_s$.
\State Initialize $\operatorname{Rec}(e)\gets\varnothing$ at each endpoint $e$.
\State \Call{Search}{$\mathbb M_0,1$}
\State \Return $H$ with each circle $e$ satisfying $|\operatorname{Rec}(e)|=1$ set to its unique recorded mark.
\Procedure{Search}{$G,i$}
    \If{$i=s+1$}
        \State For each endpoint $e$, add the mark at $e$ in $G$ to $\operatorname{Rec}(e)$ (adding both arrowhead and tail if it is a circle).
        \State \Return
    \EndIf
    \For{each complete local structure at $X_i$ agreeing with all non-circle marks of $G$ and $H$}
        \If{the local structure is valid for $G$}
            \State Obtain $G'$ by applying its complete local transformation to $G$.
            \If{no non-circle mark of $G'$ disagrees with a non-circle mark of $H$}
                \State \Call{Search}{$G',i+1$}
            \EndIf
        \EndIf
    \EndFor
\EndProcedure
\end{algorithmic}
\end{algorithm}

Each terminal PMG $G$ fixes all marks at $\mathbf S(\mathbf{BK})$ but may still contain circles elsewhere, and it represents a subset of MAGs in $\mathbf M(\mathbb M_0,\mathbf{BK})$. The union of the MAG classes represented by all terminal PMGs is $\mathbf M(\mathbb M_0,\mathbf{BK})$. Since complete local transformations preserve completeness, any circle in a terminal PMG $G$ can occur as an arrowhead in some MAG consistent with $G$ and occur as a tail in another. Therefore, when Algorithm~\ref{alg:exact-identification} terminates, $\operatorname{Rec}(e)$ contains exactly the marks that can occur at $e$ in $\mathbf M(\mathbb M_0,\mathbf{BK})$, and $|\operatorname{Rec}(e)|=1$ holds if and only if the mark at $e$ is invariant.

Let $T_{\rm LT}(n)$ denote the worst-case time on an $n$-vertex graph to test a complete local structure, apply the complete local transformation when valid, and check for conflicts with $H$. By \citet{conf/icml/WangDZ24}, $T_{\rm LT}(n)$ is polynomial in $n$.

\begin{proposition}\label{thm:general-fpt}
Given $H$ as above, Algorithm~\ref{alg:exact-identification} identifies all invariant endpoint marks in $\mathbf M(\mathbb M_0,\mathbf{BK})$ in
\begin{equation}
O\!\left(2^k\bigl(|\mathbf S(\mathbf{BK})|T_{\rm LT}(n)+n^2\bigr)\right)
\label{eq:general-fpt}
\end{equation}
time. The running time is polynomial whenever
\begin{equation}
k\le c\log_2(n+1)
\label{eq:general-log}
\end{equation}
for a fixed $c>0$ and $H$ is obtained in polynomial time.
\end{proposition}

Note that only the circles at vertices in $\mathbf S(\mathbf{BK})$ contribute to the exponent $k$. If both ends of an edge are circles at vertices in $\mathbf S(\mathbf{BK})$, they contribute two to $k$, because the two marks are assigned separately. Hence, if a sound rule orients one of these circles before the search, $k$ decreases by one and the factor $2^k$ in the running-time bound is halved. During the search, applying a complete local transformation can also reduce subsequent branching by fixing marks at unvisited vertices. We prove Proposition~\ref{thm:general-fpt} in App.~\ref{app:general-proofs}.

We can further tighten Algorithm~\ref{alg:exact-identification} using the clique condition for valid complete local structures. At depth $i$, any valid local structure at $X_i$ must assign arrowheads only to a clique among the current circle-neighbors of $X_i$ (Lemma~\ref{thm: local complete}(i) in App.~\ref{app:local-transform}). Thus the circles in $\mathcal C_{X_i}(H)$ that receive arrowheads at $X_i$ must form a clique in the induced subgraph $H[\mathcal C_{X_i}(H)]$. Restricting the loop at $X_i$ in Algorithm~\ref{alg:exact-identification} to cliques of $H[\mathcal C_{X_i}(H)]$ yields the following tractability guarantee for sparse and bounded-clique-number inputs.

\begin{bkCorollary}\label{cor:exact-sparse}
Let $s=|\mathbf S(\mathbf{BK})|$, let $c_i$ denote the number of cliques (including the empty set) in $H[\mathcal C_{X_i}(H)]$ for each $X_i\in\mathbf S(\mathbf{BK})$, and let $C=\prod_{i=1}^s c_i$. Restricting the loop at each $X_i$ in Algorithm~\ref{alg:exact-identification} to cliques identifies all invariant endpoint marks in $\mathbf M(\mathbb M_0,\mathbf{BK})$ in
\[
O\!\left(C\bigl(sT_{\rm LT}(n)+n^2\bigr)\right)
\]
time. In particular, when $H$ is obtained in polynomial time and $s$ is fixed, complete causal identification runs in polynomial time whenever the skeleton of $\mathbb M_0$ has bounded clique number $\omega$ (with $C\le n^{s(\omega-1)}$) or bounded degeneracy $d\ge1$ (with $C\le 2^{(d-1)s}n^s$), which includes graphs of bounded maximum degree, bounded treewidth, and planar graphs.
\end{bkCorollary}

We prove Corollary~\ref{cor:exact-sparse} in App.~\ref{app:general-proofs}. Because $s=1$ in Theorem~\ref{hard:thm:hardness} and $s=2$ in Theorem~\ref{thm:general-head-hardness}, Corollary~\ref{cor:exact-sparse} shows that complete identification becomes tractable for fixed $s$ on PAGs of bounded maximum degree, bounded treewidth, or bounded clique number. Consequently, unbounded cliques are unavoidable in the hardness constructions of Theorems~\ref{hard:thm:hardness} and~\ref{thm:general-head-hardness} unless $\mathrm P=\mathrm{NP}$.

\section{Novel Orientation Rules and Identification Results}\label{sec:all rules}

Although complete identification with general BK is NP-hard, many invariant marks can still be identified in polynomial time. In this section, we focus on how to identify such marks. To decide whether a circle must be a tail, we can assume that a consistent MAG has an arrowhead there and check what follows. The assumption may make a vertex $X$ an ancestor of another vertex when there is an arrowhead at $X$ on the edge between them, or require both an arrowhead and a tail at the same endpoint. Both cases are invalid, which rules out an arrowhead there. In addition, to identify invariant arrowheads, we can start with the opposite assumption and test what a tail would imply. Throughout this section, $H$ is a refinement of a PAG with $\mathbf M(H)\ne\varnothing$.

In Sec.~\ref{sec:rule-definitions}, we introduce forward-forcing reachability to identify the descendants implied by the direction of one edge, and combine it with unbridged paths to test whether those descendants are possible. In Sec.~\ref{sec:rule-local-conditions}, we define jointly implied arrowheads and local conflicts to test assumptions at a single vertex. We combine these tests into two orientation rules in Sec.~\ref{sec:strengthened-rules}. We then study what these rules can identify on PMGs compatible with local transformations under two restricted forms of BK. In Sec.~\ref{sec:multi-tail-scope}, we establish completeness for tail-only BK. In Sec.~\ref{sec:singleton-completeness}, we classify the four endpoint queries for singleton BK and show that invariant-arrowhead identification can become coNP-hard once BK involves two vertices.

\subsection{Directed continuations and unbridged paths}\label{sec:rule-definitions}
To determine whether orienting an edge as $X\rightarrow T$ leads to an ancestral conflict, we first characterize which other vertices must then be proper descendants of $X$. Suppose a MAG consistent with $H$ contains $X\to T$. In Definition~\ref{def:r22r23-reachability}, we use walks in $H$ to identify vertices that must be proper descendants of $X$ in that MAG.

\begin{myDef}[Forward-forcing reachability]
\label{def:r22r23-reachability}
Consider a walk $\langle V_0,\ldots,V_k\rangle$, $k\geq1$, in $H$. The walk is \emph{forward-forcing} if on each edge $V_iV_{i+1}$, the mark at $V_i$ is a circle or a tail and the mark at $V_{i+1}$ is a circle or an arrowhead, and each consecutive triple $V_{i-1},V_i,V_{i+1}$ consists of distinct vertices and satisfies at least one of the following conditions:
\begin{enumerate}
\item[(i)] $V_{i-1}\not\sim V_{i+1}$.
\item[(ii)] The mark at $V_i$ on $V_iV_{i+1}$ is a tail.
\end{enumerate}
Vertices may repeat elsewhere in the walk. For a neighbor $T$ of $X$, let $\mathbf{U}_X(T)$ be the set of vertices reached by forward-forcing walks starting with $\langle X,T\rangle$. The one-edge walk $\langle X,T\rangle$ already reaches $T$, so $T\in\mathbf{U}_X(T)$ if the mark at $X$ on $XT$ is a circle or a tail and the mark at $T$ is a circle or an arrowhead. Otherwise $\mathbf{U}_X(T)=\varnothing$.
\end{myDef}
If a consistent MAG contains $X\to T$, every later edge of a forward-forcing walk starting with $\langle X,T\rangle$ must point forward, since otherwise there would be a new unshielded collider or an arrowhead into an undirected edge. It follows that every vertex in $\mathbf{U}_X(T)$ is a proper descendant of $X$ in any consistent MAG containing $X\to T$. Whereas $\PossDe(X,H)$ only requires a possible directed path, every vertex in $\mathbf{U}_X(T)$ must be a proper descendant of $X$ whenever $X\to T$ holds. Allowing walks rather than paths simplifies reachability computation in $H$, while acyclicity ensures that any such walk becomes a simple directed path in that MAG (Lemma~\ref{lem:bk-forward}).

To test whether a MAG consistent with $H$ can contain $X\to T$, we use the descendant relations established above together with unbridged paths defined in Def.~\ref{def:unbridged path}.

\begin{figure}[!hb]
\centering
\begin{tikzpicture}[scale=.78]
\node[magvertex] (C1) at (-1.0,1.1) {$C_1$};
\node[magvertex] (C2) at (1.0,1.1) {$C_2$};
\node[magvertex] (F1) at (-1.0,-.9) {$F_1$};
\node[magvertex] (F2) at (1.0,-.9) {$F_2$};
\draw[hh] (C1)--(C2);
\draw[hc] (C1)--(F1);
\draw[cc] (F1)--(F2);
\draw[hc] (C2)--(F2);
\end{tikzpicture}
\caption{The circle path $\langle F_1,F_2\rangle$ is unbridged relative to $\{C_1,C_2\}$.}
\label{fig:circle-walk-condition}
\end{figure}
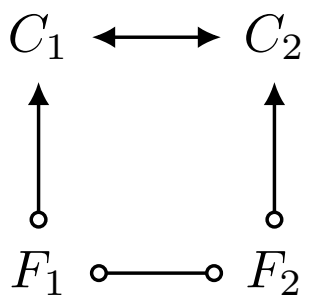

Consider the structure in Fig.~\ref{fig:circle-walk-condition}. If $F_1$ and $F_2$ are proper descendants of $X$ in a consistent MAG, each has an incoming arrowhead, which implies that $F_1F_2$ cannot be undirected. An arrowhead at $F_2$ on $F_1F_2$ implies $F_2\to C_2$ to avoid a new unshielded collider at $F_2$. Likewise, an arrowhead at $F_1$ implies $F_1\to C_1$. On a longer unbridged path, avoiding new unshielded colliders at each vertex yields a directed path along the circle edges to $C_1$ or $C_2$. Let $\mathbf{Q}$ be a set of neighbors of $X$ such that there is an arrowhead at $X$ on $XW$ for every $W\in\mathbf{Q}$ in the MAG under consideration. Suppose $\langle F_1,\ldots,F_m\rangle$ is unbridged relative to $\mathbf{Q}\cup\{X\}$, with outer vertices $C_1,C_2\in\mathbf{Q}\cup\{X\}$, and every $F_i$ belongs to $\mathbf{U}_X(T)$. If the MAG contains $X\to T$, all $F_i$ are proper descendants of $X$, so a directed walk from $X$ reaches $C_1$ or $C_2$. Since each of $C_1$ and $C_2$ is either $X$ itself or a neighbor $W\in\mathbf{Q}$ with an arrowhead at $X$ on $XW$, this forms a directed cycle or an almost directed cycle. Hence the MAG cannot contain $X\to T$. We formalize this conflict in Lemma~\ref{lem:bk-circle-walk} (App.~\ref{app:jointly-implied-arrowheads}).

\subsection{Arrowheads and local conflicts}\label{sec:rule-local-conditions}
Recall from Sec.~\ref{sec:bk-preliminaries} that $\mathcal A_X(H)$, $\mathcal C_X(H)$, and $\mathcal T_X(H)$ are the sets of neighbors of $X$ with an arrowhead, a circle, and a tail at $X$ on the connecting edge, respectively. For the current graph $H$, we denote these sets by $\mathcal A_X$, $\mathcal C_X$, and $\mathcal T_X$ for brevity.

An additional arrowhead at $X$ may imply arrowheads on its other edges. For example, if $H$ contains $V\to W\rightarrowast X$, then a tail at $X$ on $XV$ would make $X$ an ancestor of $W$. Hence the mark at $X$ on $XV$ must also be an arrowhead. In some cases, a single assumed arrowhead does not imply a new arrowhead at $X$, while two assumed arrowheads together imply one through an unbridged path, for instance. To capture such single and joint implications, we extend the \emph{prior-to} relation of \citet{conf/icml/WangDZ25} in Definition~\ref{def:joint-prior-simple}.

\begin{myDef}[Jointly implied arrowheads]
\label{def:joint-prior-simple}
Consider a vertex $X$ in $H$. Let $\mathbf{P}$ be a set of one or two neighbors of $X$ for which we assume an arrowhead at $X$ on each connecting edge. Let $V$ be a neighbor of $X$ outside $\mathbf{P}$. We write $\mathbf{P}\Rightarrow_X V$ if at least one of the following conditions holds:
\begin{enumerate}
\item[(a)] $V\in \mathcal{C}_X$ and there is $W\in \mathbf{P}\cap \mathcal{C}_X$ with $V\to W$ in $H$.
\item[(b)] A forward-forcing walk starting with $\langle X,V\rangle$ reaches a vertex in $\mathbf{P}\cup \mathcal{A}_X\cup\{X\}$, that is, $\mathbf{U}_X(V)\cap(\mathbf{P}\cup \mathcal{A}_X\cup\{X\})\ne\varnothing$.
\item[(c)] There is an unbridged path $\langle F_1,\ldots,F_m\rangle$ relative to $\mathbf{P}\cup\mathcal{A}_X\cup\{X\}$ with $F_i\in\mathbf{U}_X(V)$ for every $i$.
\end{enumerate}
Let $\mathbf{S}$ denote the neighbors whose edges to $X$ we initially assume have an arrowhead at $X$. Starting from $\mathbf{S}\cup\mathcal{A}_X$ with $H$ fixed, we repeatedly add a neighbor $V$ whenever $\mathbf{P}\Rightarrow_X V$ for some set $\mathbf{P}$ of one or two neighbors already in the set. We denote the resulting set by $\mathcal{J}_X(\mathbf{S})$. It is the smallest set containing the starting neighbors and every neighbor implied by one or two of its elements. In every MAG consistent with $H$ and satisfying the assumed arrowheads, there is an arrowhead at $X$ on the edge connecting $X$ and each vertex in $\mathcal{J}_X(\mathbf{S})$, as shown by Lemma~\ref{lem:bk-local-conditions-sound} in App.~\ref{app:jointly-implied-arrowheads}. If $\mathbf{S}$ and $\mathcal{A}_X$ are empty, there are no neighbors that can enter $\mathbf{P}$, so $\mathcal{J}_X(\varnothing)=\varnothing$.
\end{myDef}

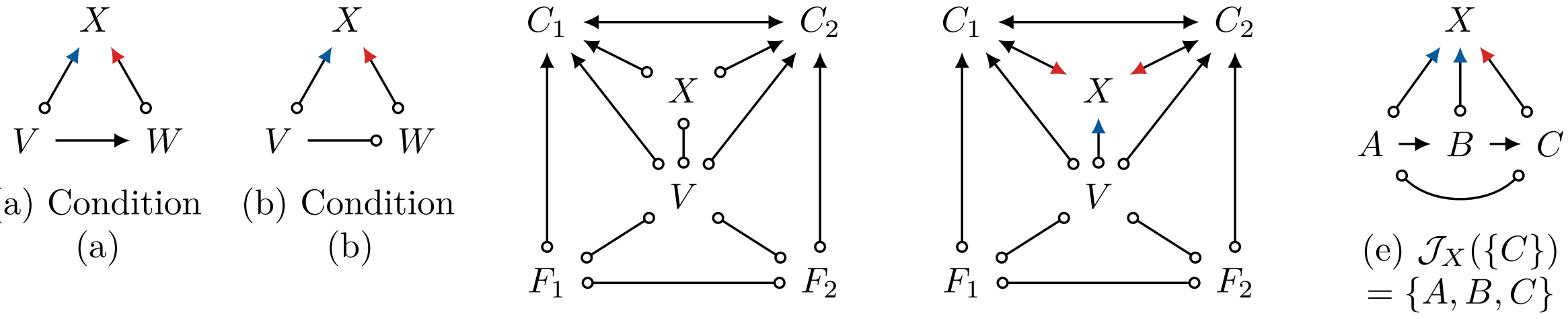
\begin{figure}[!tb]
\centering
\captionsetup[subfigure]{hypcap=true}
\renewcommand{\thesubfigure}{(\alph{subfigure})}
\begin{subfigure}[t]{.145\linewidth}\centering
\phantomsubcaption\label{fig:joint-arrowhead-direct}
\begin{tikzpicture}[scale=.68]
\node[magvertex] (X) at (0,1.35) {$X$};
\node[magvertex] (V) at (-1.0,-.4) {$V$};
\node[magvertex] (W) at (1.0,-.4) {$W$};
\draw[th] (V)--(W);
\draw[magedge,{Latex[length=4.4pt,width=4.1pt,color=assumered,fill=assumered]}-{Circle[open,length=3.4pt,width=3.4pt]}] (X)--(W);
\draw[magedge,{Latex[length=4.4pt,width=4.1pt,color=ruleblue,fill=ruleblue]}-{Circle[open,length=3.4pt,width=3.4pt]}] (X)--(V);
\end{tikzpicture}
\par\smallskip\small (a) Condition (a)
\end{subfigure}\hfill
\begin{subfigure}[t]{.145\linewidth}\centering
\phantomsubcaption\label{fig:joint-arrowhead-walk}
\begin{tikzpicture}[scale=.68]
\node[magvertex] (X) at (0,1.35) {$X$};
\node[magvertex] (V) at (-1.0,-.4) {$V$};
\node[magvertex] (W) at (1.0,-.4) {$W$};
\draw[tc] (V)--(W);
\draw[magedge,{Latex[length=4.4pt,width=4.1pt,color=assumered,fill=assumered]}-{Circle[open,length=3.4pt,width=3.4pt]}] (X)--(W);
\draw[magedge,{Latex[length=4.4pt,width=4.1pt,color=ruleblue,fill=ruleblue]}-{Circle[open,length=3.4pt,width=3.4pt]}] (X)--(V);
\end{tikzpicture}
\par\smallskip\small (b) Condition (b)
\end{subfigure}\hfill
\begin{subfigure}[t]{.245\linewidth}\centering
\phantomsubcaption\label{fig:joint-arrowhead-circle-input}
\begin{tikzpicture}[scale=.61]
\node[magvertex] (C1) at (-2.2,2.2) {$C_1$};
\node[magvertex] (C2) at (2.2,2.2) {$C_2$};
\node[magvertex] (X) at (0,1.1) {$X$};
\node[magvertex] (V) at (0,-.6) {$V$};
\node[magvertex] (F1) at (-2.2,-2.0) {$F_1$};
\node[magvertex] (F2) at (2.2,-2.0) {$F_2$};
\draw[hh] (C1)--(C2);
\draw[ch] (V)--(C1);
\draw[ch] (V)--(C2);
\draw[hc] (C1)--(F1);
\draw[hc] (C2)--(F2);
\draw[cc] (F1)--(F2);
\draw[cc] (V)--(F1);
\draw[cc] (V)--(F2);
\draw[ch] (X)--(C1);
\draw[ch] (X)--(C2);
\draw[cc] (X)--(V);
\end{tikzpicture}
\par\smallskip\small (c) The input $H=\mathcal P$\par
\small $\mathbf{U}_X(V)=\{V,F_1,F_2\}$
\end{subfigure}\hfill
\begin{subfigure}[t]{.245\linewidth}\centering
\phantomsubcaption\label{fig:joint-arrowhead-circle-result}
\begin{tikzpicture}[scale=.61]
\node[magvertex] (C1) at (-2.2,2.2) {$C_1$};
\node[magvertex] (C2) at (2.2,2.2) {$C_2$};
\node[magvertex] (X) at (0,1.1) {$X$};
\node[magvertex] (V) at (0,-.6) {$V$};
\node[magvertex] (F1) at (-2.2,-2.0) {$F_1$};
\node[magvertex] (F2) at (2.2,-2.0) {$F_2$};
\draw[hh] (C1)--(C2);
\draw[ch] (V)--(C1);
\draw[ch] (V)--(C2);
\draw[hc] (C1)--(F1);
\draw[hc] (C2)--(F2);
\draw[cc] (F1)--(F2);
\draw[cc] (V)--(F1);
\draw[cc] (V)--(F2);
\draw[magedge,{Latex[length=4.4pt,width=4.1pt,color=assumered,fill=assumered]}-{Latex[length=4.4pt,width=4.1pt]}] (X)--(C1);
\draw[magedge,{Latex[length=4.4pt,width=4.1pt,color=assumered,fill=assumered]}-{Latex[length=4.4pt,width=4.1pt]}] (X)--(C2);
\draw[magedge,{Latex[length=4.4pt,width=4.1pt,color=ruleblue,fill=ruleblue]}-{Circle[open,length=3.4pt,width=3.4pt]}] (X)--(V);
\end{tikzpicture}
\par\smallskip\small (d) Condition (c)
\end{subfigure}\hfill
\begin{subfigure}[t]{.18\linewidth}\centering
\phantomsubcaption\label{fig:joint-arrowhead-iteration}
\begin{tikzpicture}[scale=.68]
\node[magvertex] (X) at (0,1.4) {$X$};
\node[magvertex] (A) at (-1.3,-.4) {$A$};
\node[magvertex] (B) at (0,-.4) {$B$};
\node[magvertex] (C) at (1.3,-.4) {$C$};
\draw[th] (A)--(B);
\draw[th] (B)--(C);
\draw[cc] (A) to[out=-45,in=-135] (C);
\draw[magedge,{Latex[length=4.4pt,width=4.1pt,color=assumered,fill=assumered]}-{Circle[open,length=3.4pt,width=3.4pt]}] (X)--(C);
\draw[magedge,{Latex[length=4.4pt,width=4.1pt,color=ruleblue,fill=ruleblue]}-{Circle[open,length=3.4pt,width=3.4pt]}] (X)--(B);
\draw[magedge,{Latex[length=4.4pt,width=4.1pt,color=ruleblue,fill=ruleblue]}-{Circle[open,length=3.4pt,width=3.4pt]}] (X)--(A);
\end{tikzpicture}
\par\smallskip\small (e) $\mathcal{J}_X(\{C\})$\par
\small $=\{A,B,C\}$
\end{subfigure}
\caption{Examples for Def.~\ref{def:joint-prior-simple}. The red arrowheads are assumed and the blue arrowheads are implied. All colored marks are circles in the input graph $H$. Figures~\ref{fig:joint-arrowhead-direct} and~\ref{fig:joint-arrowhead-walk} show conditions (a) and (b), respectively. Figure~\ref{fig:joint-arrowhead-circle-input} shows the input PAG for the implication by condition (c) in Fig.~\ref{fig:joint-arrowhead-circle-result}. Figure~\ref{fig:joint-arrowhead-iteration} shows successive applications of condition (a).}
\label{fig:joint-arrowhead-condition}
\end{figure}

We illustrate each condition in Def.~\ref{def:joint-prior-simple} in turn. For each implication $\mathbf{P}\Rightarrow_X V$, consider a consistent MAG with the assumed arrowheads at $X$ on the edges to $\mathbf{P}$. Since $\mathbf{P}$ contains at least one neighbor, there is an incoming arrowhead at $X$. A tail at $X$ on $XV$ would therefore imply $X\to V$.

Figure~\ref{fig:joint-arrowhead-direct} shows condition (a), where there is a directed edge between two neighbors of $X$. If $X\to V$, the edge $V\to W$ leads to a directed path from $X$ to $W$, contradicting the assumed arrowhead at $X$ on $XW$. Thus the mark at $X$ on $XV$ must be an arrowhead.

Figure~\ref{fig:joint-arrowhead-walk} shows condition (b), where a forward-forcing walk reaches a neighbor with an assumed or fixed arrowhead at $X$, or returns to $X$. Note that $H$ contains $V-\circ W$. The triple $\langle X,V,W\rangle$ is shielded because $X$ and $W$ are adjacent. The tail at $V$ on $VW$ makes the walk forward-forcing. If the MAG contains $X\to V$, the arrowhead at $V$ on $XV$ implies $V\to W$. The path $X\to V\to W$ again contradicts the assumed arrowhead at $X$ on $XW$.

We illustrate condition (c) in Figs.~\ref{fig:joint-arrowhead-circle-input} and~\ref{fig:joint-arrowhead-circle-result}. In the input PAG, $\mathbf{U}_X(V)=\{V,F_1,F_2\}$. We assume arrowheads at $X$ on both $XC_1$ and $XC_2$. The path $\langle F_1,F_2\rangle$ is unbridged relative to $\{C_1,C_2,X\}$, with $C_1,C_2$ as its outer vertices. A tail at $X$ on $XV$ would imply $X\to V$, making both $F_1$ and $F_2$ proper descendants of $X$. By Lemma~\ref{lem:bk-circle-walk} in App.~\ref{app:jointly-implied-arrowheads}, this is impossible. Thus $\{C_1,C_2\}\Rightarrow_X V$. If we assume an arrowhead at $X$ on just one edge $XC_i$, then $\mathcal{J}_X(\{C_i\})=\{C_i\}$ for $i=1,2$.

Figure~\ref{fig:joint-arrowhead-iteration} shows how an implied arrowhead can be used in the next step. Starting with $\mathbf{S}=\{C\}$, we first apply condition (a) to obtain $\{C\}\Rightarrow_X B$. We add $B$ to the collected neighbors and then use $\{B\}\Rightarrow_X A$ to add $A$. Thus $\mathcal{J}_X(\{C\})=\{A,B,C\}$.

If $A$ is \emph{prior to} $B$ relative to $X$, as defined by \citet{conf/icml/WangDZ25}, then $A\in\mathcal{J}_X(\{B\})$. In the path condition of the prior-to relation, appending the final directed edge to the uncovered possible directed path yields a forward-forcing walk. The tail on that directed edge allows the last triple to be shielded. We give the full proof in App.~\ref{app:rule-correspondence}. To obtain $\mathcal{J}_X(\mathbf{S})$, we add each neighbor of $X$ at most once and keep $H$ fixed. We describe how to compute $\mathcal{J}_X(\mathbf{S})$ and analyze its running time in App.~\ref{app:fixed-graph-searches}.

An assumed arrowhead at $X$ may imply a tail at an endpoint that is already required to be an arrowhead, which rules out the assumption. In Definition~\ref{def:r22r23-bad}, we present three conditions under which the assumed arrowheads cannot occur together in a consistent MAG.

\begin{myDef}[Local conflicts]
\label{def:r22r23-bad}
Consider a vertex $X$ in $H$ and a set $\mathbf{S}$ of its neighbors. Assume an arrowhead at $X$ on $XV$ for every $V\in\mathbf S$, and let $\mathbf Q=\mathcal J_X(\mathbf S)$. If $\mathbf{Q}$ is empty, there is no local conflict. Otherwise, define
\[
 \mathbf{O}_X(\mathbf{Q})=\mathcal{T}_X\cup\{V\in\mathcal{C}_X:\text{some }W\in\mathbf{Q}\setminus\{V\}\text{ is nonadjacent to }V\}.
\]
We say that incorporating the arrowheads specified by $\mathbf{S}$ leads to a \emph{local conflict} if any of the following conditions holds:
\begin{enumerate}
\item[(i)] There is a tail at $V$ on $XV$ for some $V\in\mathbf{O}_X(\mathbf{Q})$.
\item[(ii)] $\mathbf{Q}\cap\mathbf{O}_X(\mathbf{Q})\ne\varnothing$.
\item[(iii)] There is an unbridged path $\langle F_1,\ldots,F_m\rangle$ relative to $\mathbf{Q}\cup\{X\}$ such that, for every $i$, there is a $T_i\in\mathbf{O}_X(\mathbf{Q})$ with $F_i\in\mathbf{U}_X(T_i)$. The first neighbors $T_i$ need not all be the same.
\end{enumerate}
\end{myDef}

\begin{figure}[!tb]
\centering
\begin{minipage}[t]{.30\linewidth}\centering
\begin{tikzpicture}[scale=.80]
\node[magvertex] (C) at (0,1.35) {$C$};
\node[magvertex] (X) at (0,-.25) {$X$};
\node[magvertex] (V) at (1.5,-.25) {$V$};
\draw[magedge,{Circle[open,length=3.4pt,width=3.4pt]}-{Latex[length=4.4pt,width=4.1pt,color=assumered,fill=assumered]}] (C)--(X);
\draw[tt] (X)--(V);
\end{tikzpicture}
\par\smallskip\small (a) An incoming arrowhead and an undirected edge
\end{minipage}\hfill
\begin{minipage}[t]{.30\linewidth}\centering
\begin{tikzpicture}[scale=.80]
\node[magvertex] (X) at (-1,1.15) {$X$};
\node[magvertex] (C) at (1,1.15) {$C$};
\node[magvertex] (V) at (0,-.45) {$V$};
\draw[magedge,{Latex[length=4.4pt,width=4.1pt,color=assumered,fill=assumered]}-{Circle[open,length=3.4pt,width=3.4pt]}] (X)--(C);
\draw[magedge,-{Latex[length=4.4pt,width=4.1pt,color=ruleblue,fill=ruleblue]}] (X)--(V);
\draw[th] (V)--(C);
\end{tikzpicture}
\par\smallskip\small (b) A directed path to $C$
\end{minipage}\hfill
\begin{minipage}[t]{.30\linewidth}\centering
\begin{tikzpicture}[scale=.65]
\node[magvertex] (X) at (0,0) {$X$};
\node[magvertex] (C1) at (-1.35,1.45) {$C_1$};
\node[magvertex] (C2) at (1.35,1.45) {$C_2$};
\node[magvertex] (F1) at (-1.35,-1.35) {$F_1$};
\node[magvertex] (F2) at (1.35,-1.35) {$F_2$};
\draw[hh] (C1)--(C2);
\draw[hc] (C1)--(F1);
\draw[hc] (C2)--(F2);
\draw[cc] (F1)--(F2);
\draw[magedge,{Latex[length=4.4pt,width=4.1pt,color=assumered,fill=assumered]}-{Latex[length=4.4pt,width=4.1pt]}] (X)--(C1);
\draw[magedge,{Latex[length=4.4pt,width=4.1pt,color=assumered,fill=assumered]}-{Latex[length=4.4pt,width=4.1pt]}] (X)--(C2);
\draw[magedge,-{Latex[length=4.4pt,width=4.1pt,color=ruleblue,fill=ruleblue]}] (X)--(F1);
\draw[magedge,-{Latex[length=4.4pt,width=4.1pt,color=ruleblue,fill=ruleblue]}] (X)--(F2);
\end{tikzpicture}
\par\smallskip\small (c) Descendants on an unbridged path
\end{minipage}
\caption{The conflict cases in Def.~\ref{def:r22r23-bad}. Red arrowheads are assumed at circles, and blue marks follow from the assumptions. Figures~\ref{fig:local-arrowhead-conflicts}(a), (b), and (c) show conditions (i), (ii), and (iii), respectively.}
\label{fig:local-arrowhead-conflicts}
\end{figure}
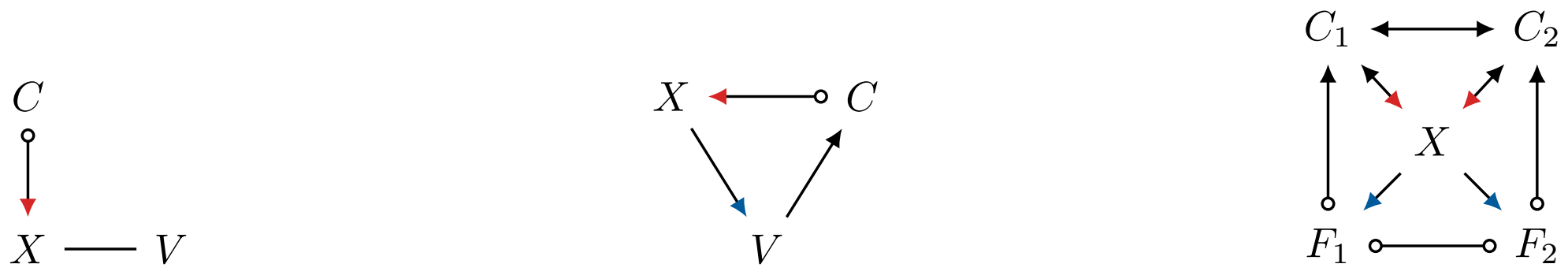

In Def.~\ref{def:r22r23-bad}, $\mathbf{O}_X(\mathbf{Q})$ consists of the neighbors whose edges must point out of $X$ when $\mathbf{Q}\ne\varnothing$. Specifically, a fixed tail at $X$ leads to an outgoing edge because an incoming arrowhead at $X$ excludes an undirected edge, and a circle at $X$ must also be a tail if an arrowhead there would form a new unshielded collider with a nonadjacent neighbor in $\mathbf{Q}$. Condition (i) excludes an arrowhead into an undirected edge, as in Fig.~\ref{fig:local-arrowhead-conflicts}(a). For condition (ii), consider Fig.~\ref{fig:local-arrowhead-conflicts}(b). From the assumed arrowhead at $X$ on $XC$ and the forward-forcing walk $\langle X,V,C\rangle$, we infer an arrowhead at $X$ on $XV$, so $V\in\mathbf{Q}$. Since there is a tail at $X$ on $XV$, we also have $V\in\mathbf{O}_X(\mathbf{Q})$. Thus $V\in\mathbf{Q}\cap\mathbf{O}_X(\mathbf{Q})$, so condition (ii) holds.

In condition (iii), each forward-forcing walk starts with an edge that must point out of $X$, so each vertex $F_i$ of the unbridged path must be a proper descendant of $X$. As in the proof of Lemma~\ref{lem:bk-circle-walk} in App.~\ref{app:jointly-implied-arrowheads}, a directed path from some $F_i$ must reach one of the two outer vertices. Reaching $X$ would form a directed cycle, and reaching a neighbor $W\in\mathbf{Q}$ would make $X$ an ancestor of $W$, violating the ancestral property due to the arrowhead at $X$ on $XW$.

For a concrete example of the last condition, consider Fig.~\ref{fig:local-arrowhead-conflicts}(c) before adding its colored arrowheads. We have $\mathcal{A}_X=\varnothing$, the fixed tails are on $XF_1$ and $XF_2$, and the two circles on $XC_1,XC_2$ are the marks being tested. For $\mathbf{S}=\{C_1,C_2\}$, the implied set is $\mathbf{Q}=\mathbf{S}$. The incoming arrowheads assumed at $X$ imply $X\to F_i$ for $i=1,2$, so $\mathbf{O}_X(\mathbf{Q})=\{F_1,F_2\}$. Each $F_i$ is reached by the one-edge walk $\langle X,F_i\rangle$. The path $\langle F_1,F_2\rangle$ is unbridged relative to $\mathbf{Q}\cup\{X\}$, with $C_1,C_2$ as its outer vertices. In this case, condition (iii) holds. Consequently, the two assumed arrowheads cannot occur together. Note that either one of these two circles can be an arrowhead in a consistent MAG, whereas orienting both as arrowheads is invalid.

When there is a local conflict, no MAG consistent with $H$ contains all the assumed arrowheads, as shown in Lemma~\ref{lem:bk-local-conditions-sound} in App.~\ref{app:jointly-implied-arrowheads}. Even if $H$ has no fixed arrowhead at $X$, a nonempty $\mathbf S$ would require an incoming arrowhead at $X$ and hence exclude any undirected edge containing $X$. If $\mathcal J_X(\mathbf S)$ is empty, we have neither an assumed nor a fixed incoming arrowhead at $X$, so we do not need these tests.

\subsection{Novel orientation rules}\label{sec:strengthened-rules}
We now combine the forward-forcing and local-conflict tests into two orientation rules that apply to BK at any number of vertices. At each step, we test the conditions for a circle in the current graph $H$ and orient it if a condition holds. To test for a local conflict at a vertex $X$, we let $\mathbf S$ in Def.~\ref{def:r22r23-bad} be the set of neighbors for which we assume an arrowhead at $X$, while all fixed arrowheads at $X$ are included through $\mathcal A_X$. These assumed arrowheads are used only for the conflict test.

For a vertex $X$ and a set of vertices $\mathbf Y$, let $\mathbf F_X(\mathbf Y)$ denote the set of neighbors $T$ of $X$ such that a forward-forcing walk starting with $\langle X,T\rangle$ reaches a vertex in $\mathbf Y$. By Def.~\ref{def:r22r23-reachability},
\[
 \mathbf{F}_X(\mathbf{Y})=\{T\in\mathbf{Adj}(X,H):\mathbf{U}_X(T)\cap\mathbf{Y}\ne\varnothing\}.
\]

Rule $\mathcal R_{15}$ identifies an arrowhead when either of the following two conditions holds.

\begin{enumerate}[wide=0pt,leftmargin=*]
\item[] $\mathcal R_{15}$ (Arrowhead). If $A\leftcircleast B$ in $H$, orient it as $A\leftarrowast B$ whenever either of the following holds:
\begin{enumerate}[label=\textnormal{(\roman*)},leftmargin=2em]
\item $B\in\mathcal{J}_A(\varnothing)$.
\item There is a vertex $X\ne A$ with $\mathcal A_X\ne\varnothing$ such that (a) $\mathbf F_X(\{A\})$ leads to a local conflict at $X$, and (b) either $A\circ\!\!-\! B$ in $H$ or $\mathbf{U}_A(B)\cap(\mathcal A_X\cup\{X\})\ne\varnothing$.
\end{enumerate}
\end{enumerate}

To see why $\mathcal R_{15}\mathrm{(ii)}$ orients $A\leftarrowast B$, suppose instead that there is a tail at $A$ on $AB$ in a consistent MAG. Under condition (b), this MAG cannot contain a directed path from $X$ to $A$. Indeed, if such a path existed, there would be an incoming arrowhead at $A$. When the mark at $B$ is a tail, this conflicts with the undirected edge $A-B$. Otherwise, it implies $A\to B$, so the path from $X$ to $A$ extends along the forward-forcing walk to $\mathcal A_X\cup\{X\}$. Both cases violate the ancestral property. Consequently, for every $T\in\mathbf F_X(\{A\})$, there must be an arrowhead at $X$ on $XT$. If there were a tail at $X$ on $XT$, the fixed incoming arrowhead at $X$ would imply $X\to T$ and yield a directed path from $X$ to $A$. However, condition (a) rules out arrowheads at $X$ on all these edges together.

Next, we turn to identifying invariant tails. Consider an edge $U\rightarrowcircle V$ in $H$. To show that the circle at $U$ must be a tail in every consistent MAG, we need to rule out $U\leftrightarrow V$. In Definition~\ref{def:simple-return}, we specify a set $\mathbf Y$ of vertices that cannot be descendants of a given vertex $X$ if a consistent MAG contains $U\leftrightarrow V$.

\begin{myDef}[Graphical conditions for excluded descendants]\label{def:simple-return}
Suppose $U\rightarrowcircle V$ in $H$ and $\mathcal{A}_X\ne\varnothing$. Let $\mathbf Y$ be the set of vertices $F\notin\{U,V\}$ that satisfy the following conditions for $UV$ and $X$:
\begin{enumerate}[label=\textnormal{(\roman*)}]
\item $U\rightarrowast F$, and either $F\to V$ or $F\rightarrowcircle V$.
\item There is a vertex $R\ne V$ such that $F\leftcircleast R$, $R\not\sim V$, and $R\in\mathbf{Anc}(\mathcal{A}_X\cup\{X\},H)$.
\end{enumerate}
\end{myDef}

Intuitively, if $U\leftrightarrow V$ holds in a consistent MAG, the local structure around $U, V, F, R$ implies $F\rightarrow R$. Then, any directed path from $X$ to $F$ extends through $R$ to a vertex in $\mathcal{A}_X\cup\{X\}$, violating the ancestral property. To see why $F\to R$ holds, fix $F\in\mathbf Y$ and a corresponding $R$ in a consistent MAG containing $U\leftrightarrow V$. If there were an arrowhead at $F$ on $FR$, then $F\to V$ would be necessary to avoid an unshielded collider $\langle R,F,V\rangle$. By the ancestral property, we must have $U\leftrightarrow F$ since $U\to F\to V$ is impossible. Thus $\langle R,F,U,V\rangle$ is a collider path. Since $R\not\sim V$ and $F\to V$, any shortest collider subsequence between $R$ and $V$ must end in $U,V$. By \citet[Theorem~2.1]{zhao2005markov}, this minimal collider path occurs in every MAG in the underlying MEC, so the arrowhead at $U$ on $UV$ is invariant, contradicting the circle at $U$ in $H$. Thus there is a tail at $F$ on $FR$, and the incoming arrowhead at $F$ on $UF$ implies $F\to R$ (Lemma~\ref{lem:simple-return-sound} in App.~\ref{app:derived-tail}).

Rule $\mathcal R_{16}$ identifies a tail when either of the following two conditions holds.
\begin{enumerate}[wide=0pt,leftmargin=*]
\item[] $\mathcal R_{16}$ (Tail). If $U\leftcircleast V$ in $H$, orient it as $U\rightast V$ whenever either of the following holds:
\begin{enumerate}[label=\textnormal{(\roman*)},leftmargin=2em]
\item $\{V\}$ leads to a local conflict at $U$.
\item $U\rightarrowcircle V$ in $H$, and there is a vertex $X$ with $\mathcal A_X\ne\varnothing$ such that, for the set $\mathbf Y$ in Def.~\ref{def:simple-return}, either $X\in\mathbf Y$ or $\mathbf F_X(\mathbf Y)$ leads to a local conflict at $X$.
\end{enumerate}
\end{enumerate}

To verify $\mathcal R_{16}\mathrm{(ii)}$, suppose instead that $U\leftrightarrow V$ holds in a consistent MAG. By Lemma~\ref{lem:simple-return-sound}, no vertex in $\mathbf Y$ is a descendant of $X$ in this MAG. This excludes $X\in\mathbf Y$, since $X$ is its own descendant. Otherwise, any forward-forcing walk from $X$ to a vertex in $\mathbf Y$ would become a directed path if its first edge had a tail at $X$, because $X$ already has an incoming arrowhead. There must therefore be an arrowhead at $X$ on $XT$ for every $T\in\mathbf F_X(\mathbf Y)$, which is ruled out by the local conflict at $X$.

Theorem~\ref{thm:new-rule-soundness} establishes the soundness of both rules.

\begin{myThm}\label{thm:new-rule-soundness}
Let $H$ be a refinement of a PAG with $\mathbf M(H)\ne\varnothing$. Rules $\mathcal R_{15}$ and $\mathcal R_{16}$ are sound for incorporating BK into $H$.
\end{myThm}

For the completeness and running-time results below, we use the rule set\footnote{Rule $\mathcal R_{14}$ \citep[Theorem~17]{arxiv/emilijaexpertknowledge} is an important rule for incorporating BK, as it extends the usual discriminating-path rule to almost discriminating paths. We leave it out of $\mathbf R$ here only because the remaining rules suffice for the completeness and identification results in the special cases below.}
\[
\mathbf R=\{\mathcal R_1,\ldots,\mathcal R_{13},\mathcal R_{15},\mathcal R_{16}\}.
\]

Given an input PMG $H_0$ and BK, we first orient the circles specified by BK and then apply $\mathbf R$ until no rule can orient another circle. We denote the resulting graph by $H$. Note that $H_0$ may be a strict refinement of its underlying PAG. Orienting the circles specified by consistent BK yields a consistent refinement, and each sound orientation preserves the set of consistent MAGs, so Theorem~\ref{thm:new-rule-soundness} applies at every step. Because the rules are sound, every MAG consistent with $H_0$ and BK is also consistent with $H$. Conversely, $H$ contains all non-circle marks in $H_0$ and those specified by BK. It follows that
\begin{equation}
\mathbf M(H)=\mathbf M(H_0,\mathbf{BK}).
\label{eq:bk-class}
\end{equation}
We compare the new rules with the earlier rules in App.~\ref{app:rule-correspondence}.

\begin{myRem}[The complexity of implementing the rules]
\label{sec:bk-complexity}
Suppose the input PMG has $n$ vertices and $m\ge1$ edges. On a fixed graph, we can compute the sets in the tests and find all endpoint orientations implied by one scan of $\mathbf R$ in $O(n^7)$ time (Proposition~\ref{prop:core-total-complexity} in App.~\ref{app:complexity-proofs}). In particular, $\mathcal R_{16}\mathrm{(i)}$ identifies every orientation obtainable by $\mathcal R_5$-$\mathcal R_{10}$ on that graph (Lemma~\ref{thm:derived-tail-implications} in App.~\ref{app:derived-tail}). Each successful scan removes at least one circle, so at most $2m$ successful scans and one final scan suffice. Thus applying $\mathbf R$ to closure takes $O(mn^7)$ time and $O(n^4)$ stored entries. If $m=0$, we return the input immediately.
\end{myRem}

\begin{figure}[!tb]
\centering
\begin{tikzpicture}[x=1cm,y=.84cm,
  every node/.style={magvertex,fill=white,font=\normalsize,inner sep=3pt,outer sep=2.2pt}]
\node (X) at (0,4.7) {$X$};
\node (F2) at (-3,3.0) {$F_2$};
\node (F2p) at (3,3.0) {$F'_2$};
\node (F1) at (0,2.5) {$F_1$};
\node (F3) at (-2,.9) {$F_3$};
\node (F3p) at (2,.9) {$F'_3$};
\node (F4) at (0,-.25) {$F_4$};
\node (F5) at (0,-2.0) {$F_5$};
\draw[magedge,{Latex[length=4.4pt,width=4.1pt,color=bkpurple,fill=bkpurple]}-{Latex[length=4.4pt,width=4.1pt]}] (X)--(F1);
\draw[cc] (X)--(F2);\draw[cc] (X)--(F2p);
\draw[ch] (F2)--(F1);\draw[ch] (F2p)--(F1);
\draw[ch] (F3)--(F1);\draw[ch] (F3p)--(F1);\draw[ch] (F4)--(F1);
\draw[ch] (F2)--(F3);\draw[ch] (F2p)--(F3p);
\draw[ch] (F4)--(F3);\draw[ch] (F4)--(F3p);
\draw[th] (F2) .. controls (-4.7,1.4) and (-4.5,-2.0) .. (F5);
\draw[th] (F2p) .. controls (4.7,1.4) and (4.5,-2.0) .. (F5);
\draw[ch] (F3)--(F5);\draw[ch] (F3p)--(F5);\draw[ch] (F4)--(F5);
\end{tikzpicture}
\par\medskip
\begin{tikzpicture}[every node/.style={magvertex,fill=white}]
\node (A0) at (0,0) {$F_4$};\node (B0) at (1.8,0) {$F_5$};
\draw[ch] (A0)--(B0);
\node[font=\small] at (3.7,0) {$\mathcal R_{16}\mathrm{(ii)}\quad\Longrightarrow$};
\node (A1) at (5.6,0) {$F_4$};\node (B1) at (7.4,0) {$F_5$};
\draw[th] (A1)--(B1);
\draw[ruleblue,line width=1.3pt] ($(A1.east)+(.02,0)$)--($(A1.east)+(.21,0)$);
\end{tikzpicture}
\caption{An eight-vertex example with one BK arrowhead at $X$ on $XF_1$ (purple). Replacing it with a circle recovers the input PAG. The outside edges are $F_2\to F_5$ and $F'_2\to F_5$. The diagram at the bottom shows the tail at $F_4$ on $F_4F_5$ identified by $\mathcal R_{16}\mathrm{(ii)}$ (blue).}
\label{fig:r15-small-example}
\end{figure}
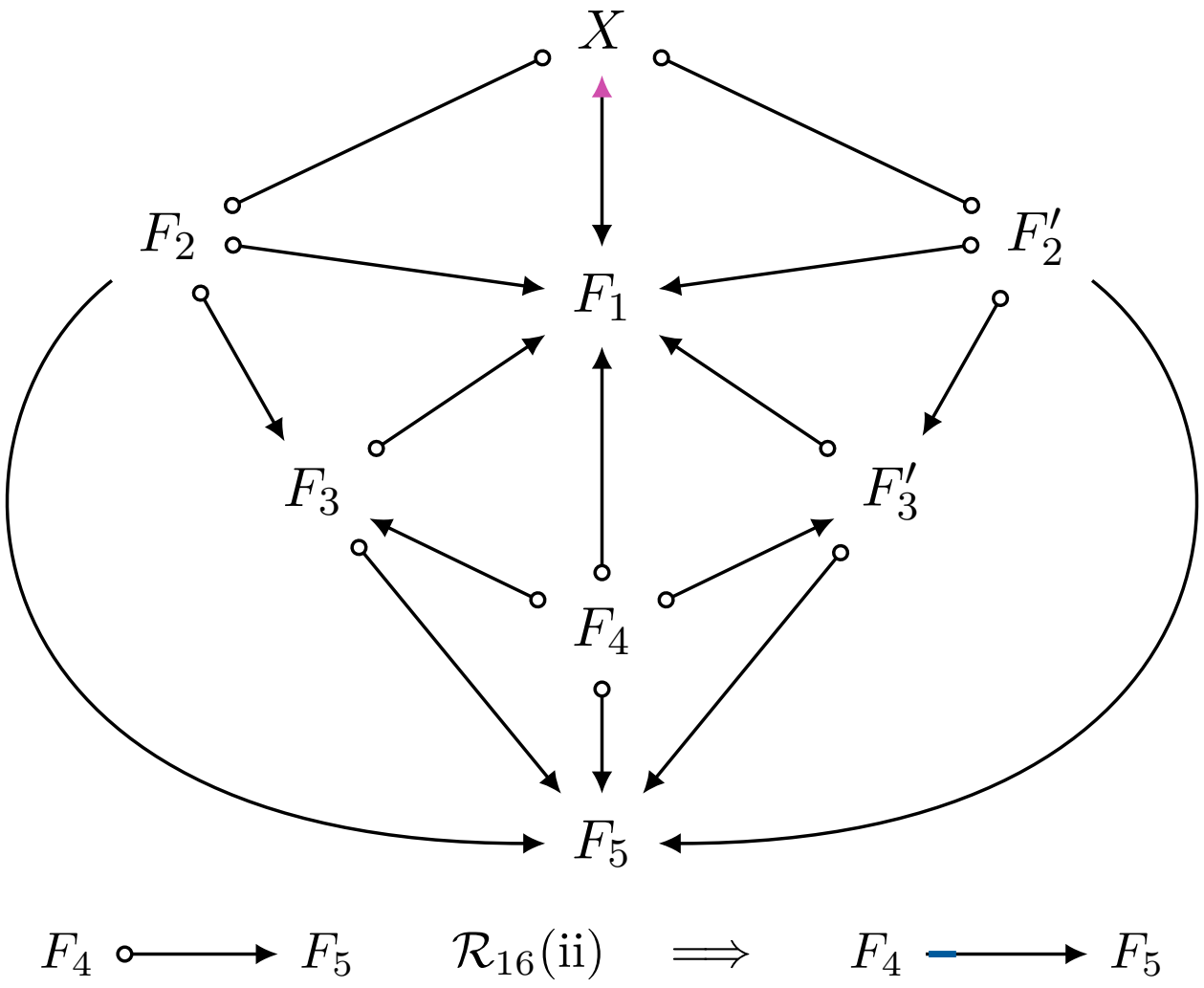

To illustrate the strict gain of the new rules over $\mathbf R_{\mathrm{base}}$, we next present two examples in which $\mathcal{R}_{15}$ identifies an additional arrowhead (Fig.~\ref{fig:small-head-example}) and $\mathcal{R}_{16}$ identifies an additional tail (Fig.~\ref{fig:r15-small-example}). Purple marks indicate BK, and blue marks indicate the orientations identified by the new rules.

\begin{figure}[!tb]
\centering
\begin{minipage}[t]{.55\linewidth}\vspace{0pt}\centering
\begin{tikzpicture}[scale=.92,magvertex/.append style={inner sep=2.8pt,outer sep=2.0pt},
   keypath/.style={preaction={draw=pathgreen,line width=3.4pt,arrows=-},draw=black,line width=.72pt}]
\node[magvertex] (X) at (0,3.35) {$X$};
\node[magvertex] (K) at (0,1.68) {$K$};
\node[magvertex] (R) at (-1.32,.55) {$R$};
\node[magvertex] (S) at (1.32,.55) {$S$};
\node[magvertex] (T1) at (-3.35,0) {$T_1$};
\node[magvertex] (T2) at (3.35,0) {$T_2$};
\node[magvertex] (T3) at (0,-2.32) {$T_3$};
\node[magvertex] (A) at (0,-.87) {$A$};
\draw[ch] (X)--(T1);
\draw[ch] (X)--(T2);
\draw[ch] (X) .. controls (-5.95,3.5) and (-5.95,-2.55) .. (T3);
\draw[hh] (T1)--(T2);
\draw[hh] (T1)--(T3);
\draw[hh] (T2)--(T3);
\draw[th] (T1)--(A);
\draw[th] (T2)--(A);
\draw[th] (T3)--(A);
\draw[ch] (X)--(K);
\draw[th] (K)--(R);
\draw[th] (K)--(S);
\draw[ch] (K)--(T1);
\draw[ch] (K)--(T2);
\draw[cc,keypath] (R)--(S);
\draw[ch,keypath] (R)--(T1);
\draw[ch,keypath] (S)--(T2);
\end{tikzpicture}
\par\smallskip\small (a) Edges among the vertices other than $C$
\end{minipage}\hfill
\begin{minipage}[t]{.43\linewidth}\vspace{0pt}\centering
\begin{tikzpicture}[scale=.92,magvertex/.append style={inner sep=2.8pt,outer sep=2.0pt}]
\node[magvertex] (C) at (0,0) {$C$};
\node[magvertex] (X) at (0,1.85) {$X$};
\node[magvertex] (A) at (1.80,1.30) {$A$};
\node[magvertex] (T3) at (2.45,0) {$T_3$};
\node[magvertex] (T2) at (1.80,-1.30) {$T_2$};
\node[magvertex] (S) at (0,-1.85) {$S$};
\node[magvertex] (R) at (-1.80,-1.30) {$R$};
\node[magvertex] (K) at (-2.45,0) {$K$};
\node[magvertex] (T1) at (-1.80,1.30) {$T_1$};
\foreach \v in {K,R,S,T1,T2,T3} \draw[ch] (\v)--(C);
\draw[magedge,{Latex[length=4.4pt,width=4.1pt,color=bkpurple,fill=bkpurple]}-{Latex[length=4.4pt,width=4.1pt]}] (X)--(C);
\draw[magedge,{Latex[length=4.4pt,width=4.1pt,color=ruleblue,fill=ruleblue]}-{Latex[length=4.4pt,width=4.1pt]}] (A)--(C);
\end{tikzpicture}
\par\smallskip\small (b) Edges containing $C$ and the orientation on $AC$
\end{minipage}
\caption{A nine-vertex PMG with one BK arrowhead at $X$ on $XC$ (purple). Figures~\ref{fig:small-head-example}(a) and~\ref{fig:small-head-example}(b) together show all 25 edges, and replacing the purple and blue arrowheads with circles recovers the input $\mathbb M_0$. The green band in Fig.~\ref{fig:small-head-example}(a) shows the unbridged path $\langle R,S\rangle$ and its edges to $T_1$ and $T_2$. After BK, $\mathbf R_{\mathrm{base}}$ leaves the circle at $A$ on $AC$ unresolved, whereas $\mathcal R_{15}\mathrm{(ii)}$ identifies the blue arrowhead at $A$ on $AC$ shown in Fig.~\ref{fig:small-head-example}(b).}
\label{fig:small-head-example}
\end{figure}

Figure~\ref{fig:small-head-example} shows how $\mathcal R_{15}\mathrm{(ii)}$ identifies an arrowhead at $A$ on $AC$. The nine-vertex input is a PMG compatible with local transformations. After we fix the BK arrowhead at $X$ on $XC$, $\mathbf R_{\mathrm{base}}$ leaves the other 17 circles unchanged (Lemma~\ref{lem:nine-base-closure} in App.~\ref{app:small-head-example}).

The forward-forcing walks from $X$ to $A$ start through $T_1,T_2,T_3$, so $\mathbf F_X(\{A\})=\{T_1,T_2,T_3\}$. These neighbors are pairwise adjacent. Moreover, although $\langle R,S\rangle$ is unbridged relative to $\{T_1,T_2\}$, neither $R$ nor $S$ is adjacent to $X$. Thus neither condition of the earlier rule for remote arrowheads $\mathcal R_{18}^{0}$ (App.~\ref{sec:published-listing-rules}) is satisfied. However, both $R$ and $S$ belong to $\mathbf U_X(K)$. If $X\to K$, both $R$ and $S$ are descendants of $X$ via $K\to R$ and $K\to S$. By Def.~\ref{def:joint-prior-simple}(c), assuming arrowheads at $X$ on $XT_1$ and $XT_2$ therefore implies an arrowhead at $X$ on $XK$. An arrowhead at $X$ on $XT_3$ would then create the unshielded collider $\langle K,X,T_3\rangle$, since $K$ and $T_3$ are nonadjacent. Thus $\mathbf F_X(\{A\})$ leads to a local conflict at $X$ under Def.~\ref{def:r22r23-bad}. Moreover, for the circle at $A$ on $AC$, the one-edge walk $\langle A,C\rangle$ gives $C\in\mathbf U_A(C)$, and $C\in\mathcal A_X(H)$ holds after BK. Therefore, the conditions of $\mathcal R_{15}\mathrm{(ii)}$ are satisfied, and the rule orients $A\leftrightarrow C$.

Figure~\ref{fig:r15-small-example} shows the PMG obtained by incorporating the BK arrowhead at $X$ on $XF_1$ into an eight-vertex PAG. With this BK, $\mathbf R_{\mathrm{base}}$ leaves all remaining circles unchanged, and $\mathcal R_{16}\mathrm{(ii)}$ orients $F_4\to F_5$. We verify these claims in App.~\ref{app:linear-r15-gain}.

For the circle at $F_4$ on $F_4\rightarrowcircle F_5$, the conditions of $\mathcal R_{16}\mathrm{(ii)}$ are satisfied with $U=F_4$, $V=F_5$, and the BK vertex $X$. Both $F_3$ and $F'_3$ belong to $\mathbf Y$ in Def.~\ref{def:simple-return} with $R=F_1$. Indeed, $F_4\ast\!\to F_3$, $F_3\rightarrowcircle F_5$, and $F_3\rightarrowcircle F_1$ are present, $F_1\not\sim F_5$, and there is an arrowhead at $X$ on $XF_1$. The same three edges are present with $F'_3$ in place of $F_3$. The forward-forcing walks $\langle X,F_2,F_3\rangle$ and $\langle X,F'_2,F'_3\rangle$ start through $F_2$ and $F'_2$, respectively, so $F_2,F'_2\in\mathbf F_X(\mathbf Y)$. These two vertices are nonadjacent, and there is a circle at $X$ on both $XF_2$ and $XF'_2$. If we assume both corresponding arrowheads at $X$, they form a new unshielded collider, leading to a local conflict at $X$. Rule $\mathcal R_{16}\mathrm{(ii)}$ therefore orients $F_4\to F_5$.

The gain in Fig.~\ref{fig:r15-small-example} extends to arbitrarily large PAGs. We take $m$ copies of the input PAG in Fig.~\ref{fig:r15-small-example} that share the vertices $X$ and $F_1$ (and the edge $XF_1$), while the other six vertices of each copy remain distinct. We denote these six vertices in copy $i$ by $F_{2,i},F'_{2,i},F_{3,i},F'_{3,i},F_{4,i},F_{5,i}$, with no additional edges between copies.

Proposition~\ref{prop:linear-r15-gain} shows that from the single BK arrowhead at $X$ on $XF_1$, rule $\mathcal R_{16}$ identifies an additional tail in every copy.

\begin{proposition}\label{prop:linear-r15-gain}
For every integer $m\ge1$, the graph $\mathcal P_m$ constructed above is a PAG with $6m+2$ vertices and $16m+1$ edges. Suppose singleton BK specifies the arrowhead at $X$ on $XF_1$, yielding $X\leftrightarrow F_1$. This BK fixes one circle and is consistent. After incorporating this BK, no rule in $\mathbf R_{\mathrm{base}}$ can orient any remaining circle, whereas $\mathcal R_{16}$ orients the circle at $F_{4,i}$ on each edge $F_{4,i}F_{5,i}$ as a tail, yielding
\[
 F_{4,i}\to F_{5,i},\qquad i=1,\ldots,m.
\]
Moreover, for each $i=1,\ldots,m$ and each endpoint of $XF_{2,i}$ and $XF'_{2,i}$, there is a BK-consistent MAG with a tail there and another with an arrowhead there.
\end{proposition}

The earlier completeness result of \citet{conf/icml/WangDZ25} concerns marks at the BK vertex $X$. In each PAG $\mathcal P_m$ of Proposition~\ref{prop:linear-r15-gain}, $\mathcal R_{16}$ identifies $(|\mathbf V(\mathcal P_m)|-2)/6$ invariant tails on edges not containing $X$ from a single BK arrowhead at $X$. We give the full construction and proof in App.~\ref{app:linear-r15-gain}.

\subsection{Complete identification for tail-only BK}\label{sec:multi-tail-scope}
Next, we study when the rules in $\mathbf R$ can identify every invariant mark on a PMG compatible with local transformations. We call BK \emph{tail-only} if every mark it specifies is a tail. Theorem~\ref{thm:general-tail-complete} shows that $\mathbf R$ is sound and complete for incorporating tail-only BK into such a PMG, even when the specified tails are at any number of vertices.

\begin{myThm}\label{thm:general-tail-complete}
Suppose the initial graph $\mathbb M_0$ is a PMG compatible with local transformations and $\mathbf{BK}$ specifies only tails, at any number of vertices. If we orient the circles specified by $\mathbf{BK}$ in $\mathbb M_0$ and then apply $\mathbf R$ until no rule can orient another circle, the resulting graph $H$ displays every invariant endpoint mark in $\mathbf M(\mathbb M_0,\mathbf{BK})$. For each circle in $H$, there is one consistent MAG with a tail there and another with an arrowhead there.
\end{myThm}

\begin{proof}[Proof sketch]
Consider a circle at $A$ on $AB$ in $H$. To obtain a MAG with an arrowhead there, we use the fact that $\mathcal R_{16}\mathrm{(i)}$ does not apply at this circle. We can choose a valid complete local structure at $A$ that specifies this arrowhead and allows all fixed tails of $H$. We then orient the remaining edges while keeping those tails and avoiding new unshielded colliders.

To obtain a MAG with a tail there, we use a valid complete local structure at $A$ that specifies that tail when $A$ has a fixed incoming arrowhead in $\mathbb M_0$, and then orient the remaining edges as above. Otherwise, starting from a MAG that already satisfies BK, we turn marks at $A$ (and possibly at other vertices without fixed incoming arrowheads) into tails, which preserves all tails specified by BK. We give the full constructions in App.~\ref{app:tail-completeness-proof}.
\end{proof}

Theorem~\ref{thm:general-tail-complete} requires the initial graph $\mathbb M_0$ to be a PMG compatible with local transformations. To see why this condition matters, we can form the input PMG by incorporating the single BK arrowhead into the PAG from Theorem~\ref{hard:thm:hardness}. If BK then specifies a tail on an edge in a disjoint component, that tail imposes no further restriction on the MAGs in the original component, so the original endpoint queries remain hard. We give the construction in App.~\ref{app:general-tail-scope}.

\begin{myRem}[Necessity of compatibility with local transformations]\label{prop:general-pmg-tail-hard}
Let the input PMG be a consistent refinement of a PAG. Even when BK specifies just one tail, deciding whether a remaining circle can be an arrowhead is NP-hard, and deciding whether it must be a tail is coNP-hard. Consequently, unless $\mathrm P=\mathrm{NP}$, no sound and complete procedure runs in polynomial time on all such inputs.
\end{myRem}

\subsection{Invariant arrowhead identification with BK}\label{sec:singleton-completeness}
Suppose the initial PMG is compatible with local transformations. In Theorem~\ref{thm:compact-arrow-incident}, we show that with singleton BK at $X$, we can identify every invariant arrowhead in the graph and every invariant mark on an edge containing $X$ in polynomial time. We then classify all four endpoint queries after incorporating singleton BK in Corollary~\ref{thm:bk-query-classification}. Once BK involves two vertices, however, deciding whether a queried circle must be an arrowhead becomes coNP-hard, as shown in Theorem~\ref{thm:general-head-hardness}.

\begin{myThm}
\label{thm:compact-arrow-incident}
Suppose the initial graph $\mathbb M_0$ is a PMG compatible with local transformations and $\mathbf{BK}_X$ is singleton BK at $X$. If we orient the circles specified by $\mathbf{BK}_X$ in $\mathbb M_0$ and then apply $\mathbf R$ until no rule can orient another circle, then the resulting graph $H$ satisfies the following:
\begin{enumerate}[label=\textnormal{(\roman*)}]
\item For each circle in $H$, there is a MAG in $\mathbf M(\mathbb M_0,\mathbf{BK}_X)$ with a tail there.
\item For each circle at either endpoint of an edge containing $X$ in $H$, there is a MAG in $\mathbf M(\mathbb M_0,\mathbf{BK}_X)$ with an arrowhead there and another with a tail there.
\end{enumerate}
\end{myThm}

By Theorem~\ref{thm:compact-arrow-incident}(i), we identify every invariant arrowhead in the graph. By Theorem~\ref{thm:compact-arrow-incident}(ii), we identify the same invariant marks at $X$ as the locally complete rules of \citet[Theorem~1]{conf/icml/WangDZ25}, as well as every invariant mark at the opposite ends of the edges containing $X$.

If $H$ has no circle at $X$, its marks there form a complete local structure that includes all marks specified by BK and is shared by all MAGs consistent with the BK. By applying the complete local transformation of \citet[Theorem~2]{conf/icml/WangDZ24} to $\mathbb M_0$ with this structure, we can identify every invariant mark. In Corollary~\ref{thm:bk-query-classification}, we classify the four endpoint queries under singleton BK. 

\begin{bkCorollary}\label{thm:bk-query-classification}
Suppose the input consists of a PMG compatible with local transformations and singleton BK. The four endpoint queries have the complexities in Table~\ref{tab:four-endpoint-questions}. The two hard cases already occur for PAGs with one BK arrowhead, as in Theorem~\ref{hard:thm:hardness}.
\end{bkCorollary}

\begin{table}[!tbp]
\centering\small
\begin{tabularx}{\linewidth}{@{}lXl@{}}
\toprule
Query & Meaning in the class of MAGs consistent with BK & Complexity\\
\midrule
Invariant arrowhead & Every consistent MAG has an arrowhead at the endpoint. & P\\[2pt]
Possible tail & Some consistent MAG has a tail at the endpoint. & P\\[2pt]
Possible arrowhead & Some consistent MAG has an arrowhead at the endpoint. & NP-complete\\[2pt]
Invariant tail & Every consistent MAG has a tail at the endpoint. & coNP-complete\\
\bottomrule
\end{tabularx}
\caption{The four endpoint queries for PMGs compatible with local transformations under singleton BK.}
\label{tab:four-endpoint-questions}
\end{table}

In Table~\ref{tab:four-endpoint-questions}, the queried endpoint can lie anywhere in the graph. On an edge containing $X$, however, the possible-arrowhead and invariant-tail queries can also be decided in polynomial time by Theorem~\ref{thm:compact-arrow-incident}(ii). Thus, for the inputs of Theorem~\ref{thm:compact-arrow-incident}, any invariant mark left unresolved by $\mathbf{R}$ must be a tail on a remote circle-arrowhead edge $\rightarrowcircle$ (Corollary~\ref{bk:cor:nonhead} in App.~\ref{sec:bk-setting}). In the completeness proof for tail-only BK, we use the local tests in $\mathcal R_{15}\mathrm{(i)}$ and $\mathcal R_{16}\mathrm{(i)}$ together with the earlier rules. For singleton BK, $\mathcal R_{15}\mathrm{(ii)}$ is also used to prove that every invariant arrowhead is identified (App.~\ref{sec:bk-completeness}). Note that neither guarantee requires $\mathcal R_{16}\mathrm{(ii)}$, which instead helps identify remote tails, as shown in Proposition~\ref{prop:linear-r15-gain}.

In Theorem~\ref{thm:general-head-hardness}, we show that two specified arrowheads at two vertices (one at each vertex) suffice for coNP-hardness.

\begin{myThm}[Arrowhead identification under BK at two vertices]
\label{thm:general-head-hardness}
Suppose the input is a PAG and BK specifies two arrowheads at two vertices, one at each vertex. Even for a queried circle at one of the two BK vertices, deciding whether every MAG consistent with BK has an arrowhead there is coNP-hard, and deciding whether some MAG consistent with BK has a tail there is NP-hard. Both results hold even when no MAG in the MEC has an undirected edge and the input includes a BK-consistent DMAG with an arrowhead at the queried endpoint.
\end{myThm}

In the reduction, BK fixes one arrowhead at $A$ and one at $X$, and the queried circle is at $A$ on a second edge (App.~\ref{app:general-head-hardness}). A procedure that identifies all invariant arrowheads, or even just all invariant marks at the two BK vertices, would decide this query. Thus, unless $\mathrm P=\mathrm{NP}$, neither the global arrowhead guarantee of Theorem~\ref{thm:compact-arrow-incident}(i) nor the guarantee for edges containing $X$ in part~(ii) extends in polynomial time to all PAGs with BK at two vertices. The same limitation applies to the larger class of PMGs compatible with local transformations.

\section{Related Works}\label{sec:related-work}
We first review relevant works on causal discovery with latent variables and on incorporating BK in Sec.~\ref{sec:related-identification}. In Sec.~\ref{sec:path-constraints}, we review methods for incorporating path constraints and related structural constraints into causal graphs. Finally, in Sec.~\ref{sec:related-structure}, we discuss intervention contexts and the use of partially oriented graphs for estimating causal effects.

\subsection{Causal identification and background knowledge}\label{sec:related-identification}
MAGs characterize conditional independence after marginalizing latent variables and conditioning on selection variables \citep{richardson2002ancestral}. The Markov equivalence can be described graphically using minimal collider paths and colliders with order \citep{zhao2005markov,ali2009markov}. Based on these results, orientation rules are used to identify the invariant marks in a PAG. \citet{conf/uai/AliRSZ05} proved arrowhead completeness, and \citet{journals/ai/Zhang08} proposed sound and complete orientation rules. For high-dimensional graphs with latent and selection variables, \citet{journals/AOS/colombo12} showed consistency results for FCI and proposed RFCI to reduce the number of conditional independence tests. Under faithfulness, FCI+ can recover the PAG with a polynomial number of conditional independence queries when the maximum degree of the underlying MAG is bounded by a constant~\citep{conf/uai/ClaassenMH13}. For time series, \citet{journal/AOS/Gerhardus23} characterized ancestral graphs that incorporate restrictions from time order and stationarity. In the presence of latent variables, there can also be equality constraints beyond conditional independence \citep{richardson2023nested}. In this paper we take the PAG obtained from observational conditional independences as the input and use BK to identify additional invariant marks.

\citet{pearl1991theory} investigated how causal relations can be inferred from observational independence information. In the absence of latent variables, \citet{conf/uai/Meek95} proposed sound and complete orientation rules for incorporating BK. With latent variables but no selection variables, \citet{conf/aistats/Andrews20} proved completeness for tiered BK. \citet{bang2025tiered} further studied tiered knowledge in the FCI algorithm and the integration of overlapping datasets, providing soundness guarantees as well as completeness for the simple versions of their algorithms. \citet{journals/aij/WangQZ2022} established sound and complete identification for local BK, and \citet{conf/icml/WangDZ24} extended complete local transformations to accommodate selection variables. Additional orientation rules have been proposed to identify further marks \citep{arxiv/WTZ2024newrules,wang2025effects}. For MAGs without undirected edges, \citet{arxiv/emilijaexpertknowledge} proposed sound rules for updating a PAG given arrowheads or directed edges. They proved completeness under additional conditions, including for input PAGs with no minimal collider paths, and gave a search procedure for checking completeness on other inputs. In the presence of latent variables, assumptions on the data-generating mechanisms can help identify causal relations that conditional independences alone do not determine~\citep{conf/uai/JanzingPMS09,vandiepen2023beyond,journals/jmlr/XieHCCGGZ24}.

\subsection{Path constraints and graph learning}\label{sec:path-constraints}
A path constraint specifies whether one variable is an ancestor of another, even if they are not adjacent, which can also be used to update a PAG. \citet{borboudakis2012} gave a sound and complete procedure for incorporating such constraints into Bayesian networks and MAGs without selection variables. They derived an exponential upper bound on the number of recursive calls without pruning, in terms of the number of circles in the input PAG.

For DAG models, \citet{journals/corr/abs-2207-05067} represented direct, ancestral, and non-ancestral constraints by a maximally partially directed acyclic graph (MPDAG) together with the remaining constraints not captured by the graph. They provided polynomial-time procedures for checking consistency and constructing this representation, in contrast to the latent-variable setting. Logical constraint solvers can combine conditional independence information with prior knowledge of ancestral relations~\citep{conf/nips/MagliacaneCM16}. \citet{hyttinen2014asp} used answer set programming to handle conflicting independence constraints in models with latent confounding and feedback, and \citet{journals/jmlr/TriantafillouT15} applied Boolean satisfiability to combine interventional data on overlapping sets of variables. These methods address different input and model settings, including constraints on the underlying causal model across datasets. For causally sufficient models, \citet{schubert2026background} incorporated structural information during constraint-based graph learning.

\subsection{Other uses of structural information}\label{sec:related-structure}
Background information can also describe intervention contexts. Joint Causal Inference represents context information together with system variables and allows different kinds of interventions to be analyzed in one framework \citep{journals/jmlr/MooijMC20}. In the presence of latent confounding, additional orientation rules have also been developed to exploit structural information from soft interventions~\citep{conf/icml/ZhouM26}.

Graphical criteria for covariate adjustment enable causal effects to be identified from partially oriented graphs \citep{journals/AOS/maathuis2015,journals/jmlr/PerkovicTKM17}. \citet{laplante2024conditional} further studied adjustment for conditional effects in MPDAGs and PAGs, and \citet{chen2026ancestral} investigated the identification of interventional distributions from a PAG under selection bias. \citet{wang2025effects} used further orientations to estimate possible causal effects with latent variables. Local transformations and orientation rules have also been used to identify possibly optimal minimal intervention sets from a PAG in structural causal bandits \citep{conf/nips/ParkABL25}.

\section{Computational Experiments}\label{sec:experiments}

In this section, we aim to answer three questions. First, how often do the new rules recover an arrowhead or a tail that the earlier rules miss? To examine this, we compare random PAGs with examples constructed to distinguish the rules. Second, do the additional tails in Proposition~\ref{prop:linear-r15-gain} persist when we embed the examples in larger random graphs and change some edges? Third, when both sets of rules leave a circle, does it always represent genuine uncertainty, or can it still be an invariant mark that the rules miss? We answer the last question independently on two PAGs from the reduction in Sec.~\ref{sec:hardness-singleton} by checking two-colorability.

\subsection{Rules and endpoint checks}\label{sec:enhanced-experimental-setup}

On each input, we compare $\mathbf R_{\mathrm{base}}$ (\textsc{Base}, Sec.~\ref{sec:existing-rules} and App.~\ref{app:earlier-rules}) with the same rules augmented by $\mathcal R_{15}$ and $\mathcal R_{16}$ (\textsc{Both}). When BK is given at one vertex, both methods start from the locally complete initialization of \citet{conf/icml/WangDZ25}. When BK is given at two vertices, we fix the specified marks directly. We apply \textsc{Base} until no further orientation is possible, and then apply all rules in \textsc{Both} until closure.

We count an \emph{additional mark} whenever \textsc{Both} orients a circle left by \textsc{Base}, excluding the marks supplied as BK. An \emph{omission} occurs when a method leaves a circle even though every MAG consistent with the input and BK has the same mark there.

\begin{table}[t]
\centering\small
\setlength{\tabcolsep}{4pt}
\begin{tabularx}{\linewidth}{@{}>{\raggedright\arraybackslash}Xrrrrr@{}}
\toprule
Input & Total & \shortstack{With\\additional marks} & \shortstack{Additional\\arrowheads} & \shortstack{Additional\\tails} & \shortstack{No omission\\with \textsc{Both}} \\
\midrule
9-vertex PAG & 1 & 1 & 1 & 0 & 1 \\
13-vertex PAG & 1 & 1 & 2 & 1 & 1 \\
\midrule
ER & 100 & 0 & 0 & 0 & 100 \\
Modular & 100 & 0 & 0 & 0 & 100 \\
8-vertex core, background & 100 & 4 & 0 & 4 & 100 \\
8-vertex core, with edge changes & 100 & 0 & 0 & 0 & 100 \\
26-vertex core, background & 100 & 46 & 0 & 121 & 100 \\
26-vertex core, with edge changes & 100 & 37 & 0 & 65 & 100 \\
\bottomrule
\end{tabularx}
\caption{Additional marks identified by \textsc{Both} over \textsc{Base}. The first two rows use the PAGs of the constructed examples, and each of the other six rows covers 100 PAGs with 50 observed vertices. For each row, we sum additional arrowheads and additional tails across all instances. The last column reports how many PAGs have no omission under \textsc{Both}.}
\label{tab:main-rule-gains}
\end{table}

\subsection{Comparison of orientation rules}\label{sec:rule-gains}

To measure how often the new rules add an orientation on randomly generated inputs, we sample 100 Erd\H{o}s-R\'enyi (ER) DAGs and 100 modular DAGs. Each DAG has 60 vertices, with 10 chosen uniformly as latent, 50 observed, and no selection variables. Given a uniformly sampled topological order, we include each directed edge from an earlier to a later vertex (a \emph{forward edge}) independently with probability $6/59$ in the ER setting. In the modular setting, we independently partition the vertices at random into five groups of 12 and use probabilities $4.8/11$ within groups and $1.2/48$ between groups. From each DAG we obtain the induced MAG and corresponding PAG, then draw one BK arrowhead uniformly from the circles that have an arrowhead in that MAG. Every sampled PAG has at least one such circle (App.~\ref{app:experimental-inputs}).

With the shared initialization, \textsc{Base} identifies all invariant marks on each of the 200 random PAGs. Thus, \textsc{Both} identifies no additional marks in either sample (Table~\ref{tab:main-rule-gains}). The initialization itself can account for orientations that the new rules would make. Across all 600 random and structured PAGs in the table, 33 endpoints at the BK vertex satisfy $\mathcal{R}_{15}$ and 231 satisfy $\mathcal{R}_{16}$ immediately after we specify BK. Initialization orients all of them (App.~\ref{app:experimental-cells}).

The constructed examples show cases where the new arrowhead rule yields additional orientations. With one BK arrowhead, $\mathcal R_{15}$ identifies an arrowhead at $A$ on $AC$ in the nine-vertex PMG (Fig.~\ref{fig:small-head-example}) and at $A$ on $AB$ in the 13-vertex PMG (Figs.~\ref{fig:new-head-strict} and~\ref{fig:new-head-full}, described in App.~\ref{app:additional-strict-examples} and verified in App.~\ref{app:verify-further-singleton}). Both inputs are strict refinements of their PAGs. When we start instead from each PAG and incorporate the same single BK arrowhead, \textsc{Base} leaves the target as a circle. On the nine-vertex PAG, \textsc{Both} identifies the target arrowhead. On the 13-vertex PAG, $\mathcal R_{15}$ identifies two additional arrowheads, including the target, after which $\mathcal R_1$ identifies one additional tail. The first two rows of Table~\ref{tab:main-rule-gains} count all additional marks on these PAGs. Table~\ref{tab:all-controls} in App.~\ref{app:experimental-controls} reports the specified target on each constructed PMG.

To test whether the additional tails in Proposition~\ref{prop:linear-r15-gain} persist in larger graphs, we embed the 8- and 26-vertex examples from Proposition~\ref{prop:linear-r15-gain} ($m=1$ and $m=4$, which we call \emph{cores}) into DAGs with 50 observed vertices (and 15 or 26 latent vertices, respectively) by replacing each bi-directed edge with a latent parent and adding a random background with four connecting edges. For each core, we generate 100 instances keeping the core edges and 100 instances replacing one internal edge and one connecting edge, then extract the induced MAG and PAG on connected graphs. Unlike the ER and modular experiments, which sample the BK arrowhead uniformly, here we rank candidate BK arrowheads (circles in the PAG that are arrowheads in the induced MAG) by short return paths and local conflicts, keeping the original arrowhead at $X$ on the shortlist whenever it remains such a circle. We then re-rank the shortlisted candidates and fix BK as described in App.~\ref{app:experimental-inputs}.

Across these 400 structured PAGs, 87 yield additional orientations, with $\mathcal R_{16}$ identifying 190 remote tails in total. After these edge changes, \textsc{Both} finds no additional mark on PAGs from the eight-vertex core, but still identifies 65 tails on 37 PAGs from the 26-vertex core (Table~\ref{tab:main-rule-gains}). Because the eight-vertex core contains only one copy of the configuration in Fig.~\ref{fig:r15-small-example}, altering an internal edge can break the paths needed for its single target. In the 26-vertex core, however, the other copies can still yield orientations when one copy is disrupted. These frequencies measure how often the gains persist under the specified graph perturbations and targeted BK selection, rather than under uniformly sampled BK.

We also check whether \textsc{Both} misses any invariant mark on these graphs. Across all 200 random and 400 structured PAGs, \textsc{Both} recovers every invariant mark. We verify this by enumerating local structures in 482 instances and constructing both a tail and an arrowhead at every remaining circle in the other 118 (App.~\ref{app:experimental-pending}). To test broader BK settings, we also examine a separate sample of 377 (PAG, BK) pairs with multiple marks at one or two vertices, where \textsc{Both} identifies 18 additional remote tails on 15 pairs (App.~\ref{app:experimental-multiple-bk}). Both methods finish on all 377 pairs, and we verify that \textsc{Both} recovers every invariant mark on 366 pairs. Whole-graph verification exceeds the computation budget on the remaining 11.

Finally, we report the runtime of \textsc{Both}. On the 600 PAGs with 50 observed vertices, running \textsc{Both} takes an average of 18.22 CPU seconds per instance (including initialization and \textsc{Base}), with 7.27 CPU seconds spent in the additional stage after \textsc{Base} (Table~\ref{tab:current-timing} in App.~\ref{app:experimental-cost}). On the connected family of Proposition~\ref{prop:linear-r15-gain}, compared against the baseline rules of \citet{conf/icml/WangDZ25}, \textsc{Both} identifies all target tails up to 386 vertices ($m=64$). At 770 vertices ($m=128$), the baseline reaches the 600-second time limit before the new rules are applied.

\subsection{Incompleteness of the compared orientation rules}
\label{sec:fano-omission}

Consider two PAGs from the construction in Sec.~\ref{sec:hardness-singleton}. The first, with 116 vertices, corresponds to the Fano hypergraph. For the second, we delete the hyperedge $\{1,2,3\}$ and obtain a PAG with 104 vertices. On both inputs we specify an arrowhead at $X$ on $XC$ and ask about the circle at $A$ on $A\rightarrowcircle B$. The two methods leave this circle unresolved.

Lemma~\ref{lem:coloring-bidirected} allows us to determine what the circle means in each case. A MAG consistent with BK containing $A\to B$ exists for both inputs, while one with $A\leftrightarrow B$ exists exactly when the input hypergraph is two-colorable. Since the Fano hypergraph has no such coloring, the rules miss an invariant tail on the first PAG. Deleting one hyperedge makes the hypergraph two-colorable, so on the second PAG both marks are possible at that circle and leaving it unoriented is exact. This change at a single endpoint shows how the answer can depend on the entire hypergraph, as established in Theorem~\ref{hard:thm:hardness}. We also checked the input PAGs independently by verifying their non-circle marks, realizing both marks at each circle, and checking each MAG and its corresponding PAG (App.~\ref{app:experimental-fano}). Across ten pairs of hypergraphs and three BK settings per pair, both rule sets missed the invariant tail at the queried endpoint in all 30 original instances and left that endpoint unoriented in all 30 instances obtained by deleting one hyperedge.

\section{Conclusion}\label{sec:conclusion}
Whether orientation rules can identify every invariant mark from a PAG with BK in polynomial time has long been an open question. We resolve this problem by proving that complete causal identification from a PAG with BK is NP-hard. Consequently, unless $\mathrm P=\mathrm{NP}$, no sound and complete orientation rules can incorporate BK in polynomial time on all PAGs. We also propose two novel orientation rules for incorporating BK. Suppose the initial graph is a PMG compatible with local transformations. For tail-only BK, which specifies only tails, we can identify all invariant marks by applying the rules, even when the tails are given at several vertices. For singleton BK at $X$, we can identify every invariant arrowhead in the graph and every invariant mark at either endpoint of an edge containing $X$.

Three questions remain about incorporating BK to refine a PAG. The first is how to design search heuristics that incorporate path constraints efficiently, including constraints on whether one vertex is an ancestor of another. \citet{borboudakis2012} presented an efficient method without selection variables. The second is how to learn an accurate causal graph when some of the given knowledge may be incorrect. The third is to characterize the parameterized complexity of complete identification on sparse or bounded-treewidth PAGs when BK involves an unbounded number of vertices, beyond the fixed-vertex tractability guarantee of Corollary~\ref{cor:exact-sparse}.

\section*{Acknowledgments}

The first author is grateful to Emilija Perković for an insightful discussion in December 2025 on the completeness of orientation rules for singleton background knowledge.

\section*{Disclosure of AI assistance}
We have studied complete causal identification with latent variables since 2021. In 2024 we began developing novel orientation rules, including those by~\citet{arxiv/WTZ2024newrules,conf/icml/WangDZ25} and the two presented here, in an effort to obtain a sound and complete update for singleton BK. We found that it was almost impossible to prove that every remaining circle could be an arrowhead in some consistent MAG, despite proving that every circle could be a tail. This led us to conjecture that complete tail identification had no polynomial-time solution. In August 2026, discussions with ChatGPT helped us connect the endpoint query in Sec.~\ref{sec:hardness-singleton} to two-colorability of simple 3-uniform hypergraphs. We developed the reduction and proof arguments using this connection. We also used ChatGPT to help draft the figures and edit the language and exposition of the manuscript. We independently verified all proofs, constructions, and computational results and take full responsibility for the correctness and originality.

\bibliographystyle{abbrvnat}
\bibliography{multiset}

\appendix
\section{Further Preliminaries}\label{app:additional-definitions}
We collect the graphical definitions used in our proofs in App.~\ref{app:graphical-definitions} and state the earlier orientation rules and their path conditions in App.~\ref{app:earlier-rules}.

\subsection{Graphical definitions}\label{app:graphical-definitions}
For adjacent $A,B$, $\Mark_H(A,B)$ is the mark at $A$ on $AB$. We use $\mathrm h$, $\mathrm t$, and $\circ$ for an arrowhead, a tail, and a circle, respectively.

A \emph{collider path} has a collider at every internal vertex. A single edge also counts as a collider path. A collider path is \emph{minimal} if its endpoints are nonadjacent and no proper subsequence retaining both endpoints is a collider path \citep[Definition~1.1]{zhao2005markov}. Minimality of a collider path is therefore different from the absence of chords. An \emph{inducing path} is a path on which every internal vertex is a collider and an ancestor of an endpoint. A graph is maximal if and only if there is no inducing path between nonadjacent vertices \citep{richardson2002ancestral}.

\subsection{Earlier orientation rules}\label{app:earlier-rules}
Together with Sec.~\ref{sec:existing-rules}, this section specifies $\mathbf R_{\mathrm{base}}$. We use both cases of Zhang's $\mathcal R_8$, the BK version of $\mathcal R_4$, and the full conclusion of $\mathcal R_{11}$. The set also includes the rules of \citet[Theorems~13, 14, and~17]{arxiv/emilijaexpertknowledge}: we use the more general return condition of $\mathcal{R}_{11}^0$ for Theorem~13, require an unshielded path with at least two internal vertices between the two spouses in Theorem~14, and denote the rule of Theorem~17 by $\mathcal R_{14}$. We use these rules on the comparison inputs, including those whose MEC contains MAGs with undirected edges.

\subsubsection{Rules for polynomial-delay MAG listing}\label{sec:published-listing-rules}
Given a PAG, the goal of MAG listing is to enumerate all the MAGs it represents. For example, the global LV-IDA algorithm enumerates these MAGs to estimate possible causal effects~\citep[Algorithm~4.1]{journal/malinsky2016}. \citet{conf/icml/WangDZ24} proposed MAGLIST for this task by enumerating valid local structures and applying complete local transformations. \citet{conf/icml/WangDZ25} established locally complete rules for singleton BK and proposed MAGLIST-POLY, which lists an MEC with polynomial delay. Local completeness is sufficient for choosing the next circle to orient. Although the delay between consecutive outputs is polynomial in the number of variables, listing the whole MEC can still take exponential time. Even for sparse random DAGs, the size of an MEC can be superpolynomial in the number of variables with high probability~\citep{conf/uai/JahnES25}. Our goal is to identify every invariant mark, including marks on edges not containing the BK vertex, without listing all consistent MAGs.

To make the relation between the rules explicit, we use $\mathcal R_i^{0}$ for a rule numbered $i$ in \citet{conf/icml/WangDZ25}. Their rules $\mathcal R_1^{0}$-$\mathcal R_{10}^{0}$ are based on the observational rules of \citet{journals/ai/Zhang08}. The rule based on an ancestral path $\mathcal R_{11}^{0}$ was proposed independently by \citet{arxiv/WTZ2024newrules} and \citet{arxiv/emilijaexpertknowledge}. The rule based on an unbridged path $\mathcal R_{12}^{0}$ was proposed by \citet{arxiv/WTZ2024newrules}, and the four-vertex rule $\mathcal R_{13}^{0}$ records the tail conclusion of $\mathcal R_{11}$. In the polynomial-delay work, \citet{conf/icml/WangDZ25} proposed $\mathcal R_{14}^{0}$-$\mathcal R_{16}^{0}$ and proved local completeness for singleton BK on PMGs compatible with local transformations. They also proposed $\mathcal R_{17}^{0}$ and $\mathcal R_{18}^{0}$ to identify further marks outside the BK vertex. Rule $\mathcal R_{17}^{0}$ is the fixed-tail case of the four-vertex configuration, listed here as $\mathcal R_{13}$. We state these rules below using the rule numbers from \citet{conf/icml/WangDZ25}.

For the following rules, we use the definition of an unbridged path relative to a set given in Def.~\ref{def:unbridged path} in Sec.~\ref{sec:graph-preliminaries}.

Recall that $\mathcal{C}_X(H)$ is the set of neighbors of $X$ for which the mark at $X$ is a circle in $H$ (Sec.~\ref{sec:bk-preliminaries}). Consider $A,B\in \mathcal{C}_X(H)$. We say that $A$ is \emph{prior to} $B$ relative to $X$ if there is a sequence $F_0=A,\ldots,F_t=B$, $t\ge1$, of vertices in $\mathcal{C}_X(H)$ such that, for every $0\le i<t$, one of the following conditions holds:
\begin{enumerate}[label=(\alph*),leftmargin=*]
\item there is an edge $F_i\to F_{i+1}$.
\item there are an uncovered possible directed path $\langle X,F_i,\ldots,M\rangle$ and an edge $M\to F_{i+1}$.
\item for $\mathbf{S}_i=\mathcal{A}_X(H)\cup\{F_{i+1}\}$, there is an unbridged path $\langle K_1,\ldots,K_m\rangle$ outside $\mathbf{S}_i$, relative to $\mathbf{S}_i$, and for every $K_j$ there is an uncovered possible directed path $\langle X,F_i,\ldots,K_j\rangle$ with $F_i\ne K_j$.
\end{enumerate}
Thus an arrowhead at $X$ on $XB$ implies an arrowhead at $X$ on $XA$ through successive applications of $\mathcal R_2^{0}$, $\mathcal R_{11}^{0}$, and $\mathcal R_{12}^{0}$. This is the relation used by $\mathcal R_{14}^{0}$ to test whether an assumed arrowhead introduces a new unshielded collider or violates the ancestral property. The term and its definition are from \citet{conf/icml/WangDZ25}.

\begin{enumerate}[wide=0pt,leftmargin=*]
\item[] $\mathcal R_{11}^{0}$. Consider $A\leftcircleast B$ and let $\mathbf{S}_A=\mathcal{A}_A(H)\cup\{A\}$. If an uncovered possible directed path $\langle A,B,\ldots,K\rangle$ ends at $K\in\Anc(\mathbf{S}_A,H)$, orient $A\leftcircleast B$ as $A\leftarrowast B$.

\item[] $\mathcal R_{12}^{0}$. Consider $A\leftcircleast B$ and let $\mathbf{S}_A=\mathcal{A}_A(H)\cup\{A\}$. Suppose there is an unbridged path $\langle K_1,\ldots,K_m\rangle$ outside $\mathbf{S}_A$ relative to $\mathbf{S}_A$. If for every $K_i$ there is an uncovered possible directed path $\langle A,B,\ldots,K_i\rangle$ with $B\ne K_i$, orient $A\leftcircleast B$ as $A\leftarrowast B$.

\item[] $\mathcal R_{13}^{0}$. Suppose $D\rightarrowast C\leftrightast A\leftrightast D$ and $C\rightast B\rightcircleast A$, and $D$ and $B$ are not adjacent. We orient $A\leftcircleast B$ as $A\rightast B$.

\item[] $\mathcal R_{14}^{0}$. Suppose $X\rightarrowcircle B$, and there are distinct $T_1,T_2\in \mathcal{C}_X(H)$ both prior to $B$ relative to $X$. We orient $X\rightarrowcircle B$ as $X\to B$ if either of the following holds:
\begin{enumerate}[label=(\alph*),leftmargin=2em]
\item There is an unbridged path $F_1\leftrightcircle\cdots\leftrightcircle F_k$ relative to $\{T_1,T_2\}$ with $F_i\in \mathcal{C}_X(H)$ for every $i$.
\item $T_1$ and $T_2$ are not adjacent.
\end{enumerate}

\item[] $\mathcal R_{15}^{0}$. If $A\rightast B\to R$ and $A\rightarrowcircle R$, orient $A\rightarrowcircle R$ as $A\to R$.

\item[] $\mathcal R_{16}^{0}$. Suppose $A\rightarrowast B$ and consider the edge $BR$. We orient $B\rightcircle R$ as $B\to R$ and $B\leftcircle R$ as $B\leftarrow R$.

\item[] $\mathcal R_{17}^{0}$. Suppose $D\rightast C\leftrightast A\leftrightast D$ and $C\rightast B\rightcircleast A$, and $D$ and $B$ are not adjacent. We orient $A\leftcircleast B$ as $A\rightast B$.

\item[] $\mathcal R_{18}^{0}$. Suppose $A\rightarrowcircle B\leftrightarrow D$, and there are two minimal possible directed paths $\langle D,T_1,\ldots,A\rangle$ and $\langle D,T_2,\ldots,A\rangle$. We orient $A\rightarrowcircle B$ as $A\leftrightarrow B$ if either of the following holds:
\begin{enumerate}[label=(\alph*),leftmargin=2em]
\item There is an unbridged path $F_1\leftrightcircle\cdots\leftrightcircle F_k$ relative to $\{T_1,T_2\}$ with $F_i\in \mathcal{C}_D(H)$ for every $i$.
\item $T_1$ and $T_2$ are distinct and not adjacent.
\end{enumerate}
\end{enumerate}

\subsubsection{Almost discriminating paths}\label{app:optional-r21}
For $\mathcal R_{14}$, we use the shortcut patterns for almost collider paths in the proof of Theorem~17 of \citet[Appendix~D]{arxiv/emilijaexpertknowledge}.

A path $\langle Q_0,\ldots,Q_k\rangle$, $k\ge2$, is \emph{almost collider} if each listed condition holds. At $Q_1$, we allow a collider or either pattern
\[
 Q_0\ast\!\to Q_1\circ\!\to Q_2,\ Q_0\ast\!-\!\circ Q_2;
 \qquad
 Q_0\ast\!-\!\circ Q_1\leftarrow\!\ast Q_2,\ Q_0\ast\!\to Q_2.
\]
At $Q_i$, $2\le i\le k-2$, we allow a collider or either pattern
\[
\begin{gathered}
 Q_{i-1}\ast\!\to Q_i\circ\!\to Q_{i+1},\quad
 Q_{i-1}\leftarrow\!\circ Q_{i+1};\\
 Q_{i-1}\leftarrow\!\circ Q_i\leftarrow\!\ast Q_{i+1},\quad
 Q_{i-1}\circ\!\to Q_{i+1}.
\end{gathered}
\]
At $Q_{k-1}$, we allow a collider or either pattern
\[
\begin{gathered}
 Q_{k-2}\ast\!\to Q_{k-1}\circ\!-\!\ast Q_k,\quad Q_{k-2}\leftarrow\!\ast Q_k;\\
 Q_{k-2}\leftarrow\!\circ Q_{k-1}\leftarrow\!\ast Q_k,\quad
 Q_{k-2}\circ\!-\!\ast Q_k.
\end{gathered}
\]
When $k=2$, only the first condition applies to $Q_1$. A path $\langle Q_0,\ldots,Q_k,Q_{k+1}=B\rangle$, $k\ge2$, is \emph{almost discriminating} for $Q_k$ when $Q_0\not\sim B$, all $Q_i\to B$ ($1\le i<k$) are present, and the subpath $\langle Q_0,\dots,Q_k\rangle$ is almost collider.

In the presence of selection variables, for $\mathcal R_{11}$, the arrowhead at $C$ on $DC$ excludes an undirected $CB$, so every consistent MAG contains $C\to B$. If $D\to C$ in a consistent MAG, we can fix the tail at $D$ and use $\mathcal R_{13}$ to obtain a tail at $A$ on $AB$. If $D\leftrightarrow C$, suppose there is an arrowhead at $A$ on $AB$. Since $B$ and $D$ are nonadjacent, every edge among the four vertices contains $A$ or $C$, both of which have an incoming arrowhead. The four-vertex contradiction of \citet[Theorem~12]{arxiv/emilijaexpertknowledge} therefore applies even if the MAG contains undirected edges elsewhere. This gives a tail at $A$ in both cases. The arrowhead at $B$ on $CB$ excludes an undirected $AB$, so $A\to B$.

To see why $\mathcal R_{14}$ also works in the presence of selection variables, suppose a consistent MAG does not contain $Q_k\to B$. Since $Q_{k-1}\to B$, the edge $Q_kB$ cannot be undirected, so there must be an arrowhead at $Q_k$ on $Q_kB$. Each $Q_i$ with $1\le i<k$ also has an incoming arrowhead by the almost collider condition. Thus every vertex of the path except $Q_0$ has an incoming arrowhead, so no edge among the path vertices is undirected. The shortcut argument in \citet[Appendix~D]{arxiv/emilijaexpertknowledge} relies only on these vertices, the ancestral property, maximality, and the invariance of minimal collider paths. It therefore yields the same contradiction for a MAG with undirected edges elsewhere.

\section{Proofs for Section~\ref{sec:hardness}}\label{app:hardness-proofs}
We first build an auxiliary graph and its MAGs (App.~\ref{app:auxiliary-mag}), then use them to obtain the PAG for the reduction with one BK arrowhead in App.~\ref{app:exact-pag-hardness}. The proof of the exact search algorithm appears in App.~\ref{app:general-proofs}.

\subsection{An auxiliary MAG construction}\label{app:auxiliary-mag}
For each hypergraph, we construct a MAG satisfying the BK arrowhead. We show that a consistent MAG satisfies both the BK arrowhead and the target arrowhead if and only if the input hypergraph is two-colorable.

\begin{lemma}\label{hard:thm:main}
Write $[r]=\{1,\ldots,r\}$. Let $\mathbf{E}\subseteq\binom{[r]}3$, $r\ge3$, be an explicitly represented simple 3-uniform hypergraph, and let $q=|\mathbf{E}|$. In polynomial time we can construct a PMG compatible with local transformations $\mathbb M_{\mathbf E}$, a DMAG $\mathcal{M}_0$ specifying its MEC, and four distinct vertices $X,C,A,B$ such that
\begin{enumerate}[label=\textnormal{(\roman*)}]
\item $X\rightarrowcircle C$ and $A\rightarrowcircle B$ are input edges.
\item a MAG satisfying $\mathbf{BK}_X=\{X\leftarrowast C\}$ and containing $A\to B$ can be constructed for \emph{every} $\mathbf{E}$.
\item
\begin{equation}
 \exists \mathcal{M}\in\M(\mathbb M_{\mathbf E};\mathcal{M}_0):
       C\in \mathcal{A}_{X}(\mathcal{M})\land B\in \mathcal{A}_{A}(\mathcal{M})
 \quad\Longleftrightarrow\quad
 \mathbf{E}\text{ is two-colorable};
 \label{hard:eq:reduction}
\end{equation}
\item the input has $4+4r+12q$ vertices and $r^2+12r+3+4qr+38q+4q^2$ edges. No two circle edges share a vertex. No consistent MAG contains an undirected edge.
\end{enumerate}
From a given coloring, we construct a MAG satisfying both specified arrowheads with at most $4qr+16q+6r+2$ legitimate arrowhead additions after a specified canonical completion. Without a coloring, we can still construct the input PMG, a MAG specifying its MEC, the MAGs used to verify the input conditions, and a BK-consistent MAG with the target tail.
\end{lemma}

We build the PMG from a hypergraph in App.~\ref{sec:hardness-construction}. To realize the desired marks, we develop tests for legitimate mark changes and construct canonical MAGs in Apps.~\ref{app:mag-transform-tools} and~\ref{app:canonical-completions}. We then use those changes to incorporate the specified arrowheads (App.~\ref{app:two-head-construction}). After verifying compatibility with local transformations in App.~\ref{app:auxiliary-compatibility}, we establish the equivalence with two-colorability in App.~\ref{app:coloring-equivalence}.

\subsubsection{The graph construction}\label{sec:hardness-construction}

The two sides of the construction are denoted by $A$ and $X$. For each hypergraph vertex $i$, we introduce a vertex $V_i$ adjacent to $A$ and a vertex $T_i$ adjacent to $X$. Let $P_i$ denote the event that there is an arrowhead at $A$ on $AV_i$, and let $Q_i$ denote the event that there is an arrowhead at $X$ on $XT_i$. For each hyperedge, we will introduce auxiliary vertices $K_g^A, R_g^A, S_g^A$ on side $A$ and $K_g^X, R_g^X, S_g^X$ on side $X$ (indexed by $g$ below) to ensure that neither $\{i:P_i \text{ holds}\}$ nor $\{i:Q_i \text{ holds}\}$ contains a hyperedge. Further vertices connecting the two sides ensure that, when both $X\leftrightarrow C$ and $A\leftrightarrow B$ occur, $P_i\lor Q_i$ holds for every $i$. The two sets therefore cover $[r]$ and yield a two-coloring. We also prove the converse by constructing a Markov equivalent MAG from any valid coloring. The remaining edges ensure compatibility with local transformations and the validity of these MAG transformations.

Consider a hyperedge $\mathbf{e}=\{i,j,k\}$, where $i<j<k$. We use the indices $g=(\mathbf{e},0)$ and $g=(\mathbf{e},1)$ and write $d(g)$ for the pair associated with each index:
\[
 d(\mathbf{e},0)=(i,j),\qquad d(\mathbf{e},1)=(j,k).
\]
The set of vertices in the constructed graph is
\[
 \{X,A,B,C\}\ \cup\ \{T_i,V_i,U_i,F_i:i\in[r]\}
 \ \cup\ \{K_g^Y,R_g^Y,S_g^Y:Y\in\{A,X\},\ g=(\mathbf{e},t)\}.
\]
For simplicity, denote $Z_i^A=V_i$ and $Z_i^X=T_i$. We list all edges of the graph below. Every other pair of vertices is nonadjacent. We begin with
\begin{equation}
\begin{gathered}
 X\rightarrowcircle B,\quad X\rightarrowcircle C,\quad A\rightarrowcircle B,\quad X\rightarrowcircle T_i,\\
 A\rightarrowcircle V_i,\quad V_i\to U_i,\quad
 U_i\leftrightarrow F_i,\quad T_i\to F_i,\\
 V_i\to C,\quad U_i\to C,\quad T_i\rightarrowcircle B,\quad V_i\rightarrowcircle B,\\
 U_i\rightarrowcircle B,\quad F_i\rightarrowcircle B,\quad
 T_i\rightarrowcircle C,\quad F_i\rightarrowcircle C \quad(i\in[r]).
\end{gathered}
\label{hard:eq:arms}
\end{equation}
The vertices in $\{V_i\}$ are pairwise connected by bi-directed edges, and the same holds for $\{T_i\}$. For each side $Y$ and each index $g$ with $d(g)=(u,v)$, we introduce
\begin{equation}
\begin{gathered}
 Y\rightarrowcircle K_g^Y,\quad K_g^Y\to R_g^Y,\quad K_g^Y\to S_g^Y,
 \quad R_g^Y\leftrightcircle S_g^Y,\\
 K_g^Y\rightarrowcircle Z_l^Y\quad(l\in[r]),\quad
 R_g^Y\rightarrowcircle Z_u^Y,\quad S_g^Y\rightarrowcircle Z_v^Y,\\
 K_g^Y\rightarrowcircle B,\quad R_g^Y\rightarrowcircle B,\quad S_g^Y\rightarrowcircle B.
\end{gathered}
\label{hard:eq:gate}
\end{equation}
For $Y=X$, there are also the edges $K_g^X\rightarrowcircle C,R_g^X\rightarrowcircle C,S_g^X\rightarrowcircle C$. For $Y=A$, none of $K_g^A,R_g^A,S_g^A$ is adjacent to $C$. Finally, the edges between $K$ vertices on each side are
\begin{equation}
 K_{(\mathbf{e},t)}^Y\leftrightarrow K_{(\mathbf{f},s)}^Y
 \quad\Longleftrightarrow\quad \mathbf{e}\ne \mathbf{f}.
 \label{hard:eq:gate-adjacency}
\end{equation}
Thus $K_{(\mathbf e,0)}^Y$ and $K_{(\mathbf e,1)}^Y$ are nonadjacent, whereas $K$ vertices of different hyperedges are adjacent even if the two pairs share an index.

The marks at $K_g^Y$ on $YK_g^Y$ are arrowheads, and $K_g^Y\to R_g^Y,S_g^Y$ are directed edges. Hence the circle component consists of disjoint $R_g^Y,S_g^Y$ pairs and is chordal for any hyperedge incidence.

To obtain a canonical completion of this graph, we turn each circle-arrowhead edge into a directed edge and choose either direction for each $R_g^Y\leftrightcircle S_g^Y$ independently. For $\mathcal{M}_0$, we take $R_g^Y\to S_g^Y$ for every pair. The edges in \eqref{hard:eq:arms} and the two terminal cliques contribute $r^2+12r+3$ edges. There are $2q(r+9)+2q(r+12)$ edges in \eqref{hard:eq:gate} and its $X$-side extension, and $2(\binom{2q}{2}-q)$ edges in \eqref{hard:eq:gate-adjacency}. Their sum is the number of edges stated in Lemma~\ref{hard:thm:main}.

For convenience, we refer to $K_g^Y$ as a \emph{gate}, $R_g^Y$ and $S_g^Y$ as \emph{leaves}, $V_i$ and $T_i$ as \emph{terminals}, $U_i$ and $F_i$ as \emph{arm children}, and $B$ and $C$ as \emph{sinks}. For an edge $U\to V$, $U\circ\to V$, or $U-\circ V$, we refer to $U$ as its \emph{source} (tail or circle end) and $V$ as its \emph{target}. Accordingly, we refer to $R_g^Y S_g^Y$ as a \emph{leaf edge}, to $K_g^Y R_g^Y$ and $K_g^Y S_g^Y$ as \emph{gate-leaf edges}, and to $R_g^Y Z_u^Y$ and $S_g^Y Z_v^Y$ as \emph{leaf-terminal edges}.

\paragraph{An example with two hyperedges.}\label{app:construction-example}
Consider the input hypergraph
\[
 \mathbf e_1=\{1,2,3\},\qquad \mathbf e_2=\{2,3,4\}.
\]
The sets $\mathbf P=\{1,2\}$ and $\mathbf Q=\{3,4\}$ form a valid coloring because each hyperedge meets both sets. The four indices used in \eqref{hard:eq:gate} are abbreviated as shown below. For example, $K_2^A$ means $K_{(\mathbf e_1,1)}^A$ throughout this example.
\begin{center}\small
\begin{tabular}{@{}cccl@{}}
\toprule
$h$ & Original index $g$ & $d(g)$ & The six distinct vertices\\
\midrule
1 & $(\mathbf e_1,0)$ & $(1,2)$ & $K_1^A,R_1^A,S_1^A,K_1^X,R_1^X,S_1^X$\\
2 & $(\mathbf e_1,1)$ & $(2,3)$ & $K_2^A,R_2^A,S_2^A,K_2^X,R_2^X,S_2^X$\\
3 & $(\mathbf e_2,0)$ & $(2,3)$ & $K_3^A,R_3^A,S_3^A,K_3^X,R_3^X,S_3^X$\\
4 & $(\mathbf e_2,1)$ & $(3,4)$ & $K_4^A,R_4^A,S_4^A,K_4^X,R_4^X,S_4^X$\\
\bottomrule
\end{tabular}
\end{center}
In particular, indices 2 and 3 specify the same pair and correspond to distinct vertices, and $K_2^A\leftrightarrow K_3^A$. On the $A$ side the four edges between distinct $K$ vertices are exactly $K_1^A\leftrightarrow K_3^A$, $K_1^A\leftrightarrow K_4^A$, $K_2^A\leftrightarrow K_3^A$, and $K_2^A\leftrightarrow K_4^A$. There is no edge $K_1^AK_2^A$ or $K_3^AK_4^A$. The same statement holds with superscript $X$.

\begin{figure}[!hb]
\centering
\newcommand{\drawAuxiliaryPanel}[2]{%
\begin{tikzpicture}[x=.78cm,y=.78cm,every node/.style={magvertex}]
  \path (0,4.5) node {\phantom{$A$}};
  \node (A)  at (0,1.25)    {$A$};
  \node (K)  at (0,3.05)    {$K_{1}^{A}$};
  \node (R)  at (-3.1,4.22) {$R_{1}^{A}$};
  \node (S)  at (3.1,4.22)  {$S_{1}^{A}$};
  \node (V1) at (-2.85,0)   {$V_{1}$};
  \node (V2) at (2.85,0)    {$V_{2}$};
  \draw[#1] (A) -- (K);
  \draw[#1] (A) -- (V1);
  \draw[#1] (A) -- (V2);
  \draw[th] (K) -- (R);
  \draw[th] (K) -- (S);
  \draw[#1] (K) -- (V1);
  \draw[#1] (K) -- (V2);
  \draw[#2] (R) -- (S);
  \draw[#1] (R) -- (V1);
  \draw[#1] (S) -- (V2);
  \draw[hh] (V1) -- (V2);
\end{tikzpicture}}
\begin{tabular}{@{}c@{\hspace{1.2cm}}c@{}}
\drawAuxiliaryPanel{ch}{cc} & \drawAuxiliaryPanel{th}{th}\\[-1pt]
$\mathbb M_{\mathbf E}$ & $\mathcal M_0$
\end{tabular}
\caption{The auxiliary PMG and the baseline MAG on $A,K_1^A,R_1^A,S_1^A,V_1,V_2$ in the example with two hyperedges. Each figure shows all 11 edges of the induced subgraph. The other figures in this example also show induced subgraphs. Edge crossings do not represent vertices.}
\label{fig:hard-running-construction}
\end{figure}
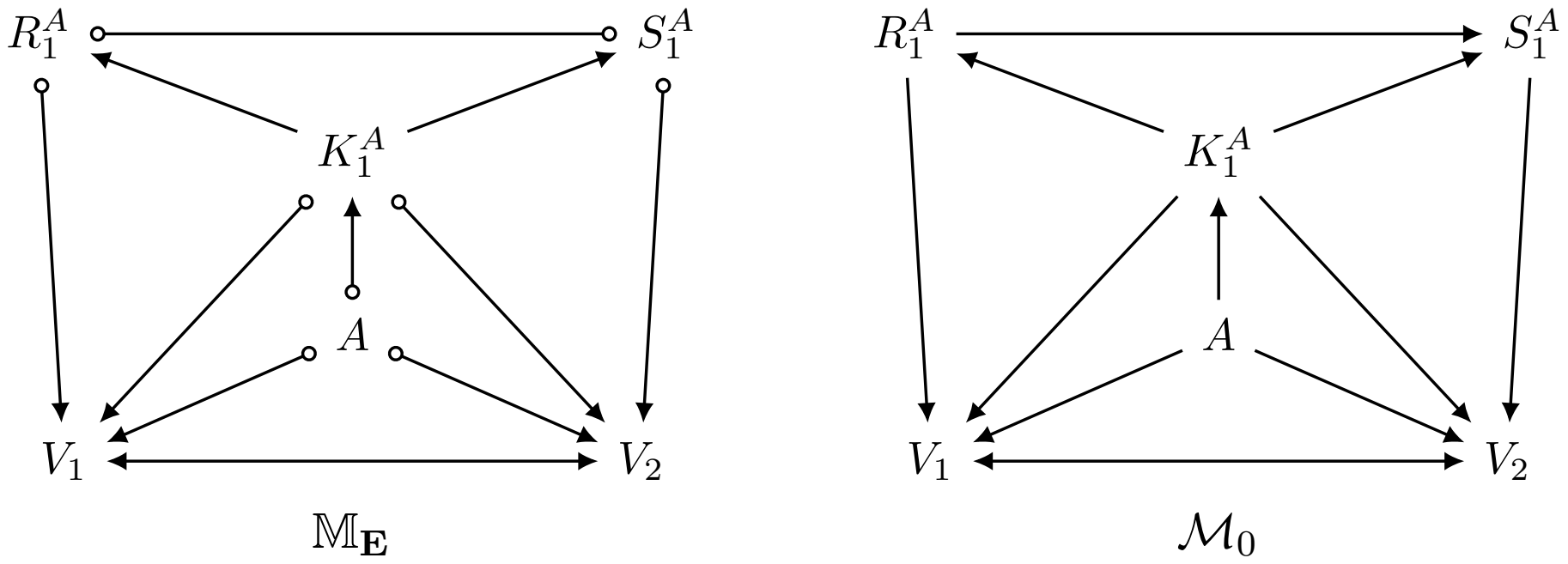

The constructed graph has 44 vertices and 191 edges. Figure~\ref{fig:hard-running-construction} shows the subgraph induced by six of its vertices. Besides the connections through $R_1^A,S_1^A$, it includes both $K_1^A\rightarrowcircle V_1,K_1^A\rightarrowcircle V_2$ and $V_1\leftrightarrow V_2$. In the full graph $K_1^A$ also connects to $V_3,V_4,B$, whereas $R_1^A$ connects to only $V_1$ among the $V$ vertices and $S_1^A$ connects to only $V_2$. None of $K_1^A,R_1^A,S_1^A$ is adjacent to $C$. The corresponding three vertices with superscript $X$ connect to the $T$ vertices and also to $C$.

The auxiliary graph fixes $U_i\to C$, whereas the PAG constructed later contains $U_i\rightarrowcircle C$. The baseline MAG $\mathcal M_0$ is fully oriented, with a tail in place of each circle at the source of an edge and each $R_h^Y\leftrightcircle S_h^Y$ assigned $R_h^Y\to S_h^Y$. The auxiliary PMG, the PAG, and $\mathcal M_0$ have the same skeleton.

\subsubsection{Supporting results for MAG transformations}\label{app:mag-transform-tools}
Recall that a discriminating path for $U$ ending at its neighbor $Z$ has the form $\langle S,Q_1,\ldots,Q_k,U,Z\rangle$, $k\ge1$, where $S\not\sim Z$, every $Q_i$ is a collider on the path, and every $Q_i\to Z$. All vertices on the path are distinct.

For a DMAG, denote the transformation of $U\to Z$ to $ U\leftrightarrow Z$ by $[U,Z]$. By \citet[Lemma~1]{conf/uai/ZhangS05}, this transformation yields a Markov equivalent DMAG if and only if three conditions hold. First, there is no other directed path from $U$ to $Z$. Second, $\Pa(U)\subseteq\Pa(Z)$ and $\SP(U)\subseteq\Pa(Z)\cup\SP(Z)$. Third, there is no discriminating path for $U$ ending at $Z$. We use this result to verify the transformations below. For a reversal of $U\to Z$, we use \citet[Lemma~2]{conf/uai/ZhangS05}, which requires $\Pa(Z)=\Pa(U)\cup\{U\}$ and $\SP(Z)=\SP(U)$. See also \citet[Theorems~3 and~4]{conf/uai/Tian05}.

\begin{lemma}\label{hard:lem:parent-test}
Consider a DMAG $\mathcal{M}$ with an edge $U\to Z$, and denote $\mathbf{D}=\Pa_{\mathcal{M}}(Z)\setminus\{U\}$. In the bi-directed subgraph on $\mathbf{D}$, let $\mathbf{Q}$ be the union of the connected components containing some $Q_0$ such that $U\ast\!\to Q_0$. There is a discriminating path for $U$ ending at $Z$ if and only if some $Q\in \mathbf{Q}$ has a neighbor $S$ with $S\ast\!\to Q$ and $S\notin\Adj_{\mathcal{M}}(Z)\cup\{U,Z\}$.
\end{lemma}
\begin{proof}
Consider a discriminating path for $U$ ending at $Z$. The last internal vertex before $U$ belongs to $\mathbf{D}$ and has an arrowhead on its edge from $U$. Any two consecutive internal vertices on the subpath ending at that vertex are joined by a bi-directed edge and belong to $\mathbf{D}$. Thus all these vertices belong to $\mathbf{Q}$, and the first vertex is a vertex $S$ satisfying this condition.

Conversely, consider a vertex $Q\in \mathbf{Q}$ and a neighbor $S$ satisfying the condition. We take a shortest bi-directed path in $\mathbf{D}$ from $Q$ to a vertex $Q_0$ with $U\ast\!\to Q_0$, and extend it with $S$ at the beginning and $U,Z$ at the end. Since $S\not\sim Z$, the set $\mathbf{D}=\Pa_{\mathcal{M}}(Z)\setminus\{U\}$ contains none of $S,U,Z$, so all vertices on the resulting path are distinct. Every internal vertex before $U$ is a collider and a parent of $Z$, which yields a discriminating path for $U$ ending at $Z$. We can check this condition by a connected-component search.
\end{proof}

\begin{lemma}
\label{hard:lem:simultaneous-seal}
Consider a DMAG $\mathcal{M}$, a vertex $Z$, and a set $\mathbf{S}\subseteq\Pa_{\mathcal{M}}(Z)$. Suppose the following conditions hold:
\begin{enumerate}[label=\textnormal{(\roman*)}]
\item For $U\in \mathbf{S}$, $(\Pa_{\mathcal{M}}(Z)\cap\De_{\mathcal{M}}(U))\setminus\{U\}\subseteq \mathbf{S}$.
\item For $U\in \mathbf{S}$, $\Pa_{\mathcal{M}}(U)\subseteq\Pa_{\mathcal{M}}(Z)$ and $\SP_{\mathcal{M}}(U)\subseteq\Pa_{\mathcal{M}}(Z)\cup\SP_{\mathcal{M}}(Z)$.
\item For every $U\in \mathbf{S}$, there is no discriminating path for $U$ ending at $Z$ in $\mathcal{M}$.
\end{enumerate}
If we perform $[U,Z]$, $U\in \mathbf{S}$, in a reverse topological order of the directed part of $\mathcal{M}$, then every transformation is legitimate. The sets and the order are determined in $\mathcal{M}$ before any transformation.
\end{lemma}
\begin{proof}
We use induction on the number of transformations. Since in each step we remove a directed edge into $Z$ without adding any directed edge, we verify the three conditions for a legitimate mark change at the current vertex $U$.

First, suppose there is another directed path from $U$ to $Z$, and let $W\ne U$ be the last vertex before $Z$ on this path. Then $W$ is both a proper descendant of $U$ and a parent of $Z$ in $\mathcal{M}$, so $W\in \mathbf{S}$ by condition (i). Because the transformations are performed in reverse topological order, $[W,Z]$ occurs before $[U,Z]$, meaning $W\to Z$ has already been removed, a contradiction.

Second, the parents and spouses of $U$ have not changed. Any parent $W$ of $U$ is processed after $U$ if $W\in \mathbf{S}$ and is never processed if $W\notin \mathbf{S}$, so every parent of $U$ remains a parent of $Z$. Similarly, every spouse of $U$ remains either a parent or a spouse of $Z$ (becoming a spouse of $Z$ if it was processed earlier). By condition~(ii), $\Pa(U)\subseteq\Pa(Z)$ and $\SP(U)\subseteq\Pa(Z)\cup\SP(Z)$ hold at this step.

Finally, since each change affects only an edge containing $Z$ and can only shrink the parent set of $Z$, any discriminating path for $U$ ending at $Z$ in the current graph has the same subpath before $Z$ and the same internal vertices that are parents of $Z$ in $\mathcal M$. That path would therefore be discriminating in $\mathcal{M}$, contradicting condition (iii). By \citet[Lemma~1]{conf/uai/ZhangS05}, the current change is legitimate.
\end{proof}

\subsubsection{Canonical completions and local structures}\label{app:canonical-completions}
\begin{lemma}\label{hard:lem:canonical}
The constructed PMG satisfies the chordal and balance conditions. Every canonical completion is a MAG containing all fixed input marks, and all canonical completions are Markov equivalent.
\end{lemma}
\begin{proof}
The circle component is a matching (vertex-disjoint edges), so the chordal condition holds. Since there are no tail-circle edges, we check the remaining cases of the balance condition. An incoming arrowhead and a circle on another edge can meet only at a gate, leaf, terminal, or arm child. For $K_g^Y$, the incoming arrowheads come from $Y$ and other gates. Each of these vertices has an edge with the required arrowhead at every terminal and every applicable sink $B,C$. A gate has no parent in the input PMG, so there is no parent case to check. For a leaf, the only parent in the input PMG is $K_g^Y$, which has directed edges to both leaves and circle-arrowhead edges to the terminal and the sinks. For $V_i$, each vertex with an arrowhead into it has an arrowhead at $B$. For $T_i$, each such vertex has arrowheads at both $B$ and $C$. For $U_i$ and $F_i$, the vertices with incoming arrowheads to them are $V_i,F_i$ and $T_i,U_i$, respectively. The parent conditions follow directly from \eqref{hard:eq:arms}. This verifies the balance condition.

Consider a canonical completion of the PMG described in App.~\ref{sec:hardness-construction}. A topological order of its directed part starts with $A,X$, followed by the $K_g^Y$ vertices, the pairs $R_g^Y,S_g^Y$ in the order chosen for each pair, the vertices $V_i,T_i$, then $U_i,F_i$, and finally $B,C$. The bi-directed edges are confined to gates, the two terminal cliques, and the pairs $U_i,F_i$. Two endpoints of a bi-directed edge are never ancestors of one another. Thus the completion is ancestral.

Suppose there is an inducing path with at least two internal vertices. Consecutive internal vertices are colliders, so they lie in a single bi-directed component. In a gate component, an arrowhead into a gate on side $Y$ comes from $Y$ or another gate on that side. Neither is a proper descendant of an internal gate. An arrowhead into a terminal on side $Y$ comes from $Y$, a gate, an adjacent leaf, or another terminal. Its only proper descendants are its arm child and the sinks, and its edges to them have tails at the terminal. In the component $U_i,F_i$, the only proper descendants are the sinks. Their edges to $U_i,F_i$ also have tails at the arm children. Thus none of these components can contain the internal vertices of an inducing path. The ancestral property also excludes a path with just one internal collider from being inducing. Hence the completion is maximal.

Finally, consider reversing a leaf edge $R\to S$. The parent sets of $R$ and $S$ are $\{K\}$ and $\{K,R\}$, respectively. Neither vertex has a spouse. By \citet[Lemma~2]{conf/uai/ZhangS05}, the reversed graph is Markov equivalent to the original. Reversals at other gates leave these parent and spouse conditions unchanged. It follows that all canonical completions are Markov equivalent.
\end{proof}

\paragraph{The baseline MAG and the two directions of $R_h^YS_h^Y$.}
In $\mathcal M_0$, the only proper descendants of $U_1$ and $F_1$ are $B$ and $C$. Thus neither endpoint of $U_1\leftrightarrow F_1$ is an ancestor of the other. On $V_1\to U_1\leftrightarrow F_1\leftarrow T_1$, both internal vertices are colliders, but neither is an ancestor of either endpoint. On $B\leftarrow U_1\leftrightarrow F_1\to C$, both internal vertices are noncolliders. Hence neither path is inducing.

In $\mathcal M_0$, the parents and spouses of $R_2^X$ and $S_2^X$ are given by
\[
 \Pa(R_2^X)=\{K_2^X\},\qquad
 \Pa(S_2^X)=\{K_2^X,R_2^X\},\qquad
 \SP(R_2^X)=\SP(S_2^X)=\varnothing.
\]
We can therefore reverse $R_2^X\to S_2^X$. This leaves the parents and spouses of every other leaf pair unchanged, so we can choose the direction of each pair independently. In the two-hyperedge example of App.~\ref{sec:hardness-construction}, when we later orient the $X$ side for $\mathbf Q=\{3,4\}$ (see Lemma~\ref{hard:lem:prepare} below), we start from the canonical completion with $S_2^X\to R_2^X$ and $S_3^X\to R_3^X$, while keeping $R_h^Y\to S_h^Y$ on the other six pairs.

A set $\mathbf{P}\subseteq[r]$ is called \emph{independent} in $\mathbf{E}$ if it contains no hyperedge in $\mathbf{E}$. For either side $Y$, denote the set of selected gates by
\[
 \mathbf{L}_Y(\mathbf{P})=\{g:d(g)=(u,v),\ \{u,v\}\subseteq\mathbf{P}\}.
\]
If $\mathbf{P}$ is independent, at most one gate of each hyperedge is selected. Hence the selected $K$ vertices are pairwise connected by bi-directed edges.

\begin{lemma}\label{hard:lem:prepare}
Consider an independent set $\mathbf{P}$. We can construct a DMAG in the canonical MEC with an arrowhead at $Y$ on $YZ_i^Y$ exactly when $i\in\mathbf P$, and on $YK_g^Y$ exactly when $g\in\mathbf L_Y(\mathbf P)$. The constructions for independent sets on the $A$ and $X$ sides can be performed in one graph without changing any edge containing $B$ or $C$.
\end{lemma}
We refer to constructing this DMAG for an independent set $\mathbf P$ on side $Y$ (prior to modifying any edge containing $B$ or $C$) as \emph{preparing} side $Y$ for $\mathbf P$.
\begin{proof}
For each unselected gate $g$ with $d(g)=(u,v)$, we set $S\to R$ if $v\in \mathbf{P}$ and $u\notin \mathbf{P}$, and set $R\to S$ otherwise. At each selected gate, we choose either direction ($R_g^Y\to S_g^Y$ or $S_g^Y\to R_g^Y$) of the leaf edge. Starting from this canonical MAG, we apply the following changes.
\begin{enumerate}[label=\textnormal{(\arabic*)}]
\item Apply $[Y,K_g^Y]$ for every selected gate.
\item At each unselected gate, apply $[R_g^Y,Z_u^Y]$ if $u\in \mathbf{P}$, or $[S_g^Y,Z_v^Y]$ if $v\in \mathbf{P}$. Then apply $[K_g^Y,Z_t^Y]$ for each $t\in \mathbf{P}$.
\item Apply $[Y,Z_t^Y]$ for every $t\in \mathbf{P}$.
\end{enumerate}
At most one of the two terminals linked to the leaves of an unselected gate is in the selected set. We check the legitimacy of the changes in four cases.

(A) Consider $[Y,K]$ at a selected gate in step (1). At this point $Y$ has no parent, and the only parent of $K$ is $Y$. This rules out another directed path from $Y$ to $K$ and a discriminating path for $Y$ ending at $K$. All spouses acquired by $Y$ are selected gates of other hyperedges, so they are spouses of $K$. Thus the three conditions hold.

(B) Consider a change on an edge from a leaf to its adjacent terminal in step (2). Because the leaf is the source of the directed edge between the two leaves, its only parent is $K$ (which is still a parent of that terminal) and it has no spouse. Any other outgoing path from the leaf must pass through either a sink or the terminal adjacent to the other leaf, neither of which can reach the terminal under consideration. Moreover, $K$ is the only parent of the target terminal that could serve as the last collider before the leaf on a discriminating path, and there is a tail at $K$ on the edge between the leaf and $K$. By Lemma~\ref{hard:lem:parent-test}, no such path exists.

(C) Consider $[K_g,Z_t]$ at an unselected gate in step (2). The earlier changes remove all directed paths through its leaves to $Z_t$. There is no directed path between gates, between terminals, or out of a sink. Hence no other directed path from $K_g$ to $Z_t$ remains. The only parent of $K_g$ is $Y$, which is still a parent of $Z_t$. Each gate spouse of $K_g$ is a parent or a spouse of $Z_t$. A terminal that has become a spouse of $K_g$ is also a spouse of $Z_t$, since the terminals form a bi-directed clique.

To check the third condition, we consider which internal vertices can come before $K_g$ on a discriminating path. We start at $K_g$ and follow the path in reverse order. The first step can only reach another gate that is still a parent of $Z_t$. The path may then pass through other such gates and through $Y$, since a selected gate is a spouse of $Y$ and $Y$ is still a parent of $Z_t$. Terminals other than $Z_t$ are spouses of $Z_t$ and hence are outside its parent set. There is a tail at each gate on its edges to the leaves. Any leaf at the current gate whose edge to $Z_t$ changes in step (2) is already a spouse of $Z_t$.

An arrowhead at any reachable gate comes from $Y$, another gate, or a terminal. Each is adjacent to $Z_t$. The arrowheads into $Y$ come from selected gates, which are also adjacent to $Z_t$. Thus no vertex nonadjacent to $Z_t$ can start a path with those internal vertices. By Lemma~\ref{hard:lem:parent-test}, no discriminating path exists, even if the path passes through $Y$.

(D) Consider $[Y,Z_t]$ in step (3). The earlier changes remove all directed paths from $Y$ to $Z_t$ through unselected gates, and no directed path from $Y$ can reach a selected gate or reach $Z_t$ through another terminal. The vertex $Y$ has no parent, and its spouses are selected gates and previously selected terminals, all of which are parents or spouses of $Z_t$. On any possible discriminating path, the last internal vertex before $Y$ (which is a parent of $Z_t$) must be a selected gate, and following bi-directed edges among parents of $Z_t$ reaches only selected gates (since $Y$ is excluded, unselected gates are now spouses of $Z_t$, terminals are never parents of one another, and there is a tail at the gate on each gate-leaf edge). Because every vertex with an arrowhead into a reachable gate is adjacent to $Z_t$, no discriminating path exists by Lemma~\ref{hard:lem:parent-test}, so the change is legitimate.

The sides indexed by $A$ and $X$ have disjoint sets of gates, leaves, and terminals, and their changes affect distinct edges. A discriminating path for a change on one side cannot cross to the other side via $U_i\leftrightarrow F_i$, because $V_i\to U_i$ and $T_i\to F_i$ have tails at the terminals (so $U_i$ and $F_i$ cannot belong to a bi-directed chain of parents of any gate or terminal). The changes leave all edges containing a sink ($B$ or $C$) unchanged. Thus either order of preparing the two sides satisfies the same conditions. Step (3) adds the arrowhead at $Y$ on its edge to each selected terminal and keeps every edge from $Y$ to an unselected terminal unchanged. These are the local structures in the statement.
\end{proof}

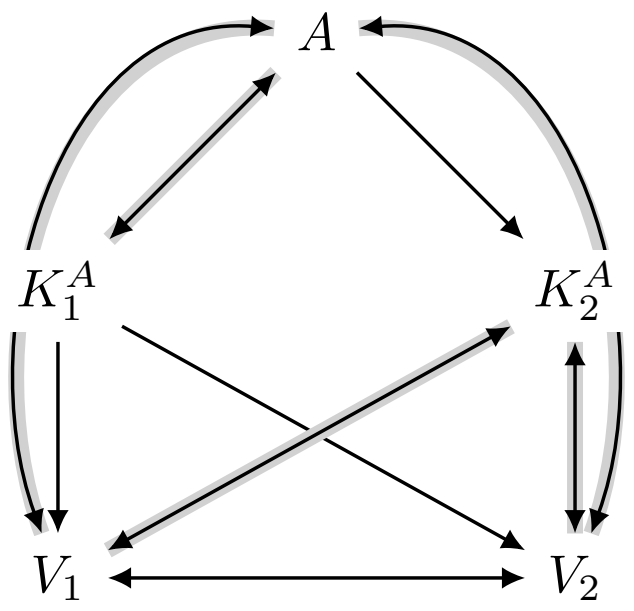
\begin{figure}[!hb]
\centering
\begin{tikzpicture}[x=0.95cm,y=0.95cm]
\node[magvertex,font=\small,text opacity=0] (ex0) at (0,3.8) {$A$};
\node[magvertex,font=\small,text opacity=0] (ex1) at (-1.8,2) {$K_{1}^{A}$};
\node[magvertex,font=\small,text opacity=0] (ex2) at (1.8,2) {$K_{2}^{A}$};
\node[magvertex,font=\small,text opacity=0] (ex3) at (-1.8,0) {$V_{1}$};
\node[magvertex,font=\small,text opacity=0] (ex4) at (1.8,0) {$V_{2}$};
\draw[hh,preaction={draw=black!18,line width=3pt,arrows=-}] (ex0) to (ex1);
\draw[th] (ex0) to (ex2);
\draw[hh,preaction={draw=black!18,line width=3pt,arrows=-}] (ex0) to[out=175,in=110] (ex3);
\draw[hh,preaction={draw=black!18,line width=3pt,arrows=-}] (ex0) to[out=5,in=70] (ex4);
\draw[th] (ex1) to (ex3);
\draw[th] (ex1) to (ex4);
\draw[hh,preaction={draw=black!18,line width=3pt,arrows=-}] (ex2) to (ex3);
\draw[hh,preaction={draw=black!18,line width=3pt,arrows=-}] (ex2) to (ex4);
\draw[hh] (ex3) to (ex4);
\node[magvertex,font=\small,fill=white] at (0,3.8) {$A$};
\node[magvertex,font=\small,fill=white] at (-1.8,2) {$K_{1}^{A}$};
\node[magvertex,font=\small,fill=white] at (1.8,2) {$K_{2}^{A}$};
\node[magvertex,font=\small,fill=white] at (-1.8,0) {$V_{1}$};
\node[magvertex,font=\small,fill=white] at (1.8,0) {$V_{2}$};
\end{tikzpicture}
\caption{The prepared $A$ side on five vertices, with all nine induced edges. Gray shading highlights the edges changed in preparing this MAG for the example coloring. $K_1^A,K_2^A$ are nonadjacent because they correspond to the same hyperedge.}
\label{fig:hard-running-prepared}
\end{figure}

\paragraph{Preparing both sides for the example coloring.}
For $\mathbf P=\{1,2\}$ on the $A$ side, only the pair $(1,2)$ has both indices in $\mathbf P$. Hence stage (1) changes $A\to K_1^A$ to $A\leftrightarrow K_1^A$. At gate 2 the pair is $(2,3)$, and only vertex 2 belongs to $\mathbf P$. In stage (2), we first change $R_2^A\to V_2$ to $R_2^A\leftrightarrow V_2$ and then change $K_2^A\to V_1$ and $K_2^A\to V_2$ to bi-directed edges. This order is needed because the first change removes the other directed path $K_2^A\to R_2^A\to V_2$ before $[K_2^A,V_2]$ is attempted. The corresponding changes are made at indices 3 and 4, after which stage (3) changes $A\to V_1,A\to V_2$ to bi-directed edges. Figure~\ref{fig:hard-running-prepared} displays the resulting marks. In particular, $K_1^A$ is still a parent of both $V_1,V_2$.

On the $X$ side, we use $\mathbf Q=\{3,4\}$. Only the pair $(3,4)$, at gate 4, lies entirely in $\mathbf Q$, so stage (1) introduces $X\leftrightarrow K_4^X$. At indices 2 and 3, $S_h^X$ is the vertex adjacent to the selected $T_3$. Choosing the direction $S_h^X\to R_h^X$ makes $S_h^X$ the source of the leaf edge, allowing $[S_h^X,T_3]$ before $[K_h^X,T_3]$. Stage (3) then orients the edges as $X\leftrightarrow T_3$ and $X\leftrightarrow T_4$. None of these preparations changes an edge containing $B$ or $C$.

\subsubsection{Incorporating the two specified arrowheads}\label{app:two-head-construction}
Denote by $\mathcal{M}(\mathbf{P},\mathbf{Q})$ the graph obtained by preparing independent sets $\mathbf{P},\mathbf{Q}$ on the $A,X$ sides, respectively. The sets $\mathbf{P},\mathbf{Q}$ are allowed to overlap. We also denote
\[
 \mathbf{X}=\{X\}\cup\{K_g^X,R_g^X,S_g^X:g\}
                        \cup\{T_i:i\in[r]\}.
\]
All edges containing either sink are still directed into the sink in $\mathcal{M}(\mathbf{P},\mathbf{Q})$.

\begin{lemma}\label{hard:lem:cseal}
Consider the graph $\mathcal{M}(\mathbf{P},\mathbf{Q})$ and denote $\mathbf{S}_C=\Pa(C)\cap\De(X)$. If we perform $[U,C]$ for $U\in \mathbf{S}_C$ in reverse topological order, then every transformation is legitimate. The resulting graph $\mathcal{M}_C(\mathbf{P},\mathbf{Q})$ has $X\leftrightarrow C$ and leaves every edge containing $B$ and the edges $T_i\to C,F_i\to C$ for $i\in \mathbf{Q}$ unchanged.
\end{lemma}
\begin{proof}
Consider the descendants of $X$ other than the sinks. They are $X$, its unselected gates and all their leaves, and $T_i,F_i$ for $i\notin \mathbf{Q}$. A selected gate is a spouse of $X$. The earlier changes remove every directed path from an unselected gate or its leaves to a selected terminal. There are no directed edges between gates or between terminals. No directed path from $X$ reaches $A$, an $A$-side gate or leaf, $V_i$, or $U_i$. Therefore every vertex in $\mathbf{S}_C$ has a circle in the input on its edge to $C$. The parents of $C$ on the edges required to stay unchanged are outside $\mathbf{S}_C$.

We check the conditions of Lemma~\ref{hard:lem:simultaneous-seal}. The first follows by transitivity of the descendant relation. For the second, we check that all parents and spouses of each vertex in $\mathbf S_C$ are parents of $C$ in $\mathcal M(\mathbf P,\mathbf Q)$. For $X$, these are selected gates and terminals. For a gate, they are $X$, other gates, and selected terminals. For a leaf ($R_g^X$ or $S_g^X$), they are its gate $K_g^X$, possibly the other leaf in its pair (as a parent), and possibly its adjacent terminal (as a spouse, if that terminal belongs to $\mathbf Q$). For a terminal, they are gates, its adjacent leaves, $X$, and other terminals. Finally, $F_i$ has parent $T_i$ and spouse $U_i$. All these vertices have unchanged directed edges into $C$. No vertex in $\mathbf{S}_C$ has spouse $B$, since all edges containing $B$ still point into $B$.

For the third condition, a discriminating path ending at $C$ can start only at $A,B$, or an $A$-side gate or leaf. It cannot start at $B$, because all marks at the neighbors of $B$ on their edges to $B$ are tails. For any other possible starting vertex, the first parent of $C$ on the path must be a vertex $V_i$. Among the parents of $C$, any bi-directed path starting at $V_i$ stays within the clique $\{V_1,\ldots,V_r\}$. The vertex $A$ and the $A$-side gates and leaves are not adjacent to $C$, and there is a tail at $V_i$ on $V_i\to U_i$. However, no vertex $V_i$ is adjacent to any vertex in $\mathbf S_C$ (each vertex in $\mathbf S_C$ is $X$, an $X$-side gate or leaf, a terminal $T_j$, or an arm child $F_j$). Hence no such path can reach a vertex in $\mathbf S_C$. By Lemma~\ref{hard:lem:parent-test}, there is no discriminating path for any vertex in $\mathbf S_C$ ending at $C$ in $\mathcal{M}(\mathbf{P},\mathbf{Q})$.

By Lemma~\ref{hard:lem:simultaneous-seal}, each change is legitimate in this order. Since $X\in \mathbf{S}_C$, the resulting graph contains $X\leftrightarrow C$.
\end{proof}

\begin{lemma}\label{hard:lem:bseal}
Suppose $\mathbf{P}\cup \mathbf{Q}=[r]$. In the graph $\mathcal{M}_C=\mathcal{M}_C(\mathbf{P},\mathbf{Q})$, denote $\mathbf{S}_B=\Pa_{\mathcal{M}_C}(B)\cap\De_{\mathcal{M}_C}(A)$. If we perform $[U,B]$ for $U\in \mathbf{S}_B$ in the reverse topological order of Lemma~\ref{hard:lem:simultaneous-seal}, then every transformation is legitimate. The resulting MAG belongs to $\M(\mathbb M_{\mathbf E};\mathcal{M}_0)$ and contains both $X\leftrightarrow C$ and $A\leftrightarrow B$.
\end{lemma}
\begin{proof}
The descendants of $A$ other than the sinks are $A$, its unselected gates and their leaves, and $V_i,U_i$ for $i\notin \mathbf{P}$. The changes to edges containing $C$ leave these descendants unchanged, because $C$ has no outgoing directed edge and all transformed vertices lie on the $X$ side. Each vertex in $\mathbf{S}_B$ has a circle on its edge to $B$ in the input. By transitivity of the descendant relation, the first condition of Lemma~\ref{hard:lem:simultaneous-seal} holds.

Every edge containing $B$ still points into $B$. Since $C$ is the only vertex not adjacent to $B$, for the second condition we need only check that $C$ is neither a parent nor a spouse of a vertex in $\mathbf{S}_B$. The vertex $A$ and the $A$-side gates and leaves are not adjacent to $C$. The edges $V_i\to C,U_i\to C$ still point into $C$. Thus $C$ is neither a parent nor a spouse of any vertex in $\mathbf{S}_B$. This verifies condition (ii) of Lemma~\ref{hard:lem:simultaneous-seal}.

Next consider a possible discriminating path from $C$ to $B$. Its first internal vertex must have received an arrowhead on its edge to $C$. The possible vertices are $X$, an $X$-side gate or leaf, and $T_i$ or $F_i$ with $i\notin \mathbf{Q}$. The bi-directed paths among parents of $B$ starting at these vertices stay in the set
\begin{equation}
 \mathbf{X}\ \cup\ \{F_i,U_i:i\notin \mathbf{Q}\}.
 \label{hard:eq:bk-bseal-entry-region}
\end{equation}
To see this, consider all edges in $\mathcal M_C$ joining a vertex in \eqref{hard:eq:bk-bseal-entry-region} to a vertex outside \eqref{hard:eq:bk-bseal-entry-region}. By \eqref{hard:eq:arms}-\eqref{hard:eq:gate-adjacency}, the only such edges are $T_i\to F_i$ (for $i\in\mathbf Q$), $V_i\to U_i$ (for $i\notin\mathbf Q$), and edges containing $B$ or $C$. None of these is a bi-directed edge between two parents of $B$, since $T_i\to F_i$ and $V_i\to U_i$ are directed and neither $B$ nor $C$ belongs to $\Pa(B)$. Hence no bi-directed path among $\Pa(B)$ can leave \eqref{hard:eq:bk-bseal-entry-region}.

Since $\mathbf{P}\cup \mathbf{Q}=[r]$, we have $[r]\setminus \mathbf{Q}\subseteq \mathbf{P}$. We now check that no vertex in \eqref{hard:eq:bk-bseal-entry-region} can be the last internal vertex before a vertex in $\mathbf{S}_B$. Each of $A$ and the $A$-side gates and leaves is nonadjacent to $X$ and the $X$-side gates and leaves. A vertex $V_i$ or $U_i$ in $\mathbf{S}_B$ has $i\notin \mathbf{P}$, whereas each pair $\{F_i,U_i\}$ in \eqref{hard:eq:bk-bseal-entry-region} has $i\in \mathbf{P}$. Neither $A$ nor any $A$-side gate or leaf is adjacent to these pairs $\{F_i,U_i\}$. Thus no such path reaches a vertex in $\mathbf{S}_B$. By Lemma~\ref{hard:lem:parent-test}, there is no discriminating path for any vertex in $\mathbf{S}_B$ ending at $B$ in $\mathcal{M}_C$.

By Lemma~\ref{hard:lem:simultaneous-seal}, each change at $B$ is legitimate in the specified order. Since $A\in \mathbf{S}_B$ and the edges containing $C$ are unchanged, the resulting MAG contains both specified arrowheads.
\end{proof}

\begin{figure}[!hb]
\centering
\begin{tabular}{@{}c@{\hspace{1.0cm}}c@{}}
\begin{tikzpicture}[x=0.8cm,y=0.8cm]
\node[magvertex,font=\small,text opacity=0] (ex0) at (0,3.6) {$X$};
\node[magvertex,font=\small,text opacity=0] (ex1) at (-2.35,1.8) {$T_{1}$};
\node[magvertex,font=\small,text opacity=0] (ex2) at (0,0.20) {$F_{1}$};
\node[magvertex,font=\small,text opacity=0] (ex3) at (2.35,1.8) {$C$};
\draw[ht,preaction={draw=black!18,line width=3pt,arrows=-}] (ex3) to (ex2);
\draw[ht,preaction={draw=black!18,line width=3pt,arrows=-}] (ex3) to (ex1);
\draw[ht,preaction={draw=black!18,line width=3pt,arrows=-}] (ex3) to (ex0);
\draw[ht] (ex2) to (ex1);
\draw[ht] (ex1) to (ex0);
\node[magvertex,font=\small,fill=white] at (0,3.6) {$X$};
\node[magvertex,font=\small,fill=white] at (-2.35,1.8) {$T_{1}$};
\node[magvertex,font=\small,fill=white] at (0,0.20) {$F_{1}$};
\node[magvertex,font=\small,fill=white] at (2.35,1.8) {$C$}; \path (0,0) node[magvertex] {\phantom{$C$}};
\end{tikzpicture} &
\begin{tikzpicture}[x=0.8cm,y=0.8cm]
\node[magvertex,font=\small,text opacity=0] (ex0) at (0,3.6) {$X$};
\node[magvertex,font=\small,text opacity=0] (ex1) at (-2.35,1.8) {$T_{1}$};
\node[magvertex,font=\small,text opacity=0] (ex2) at (0,0.20) {$F_{1}$};
\node[magvertex,font=\small,text opacity=0] (ex3) at (2.35,1.8) {$C$};
\draw[hh,preaction={draw=black!18,line width=3pt,arrows=-}] (ex3) to (ex2);
\draw[hh,preaction={draw=black!18,line width=3pt,arrows=-}] (ex3) to (ex1);
\draw[hh,preaction={draw=black!18,line width=3pt,arrows=-}] (ex3) to (ex0);
\draw[ht] (ex2) to (ex1);
\draw[ht] (ex1) to (ex0);
\node[magvertex,font=\small,fill=white] at (0,3.6) {$X$};
\node[magvertex,font=\small,fill=white] at (-2.35,1.8) {$T_{1}$};
\node[magvertex,font=\small,fill=white] at (0,0.20) {$F_{1}$};
\node[magvertex,font=\small,fill=white] at (2.35,1.8) {$C$}; \path (0,0) node[magvertex] {\phantom{$C$}};
\end{tikzpicture}\\[-1pt]Before & After
\end{tabular}
\par\medskip
\begin{tabular}{@{}c@{\hspace{1.0cm}}c@{}}
\begin{tikzpicture}[x=0.8cm,y=0.8cm]
\node[magvertex,font=\small,text opacity=0] (ex0) at (0,3.6) {$A$};
\node[magvertex,font=\small,text opacity=0] (ex1) at (-2.35,1.8) {$V_{3}$};
\node[magvertex,font=\small,text opacity=0] (ex2) at (0,0.20) {$U_{3}$};
\node[magvertex,font=\small,text opacity=0] (ex3) at (2.35,1.8) {$B$};
\draw[th,preaction={draw=black!18,line width=3pt,arrows=-}] (ex0) to (ex3);
\draw[th] (ex0) to (ex1);
\draw[ht,preaction={draw=black!18,line width=3pt,arrows=-}] (ex3) to (ex2);
\draw[ht,preaction={draw=black!18,line width=3pt,arrows=-}] (ex3) to (ex1);
\draw[ht] (ex2) to (ex1);
\node[magvertex,font=\small,fill=white] at (0,3.6) {$A$};
\node[magvertex,font=\small,fill=white] at (-2.35,1.8) {$V_{3}$};
\node[magvertex,font=\small,fill=white] at (0,0.20) {$U_{3}$};
\node[magvertex,font=\small,fill=white] at (2.35,1.8) {$B$}; \path (0,0) node[magvertex] {\phantom{$B$}};
\end{tikzpicture} &
\begin{tikzpicture}[x=0.8cm,y=0.8cm]
\node[magvertex,font=\small,text opacity=0] (ex0) at (0,3.6) {$A$};
\node[magvertex,font=\small,text opacity=0] (ex1) at (-2.35,1.8) {$V_{3}$};
\node[magvertex,font=\small,text opacity=0] (ex2) at (0,0.20) {$U_{3}$};
\node[magvertex,font=\small,text opacity=0] (ex3) at (2.35,1.8) {$B$};
\draw[hh,preaction={draw=black!18,line width=3pt,arrows=-}] (ex0) to (ex3);
\draw[th] (ex0) to (ex1);
\draw[hh,preaction={draw=black!18,line width=3pt,arrows=-}] (ex3) to (ex2);
\draw[hh,preaction={draw=black!18,line width=3pt,arrows=-}] (ex3) to (ex1);
\draw[ht] (ex2) to (ex1);
\node[magvertex,font=\small,fill=white] at (0,3.6) {$A$};
\node[magvertex,font=\small,fill=white] at (-2.35,1.8) {$V_{3}$};
\node[magvertex,font=\small,fill=white] at (0,0.20) {$U_{3}$};
\node[magvertex,font=\small,fill=white] at (2.35,1.8) {$B$}; \path (0,0) node[magvertex] {\phantom{$B$}};
\end{tikzpicture}\\[-1pt]Before & After
\end{tabular}
\caption{Changes on edges into $C$ (top) and $B$ (bottom). Each figure shows the five edges of the subgraph induced by the four displayed vertices. Shading indicates an arrowhead added at the source. The edges $T_1\to F_1$ and $V_3\to U_3$ keep their directions.}
\label{fig:hard-running-sinks}
\end{figure}
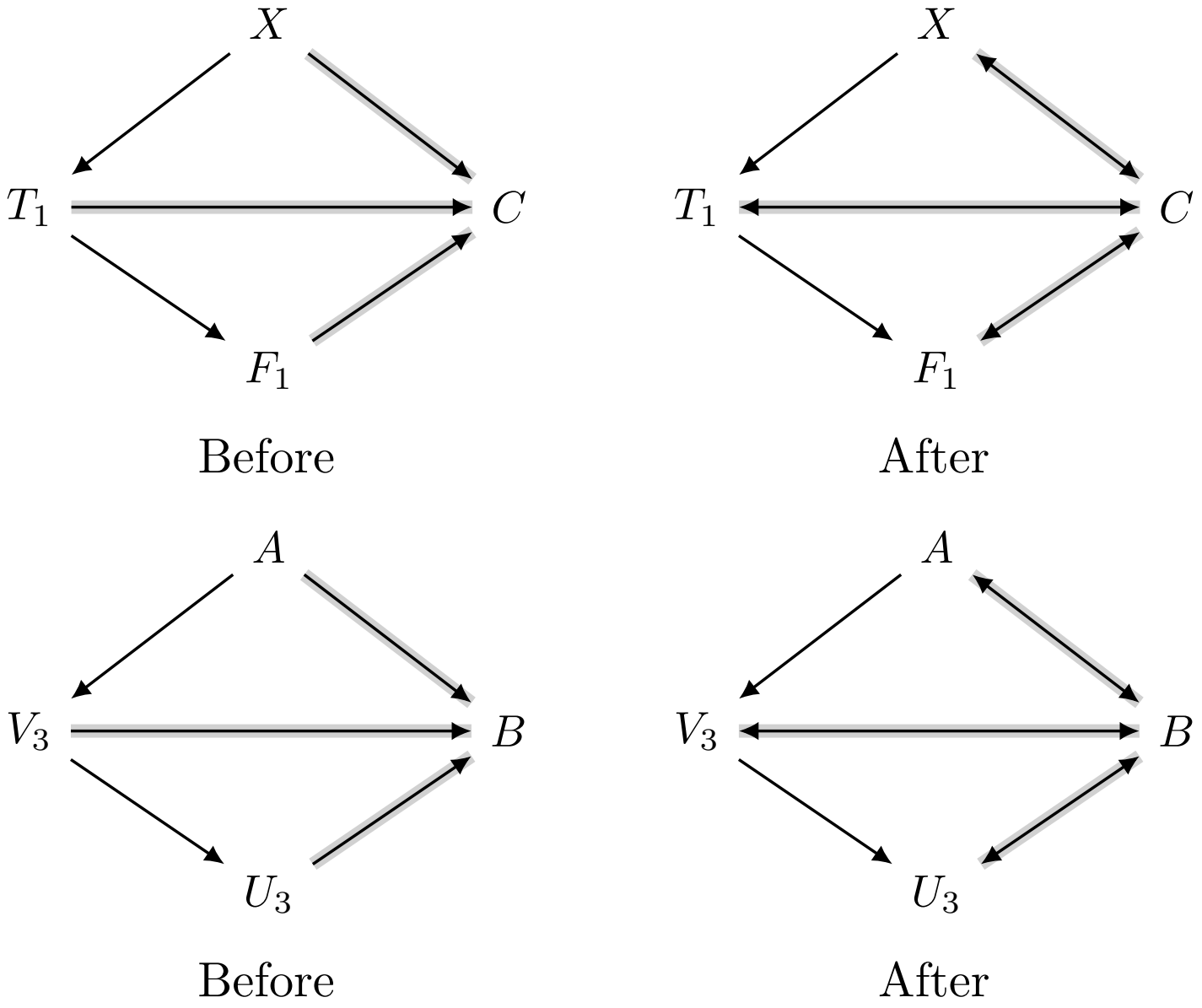

\paragraph{Introducing the two requested arrowheads in the example with two hyperedges.}
After preparing both sides, the vertices whose edges into $C$ are changed are
\[
 \mathbf S_C=\{X,T_1,T_2,F_1,F_2\}
 \ \cup\ \{K_h^X,R_h^X,S_h^X:h=1,2,3\}.
\]
There are 14 such vertices. Neither $T_3,F_3$ nor $T_4,F_4$ occurs, since these vertices are no longer descendants of $X$. For example, $T_1\to F_1\to C$ requires us to make the changes in the order $[F_1,C]$, $[T_1,C]$, then $[X,C]$. If we change $[X,C]$ first, the directed path $X\to T_1\to F_1\to C$ remains, so the change is illegitimate. Figure~\ref{fig:hard-running-sinks} shows these three changed edges together with the unchanged $T_1\to F_1$.

After the changes into $C$, the 14 vertices whose edges into $B$ are changed are
\[
 \mathbf S_B=\{A,V_3,V_4,U_3,U_4\}
 \ \cup\ \{K_h^A,R_h^A,S_h^A:h=2,3,4\}.
\]
Here we make the change $[U_3,B]$ before $[V_3,B]$ and make $[A,B]$ after all changes at the proper descendants of $A$. The edge $F_3\to C$ remains directed because $3\in\mathbf Q$ keeps $F_3$ outside $\mathbf S_C$. The resulting MAG has both $X\leftrightarrow C$ and $A\leftrightarrow B$.

\begin{figure}[!hb]
\centering
\begin{tabular}{@{}c@{\hspace{1.0cm}}c@{}}
\begin{tikzpicture}[x=0.88cm,y=0.88cm]
\node[magvertex,font=\small,text opacity=0] (ex0) at (-2,0) {$B$};
\node[magvertex,font=\small,text opacity=0] (ex1) at (-0.8,1.6) {$U_{1}$};
\node[magvertex,font=\small,text opacity=0] (ex2) at (0.8,1.6) {$F_{1}$};
\node[magvertex,font=\small,text opacity=0] (ex3) at (2,0) {$C$};
\draw[ht] (ex0) to (ex2);
\draw[ht] (ex0) to (ex1);
\draw[hh] (ex3) to (ex2);
\draw[ht] (ex3) to (ex1);
\draw[hh] (ex2) to (ex1);
\node[magvertex,font=\small,fill=white] at (-2,0) {$B$};
\node[magvertex,font=\small,fill=white] at (-0.8,1.6) {$U_{1}$};
\node[magvertex,font=\small,fill=white] at (0.8,1.6) {$F_{1}$};
\node[magvertex,font=\small,fill=white] at (2,0) {$C$};
\end{tikzpicture} &
\begin{tikzpicture}[x=0.88cm,y=0.88cm]
\node[magvertex,font=\small,text opacity=0] (ex0) at (-2,0) {$B$};
\node[magvertex,font=\small,text opacity=0] (ex1) at (-0.8,1.6) {$U_{3}$};
\node[magvertex,font=\small,text opacity=0] (ex2) at (0.8,1.6) {$F_{3}$};
\node[magvertex,font=\small,text opacity=0] (ex3) at (2,0) {$C$};
\draw[ht] (ex0) to (ex2);
\draw[hh] (ex0) to (ex1);
\draw[ht] (ex3) to (ex2);
\draw[ht] (ex3) to (ex1);
\draw[hh] (ex2) to (ex1);
\node[magvertex,font=\small,fill=white] at (-2,0) {$B$};
\node[magvertex,font=\small,fill=white] at (-0.8,1.6) {$U_{3}$};
\node[magvertex,font=\small,fill=white] at (0.8,1.6) {$F_{3}$};
\node[magvertex,font=\small,fill=white] at (2,0) {$C$};
\end{tikzpicture}\\[-1pt]$1\in\mathbf P$ & $3\in\mathbf Q$
\end{tabular}
\caption{Two final four-vertex induced subgraphs. Each figure has all five induced edges. The vertices $B$ and $C$ are nonadjacent. The retained directed edge is $U_1\to B$ on the left and $F_3\to C$ on the right.}
\label{fig:hard-running-covered}
\end{figure}
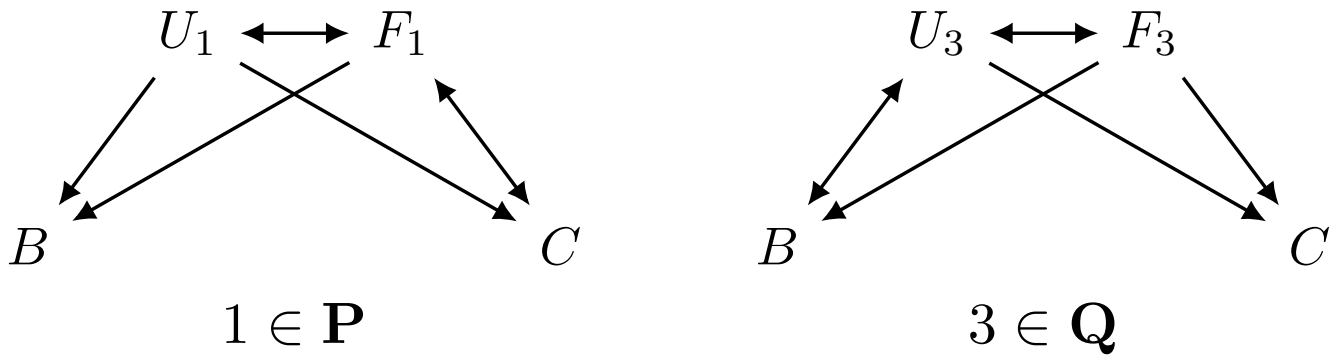

Figure~\ref{fig:hard-running-covered} shows why the construction requires $\mathbf P\cup\mathbf Q=[r]$. The two figures show the subgraphs of the final MAG induced by $\{B,U_1,F_1,C\}$ and $\{B,U_3,F_3,C\}$. We retain $U_1\to B$ because $1\in\mathbf P$, and $F_3\to C$ because $3\in\mathbf Q$. Thus each displayed path from $B$ through $U_i,F_i$ to $C$ contains a noncollider. Suppose an index $i$ belongs to neither $\mathbf P$ nor $\mathbf Q$. Then $F_i\in\mathbf S_C$ and $U_i\in\mathbf S_B$, so turning both $F_iC$ and $U_iB$ into bi-directed edges would produce the collider path $B\leftrightarrow U_i\leftrightarrow F_i\leftrightarrow C$. Conditioning on every vertex except $B$ and $C$ activates this path. In $\mathcal M_0$, however, $B$ and $C$ are nonadjacent and every edge containing $C$ points into $C$. The vertex immediately before $C$ on each path from $B$ to $C$ is therefore a conditioned noncollider. Thus the active path would violate an $m$-separation of $\mathcal M_0$.

\subsubsection{Compatibility with local transformations}\label{app:auxiliary-compatibility}
\begin{lemma}\label{hard:lem:promises}
For every simple hypergraph $\mathbf{E}$, the PMG $\mathbb M_{\mathbf E}$ is compatible with local transformations. A MAG satisfying $\mathbf{BK}_X=\{X\leftarrowast C\}$ and containing $A\to B$ can be constructed in polynomial time. Moreover, $\mathbb M_{\mathbf E}$ refines the PAG of $\mathcal{M}_0$.
\end{lemma}
\begin{proof}
By Lemma~\ref{hard:lem:canonical}, the chordal, balance, and constructive conditions hold. For the completeness condition, we show that each input circle can be realized as a tail and as an arrowhead in consistent MAGs. The canonical MAG $\mathcal{M}_0$ has a tail at every source circle. Reversing a leaf edge is legitimate, so each endpoint of a leaf edge can take either mark. For the circle at $Y$ on $YK_g^Y$, consider the change $[Y,K_g^Y]$ in $\mathcal{M}_0$. The gate's only parent is $Y$, and $Y$ has no parents or spouses. Thus no other directed path or discriminating path exists, and the parent and spouse conditions hold.

Every singleton $\{i\}$ is independent. We apply Lemma~\ref{hard:lem:prepare} to prepare $\{i\}$ on either side. In this preparation, there is an arrowhead at $Y$, at every gate, and at every adjacent leaf on their respective edges to the terminal. This realizes an arrowhead at each remaining source circle outside the sinks.

We apply Lemma~\ref{hard:lem:cseal} with $\mathbf{P}=\mathbf{Q}=\varnothing$ to $\mathcal{M}_0$. The changes replace all circles at the sources of edges into $C$ with arrowheads. The resulting MAG satisfies BK and leaves each edge containing $B$ unchanged, including $A\to B$.

To realize arrowheads at the source circles on edges containing $B$, we begin again with $\mathcal{M}_0$, leaving the edges containing $C$ as in the canonical MAG. We apply Lemma~\ref{hard:lem:simultaneous-seal} with $\mathbf{S}=\Pa_{\mathcal{M}_0}(B)$. Each source mark is an input circle, and the whole parent set satisfies condition (i). Every parent or spouse of a vertex in $\mathbf{S}$ is a parent of $B$, since all vertices other than $C$ are adjacent to $B$ and $C$ is a sink without spouses in $\mathcal{M}_0$. A discriminating path can start only at $C$, but all marks at the neighbors of $C$ on their edges to $C$ are tails. Thus the changes $[U,B]$, $U\in \mathbf{S}$, are legitimate. They orient the remaining source circles as arrowheads, including $A\leftrightarrow B$ in the case without BK.

All the MAGs just constructed are obtained from canonical MAGs by legitimate mark changes at input circles, so they are consistent with the input and together realize both an arrowhead and a tail at each circle. This establishes the completeness condition and shows that every circle in $\mathbb M_{\mathbf E}$ is also a circle in the PAG of the underlying MEC. Since all fixed input marks agree with $\mathcal{M}_0$, $\mathbb M_{\mathbf E}$ refines this PAG.

There is at least one fixed arrowhead on every input edge except the leaf edges, and on each leaf edge both endpoints receive fixed incoming arrowheads from their gate, which excludes an undirected edge by the ancestral property. Hence every consistent MAG has only directed and bi-directed edges. For every hypergraph, all of these constructions (preparing singletons via Lemma~\ref{hard:lem:prepare}, the changes $[Y,K_g^Y]$, leaf-edge reversals, and the two sequences of changes into the sinks) take polynomially many steps and do not require a two-coloring of $\mathbf E$, so they apply even when $\mathbf E$ is not two-colorable.
\end{proof}

\begin{lemma}
\label{hard:lem:proper-refinement}
For every hypergraph in Lemma~\ref{hard:thm:main}, $\mathbb M_{\mathbf E}$ is a strict refinement of the PAG of $\mathcal{M}_0$.
\end{lemma}
\begin{proof}
Consider $i\in[r]$. The input fixes a tail at $U_i$ on $U_i\to C$. We check that $[U_i,C]$ is legitimate in $\mathcal{M}_0$. There is no other directed path from $U_i$ to $C$, since the only other child of $U_i$ is the sink $B$. The parent and spouse conditions follow from $\Pa(U_i)=\{V_i\}\subseteq\Pa(C)$ and $\SP(U_i)=\{F_i\}\subseteq\Pa(C)$. For the third condition in Lemma~\ref{hard:lem:parent-test}, the only possible collider that is a parent of the target and is reached from $U_i$ is $F_i$. Its bi-directed component in $\Pa(C)\setminus\{U_i\}$ is $\{F_i\}$ because its only spouse is the excluded vertex $U_i$. The only other edge with an arrowhead at $F_i$ comes from $T_i$, which is adjacent to $C$. By Lemma~\ref{hard:lem:parent-test}, there is no discriminating path.

This change orients the specified endpoint as an arrowhead in a MAG Markov equivalent to $\mathcal{M}_0$. The graph $\mathcal{M}_0$ has a tail at that endpoint. Hence the corresponding mark in the PAG is a circle, and the tail in $\mathbb M_{\mathbf E}$ makes the refinement strict.
\end{proof}

\subsubsection{The relation to hypergraph two-colorability}\label{app:coloring-equivalence}
\begin{lemma}
\label{hard:lem:local}
For every $\mathcal{M}\in\M(\mathbb M_{\mathbf E};\mathcal{M}_0)$ and $Y=A,X$, the set
\[
 \mathbf{P}_Y(\mathcal{M})=\{i:Z_i^Y\in \mathcal{A}_{Y}(\mathcal{M})\}
\]
is independent in the hypergraph.
\end{lemma}
\begin{proof}
Consider a gate $g$ with $d(g)=(u,v)$. Suppose both terminal arrowheads occur while $YK_g^Y$ has a tail at $Y$. Then $Y\to K_g^Y\to R_g^Y,S_g^Y$. There are arrowheads at $Y$ on $YZ_u^Y,YZ_v^Y$, so the ancestral property requires $R_g^Y\leftrightarrow Z_u^Y$ and $S_g^Y\leftrightarrow Z_v^Y$. Since $S_g^Y\not\sim Z_u^Y$ and $R_g^Y\not\sim Z_v^Y$, the triples $\langle Z_u^Y,R_g^Y,S_g^Y\rangle$ and $\langle R_g^Y,S_g^Y,Z_v^Y\rangle$ are unshielded noncolliders in $\mathcal{M}_0$. They must remain noncolliders. The arrowheads at $R_g^Y,S_g^Y$ on the terminal edges then imply tails at both endpoints of $R_g^YS_g^Y$. There is an incoming arrowhead at each endpoint of this undirected edge from $K_g^Y\to R_g^Y$ and $K_g^Y\to S_g^Y$. This violates the ancestral property. Thus if both $Y\leftrightarrow Z_u^Y$ and $Y\leftrightarrow Z_v^Y$ hold, then $Y\leftrightarrow K_g^Y$ also holds.

Suppose all three arrowheads for a hyperedge $\mathbf{e}=\{i,j,k\}$ occur. By the implication, both gates of $\mathbf{e}$ have arrowheads at $Y$. They are nonadjacent by \eqref{hard:eq:gate-adjacency}, so they form an unshielded collider at $Y$. In $\mathcal{M}_0$, all edges containing $Y$ point away from $Y$. This contradicts Markov equivalence. Hence $\mathbf{P}_Y(\mathcal{M})$ contains no hyperedge.
\end{proof}

\begin{lemma}\label{hard:lem:cover}
Suppose $\mathcal{M}\in\M(\mathbb M_{\mathbf E};\mathcal{M}_0)$ contains $X\leftrightarrow C$ and $A\leftrightarrow B$. Let $P_i$ denote the event $A\leftrightarrow V_i$ and $Q_i$ denote the event $X\leftrightarrow T_i$. Then $P_i\lor Q_i$ holds for every $i$.
\end{lemma}
\begin{proof}
Every edge containing $C$ in $\mathcal{M}_0$ points into $C$. Thus on any path ending at $C$ with at least one internal vertex, the vertex just before $C$ is a noncollider. Conditioning on all other vertices blocks every such path. Hence
\begin{equation}
 B\perp_m C\mid \mathbf{V}(\mathbb M_{\mathbf E})\setminus\{B,C\}\qquad\text{in }\mathcal{M}_0.
 \label{hard:eq:sep}
\end{equation}
Suppose $P_i$ fails. Then $A\to V_i\to U_i$ and $A\leftrightarrow B$ imply $U_i\leftrightarrow B$ by the ancestral property. If $F_i\leftrightarrow C$ also occurs, the path $B\leftrightarrow U_i\leftrightarrow F_i\leftrightarrow C$ is active given the conditioning set in \eqref{hard:eq:sep}. This contradicts Markov equivalence with $\mathcal{M}_0$. Thus $F_i\to C$. Suppose $Q_i$ also fails. Using $T_i\to F_i$, we obtain $X\to T_i\to F_i\to C$. This contradicts $X\leftrightarrow C$ by the ancestral property. Hence $P_i\lor Q_i$ holds.
\end{proof}

\begin{proof}[Proof of Lemma~\ref{hard:thm:main}]
The constructed graph has polynomial size. By Lemma~\ref{hard:lem:promises}, the input PMG $\mathbb M_{\mathbf E}$ is compatible with local transformations, and we can construct a BK-consistent MAG with the target tail for every hypergraph. It remains to prove \eqref{hard:eq:reduction} and count the transformations.

Suppose there is a consistent MAG $\mathcal{M}$ with both specified arrowheads. Set $\mathbf{P}=\mathbf{P}_A(\mathcal{M})$ and $\mathbf{Q}=\mathbf{P}_X(\mathcal{M})$. By Lemma~\ref{hard:lem:local}, both sets are independent. By Lemma~\ref{hard:lem:cover}, $\mathbf{P}\cup \mathbf{Q}=[r]$. We color $\mathbf{P}$ red and its complement blue. The red class is independent. The blue class lies in $\mathbf{Q}$, so it is also independent. The two independent color classes form a valid two-coloring whether $\mathbf{P}$ and $\mathbf{Q}$ overlap or not.

Conversely, suppose there is a valid two-coloring with color classes $\mathbf{P},\mathbf{Q}$. They are independent and cover $[r]$. We prepare both sides as in Lemma~\ref{hard:lem:prepare} (choosing the leaf-edge directions according to $\mathbf P$ and $\mathbf Q$). We apply Lemma~\ref{hard:lem:cseal} for the BK arrowhead and then Lemma~\ref{hard:lem:bseal} for the target arrowhead. Each step keeps the graph a DMAG in the same MEC and preserves the fixed input marks. The resulting MAG therefore has both specified arrowheads.

On each side, each of the $2q$ gates requires at most one change on the edge from $Y$ to the gate or on a leaf-terminal edge. The changes from gates to terminals contribute at most $2qr$, and the changes from $Y$ to terminals contribute at most $r$. Each of the two sinks requires at most $1+6q+2r$ changes. Summing these bounds for both sides and both sinks gives at most $4qr+16q+6r+2$ changes. A topological order and the three conditions for each change can be checked in polynomial time. Note that the coloring is used only to construct the MAG with both arrowheads; all other graphs in the lemma are constructed directly from $\mathbf E$.
\end{proof}

\subsection{The reduction using one BK arrowhead}
\label{app:exact-pag-hardness}

The reduction can be strengthened so that its input is a PAG. The fixed tails at $U_i$ on $U_iC$ in the construction above are not required for the equivalence with two-colorability. We replace these tails with circles and show that, after a restriction on the input hypergraph, every other non-circle mark is invariant in the MEC.

\begin{lemma}\label{pag:lem:source-restriction}
Two-colorability remains NP-complete for explicitly represented simple 3-uniform hypergraphs with no isolated vertices and at least two hyperedges.
\end{lemma}
\begin{proof}
Given a simple 3-uniform hypergraph, we remove its isolated vertices and add two disjoint hyperedges on six fresh vertices. The removal preserves two-colorability, and each new hyperedge admits a coloring using both colors independently of the original vertices. Thus the new hypergraph is two-colorable exactly when the original is. The construction takes polynomial time, preserves simplicity, and satisfies these restrictions. A proposed coloring can be checked in polynomial time, so the problem is in NP.
\end{proof}

Henceforth, we write $\mathbf I=\{1,\ldots,r\}$ and let $\mathbf E\subseteq\binom{\mathbf I}3$ have no isolated vertices and $q=|\mathbf E|\ge2$. We construct $\mathbb M_{\mathbf E}$ and $\mathcal M_0$ as in App.~\ref{sec:hardness-construction}, and define $\mathcal P_{\mathbf E}$ by replacing
\[
 U_i\to C\quad\text{with}\quad U_i\rightarrowcircle C
 \qquad (i\in\mathbf I)
\]
in $\mathbb M_{\mathbf E}$ and leaving every other endpoint unchanged. In particular, the set of vertices and the skeleton are unchanged.

\begin{lemma}\label{pag:lem:valid-pag}
The graph $\mathcal P_{\mathbf E}$ is the PAG of $\mathcal M_0$.
\end{lemma}
\begin{proof}
By Lemma~\ref{hard:lem:canonical}, $\mathcal M_0$ is a MAG. We first prove invariance of the non-circle marks in $\mathcal P_{\mathbf E}$. We then construct MAGs realizing the two marks at each circle.

Write $Z_i^A=V_i$ and $Z_i^X=T_i$. Since there are no isolated vertices in the hypergraph, for each $i$ and each side $Y\in\{A,X\}$ some leaf is adjacent to $Z_i^Y$. This leaf is nonadjacent to $Y$ and to all other terminals. For a gate $g=(\mathbf e,t)$, let $\bar g=(\mathbf e,1-t)$ denote the other gate of the same hyperedge. Then $K_g^Y,K_{\bar g}^Y$ are nonadjacent and both are parents of every terminal in $\mathcal M_0$.

Consider the unshielded colliders of $\mathcal M_0$ in Table~\ref{tab:pag-fixed-heads}. Every MAG Markov equivalent to $\mathcal M_0$ has these same unshielded colliders. Thus the arrowheads listed in the table are invariant.

\begin{table}[!hb]
\centering\small
\begin{tabularx}{\linewidth}{@{}p{0.32\linewidth}X@{}}
\toprule
Arrowheads established & Unshielded colliders in $\mathcal M_0$\\
\midrule
At $Z_i^Y$ on $YZ_i^Y$ and on each leaf-terminal edge containing $Z_i^Y$
&
$\langle Y,Z_i^Y,L\rangle$, where $L$ is the leaf on the leaf-terminal edge under consideration.
\\[3pt]
At $Z_i^Y$ on $Z_j^YZ_i^Y$, $j\ne i$
&
$\langle Z_j^Y,Z_i^Y,L\rangle$, where $L$ is any leaf adjacent to $Z_i^Y$. \\[3pt]
At $Z_l^Y$ on $K_g^YZ_l^Y$
& $\langle K_g^Y,Z_l^Y,K_{\bar g}^Y\rangle$. \\[3pt]
At $K_g^Y$ on its edges to gates of another hyperedge $\mathbf f$ & $\langle K_{(\mathbf f,0)}^Y,K_g^Y, K_{(\mathbf f,1)}^Y\rangle$, where $g=(\mathbf e,t)$ and $\mathbf f\ne\mathbf e$. \\[3pt]
At $U_i$ on $V_iU_i$ and $F_iU_i$, and at $F_i$ on $T_iF_i$ and $U_iF_i$ & $\langle V_i,U_i,F_i\rangle$ and $\langle T_i,F_i,U_i\rangle$. \\[3pt]
At $B$ on every edge $UB$ containing $B$ &
$\langle W,B,U\rangle$. Take $W=A$ for $U\in\{X,T_i,F_i,K_g^X,R_g^X,S_g^X\}$, and $W=X$ for $U\in\{A,V_i,U_i,K_g^A,R_g^A,S_g^A\}$. The displayed choices range over all valid indices. \\[3pt]
At $C$ on every edge containing $C$ & Use $\langle X,C,V_i\rangle$ and $\langle X,C,U_i\rangle$. For every remaining neighbor $U$ of $C$, use $\langle V_1,C,U\rangle$. \\
\bottomrule
\end{tabularx}
\caption{Unshielded colliders establishing the fixed arrowheads of $\mathcal P_{\mathbf E}$, apart from those on the edges $YK_g^Y$ and on the edges joining gates to leaves, which the proof considers separately. Each displayed triple has nonadjacent end vertices by the complete edge list in App.~\ref{sec:hardness-construction}.}
\label{tab:pag-fixed-heads}
\end{table}

Next consider the arrowhead at $K_g^Y$ on $YK_g^Y$. We fix a gate $g=(\mathbf e,t)$ and choose a different hyperedge $\mathbf f$, using $q\ge2$. By the fourth row of Table~\ref{tab:pag-fixed-heads}, the edges from $K_g^Y$ to $K_{(\mathbf f,0)}^Y,K_{(\mathbf f,1)}^Y$ are bi-directed in every MAG in the MEC. Suppose that such a MAG contains a tail at $K_g^Y$ on $YK_g^Y$. The incoming arrowheads at $K_g^Y$ exclude an undirected edge there, so $K_g^Y\to Y$, which in turn excludes all undirected edges containing $Y$ by the ancestral property. For each $s\in\{0,1\}$, a tail at $Y$ on $YK_{(\mathbf f,s)}^Y$ would imply $Y\to K_{(\mathbf f,s)}^Y$ and make $K_g^Y$ an ancestor of its spouse. Hence there is an arrowhead at $Y$ on both edges $YK_{(\mathbf f,0)}^Y$ and $YK_{(\mathbf f,1)}^Y$. The gates of $\mathbf f$ are nonadjacent, so the two arrowheads form an unshielded collider at $Y$. In $\mathcal M_0$, all edges containing $Y$ point away from $Y$, which contradicts Markov equivalence. Thus the arrowhead at $K_g^Y$ on $YK_g^Y$ is invariant.

The triples $\langle Y,K_g^Y,R_g^Y\rangle$ and $\langle Y,K_g^Y,S_g^Y\rangle$ are unshielded noncolliders in $\mathcal M_0$. The invariant arrowhead at $K_g^Y$ on $YK_g^Y$ implies tails at $K_g^Y$ on both gate-leaf edges. Because $K_g^Y$ has an incoming arrowhead, both gate-leaf edges must be directed. Hence $K_g^Y\to R_g^Y$ and $K_g^Y\to S_g^Y$ are invariant (as also follows from $\mathcal R_1$).

We check the remaining fixed tails in the same way. The invariant arrowhead at $V_i$ on $AV_i$, together with $A\not\sim U_i$ and $A\not\sim C$, implies $V_i\to U_i$ and $V_i\to C$. The invariant arrowhead at $T_i$ on $XT_i$, together with $X\not\sim F_i$, implies $T_i\to F_i$. This verifies all fixed tails of $\mathcal P_{\mathbf E}$ and completes the check of the non-circle marks.

For each circle inherited from $\mathbb M_{\mathbf E}$, we can construct two MAGs in the MEC with opposite marks there by Lemma~\ref{hard:lem:promises}. They are also consistent with $\mathcal P_{\mathbf E}$. For a new circle at $U_i$ on $U_iC$, the tail occurs in $\mathcal M_0$. Applying $[U_i,C]$ yields a MAG with an arrowhead at that endpoint in the same MEC by Lemma~\ref{hard:lem:proper-refinement}. Thus the non-circle marks are exactly the invariant marks, and each circle is an arrowhead in some MAG in the MEC and a tail in another. Hence $\mathcal P_{\mathbf E}$ is the PAG of this MEC.
\end{proof}

We now show that replacing $U_i\to C$ by $U_i\rightarrowcircle C$ for each $i$ preserves the equivalence in \eqref{hard:eq:reduction}.

\begin{lemma}\label{pag:thm:reduction}
For every hypergraph satisfying Lemma~\ref{pag:lem:source-restriction}, one can construct in polynomial time a PAG $\mathcal P_{\mathbf E}$, four distinct vertices $X,C,A,B$, and one additional arrowhead $\mathbf{BK}_X=\{X\leftarrowast C\}$, such that
\[
 X\rightarrowcircle C,\ A\rightarrowcircle B\ \in\mathbf E(\mathcal P_{\mathbf E})
\]
and
\begin{equation}
 \exists\mathcal M\in
 \mathbf M(\mathcal P_{\mathbf E},\mathbf{BK}_X)
 \text{ with }A\leftrightarrow B
 \quad\Longleftrightarrow\quad
 \mathbf E\text{ is two-colorable}.
 \label{pag:eq:reduction}
\end{equation}
A MAG consistent with $\mathcal P_{\mathbf E}$ and $\mathbf{BK}_X$ that contains $A\to B$ can be constructed for every input hypergraph, without finding a coloring. The PAG has $4+4r+12q$ vertices and $r^2+12r+3+4qr+38q+4q^2$ edges. Its circle component is a matching, and every MAG in its MEC has no undirected edge.
\end{lemma}
\begin{proof}
We apply the endpoint changes above to obtain $\mathcal P_{\mathbf E}$. By Lemma~\ref{pag:lem:valid-pag}, the resulting graph is the PAG. The two specified circle-arrowhead edges are present, and the construction makes $X,C,A,B$ distinct.

We apply Lemma~\ref{hard:lem:cseal} to $\mathcal M_0$ with $\mathbf P=\mathbf Q=\varnothing$. The resulting MAG is Markov equivalent to $\mathcal M_0$, contains $X\leftrightarrow C$, and retains every edge containing $B$. In particular, $A\to B$ remains. Thus for every input hypergraph we obtain a MAG satisfying BK and having the target tail.

Suppose $\mathbf E$ is two-colorable. From this coloring, we can construct a MAG with $X\leftrightarrow C$ and $A\leftrightarrow B$ by Lemma~\ref{hard:thm:main}. This MAG belongs to the MEC of $\mathcal M_0$ and hence is represented by $\mathcal P_{\mathbf E}$. This proves the \emph{if} direction of \eqref{pag:eq:reduction}.

Conversely, consider any MAG $\mathcal M$ represented by $\mathcal P_{\mathbf E}$ with both arrowheads. Unlike in Lemma~\ref{hard:thm:main}, the PAG $\mathcal P_{\mathbf E}$ has a circle at $U_i$ on $U_i C$, so either $U_i\to C$ or $U_i\leftrightarrow C$ can occur in $\mathcal M$. For $Y\in\{A,X\}$, define
\[
 \mathbf P_Y=
 \{i\in\mathbf I:Y\leftrightarrow Z_i^Y
                    \text{ occurs in }\mathcal M\}.
\]
We first show that $\mathbf P_Y$ contains no hyperedge. Consider a gate $g$ with $d(g)=(u,v)$ and suppose $u,v\in\mathbf P_Y$ while $YK_g^Y$ has a tail at $Y$. Then the invariant marks imply $Y\to K_g^Y\to R_g^Y,S_g^Y$. Since $\mathcal M$ contains $Y\leftrightarrow Z_u^Y$ and $Y\leftrightarrow Z_v^Y$, it must also contain $R_g^Y\leftrightarrow Z_u^Y$ and $S_g^Y\leftrightarrow Z_v^Y$ by the ancestral property. The triples with internal vertices $R_g^Y$ and $S_g^Y$ on $\langle Z_u^Y,R_g^Y,S_g^Y,Z_v^Y\rangle$ are unshielded noncolliders in $\mathcal M_0$. To keep them noncolliders, both marks on $R_g^YS_g^Y$ must be tails in $\mathcal M$. There are incoming arrowheads from $K_g^Y$ at both endpoints of this undirected edge, a contradiction. Thus the two terminal arrowheads imply an arrowhead at $Y$ on $YK_g^Y$. If all three vertices of a hyperedge belong to $\mathbf P_Y$, there are arrowheads at $Y$ on the edges from its two gates to $Y$. Their nonadjacency makes this an unshielded collider at $Y$ absent from $\mathcal M_0$. This contradicts Markov equivalence. Hence $\mathbf P_Y$ is independent.

Next we show $\mathbf P_A\cup\mathbf P_X=\mathbf I$. In $\mathcal M_0$, the vertices $B$ and $C$ are nonadjacent and all edges containing $C$ point into $C$. Every path from $B$ to $C$ therefore has a noncollider immediately before $C$. Conditioning on all other vertices blocks every path. Hence
\[
 B\perp_m C\mid
 \mathbf V(\mathcal M_0)\setminus\{B,C\}.
\]
This separation also holds in $\mathcal M$ by Markov equivalence. Suppose $i\notin\mathbf P_A$. Then $A\to V_i\to U_i$ by the invariant marks. Together with $A\leftrightarrow B$, this implies $U_i\leftrightarrow B$ by the ancestral property. If $\mathcal M$ also contains $F_i\leftrightarrow C$, the collider path $B\leftrightarrow U_i\leftrightarrow F_i \leftrightarrow C$ is active given all other vertices, which contradicts this m-separation. Hence $F_i\to C$. If $i\notin\mathbf P_X$ as well, we obtain $X\to T_i\to F_i\to C$, which contradicts $X\leftrightarrow C$. Thus every $i$ belongs to $\mathbf P_A\cup\mathbf P_X$. This argument places no additional restriction on the input mark at $U_i$ on $U_iC$.

We color $\mathbf P_A$ with one color and its complement with the other. The first color class is independent, and the complement is an independent subset of $\mathbf P_X$. This proves the converse.

The numbers of vertices and edges are as in Lemma~\ref{hard:thm:main}. The $r$ tails become circles on circle-arrowhead edges, so the circle component still consists of the matching of leaf pairs. There is an invariant arrowhead on every other edge. Every leaf has an invariant incoming arrowhead from its gate, which excludes an undirected edge on a leaf pair. Thus every MAG in the MEC has only directed and bi-directed edges. The construction of the BK-consistent MAG uses polynomially many legitimate arrowhead additions. Given a coloring, we can construct the MAG with both arrowheads in at most $4qr+16q+6r+2$ legitimate changes by Lemma~\ref{hard:thm:main}.
\end{proof}

\begin{proof}[Proof of Theorem~\ref{hard:thm:hardness}]
We apply Lemma~\ref{pag:lem:source-restriction} and Lemma~\ref{pag:thm:reduction}. A consistent MAG has an arrowhead at the target exactly when the hypergraph $\mathbf{E}$ is two-colorable. This establishes NP-hardness. A consistent MAG with the target tail exists for every hypergraph $\mathbf{E}$, so the tail is invariant exactly when $\mathbf{E}$ is non-two-colorable. This establishes coNP-hardness.

Each constructed input contains exactly one BK arrowhead, and its queried edge is disjoint from the BK edge. The additional properties of the constructed PAG and its MEC follow from Lemma~\ref{pag:thm:reduction}.
\end{proof}

\begin{proof}[Proof of Corollary~\ref{cor:no-selection-hardness}]
Consider the PAG instances $\mathcal P_{\mathbf E}$ from Lemma~\ref{pag:thm:reduction}. There is an invariant arrowhead on every edge except the edges between two leaves. The invariant edges $K_g^Y\to R_g^Y$ and $K_g^Y\to S_g^Y$ give each leaf an incoming arrowhead. The ancestral property excludes an incoming arrowhead at an endpoint of an undirected edge. Thus the leaf edges cannot be undirected. This holds for the entire MEC before incorporating BK.

Therefore every MAG represented by $\mathcal P_{\mathbf E}$ is a DMAG, and
\[
\mathbf M(\mathcal P_{\mathbf E},\mathbf{BK}_X)
=\{\mathcal M\in\mathbf M(\mathcal P_{\mathbf E},\mathbf{BK}_X):
               \mathcal M\text{ is a DMAG}\}.
\]
The restriction to DMAGs preserves the entire MEC, its invariant marks, and the class after BK. In particular, it preserves the constructed MAGs satisfying BK, those with the target tail, and those with both arrowheads given a valid coloring. By \eqref{pag:eq:reduction}, possible arrowheads are still NP-hard to identify and invariant tails are still coNP-hard to identify. A sound and complete polynomial-time orientation procedure distinguishes the same two cases.

For the representation as a DAG, we keep every directed edge of a DMAG and replace each bi-directed edge $U\leftrightarrow V$ by a distinct latent root $L_{UV}$ with edges $L_{UV}\to U$ and $L_{UV}\to V$. The resulting graph is acyclic, and its latent projection onto the observed vertices is the original DMAG. The projection uses only latent vertices.
\end{proof}

\subsection{Exact orientation by local transformations}\label{app:general-proofs}
Let $\mathbb M_0$ be a PMG compatible with local transformations, and let $\mathbf{BK}$ specify marks at any number of vertices. Let $H$ be obtained from $\mathbb M_0$ by incorporating $\mathbf{BK}$ and orienting only marks shared by all MAGs in $\mathbf{M}(\mathbb M_0,\mathbf{BK})$. In particular, $\mathbf{M}(H)=\mathbf{M}(\mathbb M_0,\mathbf{BK})$. The graph $H$ itself need not be a PMG compatible with local transformations. For an endpoint $e=(A,B)$, let $\mathbf{V}_e(\mathbb M_0,\mathbf{BK})$ collect the marks that occur there in at least one MAG consistent with $\mathbb M_0,\mathbf{BK}$,
\begin{equation}
 \mathbf{V}_e(\mathbb M_0,\mathbf{BK})=\{s\in\{\mathrm t,\mathrm h\}:\exists \mathcal{M}\in\mathbf{M}(\mathbb M_0,\mathbf{BK}),\ \Mark_{\mathcal{M}}(A,B)=s\}.
 \label{eq:general-values}
\end{equation}

The exact output has a tail if $\mathbf{V}_e=\{\mathrm t\}$, an arrowhead if $\mathbf{V}_e=\{\mathrm h\}$, and a circle if $\mathbf{V}_e=\{\mathrm t,\mathrm h\}$. Our assumption that BK is consistent ensures $\mathbf{V}_e\ne\varnothing$.

On a PMG compatible with local transformations, we can decide in polynomial time whether a proposed complete local structure occurs in any MAG consistent with the input PMG. For a valid structure, the update returns a complete PMG compatible with local transformations representing exactly the MAGs with that structure \citep[Theorems 1 and 2 and Algorithm 2]{conf/icml/WangDZ24}. As defined in Sec.~\ref{sec:exact-bk}, $T_{\rm LT}(n)$ includes forming and testing each proposed complete local structure, applying its transformation if valid, and checking the output for conflicts with $H$.

We count the circles that remain at the vertices where BK specifies a mark. Let
\begin{equation}
\begin{split}
 \mathbf{S}(\mathbf{BK})&=\{X:\mathbf{BK}\text{ explicitly specifies a mark at }X\},\\
 \mathbf{U}_{\mathbf{BK}}(H)&=\{(X,Y):X\in \mathbf{S}(\mathbf{BK}),\ Y\in \mathcal{C}_X(H)\},\\
 k&=|\mathbf{U}_{\mathbf{BK}}(H)|=\sum_{X\in \mathbf{S}(\mathbf{BK})}|\mathcal{C}_X(H)|.
\end{split}
\label{eq:general-parameter}
\end{equation}
We count the two endpoints of an edge separately when both occur in $\mathbf U_{\mathbf{BK}}(H)$.

We fix an order $X_1,\ldots,X_s$ of the vertices in $\mathbf{S}(\mathbf{BK})$ and take $\mathbb M_0$ as the root of the search. At depth $i-1$, each retained search-tree node stores a graph $G$ obtained by valid transformations at $X_1,\ldots,X_{i-1}$. At $X_i$, we form all complete local structures agreeing with all non-circle marks of $G$ and $H$. Thus, only endpoints at $X_i$ where both $G$ and $H$ have a circle need to be assigned a tail or an arrowhead. For each valid structure, we apply its complete local transformation to $G$. If the resulting graph has a non-circle mark that disagrees with a non-circle mark of $H$, we discard it. Otherwise we continue from this graph at depth $i$. Every graph used for a transformation is compatible with local transformations, since $\mathbb M_0$ fulfills this property and each transformation preserves it.

Each retained leaf at depth $s$ fixes all marks at the vertices in $\mathbf S(\mathbf{BK})$. We index its graph $\mathbb M_\sigma$ by its choice $\sigma$ of arrowheads and tails for $\mathbf U_{\mathbf{BK}}(H)$, and write $\mathbf Q=\mathbf Q(\mathbb M_0,H,\mathbf{BK})$ for the family of leaf graphs. We show that the union of their MAG classes is $\mathbf M(\mathbb M_0,\mathbf{BK})$.

\begin{lemma}\label{thm:general-decomposition}
For any $\mathbf{BK}$ and $H$ satisfying the conditions above, the nonempty family $\mathbf{Q}=\mathbf{Q}(\mathbb M_0,H,\mathbf{BK})$ consists of complete PMGs compatible with local transformations and satisfies
\begin{equation}
 \mathbf{M}(\mathbb M_0,\mathbf{BK})=\bigcup_{\mathbb M_\sigma\in\mathbf{Q}}\mathbf{M}(\mathbb M_\sigma).
 \label{eq:general-decomposition}
\end{equation}
For every endpoint $e=(A,B)$ and $s\in\{\mathrm t,\mathrm h\}$,
\begin{equation}
 s\in \mathbf{V}_e(\mathbb M_0,\mathbf{BK})\quad\Longleftrightarrow\quad
 \exists \mathbb M_\sigma\in\mathbf{Q}:\Mark_{\mathbb M_\sigma}(A,B)\in\{s,\circ\}.
 \label{eq:general-endpoint-criterion}
\end{equation}
Consequently a mark is identifiable precisely when every resulting PMG fixes the same mark there. Otherwise there exist two MAGs consistent with $\mathbb M_0,\mathbf{BK}$ having opposite marks at that endpoint.
\end{lemma}
\begin{proof}
By induction on depth, each retained search-tree node represents exactly the MAGs of $\mathbb M_0$ with the complete local structures chosen along its branch. The completeness of local transformations establishes the induction step. In a leaf graph, these structures fix all marks specified by BK. Hence every MAG represented by a leaf belongs to $\mathbf M(\mathbb M_0,\mathbf{BK})$.

Conversely, we take $\mathcal M\in\mathbf M(\mathbb M_0,\mathbf{BK})$ and follow its local structure at each vertex. If the current graph represents $\mathcal M$, its structure at the next vertex agrees with the current graph and $H$, and the validity test succeeds. The new graph still represents $\mathcal M$, so every non-circle mark of the new graph agrees with $\mathcal M$. Since $\mathcal M$ also agrees with $H$, the conflict check retains this branch. Thus every BK-consistent MAG is represented at a leaf. Consistency of BK also ensures at least one such leaf.

Consider a resulting $\mathbb M_\sigma$. Every MAG in $\mathbf{M}(\mathbb M_\sigma)$ has the non-circle marks of this PMG, and each circle can be an arrowhead in one consistent MAG and a tail in another by the completeness condition. By the union decomposition~\eqref{eq:general-decomposition}, a mark $s\in\{\mathrm t,\mathrm h\}$ occurs at $(A,B)$ in some MAG in $\mathbf{M}(\mathbb M_0,\mathbf{BK})$ if and only if it occurs in some MAG in $\mathbf{M}(\mathbb M_\sigma)$ for at least one $\mathbb M_\sigma\in\mathbf{Q}$, which proves~\eqref{eq:general-endpoint-criterion}. Since the family is nonempty, a mark is identifiable exactly when every $\mathbb M_\sigma$ fixes the same mark there. Otherwise some $\mathbb M_\sigma$ has a circle at that endpoint or two final PMGs fix opposite marks there. In either case, two consistent MAGs have opposite marks.
\end{proof}

\begin{proof}[Proof of Proposition~\ref{thm:general-fpt}]
Let $k_i=|\mathcal C_{X_i}(H)|$ and $K_i=\sum_{j=1}^i k_j$. Each attempted structure at depth $i$ specifies all $K_i$ marks that are circles in $H$ at the first $i$ vertices, including those already fixed by earlier transformations. Distinct attempts at that depth differ in the arrowheads and tails they assign. At the first vertex where two attempts differ, one assigns an arrowhead and the other a tail to an endpoint with a circle in both $H$ and the common parent graph. Thus at depth $i$ there are at most $2^{K_i}$ attempts, including rejected structures, and there are at most $2^k$ leaves. The total time for the attempts is at most $O(2^k|\mathbf S(\mathbf{BK})|T_{\rm LT}(n))$.

By Lemma~\ref{thm:general-decomposition}, we can record the possible marks from each leaf graph in $O(n^2)$ time and then continue the search. In depth-first order the algorithm stores one graph and one enumeration position per vertex on the current branch, the working memory of one transformation, and the marks found so far. These require polynomial space. Summing these costs yields the bound in \eqref{eq:general-fpt}. Under \eqref{eq:general-log}, $2^k\le(n+1)^c$. If obtaining $H$ also takes polynomial time, the total running time is polynomial. When $k=0$, there is a single retained path, and its leaf represents the entire BK-consistent class.
\end{proof}
The bound in~\eqref{eq:general-fpt} excludes the time needed to obtain $H$. We can obtain $H$ by a sound polynomial-time orientation procedure or by orienting only the circles specified by $\mathbf{BK}$ in $\mathbb M_0$. For singleton BK, $k=|\mathcal C_X(H)|$. If $H$ is obtained in polynomial time and $k\le c\log_2(n+1)$ for a fixed $c>0$, the entire procedure runs in polynomial time. This condition is sufficient, but not necessary. For tail-only BK at any number of vertices, Theorem~\ref{thm:general-tail-complete} gives a polynomial-time procedure even when $k$ is large.

The exact search can be run separately on each connected component of the skeleton because the class of BK-consistent MAGs factors over these components.

\begin{proof}[Proof of Corollary~\ref{cor:exact-sparse}]
At depth $i$ of Algorithm~\ref{alg:exact-identification}, consider a retained PMG $G$ compatible with local transformations and a complete local structure at $X_i$ agreeing with all non-circle marks of $G$ and $H$. Let $\mathbf D\subseteq\mathcal C_{X_i}(G)$ be the set of circle-neighbors of $X_i$ in $G$ assigned an arrowhead at $X_i$. The set of circles in both $G$ and $H$ assigned an arrowhead at $X_i$ is $\mathbf D_{\rm new}=\mathbf D\cap\mathcal C_{X_i}(H)\subseteq\mathbf D$. By Lemma~\ref{thm: local complete}(i) in App.~\ref{app:local-transform}, if $\mathbf D$ is valid for $G$, then $G[\mathbf D]$ is complete. Because $G$, $H$, and $\mathbb M_0$ share the same skeleton, $\mathbf D\cap\mathcal C_{X_i}(H)$ must be a clique in $H[\mathcal C_{X_i}(H)]$. Restricting the loop at $X_i$ to subsets $\mathbf D_{\rm new}\subseteq\mathcal C_{X_i}(G)\cap\mathcal C_{X_i}(H)$ that form a clique in $H[\mathcal C_{X_i}(H)]$ therefore retains every valid branch, so Lemma~\ref{thm:general-decomposition} still guarantees exact identification.

We enumerate all cliques of $G[\mathcal C_{X_i}(G)\cap\mathcal C_{X_i}(H)]$ by recursive backtracking over an ordered vertex list. At each step, we restrict the remaining candidates to neighbors of the most recently added vertex. Each node of the recursion tree corresponds to a distinct clique of $H[\mathcal C_{X_i}(H)]$ and spends $O(n)$ time updating the candidate list. There are therefore at most $c_i$ attempts and $O(c_i n)$ enumeration time per call at depth $i$. By induction on $i$, there are at most $\prod_{j=1}^{i-1} c_j$ calls at depth $i$, so depth $i$ performs at most $\prod_{j=1}^i c_j\le C$ local-structure attempts and takes $O(C n)$ enumeration time. Summing over $i=1,\ldots,s$ (with $s\le n$) yields $O(CsT_{\rm LT}(n)+Csn)\subseteq O(C(sT_{\rm LT}(n)+n^2))$ time for all internal steps, and recording the marks at the at most $C$ terminal leaves takes $O(Cn^2)$ time. Depth-first execution still uses polynomial space.

It remains to bound $c_i$ for the two graph classes. If the skeleton of $\mathbb M_0$ has clique number at most $\omega\ge1$, then for every clique $\mathbf K$ in $H[\mathcal C_{X_i}(H)]$, the set $\mathbf K\cup\{X_i\}$ is a clique in the skeleton, so $|\mathbf K|\le\omega-1$. Writing $k_i=|\mathcal C_{X_i}(H)|\le n-1$ and using $\binom{k_i}{j}\le k_i^j\le\binom{\omega-1}{j}k_i^j$ for $0\le j\le\omega-1$, we obtain
\[
 c_i\le\sum_{j=0}^{\omega-1}\binom{k_i}{j}\le(k_i+1)^{\omega-1}\le n^{\omega-1},
\]
and hence $C\le n^{s(\omega-1)}$.

Now suppose the skeleton of $\mathbb M_0$ is $d$-degenerate with $d\ge1$. For any nonempty subset $\mathbf U\subseteq\mathbf{Adj}(X_i,\mathbb M_0)$, the subgraph induced by $\mathbf U\cup\{X_i\}$ contains a vertex $v$ of degree at most $d$. If $v\in\mathbf U$, removing its neighbor $X_i$ leaves $v$ with degree at most $d-1$ in $\mathbb M_0[\mathbf U]$. If $v=X_i$, then $|\mathbf U|\le d$, so every vertex in $\mathbf U$ has degree at most $d-1$ in $\mathbb M_0[\mathbf U]$. Hence the induced subgraph $\mathbb M_0[\mathbf{Adj}(X_i,\mathbb M_0)]$, and therefore its subgraph $H[\mathcal{C}_{X_i}(H)]$, is $(d-1)$-degenerate. Ordering $\mathcal C_{X_i}(H)$ as $v_1,\ldots,v_{k_i}$ so that each $v_j$ has at most $d-1$ neighbors among $\{v_{j+1},\ldots,v_{k_i}\}$, every nonempty clique of $H[\mathcal C_{X_i}(H)]$ has a unique earliest vertex $v_j$ and is determined by a subset of its at most $d-1$ later neighbors. Thus
\[
 c_i\le 1+k_i2^{d-1}\le 1+(n-1)2^{d-1}\le n2^{d-1},
\]
which gives $C\le 2^{(d-1)s}n^s$. Since every graph of maximum degree at most $\Delta$ is $\Delta$-degenerate, every graph of treewidth at most $w$ is $w$-degenerate, and every planar graph is $5$-degenerate, the final claim follows.
\end{proof}

\section{Proofs for Section~\ref{sec:strengthened-rules}}\label{sec:predicate-semantics}
We prove soundness and compare the new and earlier rules in App.~\ref{app:rule-soundness}. For the running time, we bound the cost of testing the rules on a fixed graph and the number of times we repeat these tests after fixing a mark (App.~\ref{app:complexity-proofs}).

\subsection{Soundness of the rules}\label{app:rule-soundness}
Throughout the soundness proofs, $H$ satisfies the conditions of Theorem~\ref{thm:new-rule-soundness}. Every MAG considered belongs to the MEC represented by the underlying PAG and has all non-circle marks of $H$. Thus each circle in $H$ corresponds to a circle in that PAG.

\subsubsection{Jointly implied arrowheads}\label{app:jointly-implied-arrowheads}
If the first edge of a forward-forcing walk in $H$ is directed forward in a consistent MAG, then every edge on the walk is directed forward in that MAG. We use this fact to show which arrowheads must occur together in every consistent MAG satisfying the assumptions.
\begin{lemma}
\label{lem:bk-forward}
Let $\langle V_0,\ldots,V_k\rangle$ be forward-forcing in $H$, and let $\mathcal{M}\in\mathbf{M}(H)$. If $V_0\to V_1$ is in $\mathcal{M}$, then the entire walk is directed in $\mathcal{M}$ and cannot repeat a vertex. In particular, this holds if $V_0$ has an incoming arrowhead in $\mathcal{M}$ and the mark at $V_0$ on $V_0V_1$ is a tail.
\end{lemma}
\begin{proof}
Suppose we have obtained $V_{i-1}\to V_i$. If the mark at the source of the next edge is a tail in $H$, it remains a tail in $\mathcal{M}$. The incoming arrowhead at $V_i$ excludes an undirected edge, so $V_i\to V_{i+1}$. Otherwise the triple is uncovered. An arrowhead at $V_i$ on the next edge creates an unshielded collider at a mark that is a circle in $H$. This contradicts consistency with the underlying PAG. The mark is therefore a tail. As before, the incoming arrowhead excludes an undirected edge, so the next edge is directed forward.

Repeating this reasoning at each step shows that the walk is directed. It cannot visit a vertex twice, since doing so forms a directed cycle. For the last claim, the incoming arrowhead at $V_0$ excludes an undirected first edge, so the first edge has the required direction.
\end{proof}

\begin{lemma}
\label{lem:bk-circle-walk}
Let $\mathbf{Q}$ be a set of neighbors of $X$ and suppose $\mathcal{M}\in\mathbf{M}(H)$ satisfies $\mathbf{Q}\subseteq\mathcal{A}_X(\mathcal{M})$. If $\langle F_1,\ldots,F_m\rangle$ is unbridged relative to $\mathbf{Q}\cup\{X\}$ in $H$, the vertices $F_1,\ldots,F_m$ cannot all be proper descendants of $X$ in $\mathcal M$.
\end{lemma}
\begin{proof}
Let $C_1,C_2\in\mathbf Q\cup\{X\}$ be the two outer vertices in Def.~\ref{def:unbridged path}. Suppose all $F_i$ are proper descendants of $X$ in $\mathcal M$. Each $F_i$ has an incoming arrowhead, which excludes an undirected edge containing it. On $\langle C_1,F_1,\ldots,F_m,C_2\rangle$, the triple centered at $F_i$ is uncovered and has two circles at $F_i$ in $H$. Thus $F_i$ is a noncollider on this path in every consistent MAG.

We take $V=F_i$ for any $i$. At least one of the two edges on the path containing $V$ points out of $V$. We follow that direction along the path. At each subsequent vertex $F_j$ along the path, the incoming arrowhead and the noncollider condition imply that the next edge points forward. This gives a directed subpath from $V$ to an outer vertex. If this outer vertex is $X$, the subpath and a directed path from $X$ to $V$ give a directed cycle. If it ends at $Q\in\mathbf{Q}$, then $X$ is an ancestor of $Q$, which contradicts the arrowhead at $X$ on $XQ$. Both cases contradict the ancestral property.
\end{proof}

For the proofs, write $\mathbf{W}_X(\mathbf{Q})=\bigcup_{V\in\mathbf{O}_X(\mathbf{Q})}\mathbf{U}_X(V)$ for all vertices reached by forward-forcing walks from $X$ whose first neighbor is in $\mathbf{O}_X(\mathbf{Q})$. In condition (iii) of Def.~\ref{def:r22r23-bad}, the vertices of the unbridged path are restricted to $\mathbf{W}_X(\mathbf{Q})\setminus(\mathbf{Q}\cup\{X\})$.

\begin{lemma}
\label{lem:bk-local-conditions-sound}
Let $\mathbf Q=\mathcal J_X(\mathbf S)$. It is the smallest set $\mathbf K$ containing $\mathbf S\cup\mathcal A_X$ such that $\mathbf P\subseteq\mathbf K$ and $\mathbf P\Rightarrow_X V$ imply $V\in\mathbf K$. The set $\mathcal{J}_X(\mathbf{S})$ is monotone in $\mathbf{S}$ and satisfies that $\mathbf{S}\subseteq \mathcal{A}_X(\mathcal{M})$ implies $\mathbf{Q}\subseteq \mathcal{A}_X(\mathcal{M})$ for every $\mathcal{M}\in\mathbf{M}(H)$. If $\mathbf{Q}\ne\varnothing$ and $V$ is a neighbor of $X$ outside $\mathbf{Q}$, then
\begin{equation}
 \mathbf{U}_X(V)\cap(\mathbf{Q}\cup\{X\})=\varnothing.
 \label{eq:bk-saturated-reach}
\end{equation}
For the same nonempty $\mathbf Q$ and neighbor $V\notin\mathbf Q$, no path with all its vertices in $\mathbf U_X(V)$ is unbridged relative to $\mathbf Q\cup\{X\}$. Moreover, $V,W\in \mathcal{C}_X$, $V\to W$, and $W\in \mathbf{Q}$ imply $V\in \mathbf{Q}$. If the requested arrowheads lead to a local conflict at $X$, no $\mathcal{M}\in\mathbf{M}(H)$ satisfies $\mathbf{S}\subseteq \mathcal{A}_X(\mathcal{M})$. A local conflict at $X$ also occurs for every superset of $\mathbf{S}$.
\end{lemma}
\begin{proof}
Consider an implication $\mathbf{P}\Rightarrow_X V$. Suppose a MAG $\mathcal{M}\in\mathbf{M}(H)$ satisfies $\mathbf{P}\subseteq \mathcal{A}_X(\mathcal{M})$ and $V\notin \mathcal{A}_X(\mathcal{M})$. The nonempty support ensures an incoming arrowhead at $X$, so the next edge must be $X\to V$. In case (a), this makes $X$ an ancestor of a neighbor whose edge to $X$ has an arrowhead at $X$. In case (b), the walk becomes directed and reaches such a neighbor or returns to $X$. Both cases contradict the ancestral property. In case (c), all vertices of the unbridged path become proper descendants of $X$, contradicting Lemma~\ref{lem:bk-circle-walk}. This proves soundness of each implication.

We start with $\mathbf{S}\cup \mathcal{A}_X$ and add a vertex whenever the current set contains all elements of one of its supporting sets. Since $X$ has finitely many neighbors, this procedure terminates. The final set contains $V$ whenever it contains all elements of a set $\mathbf{P}$ with $\mathbf{P}\Rightarrow_X V$. Any set with this property that contains $\mathbf{S}\cup \mathcal{A}_X$ contains every vertex added in the procedure. Thus the final set is $\mathcal{J}_X(\mathbf{S})$. Enlarging the starting set allows every addition made from the smaller set, which proves monotonicity. In any $\mathcal{M}$ containing the assumed arrowheads, induction on the order in which we add the vertices ensures that every implied arrowhead is present.

For \eqref{eq:bk-saturated-reach}, we use the vertex reached in $\mathbf{Q}$ as the only element of the support. If the walk reaches a vertex in $\mathcal{A}_X\cup\{X\}$, any element of the nonempty set $\mathbf{Q}$ suffices. For an unbridged path relative to $\mathbf{Q}\cup\{X\}$ with vertices in $\mathbf U_X(V)$, we take as support its outer vertices outside $\mathcal A_X\cup\{X\}$, or choose any element of the nonempty set $\mathbf Q$ if both outer vertices belong to $\mathcal A_X\cup\{X\}$. The path vertices lie outside $\mathbf Q\cup\{X\}$, so condition (c) applies with this support. The claim for directed neighbors follows from condition (a).

Suppose $\mathcal{M}$ satisfies $\mathbf{Q}\subseteq \mathcal{A}_X(\mathcal{M})$ with $\mathbf{Q}\ne\varnothing$. For each vertex in $\mathbf{O}_X(\mathbf{Q})$, the mark at $X$ is either a tail in $H$ or a tail due to the absence of a new unshielded collider with a nonadjacent vertex in $\mathbf{Q}$. The incoming arrowheads at $X$ make these edges directed out of $X$. By Lemma~\ref{lem:bk-forward}, the vertices of $\mathbf{W}_X(\mathbf{Q})$ are proper descendants of $X$. In condition (i) of Def.~\ref{def:r22r23-bad}, the outgoing direction conflicts with the tail at the other end in $H$. In condition (ii), the same mark at $X$ must be both a tail and an arrowhead. Condition (iii) contradicts Lemma~\ref{lem:bk-circle-walk}.

As $\mathbf{Q}$ grows, $\mathbf{O}_X(\mathbf{Q})$ and $\mathbf{W}_X(\mathbf{Q})$ grow as well, so if condition (i) or (ii) holds for the original set, it also holds for the enlarged set. The same unbridged path satisfies condition (iii) if its vertices $F_i$ stay outside the enlarged $\mathbf{Q}$. If some $F_i$ belongs to the enlarged set, a forward-forcing walk from a neighbor in the enlarged $\mathbf{O}_X(\mathbf{Q})$ reaches it. By \eqref{eq:bk-saturated-reach}, that first neighbor is in the enlarged $\mathbf{Q}$, so condition (ii) holds.
\end{proof}

\subsubsection{Comparison with earlier rules}\label{app:rule-correspondence}

\begin{table}[!tb]
\centering
\small
\begin{tabular}{>{\raggedright\arraybackslash}p{.12\linewidth}>{\raggedright\arraybackslash}p{.37\linewidth}>{\raggedright\arraybackslash}p{.41\linewidth}}
\toprule
Earlier rule & Condition or purpose & Corresponding rule in this paper\\
\midrule
$\mathcal R_{11}^{0}$ & An uncovered possible directed path from $A$ reaches an ancestor of $A$ or of a vertex in $\mathcal{A}_A$. & $\mathcal R_{15}\mathrm{(i)}$, through the reachability condition in Def.~\ref{def:joint-prior-simple}.\\
$\mathcal R_{12}^{0}$ & An unbridged path is reached through the same first neighbor. & $\mathcal R_{15}\mathrm{(i)}$, through condition (c) in Def.~\ref{def:joint-prior-simple}.\\
$\mathcal R_{13}^{0}$ & A four-vertex configuration identifies a tail. & $\mathcal R_{11}$ identifies its tail and the opposite arrowhead.\\
$\mathcal R_{14}^{0}$ & Two prior vertices imply incompatible local arrowheads. & $\mathcal R_{16}\mathrm{(i)}$, through condition (i), (ii), or (iii) of Def.~\ref{def:r22r23-bad}.\\
$\mathcal R_{15}^{0}$ & $A-\!\ast B\to R$ and $A\circ\!\to R$ imply $A\to R$. & $\mathcal R_{16}\mathrm{(i)}$, through condition (i) or (ii) of Def.~\ref{def:r22r23-bad}.\\
$\mathcal R_{16}^{0}$ & An incoming arrowhead resolves a tail-circle edge. & $\mathcal R_{12}$, with both endpoint cases.\\
$\mathcal R_{17}^{0}$ & A further four-vertex configuration identifies a tail. & $\mathcal R_{13}$.\\
$\mathcal R_{18}^{0}$ & Two possible directed paths determine a remote arrowhead. & $\mathcal R_{15}\mathrm{(ii)}$, testing for a local conflict at a spouse of the vertex at the arrowhead end of the target edge.\\
\bottomrule
\end{tabular}
\caption{Correspondence between individual rules. The superscript $0$ indicates the rule numbers used in \citet{conf/icml/WangDZ25}.}
\label{tab:icml25-rule-correspondence}
\end{table}

Lemma~\ref{lem:icml25-rule-correspondence} shows that whenever an earlier rule in Table~\ref{tab:icml25-rule-correspondence} applies, the corresponding rule in this paper identifies every mark in its conclusion.

For an unbridged path $\langle F_1,\ldots,F_k\rangle$ in the earlier rules, we write $T_1,T_2$ for the two outer vertices in Def.~\ref{def:unbridged path}.

\begin{lemma}\label{lem:icml25-rule-correspondence}
Let $H$ be a refinement of a PAG with $\mathbf{M}(H)\ne\varnothing$. Whenever the premise of an earlier rule in Table~\ref{tab:icml25-rule-correspondence} holds in $H$, the corresponding rule of this paper identifies every mark in its conclusion.
\end{lemma}
\begin{proof}
First consider $\mathcal R_{11}^{0}$ at $A$ on $AB$, and set $\mathbf{S}_A=\mathcal{A}_A\cup\{A\}$. The uncovered possible directed path in this rule from $A$ through $B$ reaches some $K\in\mathbf{Anc}(\mathbf{S}_A,H)$. We append a directed path from $K$ to $\mathbf{S}_A$ if $K\notin \mathbf{S}_A$. The triples in the first path are uncovered. In each later triple, the outgoing mark at the middle vertex is a tail in $H$. Thus the resulting walk is forward-forcing. The first appended edge cannot go back to the vertex just before $K$, because the possible directed path has no tail at $K$ on its last edge. Thus
\[
\mathbf{U}_A(B)\cap(\mathcal{A}_A\cup\{A\})\ne\varnothing.
\]
Also $\mathcal{A}_A\ne\varnothing$. To see this, suppose $\mathcal{A}_A=\varnothing$. Then $\mathbf{S}_A=\{A\}$ and, since $K\ne A$ is an ancestor of $A$, the last edge of a directed path from $K$ to $A$ has an arrowhead at $A$. This contradicts $\mathcal{A}_A=\varnothing$. We choose any $L\in\mathcal A_A$ and set $\mathbf P=\{L\}$. By condition (b) of Def.~\ref{def:joint-prior-simple}, we have $B\in\mathcal J_A(\varnothing)$.

Next consider $\mathcal R_{12}^{0}$. Its premise gives an unbridged path $\langle K_1,\ldots,K_m\rangle$ relative to $\mathbf S_A=\mathcal A_A\cup\{A\}$. The two distinct outer vertices belong to $\mathbf S_A$, so $\mathcal A_A\ne\varnothing$. Each $K_i$ belongs to $\mathbf U_A(B)$ because the uncovered possible directed path from $A$ to $K_i$ starts with $A,B$. Taking any singleton $\mathbf P\subseteq\mathcal A_A$, condition (c) of Def.~\ref{def:joint-prior-simple} gives $B\in\mathcal J_A(\varnothing)$. This proves the two correspondences with $\mathcal R_{15}\mathrm{(i)}$.

We next consider $\mathcal R_{14}^{0}$ at $X$ on $XB$. Set $\mathbf{Q}=\mathcal{J}_X(\{B\})$. We show that every vertex prior to $B$ in \citet{conf/icml/WangDZ25} belongs to $\mathbf{Q}$. We follow the chain in their definition backwards from $B$. A directed edge between two circle-neighbors satisfies condition (a) of Def.~\ref{def:joint-prior-simple}. For condition (b) of the earlier definition in App.~\ref{sec:published-listing-rules}, we append $M\to F_{i+1}$ to its uncovered possible directed path $\langle X,F_i,\ldots,M\rangle$. The tail at $M$ on $M\to F_{i+1}$ allows the last triple to be shielded. The vertex $F_{i+1}$ cannot be the vertex just before $M$ on the path, since the path has no tail at $M$ on its last edge. Hence $F_{i+1}\in\mathbf{U}_X(F_i)$, and condition (b) applies with $\mathbf{P}=\{F_{i+1}\}$. For an unbridged path relative to $\mathcal{A}_X\cup\{F_{i+1}\}$, every path vertex is reached by an uncovered possible directed path starting with $X,F_i$. Thus each belongs to $\mathbf U_X(F_i)$ and is distinct from $X$. The same path satisfies condition (c) with $\mathbf P=\{F_{i+1}\}$. These implications place both prior vertices $T_1,T_2$ in $\mathbf{Q}$.

If $T_1$ and $T_2$ are not adjacent, condition (ii) of Def.~\ref{def:r22r23-bad} holds. Otherwise we take the unbridged path given by the earlier rule. All its vertices $F_i$ are circle-neighbors of $X$. Each $F_i$ is nonadjacent to at least one of $T_1,T_2$, so $F_i\in \mathbf{O}_X(\mathbf{Q})$. If any $F_i\in \mathbf{Q}$, condition (ii) holds. If there is a tail at $F_i$ on $XF_i$, condition (i) holds. Otherwise each $F_i$ belongs to $\mathbf U_X(F_i)$ by Def.~\ref{def:r22r23-reachability} and hence to $\mathbf{W}_X(\mathbf{Q})$. The unbridged path then satisfies condition (iii). Thus the assumed arrowhead on $XB$ leads to a local conflict in both cases, and $\mathcal R_{16}\mathrm{(i)}$ identifies the same tail as the earlier rule.

For $\mathcal R_{15}^{0}$, suppose $A-\!\ast B\to R$ and $A\circ\!\to R$. Set $\mathbf{Q}=\mathcal{J}_A(\{R\})$. We have $B\in \mathcal{T}_A\subseteq \mathbf{O}_A(\mathbf{Q})$ and $R\in \mathbf{Q}$. If the mark at $B$ on $AB$ is a tail, condition (i) of Def.~\ref{def:r22r23-bad} holds. If it is a circle or an arrowhead, $\langle A,B,R\rangle$ is forward-forcing even when the triple is shielded, because the mark at $B$ on $BR$ is a tail in $H$. Thus $R\in\mathbf{U}_A(B)$, and the implication $\{R\}\Rightarrow_A B$ gives $B\in\mathbf{Q}$. Condition (ii) of Def.~\ref{def:r22r23-bad} holds. In either case $\mathcal R_{16}\mathrm{(i)}$ orients $A\circ\!\to R$ as $A\to R$.

Rules $\mathcal R_{13}^{0}$ and $\mathcal R_{11}$ have the same premise. In Sec.~\ref{sec:existing-rules}, $\mathcal R_{11}$ orients $A\to B$, which yields the earlier tail at $A$ as well as an arrowhead at $B$. Rules $\mathcal R_{16}^{0}$ and $\mathcal R_{17}^{0}$ have the same premises and conclusions as $\mathcal R_{12}$ and $\mathcal R_{13}$, respectively.

Finally consider $\mathcal R_{18}^{0}$, whose target is $A\circ\!\to B$ with $B\leftrightarrow D$. In $\mathcal R_{15}\mathrm{(ii)}$, we set $X=D$. Then $B\in \mathcal{A}_D$ and both first neighbors $T_1,T_2$ of the two minimal possible directed paths from $D$ to $A$ belong to $\mathbf{F}_D(\{A\})$. A possible directed path from $D$ starts with a circle or a tail at $D$. Hence each $T_i$ belongs to $\mathcal{C}_D\cup \mathcal{T}_D$, which is disjoint from $\mathcal{A}_D$. If one belongs to $\mathcal{T}_D$, it is in both $\mathbf{O}_D(\mathbf{Q})$ and $\mathbf{Q}$, where $\mathbf{Q}=\mathcal{J}_D(\mathbf{F}_D(\{A\}))$, so condition (ii) of Def.~\ref{def:r22r23-bad} holds. Otherwise both are circle-neighbors. Their nonadjacency implies condition (ii). In the adjacent case the unbridged-path premise implies condition (i), (ii), or (iii), as in the proof for $\mathcal R_{14}^{0}$. Thus assuming arrowheads at $D$ on edges to vertices in $\mathbf{F}_D(\{A\})$ leads to a local conflict at $D$. The one-edge walk $\langle A,B\rangle$ shows that
\[
\mathbf{U}_A(B)\cap \mathcal{A}_D\ne\varnothing.
\]
All premises of $\mathcal R_{15}\mathrm{(ii)}$ hold, so the rule orients $A\leftrightarrow B$.
\end{proof}

With condition (b) of Def.~\ref{def:joint-prior-simple}, we can use a walk whose last edge has no fixed direction in $H$. The second case of \emph{prior to} requires a directed edge after the uncovered possible directed path. In Fig.~\ref{fig:joint-arrowhead-walk}, we use $\langle X,V,W\rangle$ with $V-\circ W$. In the third case of \emph{prior to}, each step uses one assumed arrowhead at $X$ together with the fixed arrowheads at $X$ to find an unbridged path. With condition (c), we can instead use two assumed arrowheads. In Fig.~\ref{fig:joint-arrowhead-circle-result}, we infer the arrowhead at $X$ on $XV$ by assuming arrowheads at $X$ on both $XC_1$ and $XC_2$. With an assumed arrowhead at $X$ on just $XC_i$, we obtain $\mathcal{J}_X(\{C_i\})=\{C_i\}$ for each $i=1,2$.

\subsubsection{Arrowheads at other vertices}\label{app:remote-arrowheads}
To prove the rule for remote arrowheads, we characterize when $X$ is not an ancestor of $A$ in a given MAG consistent with $H$.

\begin{lemma}\label{bk:lem:nonancestry}
If $\mathcal{A}_X(H)\ne\varnothing$ and $A\ne X$, then for every $\mathcal{M}\in\mathbf{M}(H)$,
\[
 X\notin\mathbf{Anc}(A,\mathcal{M})\quad\Longleftrightarrow\quad \mathbf{F}_X(\{A\})\subseteq \mathcal{A}_X(\mathcal{M}).
\]
\end{lemma}
\begin{proof}
Suppose $T\in\mathbf F_X(\{A\})$ and there is a tail at $X$ on $XT$ in $\mathcal M$. Since $X$ has an incoming arrowhead, $\mathcal M$ contains $X\to T$. According to Lemma~\ref{lem:bk-forward}, there is a directed path from $X$ through $T$ to $A$ in $\mathcal M$.

Conversely, we take a shortest directed path $\langle V_0,\ldots,V_k\rangle$ from $V_0=X$ to $V_k=A$ in $\mathcal M$. Suppose there is an edge between $V_i$ and $V_j$ with $i<j-1$. If the edge is $V_j\to V_i$ or $V_i\leftrightarrow V_j$, it forms a directed or almost directed cycle with the subpath from $V_i$ to $V_j$. If it is $V_i-V_j$, it conflicts with the incoming arrowhead at $V_j$. If it is $V_i\to V_j$, it shortens the path. Hence the path has no chord. It is forward-forcing in $H$, and its first neighbor $V_1$ belongs to $\mathbf{F}_X(\{A\})$ with a tail at $X$.
\end{proof}

\subsubsection{Proof of rule soundness and derivation of $\mathcal R_{5}$-$\mathcal R_{10}$}\label{app:derived-tail}
We first show that $\mathcal{R}_{16}\mathrm{(i)}$ already implies every orientation obtained by $\mathcal{R}_5$-$\mathcal{R}_{10}$ (Sec.~\ref{sec:existing-rules}).

\begin{lemma}\label{thm:derived-tail-implications}
Every conclusion of $\mathcal R_{5}$-$\mathcal R_{10}$ is an application of $\mathcal R_{16}\mathrm{(i)}$ on the same graph. Hence a graph closed under $\mathbf R$ is also closed under these implications.
\end{lemma}
\begin{proof}
For each endpoint at which the earlier rule identifies a tail, we assume an arrowhead there. In $\mathcal R_{6}$, the undirected edge at the tested vertex satisfies condition (i) of Def.~\ref{def:r22r23-bad}. In $\mathcal R_{7}$, we assume the arrowhead at $B$ on $BR$. Since $A$ and $R$ are nonadjacent, $BA$ must point out of $B$. The tail at $A$ on $AB$ then leads to the same conflict.

For $\mathcal R_{8}$, set $\mathbf{Q}=\mathcal{J}_A(\{R\})$. The tested arrowhead at $A$ makes $\mathbf{Q}$ nonempty. The tail at $A$ on $AB$ gives $B\in\mathbf{O}_A(\mathbf{Q})$. In both cases of the rule, the walk $\langle A,B,R\rangle$ satisfies Def.~\ref{def:r22r23-reachability} because the mark at $B$ on $BR$ is a tail. Thus $\{R\}\Rightarrow_A B$, so $B$ belongs to both $\mathbf{Q}$ and $\mathbf{O}_A(\mathbf{Q})$ and satisfies condition (ii). In $\mathcal R_{9}$, the first neighbor $B$ belongs to $\mathbf{O}_A(\mathbf{Q})$, either directly if $B\in\mathcal T_A$ or by nonadjacency to $R$ if $B\in\mathcal C_A$. By the same implication, the walk to $R$ shows that this neighbor belongs to $\mathbf{Q}$.

In $\mathcal R_{10}$, we append $B\to R$ to the path ending at $B$ and $D\to R$ to the path ending at $D$. The outgoing tail allows the final triple even if it is shielded. Both first neighbors belong to $\mathcal{J}_A(\{R\})$. If either first edge has a tail at $A$, that neighbor belongs to $\mathbf{O}_A(\mathbf{Q})$. If both first edges have circles at $A$, both neighbors belong to $\mathbf{O}_A(\mathbf{Q})$ because they are nonadjacent. Either way, condition (ii) holds. Finally, consider an edge $AR$ on the uncovered circle cycle in $\mathcal R_{5}$ and assume an arrowhead at $A$ on $AR$. Let $T$ be the other neighbor of $A$ on the cycle. Since $T$ and $R$ are nonadjacent, $T\in\mathbf{O}_A(\mathbf{Q})$, where $\mathbf{Q}=\mathcal{J}_A(\{R\})$. The walk along the rest of the cycle from $A$ through $T$ to $R$ is forward-forcing. It gives $T\in\mathbf{Q}$, so condition (ii) holds. Since $A$ can be either endpoint, the rule identifies both tails on every edge of the cycle.
\end{proof}

\begin{lemma}\label{lem:simple-return-sound}
Let $H$ be a consistent refinement of a PAG, and suppose $U\rightarrowcircle V$. Suppose $F$ and $R$ satisfy Def.~\ref{def:simple-return} for $UV$ and $X$. If $\mathcal M\in\mathbf M(H)$ contains $U\leftrightarrow V$, it also contains $F\to R$, and $X$ is not an ancestor of $F$ in $\mathcal M$.
\end{lemma}
\begin{proof}
Suppose there is an arrowhead at $F$ on $FR$ in $\mathcal M$. If there is also an arrowhead at $F$ on $FV$, the triple $R,F,V$ is an unshielded collider because $R\not\sim V$. The latter arrowhead is then invariant in the MEC, which contradicts the circle in $H$. Thus $F\to V$. The same conclusion holds if the edge is already directed in $H$.

The arrowhead at $F$ on $UF$ in $H$ and the edge $U\leftrightarrow V$ require an arrowhead at $U$ on $UF$, since $U\to F\to V$ would contradict the ancestral property. Since $R\not\sim V$ whereas $U\sim V$, we have $R\ne U$. Together with $F\notin\{U,V\}$, $F\sim R$, and $R\ne V$, this gives four distinct vertices. Thus $\langle R,F,U,V\rangle$ is a collider path in $\mathcal M$. We take a shortest collider subsequence with endpoints $R,V$. Its last internal vertex must be $U$. There is no $RV$ edge, and $F\to V$ cannot end a collider path with $F$ as a collider. By \citet[Theorem~2.1]{zhao2005markov}, every MAG in the MEC has this minimal collider path. Its arrowhead at $U$ on $UV$ is therefore invariant, contrary to the circle in $H$. Hence the mark at $F$ on $FR$ is a tail. The incoming arrowhead at $F$ on $UF$ excludes an undirected $FR$, so $F\to R$.

Suppose $X$ is an ancestor of $F$. We extend the directed path through $F\to R$ and then to $X$ or to a neighbor whose edge to $X$ has an arrowhead at $X$ in $H$, by condition (ii) of Def.~\ref{def:simple-return}. This produces a directed cycle through $X$ or a directed path from $X$ to a vertex with an arrowhead at $X$ on its edge to $X$. Both contradict the ancestral property.
\end{proof}

\begin{proof}[Proof of Theorem~\ref{thm:new-rule-soundness}]
Fix a MAG $\mathcal M\in\mathbf M(H)$. Rule $\mathcal R_{15}\mathrm{(i)}$ follows from the arrowhead implications in Lemma~\ref{lem:bk-local-conditions-sound}. Soundness of $\mathcal R_{16}\mathrm{(i)}$ follows from Lemma~\ref{lem:bk-local-conditions-sound} through the local conflict test.

For $\mathcal R_{15}\mathrm{(ii)}$, suppose that the mark at $A$ on $AB$ is a tail in $\mathcal M$. If the mark at $B$ on $AB$ is a tail in $H$, the edge is undirected in $\mathcal M$. Since $X\ne A$, any directed path from $X$ to $A$ ends in an arrowhead at $A$, which is impossible when an undirected edge contains $A$. In the other case, suppose such a directed path exists. Its final arrowhead excludes an undirected $AB$, so $A\to B$. The forward-forcing walk in the rule then yields a directed path from $A$ to $X$ or to a neighbor with an arrowhead at $X$. Together with the path from $X$ to $A$, this contradicts the ancestral property. Thus in both cases $X$ is not an ancestor of $A$. By Lemma~\ref{bk:lem:nonancestry}, every mark at $X$ on an edge to a vertex in $\mathbf F_X(\{A\})$ must be an arrowhead, contradicting the local conflict. This proves $\mathcal R_{15}\mathrm{(ii)}$.

For $\mathcal R_{16}\mathrm{(ii)}$, suppose $\mathcal M$ has the tested arrowhead. Since $U\rightarrowcircle V$ in $H$, we have $U\leftrightarrow V$. By Lemma~\ref{lem:simple-return-sound}, $X$ is not an ancestor of any vertex in $\mathbf Y$ from Def.~\ref{def:simple-return}. In particular, such a vertex cannot be $X$ itself. Consider the first edge of a forward-forcing walk to one of these vertices. A tail at $X$, together with the fixed incoming arrowhead there, makes the walk a directed path to that vertex. Thus all the requested first-edge marks are arrowheads in the same MAG. This contradicts the local conflict in the rule, so the tested mark is a tail.

Since the proof does not rule out undirected edges elsewhere in $\mathcal M$, both rules remain sound when selection variables are present.
\end{proof}

\subsection{Running time}\label{app:complexity-proofs}
Let $n$ and $m$ be the numbers of vertices and edges. We count the operations needed to find applicable rules and recompute the required sets after an orientation.

\begin{proposition}
\label{prop:core-total-complexity}
For a graph with $n$ vertices and $m\ge1$ edges, incorporating BK by orienting the specified circles and applying $\mathbf R$ until no circle can be oriented takes $O(mn^7)$ time and $O(n^4)$ stored entries.
\end{proposition}

Let $n=|\mathbf{V}(H)|$, $m=|\mathbf{E}(H)|$, and $d_X=|\mathbf{Adj}(X,H)|$. We store the skeleton and the two endpoint marks of each edge in an adjacency matrix. Then each mark or adjacency test takes constant time. We bound the worst-case running time in terms of elementary operations. A \emph{scan} finds all endpoint orientations that the rules imply in one step on the current graph (different paths may yield the same orientation). Whenever a scan orients at least one circle, we recompute the auxiliary sets and tables for the updated graph before the next scan.

\subsubsection{Fixed-graph searches}\label{app:fixed-graph-searches}
For the forward-forcing search, we use each ordered adjacent pair $(U,V)$ as a state. There are $O(n^2)$ states and $O(n^3)$ possible transitions $(U,V)\to(V,W)$. Searching from every first edge takes $O(n^5)$ time, and the resulting sets of vertices take $O(n^3)$ space. A walk may revisit a nonconsecutive vertex, so reachability among these states yields exactly the required sets. Computing the directed ancestor sets takes $O(n^3)$ time. 

To find an unbridged path relative to $\mathbf S$ with all its vertices in $\mathbf W\setminus\mathbf S$, we fix $C_1\in\mathbf S$. We start the ordered-pair search with each edge $F_1\circ\!\to C_1$ in $H$ with $F_1\in\mathbf W\setminus\mathbf S$. From a state $(U,F)$, we extend through a circle edge $FF'$ to $F'\in\mathbf W\setminus\mathbf S$ only if $\langle U,F,F'\rangle$ is uncovered. We terminate and report $C_2\in\mathbf S\setminus\{C_1\}$ whenever $F\circ\to C_2$ and $C_1\leftrightarrow C_2$ in $H$ and $\langle U,F,C_2\rangle$ is uncovered. Since $C_1$ and $C_2$ are adjacent, any reported walk has at least two internal vertices. There are $O(n^3)$ transitions per start and at most $n$ starts, giving $O(n^4)$ time.

Consider any walk $\langle C_1,F_1,\ldots,F_k,C_2\rangle$ reported by this search in the underlying PAG $\mathcal P$. The vertices $F_1,\ldots,F_k$ lie in one connected circle component. This component is chordal by Def.~\ref{def: partial mixed graph adaptive} and contains every adjacency between its vertices, as shown in the proof of Lemma~\ref{lem:tail-joint-extension} in App.~\ref{app:joint-tails}. In a chordal graph, every uncovered path $\langle F_1,\ldots,F_k\rangle$ is minimal (has no chord): if some nonconsecutive vertices $F_i$ and $F_j$ ($i<j-1$) were adjacent, choosing such a pair with $j-i$ minimal would give $j-i\ge 3$ (as the path is uncovered), so $\langle F_i,F_{i+1},\ldots,F_j,F_i\rangle$ would form a chordless cycle of length at least four. If an internal vertex repeats, a shortest segment between two occurrences has at least four edges because all consecutive triples are uncovered. Omitting the repeated last vertex of that segment gives an uncovered path with adjacent endpoints, contradicting that every uncovered path in this chordal graph is minimal. Thus the internal vertices form a minimal path, disjoint from $\mathbf S$.

It remains to exclude edges from an outer vertex to a nonconsecutive internal vertex. Suppose $C_1\sim F_j$ for the least $j>1$. Then $j\ge3$ and $C_1\not\sim F_{j-1}$. If either $C_1F_1$ or $C_1F_j$ is a circle edge in $\mathcal P$, then $C_1$ belongs to the circle component of the internal vertices. Hence the uncovered path $\langle C_1,F_1,\ldots,F_j\rangle$ lies in the same chordal circle component, so its endpoints cannot be adjacent. Otherwise $\mathcal P$ has $F_1\circ\!\to C_1$, since $H$ refines $\mathcal P$. An arrowhead at $F_j$ on $C_1F_j$, or a tail at $C_1$ and a circle at $F_j$, would imply $C_1\sim F_{j-1}$ by balance applied to $C_1,F_j,F_{j-1}$. An undirected $C_1F_j$ would fix a tail at $F_j$ on $F_jF_{j-1}$ by $\mathcal R_6$. Hence $F_jC_1$ permits a step toward $C_1$ on a possible directed path. The path $\langle F_1,\ldots,F_j,C_1\rangle$ is uncovered and $F_2\not\sim C_1$, so $\mathcal R_9$ would orient $F_1\to C_1$ in $\mathcal P$, contrary to the circle at $F_1$. The same argument from $C_2$ excludes all extra edges at that end. Thus $C_1C_2$ is the only adjacency between nonconsecutive vertices. Conversely, every unbridged path with the specified outer and internal vertices satisfies all the search tests.

We can share the path searches used in Def.~\ref{def:joint-prior-simple} among all choices of $\mathbf P$ for a fixed ordered pair $(X,V)$. We put $\mathbf U=\mathbf U_X(V)$. For each start $C_1\notin\mathbf U$, we run the same search with internal vertices in $\mathbf U$ and record each reported $C_2\notin\mathbf U$. The table thus records the pairs $\{C_1,C_2\}$ for which there is an unbridged path relative to that pair with all its vertices in $\mathbf U$. There are $O(n)$ starts, each taking $O(n^3)$ time. Thus the table costs $O(n^4)$ time per $(X,V)$ and $O(n^6)$ time over all such pairs.

For an implication $\mathbf P\Rightarrow_X V$, we put $\mathbf E=\mathbf P\cup\mathcal A_X\cup\{X\}$. We test condition (a) directly. If $\mathbf U\cap\mathbf E\ne\varnothing$, condition (b) holds. Otherwise all of $\mathbf E$ lies outside $\mathbf U$, so condition (c) holds exactly when some pair of distinct vertices of $\mathbf E$ is marked in the table for $(X,V)$. This last test takes $O(n^2)$ time by enumerating endpoint pairs. There are $O(d_X^3)$ implications at $X$ and $O(n^4)$ in total. Thus building the tables and testing all implications takes $O(n^6)$ time and $O(n^4)$ stored entries on a fixed graph.

To compute $\mathcal{J}_X(\mathbf S)$, for each implication $\mathbf P\Rightarrow_X V$ we track how many vertices of $\mathbf P$ have not yet been added (initially $|\mathbf P|\in\{1,2\}$), and link each vertex in $\mathbf P$ to that implication. Starting from an empty set, we insert the vertices of $\mathbf S\cup\mathcal A_X$ one at a time. Whenever a new vertex is inserted, we reduce the count by one for each linked implication and insert its implied vertex $V$ once the count reaches zero (if $V$ is not already in the set). Each vertex is added at most once and each implication is processed at most twice. Thus computing $\mathcal{J}_X$ takes $O(d_X^3)$ time. It then takes $O(n^4)$ time to compute $\mathbf{O}_X,\mathbf{W}_X$ and check for a local conflict. After preprocessing, we use $b(n)=O(n^4)$ as a common worst-case upper bound on the time to compute $\mathcal J_X$ or check for a local conflict.

For $\mathcal R_{4}$, consider a candidate edge $BR$, where we look for a discriminating path for $B$ ending at $R$. We search among the parents of $R$, using only the bi-directed edges between them. We start at a parent with an incoming arrowhead from a vertex nonadjacent to $R$. The search needs to reach a parent with an arrowhead at that parent on its edge to $B$. A shortest path between such parents gives the internal collider subpath of a discriminating path for $B$.

\subsubsection{Applying all rules until no circle can be oriented}
\begin{center}
\begin{tabular}{@{}p{.39\linewidth}p{.57\linewidth}@{}}
\toprule
Rule or component & Cost per scan or target query\\
\midrule
Local implication tables & $O(n^6)$ per scan\\
$\mathcal R_{1}$, $\mathcal R_{2}$, $\mathcal R_{12}$ & $O(n^3)$ per scan\\
$\mathcal R_{3}$, $\mathcal R_{11}$, $\mathcal R_{13}$ & $O(n^4)$ per scan\\
$\mathcal R_{4}$ & $O(n^4)$ per scan\\
$\mathcal R_{15}\mathrm{(i)}$ & $O(n^4)$ per scan after local preprocessing\\
$\mathcal R_{15}\mathrm{(ii)}$ & $O(n^7)$ per scan after preprocessing\\
$\mathcal R_{16}\mathrm{(i)}$, all endpoints & $O(n^6)$ per scan after preprocessing\\
$\mathcal R_{16}\mathrm{(ii)}$, all endpoints & $O(n^7)$ per scan after preprocessing\\
\bottomrule
\end{tabular}
\end{center}
For a rule on three or four vertices, we enumerate the corresponding vertex tuples. For $\mathcal R_{4}$, for each candidate edge $BR$, we search among the parents of $R$ joined by bi-directed edges as described above. For $\mathcal R_{15}\mathrm{(ii)}$, there are at most $O(n^3)$ choices of the target edge and the vertex $X$ at which we test for a local conflict. We use the stored sets to obtain $\mathbf{F}_X(\{A\})$ and check condition (b), then check for a local conflict. Thus all target edges and choices of $X$ together require at most $O(n^3)$ local-conflict tests.

\begin{proof}[Proof of Proposition~\ref{prop:core-total-complexity}]
For a fixed graph, we compute the forward-forcing reachability sets and the local arrowhead tables in $O(n^6)$ time and store $O(n^4)$ entries. Checking all applications of $\mathcal R_{15}\mathrm{(ii)}$ takes $O(n^7)$ time. Checking $\mathcal R_{16}\mathrm{(i)}$ at every endpoint takes $O(n^2b(n))=O(n^6)$.

For $\mathcal R_{16}\mathrm{(ii)}$, we enumerate $U,V,X,F,R$ and check the conditions of Def.~\ref{def:simple-return} using the stored ancestor sets. There are $O(n^5)$ choices. For each target edge and vertex $X$, we collect the vertices $F$ and the first neighbors of the stored forward-forcing walks to them. There are $O(n^3)$ choices of the target edge and $X$, and we make one local-conflict query costing $b(n)=O(n^4)$ for each choice. Hence this part takes $O(n^7)$ time per scan. The remaining rules on a fixed number of vertices take at most $O(n^4)$ time. Rule $\mathcal R_{16}\mathrm{(i)}$ also implies the conclusions of $\mathcal R_{5}$-$\mathcal R_{10}$.

A scan therefore takes $O(n^7)$ time. Each successful scan orients at least one circle. There are at most $2m$ such scans and one final scan that finds no applicable rule. Orienting the circles specified by BK takes at most $O(m)$ time. Since $m\ge1$, the total time is $O(mn^7)$, and we store $O(n^4)$ entries. If $m=0$, we return the input graph since it has no circles.
\end{proof}

\section{Proofs for Section~\ref{sec:multi-tail-scope}}
The proof uses the local transformation results recalled in App.~\ref{app:local-transform}. To satisfy tails at multiple vertices, we first find a suitable orientation order and use it to construct MAGs satisfying the tail requirements (Apps.~\ref{app:general-tail-completeness} and~\ref{app:joint-tails}). This yields completeness in App.~\ref{app:tail-completeness-proof}. We examine the input condition in Remark~\ref{prop:general-pmg-tail-hard} separately in App.~\ref{app:general-tail-scope}.

\subsection{Local transformation results}\label{app:local-transform}
Consider a complete local structure at $X$ that agrees with the marks already specified in $\mathbb M_0$. Let $\mathbf{D}\subseteq\mathcal{C}_X(\mathbb M_0)$ be the set of neighbors whose circles at $X$ in $\mathbb M_0$ become arrowheads in this structure. The other circles at $X$ become tails. Thus $\mathbf{J}_{\mathbf{D}}=\mathcal{A}_X(\mathbb M_0)\cup \mathbf{D}$ also includes the original arrowheads. We say that $\mathbf{D}$ is valid for $\mathbb M_0$ if
\[
\exists\mathcal M\in\mathbf{M}(\mathbb M_0):
\mathcal{A}_X(\mathcal M)=\mathcal{A}_X(\mathbb M_0)\cup \mathbf{D}.
\]

To test whether $\mathbf D$ is valid, we first find $X$ and the vertices connected to $X$ by the undirected edges implied by the proposed local structure. These vertices form $\mathbf Z_{\mathbf D}$. If the initial check below passes, we find the possible descendants of $\mathbf Z_{\mathbf D}$ in $\mathbb M_0[-\mathbf D]$ and use the condition on circle paths given below.

\begin{myDef}[Regions of a local transformation and bridgedness]
\label{def:bridged}
Let $\mathbf{Z}_{\mathbf{D}}$ consist of $X$ and every vertex with a tail-circle path $V-\circ\cdots-\circ V'-\circ X$ in $\mathbb M_0$ with $V'\notin \mathbf{D}$. We first check whether $\mathbf{Z}_{\mathbf{D}}=\{X\}$ or $\mathbf{J}_{\mathbf{D}}=\varnothing$. If neither holds, $\mathbf{D}$ is invalid, because the tail specified at $X$ on $V'X$ makes that edge undirected while $\mathbf{J}_{\mathbf{D}}$ requires an arrowhead at $X$. If either holds, then $\mathbf{Z}_{\mathbf{D}}\cap\mathbf{D}=\varnothing$, and we define
\[
 \mathbf{W}_{\mathbf{D}}=\mathbf{PossDe}(\mathbf{Z}_{\mathbf{D}},\mathbb M_0[-\mathbf{D}]),\qquad
 \mathbf{F}_V=\{T\in \mathbf{D}\cup \mathbf{Z}_{\mathbf{D}}:T\ast\!-\!\circ V\text{ in }\mathbb M_0\}
 \quad(V\in \mathbf{W}_{\mathbf{D}}\setminus \mathbf{Z}_{\mathbf{D}}).
\]
An induced subgraph on vertices disjoint from $\mathbf S$ is \emph{bridged relative to $\mathbf S$} if on every minimal circle path $\langle V_0,\ldots,V_k\rangle$, the sets $\mathbf S_i=\{T\in\mathbf S:T\ast\!-\!\circ V_i\}$ satisfy $\mathbf S_0\subseteq\cdots\subseteq\mathbf S_p\supseteq\cdots\supseteq\mathbf S_k$ for some index $p\in\{0,\ldots,k\}$. The condition holds trivially for a path of length zero. Vertices in different circle components impose no condition.
\end{myDef}
If $\mathbf{D}$ is valid for $\mathbb M_0$ and $\mathbf{J}_{\mathbf{D}}\ne\varnothing$, the initial check implies $\mathbf{Z}_{\mathbf{D}}=\{X\}$. Lemma~\ref{lem:bk-region} shows that $\mathbf{W}_{\mathbf{D}}=\mathbf{De}(X,\mathcal M)$ for every MAG $\mathcal M$ consistent with $\mathbb M_0$ and the complete local structure represented by $\mathbf{D}$. The set $\mathbf{F}_V$ records which vertices in $\mathbf{D}\cup \mathbf{Z}_{\mathbf{D}}$ are adjacent to $V$ at a circle mark. When the induced subgraph is bridged, the sets $\mathbf F_{V_i}$ along each minimal circle path satisfy $\mathbf F_{V_0}\subseteq\cdots\subseteq\mathbf F_{V_p}\supseteq\cdots\supseteq\mathbf F_{V_k}$ for some index $p$. This condition allows us to orient the component without introducing an unshielded collider. An unbridged path (Def.~\ref{def:unbridged path}) violates this condition.

\begin{lemma}
\label{thm: local complete}
We use the following results of \citet{conf/icml/WangDZ24,conf/icml/WangDZ25} for PMGs compatible with local transformations.
\begin{enumerate}[label=\textnormal{(\roman*)}]
\item The set $\mathbf{D}$ is invalid if it fails the initial check in Def.~\ref{def:bridged}. If $\mathbf{D}$ passes the check, it is valid if and only if
\[
\begin{gathered}
 \mathbf{W}_{\mathbf{D}}\cap\mathbf{Pa}(\mathbf{D},\mathbb M_0)=\varnothing,\qquad \mathbb M_0[\mathbf{D}]\text{ is complete},\\
 \mathbb M_0[\mathbf{W}_{\mathbf{D}}\setminus \mathbf{Z}_{\mathbf{D}}]\text{ is bridged relative to }\mathbf{D}\cup \mathbf{Z}_{\mathbf{D}}.
\end{gathered}
\]
For valid $\mathbf{D}$, the complete local transformation below gives a complete PMG $\mathbb M_{\mathbf D}$ compatible with local transformations. It represents exactly the MAGs consistent with $\mathbb M_0$ that have this local structure \citep[Theorems~1 and 2 and Algorithm~2]{conf/icml/WangDZ24}.
\item In a PMG compatible with local transformations, we can shorten any possible directed path to a minimal possible directed path with the same endpoints by deleting vertices from the original path \citep[proof of Lemma~3]{conf/icml/WangDZ24}. If the original path avoids $\mathbf{D}$, the shortened path also avoids $\mathbf{D}$.
\item If a minimal circle path is not bridged relative to a clique $\mathbf{S}$, and none of its vertices is an ancestor of $\mathbf{S}$ in the PMG compatible with local transformations, it has an unbridged subpath relative to $\mathbf{S}$ \citep[Appendix~D, Proposition~3]{conf/icml/WangDZ25}.
\item The final phase only changes $U\circ\!\to V$ or $U-\circ V$ to $U\to V$ \citep[Lemma~22]{conf/icml/WangDZ24}. The circle-phase path used below is proved separately in Lemma~\ref{lem:bk-circle-phase-path}.
\end{enumerate}
\end{lemma}

\begin{myDef}[Complete local transformation]\label{algo:update PMG}
For a valid $\mathbf{D}$, the update has three phases.
\begin{enumerate}[label=\textnormal{(\arabic*)}]
\item For $K\in \mathbf{W}_{\mathbf{D}},T\in \mathbf{D}$ with $K\circ\!-\ast T$, replace the circle at $K$ by an arrowhead. Replace circles between vertices of $\mathbf{Z}_{\mathbf{D}}$ by tails, and replace a circle at $Z$ on $ZK$ by a tail when $Z\in \mathbf{Z}_{\mathbf{D}}$, $K\in \mathbf{W}_{\mathbf{D}}\setminus \mathbf{Z}_{\mathbf{D}}$.
\item In the circle component induced by $\mathbf{W}_{\mathbf{D}}\setminus \mathbf{Z}_{\mathbf{D}}$, orient a circle at $V_l$ on $V_lV_j$ as a tail if $\mathbf{F}_{V_l}\setminus\mathbf{F}_{V_j}\ne\varnothing$, or if the sets are equal and some $V_m\not\sim V_j$ in that region has $V_m-\!\ast V_l\circ\!-\ast V_j$. Repeat these circle-phase updates until no mark can be changed.
\item Close under $\mathcal R_{1}$-$\mathcal R_{3}$, $\mathcal R_{4}$, $\mathcal R_{5}$-$\mathcal R_{10}$ and the outgoing case of $\mathcal R_{12}$ (orienting $V-\!\circ W$ as $V\to W$ whenever $U\ast\!\to V$). The final phase is the one in Algorithm~2 of \citet{conf/icml/WangDZ24}, whose additional rule is numbered $\mathcal R_{11}$ in \citet{conf/icml/WangDZ24}.
\end{enumerate}
We compute each set $\mathbf F_V$ in $\mathbb M_0$ and keep it fixed throughout the update. Denote the resulting PMG by $\mathbb M_{\mathbf D}$.
\end{myDef}

\begin{lemma}
\label{lem:bk-region}
For valid $\mathbf{D}$ with $\mathbf{J}_{\mathbf{D}}\ne\varnothing$, $\mathbf{Z}_{\mathbf{D}}=\{X\}$ and every $\mathcal{M}\in\mathbf{M}(\mathbb M_{\mathbf D})$ satisfies
\begin{equation}
 \mathbf{De}(X,\mathcal{M})=\mathbf{W}_{\mathbf{D}}.\label{eq:bk-exact-region}
\end{equation}
\end{lemma}
\begin{proof}
Validity and $\mathbf{J}_{\mathbf D}\ne\varnothing$ imply $\mathbf{Z}_{\mathbf D}=\{X\}$ by the initial check in Def.~\ref{def:bridged}. Thus $\mathbf{W}_{\mathbf D}$ is the set of possible descendants of $X$ in $\mathbb M_0[-\mathbf D]$. The MAGs in $\mathbf M(\mathbb M_{\mathbf D})$ are exactly those that have the complete local structure represented by $\mathbf{D}$ in $\mathbb M_0$. Applying \citet[Lemma~4]{conf/icml/WangDZ24} at $X$ with $C=\mathbf D$ proves \eqref{eq:bk-exact-region}.
\end{proof}

\begin{lemma}
\label{lem:bk-circle-phase-path}
Let $\mathbf{D}$ represent a valid complete local structure at $X$. If the circle phase introduces a tail at $F_1$ on $F_1F_0$, then there is an original minimal circle path
\[
 \langle F_m,\ldots,F_1,F_0\rangle
 \quad\text{in }\mathbb M_0[\mathbf{W}_{\mathbf{D}}\setminus \mathbf{Z}_{\mathbf{D}}],\qquad m\ge1,
\]
such that
\[
 \mathbf{F}_{F_m}\supsetneq
 \mathbf{F}_{F_{m-1}}=\cdots=\mathbf{F}_{F_0}.
\]
After the circle phase, each edge $F_iF_{i-1}$, $1\le i\le m$, has a tail at $F_i$. If $\mathbf J_{\mathbf D}=\mathcal A_X(\mathbb M_0)\cup\mathbf D\ne\varnothing$, every MAG represented by $\mathbb M_{\mathbf D}$ contains $F_m\to\cdots\to F_0$.
\end{lemma}
\begin{proof}
We follow the earlier updates as in the proof of \citet[Lemma~8]{conf/icml/WangDZ24}. First consider the triggering edge $V_m-\!\ast V_l$ with $V_m\not\sim V_j$. Its tail cannot be an input tail. If the mark at $V_l$ on $V_mV_l$ is a circle or an arrowhead, the balance condition implies $V_m\sim V_j$. If it is a tail, completeness and $\mathcal R_{6}$ exclude the target circle. The first phase introduces tails only at vertices in $\mathbf Z_{\mathbf D}$, so an earlier update in the circle phase adds this tail on an original circle edge. We trace these circle-phase updates backwards across edges with equal $\mathbf F$ sets until we reach an edge $F_mF_{m-1}$ where $\mathbf F_{F_m}\supsetneq\mathbf F_{F_{m-1}}$ (oriented by the first condition of phase~(2) in Def.~\ref{algo:update PMG}). This identifies the minimal path and the source tail on each edge.

If $\mathbf J_{\mathbf D}\ne\varnothing$, by Lemma~\ref{lem:bk-region}, every path vertex is a proper descendant of $X$. Each vertex then has an incoming arrowhead, so the source tail makes the edge directed.
\end{proof}

\begin{lemma}[Localization of new marks]
\label{lemma:new arrowheads}
If $\mathbf J_{\mathbf D}\ne\varnothing$, no update introduces an undirected edge. At each stage of the transformation, the new arrowheads and tails satisfy 
\begin{equation}\label{eq:bk-localization}
\begin{aligned}
&\text{if a new arrowhead is added at } U, \text{ then } U\in \mathbf W_{\mathbf D}, \\
&\text{if a new tail is added at } U\notin \mathbf W_{\mathbf D}, \text{ then it is on an edge } U\to V \text{ with } V\in \mathbf W_{\mathbf D}.
\end{aligned}
\end{equation}
\end{lemma}
\begin{proof}
Set $\mathbf{W}=\mathbf{W}_{\mathbf{D}}$. We first show that for any edge $UV$ at any stage of the transformation,
\begin{equation}
\text{if } U\to V \text{ or } U-\!\circ V \text{ holds with } U\in\mathbf W, \text{ then } V\in\mathbf W.
\label{eq:W-closure}
\end{equation}

The original edge can extend the possible directed path used to reach its source. We need to rule out $V\in \mathbf{D}$. Suppose $\mathbf{D}\ne\varnothing$. Then $\mathbf{Z}_{\mathbf{D}}=\{X\}$, and by Lemma~\ref{lem:bk-region} either $U=X$ or $U$ is a descendant of $X$ in every MAG represented by $\mathbb M_{\mathbf D}$. In such a MAG, the edge $UV$ must be $U\to V$. Thus $V\in \mathbf{D}$ contradicts the arrowhead at $X$ on $XV$. When $\mathbf{D}=\varnothing$, no vertex is excluded. We use \eqref{eq:W-closure} repeatedly below.

By Def.~\ref{algo:update PMG}, the first two phases add arrowheads and tails only at vertices in $\mathbf W$. Thus, \eqref{eq:bk-localization} holds in both phases. Suppose $\mathbf J_{\mathbf D}\ne\varnothing$. Then $X$ has an incoming arrowhead in every MAG represented by $\mathbb M_{\mathbf D}$. By Lemma~\ref{lem:bk-region}, every other vertex in $\mathbf W$ is a proper descendant of $X$ in each such MAG and therefore also has an incoming arrowhead. No vertex in $\mathbf W$ can then belong to an undirected edge in any such MAG. Thus the first two phases introduce no undirected edge, and the last phase only produces directed edges.

We now prove the conclusions by induction on the rule applications in the last phase. The input PMG $\mathbb M_0$ is compatible with local transformations, so it is already closed under the sound rules. Each rule that first applies in the last phase must therefore use a newly non-circle mark. By \citet[Lemma~22]{conf/icml/WangDZ24}, the only changes in this phase are from circle-arrowhead or tail-circle edges to directed edges. A new arrowhead therefore completes $T-\circ R$. Rules $\mathcal R_{1}$ and $\mathcal R_{4}$ require a circle at the source, so they can add only a tail in this phase. The remaining rules that can add an arrowhead are $\mathcal R_{2}$, $\mathcal R_{3}$, and the outgoing case of $\mathcal R_{12}$. For $\mathcal R_{12}$, the new incoming arrowhead or source tail gives $R\in\mathbf{W}$ by the induction hypothesis and \eqref{eq:W-closure}. For $\mathcal R_{3}$, the premise requires a new collider arrowhead at $R$.

For $\mathcal R_{2}$, suppose the tail at $T$ on $T-\circ R$ is new. If $T\notin\mathbf W$, the second part of the induction hypothesis would require an arrowhead at $R$, where the mark is still a circle. Thus $T\in\mathbf W$, and \eqref{eq:W-closure} gives $R\in\mathbf W$. Suppose this tail is original and the premise is $T\to U\ast\!\to R$. The arrowhead at $R$ must be new. If it is original, the balance condition applied to $U\ast\!\to R\circ\!-\ast T$ in the input implies an arrowhead at $T$ on $TU$, a contradiction. For the premise $T\ast\!\to U\to R$, a new arrowhead at $U$ or $R$, or a new source tail on $UR$, implies $R\in \mathbf{W}$. If all these marks are original, $\mathcal R_{2}$ already applies in the input.

We next consider new tails. In $\mathcal R_{1}$ the incoming arrowhead at the middle vertex of the triple must be new. In $\mathcal R_{6}$ the undirected edge in the premise must be new. The vertices at which these rules introduce tails therefore belong to $\mathbf{W}$. For $\mathcal R_{7}$, a new premise $T-\circ U$ must use a new source tail. The second part of the induction hypothesis rules out $T\notin \mathbf{W}$ because the mark at $U$ is still a circle. By~\eqref{eq:W-closure}, $U\in \mathbf{W}$. $\mathcal R_{5}$ cannot first apply in this phase because its premise uses only circles and nonadjacencies, all of which are already present in the input.

For $\mathcal R_{4}$, a new collider arrowhead at a parent of the target or a new mark on a parent edge implies that the target belongs to $\mathbf{W}$. For $\mathcal R_{8}$, consider $A\to B\to R$ or $A-\circ B\to R$ together with $A\circ\!\to R$. If the source tail on $AB$ or the arrowhead at $B$ is new, then $B\in\mathbf{W}$ by the induction hypothesis and \eqref{eq:W-closure}, which in turn implies $R\in\mathbf{W}$. A new source tail on $BR$ or a new arrowhead at $R$ likewise gives $R\in\mathbf{W}$. Otherwise all these marks are original, so $\mathcal R_{8}$ already applies in the input. For $\mathcal R_{9}$, the possible directed path is already present in the input, so the target arrowhead must be new. $\mathcal R_{10}$ also requires a new target arrowhead or a new mark on a parent edge. By induction and \eqref{eq:W-closure}, the targets for $\mathcal R_{9}$ and $\mathcal R_{10}$ belong to $\mathbf{W}$. This proves the induction for all rules that introduce tails.
\end{proof}

\begin{lemma}\label{bk:lem:tco}
If $U\mathbin{-\!\circ} V$ is in $\mathbb M_0$, neither endpoint has an original incoming arrowhead.
\end{lemma}
\begin{proof}
Suppose an endpoint has an incoming arrowhead in $\mathbb M_0$. The ancestral property excludes an undirected $UV$ in every consistent MAG. The tail at $U$ is fixed, so every consistent MAG contains $U\to V$. By the complete property of $\mathbb M_0$, the circle at $V$ can be a tail in some consistent MAG. This is a contradiction.
\end{proof}

Set $\mathbf{F}_0=\{V:\mathcal{A}_V(\mathbb M_0)=\varnothing\}$. If $X\in \mathbf{F}_0$, let $\mathbf{K}$ be its connected component in the skeleton of $\mathbb M_0[\mathbf{F}_0]$, using all skeleton edges.
\begin{lemma}\label{bk:thm:component}
For any $\mathcal{M}\in\mathbf{M}(\mathbb M_0)$, replace every endpoint at a vertex of $\mathbf{K}$ by a tail and leave all endpoints outside $\mathbf{K}$ unchanged. The resulting $\rho_{\mathbf{K}}(\mathcal{M})$ belongs to $\mathbf{M}(\mathbb M_0)$. In particular, it satisfies every tail-only BK at $X$ and leaves all marks at vertices outside $\mathbf{K}$ unchanged.
\end{lemma}
\begin{proof}
Consider the edges between $\mathbf{K}$ and the remaining vertices. By the definition of a connected component, no edge joins $\mathbf{K}$ to $\mathbf{F}_0\setminus \mathbf{K}$. Suppose $U\in \mathbf{K}$ is adjacent to $V\notin \mathbf{F}_0$. We show that the mark at $V$ is a fixed arrowhead in $\mathbb M_0$. If the mark at $V$ is a circle, the balance condition implies an arrowhead at $U$. If it is a tail, the completeness condition allows an undirected edge containing $V$ despite the incoming arrowhead at $V$. Both cases are impossible. Thus, after applying $\rho_{\mathbf{K}}$, every edge within $\mathbf{K}$ is undirected. Every edge between $\mathbf{K}$ and $\mathbf V(\mathbb M_0)\setminus\mathbf K$ points out of $\mathbf{K}$, and the graph outside $\mathbf{K}$ is unchanged.

The resulting graph is ancestral. There is no incoming arrowhead at any vertex in $\mathbf{K}$. A directed or almost directed cycle can therefore occur only in the unchanged graph outside $\mathbf{K}$. Suppose the resulting graph has an inducing path between two nonadjacent vertices. Every internal collider lies outside $\mathbf{K}$, and its ancestral path cannot reach a vertex in $\mathbf{K}$. The inducing path and the ancestral connections then also occur in $\mathcal{M}$. This contradicts the maximality of $\mathcal{M}$.

To prove Markov equivalence, we use the characterization by minimal collider paths in \citet{zhao2005markov}. The internal arrowheads of each minimal collider path are invariant in the underlying MEC and occur in its PAG. Thus none of the internal vertices lies in $\mathbf{F}_0$ or $\mathbf{K}$, so these paths are unchanged. Removing arrowheads cannot create a collider path. Any collider path that remains and is not minimal in the original graph still contains its original minimal collider subsequence. Therefore the skeleton and minimal collider paths are unchanged. There is no original arrowhead at any vertex of $\mathbf{K}$, so the transformation keeps all non-circle marks of $\mathbb M_0$. Hence $\rho_{\mathbf{K}}(\mathcal{M})\in\mathbf{M}(\mathbb M_0)$, as claimed.
\end{proof}

\begin{lemma}
\label{lem:bk-compatible-simultaneous-tails}
Let $\mathbb M$ be a PMG compatible with local transformations and let $X$ be a vertex. There is a MAG consistent with $\mathbb M$ that has a tail wherever $\mathbb M$ has a circle at $X$. Consequently, a collection of tail requirements at $X$ is possible in $\mathbf{M}(\mathbb M)$ if and only if none of the required endpoints is a fixed arrowhead of $\mathbb M$.
\end{lemma}
\begin{proof}
Suppose first that $X$ has no fixed incoming arrowhead. By Lemma~\ref{bk:thm:component}, we can take any MAG consistent with $\mathbb M$ and transform it, using $\mathbb M$ as the input, to obtain a tail at every endpoint at $X$.

Now suppose $X$ has a fixed incoming arrowhead. By Lemma~\ref{bk:lem:tco}, no tail-circle edge of $\mathbb M$ contains $X$. A circle at $X$ thus lies on a circle edge or on $X\circ\!\to Y$. We choose a perfect elimination order of the chordal circle component with $X$ last and orient each circle edge from the later vertex to the earlier vertex, so $X$ is a source and no new unshielded collider is introduced. We complete the other circle components in the same way and orient the remaining circle-arrowhead and tail-circle edges as directed edges. The constructive property of $\mathbb M$ ensures a consistent MAG with tails at all the circles at $X$.

Every consistent MAG retains all fixed marks of $\mathbb M$, so no consistent MAG can have a tail at an endpoint that is a fixed arrowhead in $\mathbb M$. Conversely, if none of the required endpoints is a fixed arrowhead in $\mathbb M$, each is either a fixed tail or a circle in $\mathbb M$; the MAG constructed above retains every fixed tail and has a tail at every circle at $X$, which proves the last claim.
\end{proof}

\begin{lemma}
\label{lem:bk-first-step-blockage}
Let $H$ be a consistent refinement of $\mathbb M_0$, closed under $\mathcal R_{1}$, $\mathcal R_{6}$ and $\mathcal R_{7}$. Let $p=\langle V_0,V_1,\ldots,V_k\rangle$ be forward-forcing in $\mathbb M_0$. If $p$ is not forward-forcing in $H$, then
\[
 \Mark_H(V_0,V_1)=\mathrm h
 \quad\text{or}\quad
 \Mark_H(V_1,V_0)=\mathrm t.
\]
Consequently, if the first step remains possibly directed in $H$, every such walk remains forward-forcing in $H$. Hence
\[
 \mathbf{U}_{V_0}^{\mathbb M_0}(V_1)\subseteq
 \mathbf{U}_{V_0}^{H}(V_1).
\]
\end{lemma}
\begin{proof}
The graph $H$ keeps all nonadjacencies and original source tails. Thus a step can fail the forward-forcing condition only if its source acquires an arrowhead or its target acquires a tail.

Suppose an internal source mark at $V_i$ becomes an arrowhead. The original triple is uncovered. An arrowhead at $V_i$ on $V_{i-1}V_i$ creates a new unshielded collider. If that mark is still a circle, $\mathcal R_{1}$ in the reverse direction orients it as a tail. Thus an arrowhead at an internal source implies a tail at $V_i$ on $V_{i-1}V_i$.

Suppose the mark at $V_{j+1}$ on $V_jV_{j+1}$ is a tail, with $j\ge1$. Consider the mark at $V_j$ on that edge. If it is a tail, the edge is undirected. The ancestral property excludes an incoming arrowhead at $V_j$, and $\mathcal R_{6}$ orients the mark at $V_j$ on $V_{j-1}V_j$ as a tail. If the mark is an arrowhead, the triple is uncovered and $\mathcal R_{1}$ in the reverse direction again implies a tail at $V_j$ on $V_{j-1}V_j$. If the mark is a circle, the triple is also uncovered. In that case $\mathcal R_{1}$ rules out an incoming arrowhead at $V_j$ on $V_{j-1}V_j$, and $\mathcal R_{7}$ changes an incoming circle into a tail.

Repeating this backward step decreases the index along $\langle V_0,\ldots,V_k\rangle$ by one each time (even if nonconsecutive vertices repeat), so it terminates at the first edge and yields either a tail at $V_1$ or an arrowhead at $V_0$ on $V_0V_1$.
\end{proof}

For a vertex $A$ in $H$, define
\[
 \mathbf{E}_A=\{V\in \mathcal{C}_A:\Mark_H(V,A)=\mathrm t\}.
\]
If we assume an arrowhead at $A$, every MAG consistent with $H$ that satisfies this assumption contains $V\to A$ for each $V\in\mathbf E_A$. These extra arrowheads do not necessarily follow from the local arrowhead implications.
\begin{lemma}
\label{lem:bk-tail-compatible-head-branch}
Let $\mathbb M_0$ be a PMG compatible with local transformations, and let $H$ be a consistent refinement of $\mathbb M_0$ that is closed under $\mathbf R$. For a set $\mathbf{S}$ of neighbors of $A$, suppose $\mathbf{Q}=\mathcal{J}_A(\mathbf{S})\ne\varnothing$ and the arrowheads requested by $\mathbf{S}$ lead to no local conflict at $A$ (Def.~\ref{def:r22r23-bad}).
Write $\mathbf{A}_0^A=\mathcal{A}_A(\mathbb M_0)$ and set
\[
 \mathbf{D}=(\mathbf{Q}\cup \mathbf{E}_A)\setminus \mathbf{A}_0^A.
\]
Then $\mathbf{D}$ represents a valid complete local structure at $A$ in $\mathbb M_0$. The neighbors whose edges to $A$ have arrowheads at $A$ are exactly $\mathbf{Q}\cup \mathbf{E}_A$. Let $\mathbb M_{\mathbf D}$ be the complete PMG compatible with local transformations obtained by applying the transformation. For every endpoint,
\begin{equation}
 \Mark_H(Y,Z)=\mathrm t
 \quad\Longrightarrow\quad
 \Mark_{\mathbb M_{\mathbf D}}(Y,Z)\ne\mathrm h.
 \label{eq:bk-tail-compatible-branch}
\end{equation}
The conclusion does not require $\mathbb M_{\mathbf D}$ to extend $H$. A newly fixed arrowhead of $H$ may still be absent from the PMG obtained by incorporating this local structure.
\end{lemma}
\begin{proof}
We call a mark original if it is a mark in $\mathbb M_0$. We verify that $\mathbf{D}$ is valid and then show \eqref{eq:bk-tail-compatible-branch}.

\paragraph{The local structure at $A$.}

Since condition (ii) does not hold, $\mathbf{Q}\cap\mathcal{T}_A=\varnothing$. Thus $\mathbf D\subseteq\mathcal C_A(\mathbb M_0)$ and agrees with each non-circle mark at $A$ in $H$. An undirected edge at $A$ in $H$ would satisfy condition (i), so no undirected edge in $H$ contains $A$. For each $V\in \mathbf{E}_A$, $\mathcal R_{12}$ in $H$ excludes incoming arrowheads at both $A$ and $V$ in $H$. In particular, $V$ has no original parent. By $\mathcal R_{7}$, $\mathbf{E}_A$ is a clique. If one of its vertices is nonadjacent to a distinct vertex of $\mathbf{Q}$, the tail at that vertex of $\mathbf{E}_A$ would satisfy condition (i). Now consider two vertices in $\mathbf Q\cap\mathcal C_A(\mathbb M_0)$. Since $\mathbf Q\cap\mathcal T_A(H)=\varnothing$, each has either a circle or an arrowhead at $A$ in $H$. If they are nonadjacent and at least one still has a circle at $A$ in $H$ (i.e., belongs to $\mathcal C_A(H)$), then that vertex also belongs to $\mathbf O_A(\mathbf Q)$, so condition~(ii) of Def.~\ref{def:r22r23-bad} holds. If both already have arrowheads at $A$ in $H$, they form a forbidden new collider. Thus $\mathbf D$ is a clique.

Consider an original edge $V-\circ A$. A tail at $A$ in $H$ makes the edge undirected. If the mark at $A$ is an arrowhead, $V\in\mathbf{Q}$. If it is a circle, $V\in\mathbf{E}_A$. Thus each such $V$ belongs to $\mathbf{D}$, so $\mathbf{Z}_{\mathbf{D}}=\{A\}$. The set $\mathbf{D}$ passes the initial check in Def.~\ref{def:bridged}, and we write $\mathbf{W}=\mathbf{W}_{\mathbf{D}}=\PossDe(A,\mathbb M_0[-\mathbf{D}])$.

\paragraph{Possible descendants and excluded parents.}

For $Y\in \mathbf{W}\setminus\{A\}$, we take an original possible directed path avoiding $\mathbf{D}$ and shorten it to $p=\langle A,V,\ldots,Y\rangle$. The source mark of the first edge cannot be an arrowhead in $H$. A newly oriented arrowhead yields $V\in\mathbf{D}$, and an original arrowhead rules out the original path. If the mark at $V$ is a tail, a circle at $A$ gives $V\in\mathbf{E}_A\subseteq\mathbf{D}$ and a tail at $A$ makes the edge undirected. By Lemma~\ref{lem:bk-first-step-blockage}, $p$ remains forward-forcing in $H$ and $V\notin \mathbf{Q}$.

If a vertex in $\mathbf{W}\setminus\{A\}$ belongs to an undirected edge in $H$, $\mathcal R_{6}$ and the ancestral property block the arriving edge of $p$. Suppose $L\in\mathbf{W}\cap\mathbf{A}_0^A$. The path just constructed from $A$ to $L$ remains forward-forcing in $H$ and starts with a neighbor $V\notin\mathbf{Q}$. Since $L\in\mathbf{Q}$ and $L\in\mathbf{U}_A(V)$, condition (b) of Definition~\ref{def:joint-prior-simple} implies $\{L\}\Rightarrow_A V$. By the definition of $\mathbf{Q}$, we have $V\in\mathbf{Q}$, a contradiction. Thus $\mathbf{W}\cap\mathbf{A}_0^A=\varnothing$. Since we compute $\mathbf{W}$ after removing $\mathbf{D}$, we also have $\mathbf{W}\cap(\mathbf{Q}\cup\mathbf{E}_A)=\varnothing$.

We show that $\mathbf{W}\cap\Pa(\mathbf{D},\mathbb M_0)=\varnothing$. Suppose $F\in \mathbf{W}$ and that $F\to J$ is an original edge for some $J\in \mathbf{D}$. If $F=A$, this contradicts the original circle on $AJ$. If $J\in \mathbf{E}_A$, this contradicts the absence of an original parent of $J$. In the remaining case, $J\in \mathbf{Q}$. We append $F\to J$ to a path from $A,V$ to $F$ that remains forward-forcing in $H$. The tail at $F$ on $FJ$ allows us to append the step even if the triple is shielded. Thus $J\in\mathbf{U}_A(V)$ and hence $V\in \mathbf{Q}$, a contradiction.

We can also rule out an original directed path in the same way from $\mathbf{W}\setminus\{A\}$ to $\mathbf{D}$ by considering the first selected vertex on the path. An original directed path back to $A$ extends the forward-forcing walk back to $A$. We choose any $L\in\mathbf{Q}$, which exists since $\mathbf{Q}\ne\varnothing$. Condition (b) implies $\{L\}\Rightarrow_A V$, contradicting $V\notin\mathbf{Q}$. When we join the two walks at the starting vertex of the returning path, its first edge cannot go back to the immediately preceding vertex: the returning edge has a tail at its source in $H$, whereas the arriving edge has no tail at that vertex.

\paragraph{Bridgedness.}

It remains to show that the region is bridged. If it is unbridged, Lemma~\ref{thm: local complete} implies that there is a path of the form
\[
 C_1\leftarrow\!\circ F_1\circ\!-\!\circ\cdots
 \circ\!-\!\circ F_m\circ\!\to C_2,\qquad
 C_1\leftrightarrow C_2,\quad m\ge2,
\]
where $F_i\in \mathbf{W}\setminus\{A\}$ and the only nonconsecutive adjacency is $C_1C_2$. Neither outer vertex is $A$ because its edges to $\mathbf{D}$ have circles at $A$. Neither outer vertex belongs to $\mathbf{E}_A$ because those vertices have no original incoming arrowheads. Thus $C_1,C_2\in \mathbf{D}\cap \mathbf{Q}$. The original edges $AC_i$ are $A\circ\!\to C_i$. A circle at $C_i$ implies an arrowhead at $A$ on the other selected edge by the balance condition. A tail at $C_i$ is ruled out by Lemma~\ref{bk:lem:tco}.

We show that $A$ is adjacent to all $F_i$ or to none of them. Every edge $AF_i$ permits the direction away from $A$. If one of these edges has an original arrowhead at $F_i$ or is an original tail-circle edge, the balance condition propagates the adjacency along the circle path. Hence if there are both adjacent and nonadjacent vertices, every existing $AF_i$ is a circle edge. By chordality, the adjacent indices form an interval. Suppose $F_1$ is outside the interval, and let $i\ge2$ be its smallest index. Then the original path $\langle F_1,F_2,\ldots,F_i,A,C_1\rangle$ is uncovered and possibly directed, with $F_2\not\sim C_1$. $\mathcal R_{9}$ orients the circle on $F_1\circ\!\to C_1$ in $\mathbb M_0$, contradicting its completeness. Reversing the circle path leads to the same contradiction if the interval excludes the other end. Thus the claim holds.

Suppose $A$ is adjacent to all $F_i$. We have $F_i\in \mathbf{O}_A(\mathbf{Q})$ for each vertex since it is nonadjacent to at least one outer vertex. Since $F_i\in\mathbf O_A(\mathbf Q)$, the mark at $A$ on $AF_i$ is a circle or a tail. Since conflict (i) is absent, the mark at $F_i$ on $AF_i$ cannot be a tail. Thus $\langle A,F_i\rangle$ is forward-forcing and $F_i\in\mathbf{W}_A(\mathbf{Q})$. Suppose instead that $A$ is adjacent to none of them. We take a minimal possible directed path from $A$ to $F_1$ in $\mathbb M_0[-\mathbf{D}]$, and let $V$ be its first neighbor. We then join this path to the subpath from $F_1$ to the desired $F_i$, remove loops, and shorten it within the resulting set of vertices. The only neighbor of $A$ in this set is $V$. Thus the shortened paths start with $A,V$ and remain forward-forcing in $H$. Hence $\{F_1,\ldots,F_m\}\subseteq\mathbf{U}_A(V)$ with $V\notin \mathbf{Q}$.

If the two path marks at each $F_i$ are still circles in $H$, then $\langle F_1,\ldots,F_m\rangle$ is unbridged relative to $\mathbf Q\cup\{A\}$ in $H$, with outer vertices $C_1,C_2$. In the first case this path gives conflict (iii). In the second case all its vertices belong to $\mathbf U_A(V)$, contradicting Lemma~\ref{lem:bk-local-conditions-sound} for $V\notin\mathbf Q$. Otherwise, we choose a mark on the path that is a tail or an arrowhead in $H$. In the arrowhead case, $\mathcal R_{1}$ gives a tail in the opposite direction. We follow the direction of this tail toward an outer vertex. If the arriving mark is an arrowhead, $\mathcal R_{1}$ propagates the tail. If it is a circle, $\mathcal R_{7}$ propagates the tail, and $\mathcal R_{1}$ in the reverse direction excludes an opposite arrowhead. A tail at the end of the edge makes it undirected at an internal vertex. We have already ruled this out. Thus we obtain a forward-forcing suffix that starts with a tail in $H$ and reaches $C_1$ or $C_2$.

We append this suffix to the corresponding path from $A$ that remains forward-forcing in $H$ (either $\langle A,F_i\rangle$ or the path starting with $\langle A,V\rangle$). The tail at the source of the first edge of the suffix ensures that the joined walk is forward-forcing and cannot immediately go back to the preceding vertex. The resulting walk reaches $\mathbf{Q}$, so its first neighbor is in $\mathbf{Q}$ by \eqref{eq:bk-saturated-reach} in App.~\ref{app:jointly-implied-arrowheads}. In the first case this neighbor belongs to $\mathbf{O}_A(\mathbf{Q})$ and satisfies condition (ii). In the second case it is $V\notin\mathbf{Q}$. Both cases lead to a contradiction. Hence $\mathbf D$ is valid.

\paragraph{Compatibility with the tails of $H$.}

We now prove \eqref{eq:bk-tail-compatible-branch}. Every new arrowhead at $A$ agrees with the non-circle marks at that vertex in $H$. Suppose there is a new arrowhead at $Y\ne A$ in the initial phase. It is on $YC$, where $Y\in \mathbf{W}$ and $C\in \mathbf{D}$. Suppose $H$ has a tail at $Y$ on this edge. The mark at the other endpoint cannot be a tail because no undirected edge contains $Y$. We append the step $Y,C$ to a path from $A,V$ to $Y$ that is still forward-forcing in $H$. If $C\in\mathbf{Q}$, the walk reaches $\mathbf{Q}$, while if $C\in\mathbf{E}_A$, we append the step $C,A$ to return to $A$. By \eqref{eq:bk-saturated-reach} in App.~\ref{app:jointly-implied-arrowheads}, either walk implies $V\in\mathbf{Q}$, which contradicts the choice of $V$.

By \citet[Lemma~22]{conf/icml/WangDZ24}, a new arrowhead in the final phase completes an edge $T-\circ Y$, where $Y\ne A$. Every tail added in that phase is on an edge whose opposite arrowhead is already fixed, so the source tail on $TY$ is present at the start of the final phase. If the source tail is original, a tail at $Y$ in $H$ makes $Y\in \mathbf{W}\setminus\{A\}$ an endpoint of an undirected edge. If the tail at $T$ on $TY$ is added in phase~(1), then $T=A$. Now suppose $Y$ has a tail on $AY$ in $H$. Then $AY$ is undirected, $Y\in\mathbf{E}_A$, or $Y$ is a selected neighbor whose edge to $A$ has an arrowhead at $A$ in $H$, depending on the mark at $A$. Each case contradicts the fact that the edge is unselected and directed out of $A$.

Now suppose the tail at $T$ on $TY$ is added in the circle phase (phase~(2) of Def.~\ref{algo:update PMG}). By Lemma~\ref{lem:bk-circle-phase-path}, there is a path $\langle F_m,\ldots,F_1=T,F_0=Y\rangle$. We choose $C\in\mathbf{F}_{F_m}\setminus\mathbf{F}_{F_{m-1}}$. Then $C\in \mathbf{D}\cup\{A\}$ and $C\not\sim F_j$ for every $j<m$. A circle at $F_j$ in $\mathbb M_0$ gives $C\in\mathbf{F}_{F_j}$, contradicting the choice of $C$. An original arrowhead there propagates by the balance condition to $F_m$. An original tail makes $F_j\to C$ in every MAG represented by $\mathbb M_{\mathbf D}$, contradicting the ancestral property. Thus the extended path is minimal.

Since $C\in\mathbf F_{F_m}$, the mark at $F_m$ on $CF_m$ is a circle in $\mathbb M_0$. A tail at $C$ would give $C\rightcircle F_m\leftrightcircle F_{m-1}$ in $\mathbb M_0$, and the balance condition would then imply $C\sim F_{m-1}$, a contradiction. Thus the minimal path $\langle F_0,F_1,\ldots,F_m,C\rangle$ is forward-forcing in $\mathbb M_0$.

Suppose $H$ has a tail at $Y=F_0$ on $YT$, where $T=F_1$. Since $\mathbf J_{\mathbf D}=\mathbf Q\cup\mathbf E_A\ne\varnothing$, the new arrowhead at $Y$ gives $Y\in\mathbf W\setminus\{A\}$ by \eqref{eq:bk-localization}. As shown above, no undirected edge in $H$ contains $Y$, so the mark at $T$ on $YT$ cannot be a tail. The first step therefore remains possibly directed in $H$, and Lemma~\ref{lem:bk-first-step-blockage} implies that the entire path $\langle F_0,F_1,\ldots,F_m,C\rangle$ remains forward-forcing in $H$.

We append $\langle Y,T,\ldots,F_m,C\rangle$ to a path from $A$ to $Y$ that remains forward-forcing in $H$. The tail at $Y$ on $YT$ ensures that the joined walk is forward-forcing and cannot immediately go back to the vertex preceding $Y$. If the walk ends at $C\in\mathbf{E}_A$ outside $\mathbf{Q}$, we append the step $C,A$ using the tail at $C$ on $CA$. The resulting walk reaches $\mathbf{Q}$ or returns to $A$. By \eqref{eq:bk-saturated-reach} in App.~\ref{app:jointly-implied-arrowheads}, its first neighbor belongs to $\mathbf{Q}$, which contradicts the choice of the path from $A$ to $Y$. We have covered every new arrowhead, so no fixed tail of $H$ becomes an arrowhead in $\mathbb M_{\mathbf D}$. This proves \eqref{eq:bk-tail-compatible-branch}.
\end{proof}

\subsection{A chordal order satisfying tail constraints}\label{app:general-tail-completeness}

\begin{lemma}\label{lem:tail-chordal-order}
Let $G$ be a chordal undirected graph, and direct a subset of its edges, leaving the other edges unoriented. Suppose the directed part is acyclic, contains no unshielded collider, and has no unshielded triple $U\to V-W$ whose second edge is still unoriented. There is a DAG orientation of $G$ that preserves all directed edges and has no unshielded collider.
\end{lemma}
\begin{proof}
We use maximum cardinality search to obtain a topological order of the directed edges. Suppose the selected vertices form a topological prefix $\mathbf U$. We assign each unselected vertex a score equal to the number of its neighbors in $\mathbf U$, and choose an unselected vertex $V$ with maximum score. Suppose another unselected vertex $U$ satisfies $U\to V$. Then every $W\in\mathbf U$ adjacent to $V$ is also adjacent to $U$. To see this, suppose the two vertices are nonadjacent. The edge $WV$ cannot be $W\to V$, since this forms the unshielded collider $U\to V\leftarrow W$. It cannot be $V\to W$, since $\mathbf U$ is a topological prefix. If the edge is unoriented, the assumption on unshielded triples requires $V\to W$. Thus $U$ has at least as many selected neighbors as $V$ and also has maximum score.

If the chosen vertex has an unselected parent, we move to that parent. Each vertex reached has maximum score. Since the directed part is acyclic, we eventually reach a vertex with no unselected parent. Selecting it extends the topological prefix and satisfies the maximum cardinality search rule. We repeat this process until all vertices are selected. For a chordal graph, the reverse of this search order is a perfect elimination order \citep{tarjan1984chordality}. Thus, orienting each edge from the earlier to the later vertex yields a DAG with no unshielded collider. The order is topological, so it preserves the direction of every directed input edge.
\end{proof}

\subsection{Satisfying tails at several vertices simultaneously}\label{app:joint-tails}

\begin{lemma}\label{lem:tail-joint-extension}
Let $\mathbb M_0$ be a PMG compatible with local transformations. Let $H$ be a consistent refinement of $\mathbb M_0$, closed under $\mathbf R$. Let $\mathbb M'$ be a PMG compatible with local transformations that refines $\mathbb M_0$ in the same underlying MEC, and suppose that
\begin{equation}
 \Mark_H(U,V)=\mathrm t
 \quad\Longrightarrow\quad
 \Mark_{\mathbb M'}(U,V)\ne\mathrm h
 \qquad\text{for every endpoint }(U,V).
 \label{eq:tail-joint-no-opposite}
\end{equation}
Then there is a MAG consistent with $\mathbb M'$ that contains every fixed tail of $H$ simultaneously. It can moreover be chosen to have a tail at the source circle of every circle-arrowhead edge of $\mathbb M'$.
\end{lemma}
\begin{proof}
We first orient the circle components of $\mathbb M'$ that have a fixed incoming arrowhead. For the vertices with no fixed incoming arrowhead, we then apply Lemma~\ref{bk:thm:component}.

\paragraph{The circle components.}
Each circle component in a PMG compatible with local transformations is chordal and contains all edges between its vertices. To see the second claim, consider an edge between two vertices of a circle path. If the edge has an arrowhead, the balance condition propagates it backwards along the path and contradicts one of the circle edges. The balance condition gives the same contradiction if the edge is a tail-circle edge. An undirected edge contradicts the completeness condition by soundness of $\mathcal R_{6}$ at a circle on an adjacent edge. Hence every edge between vertices of the component is a circle edge. If the component has a fixed incoming arrowhead at one vertex, the balance condition implies a fixed incoming arrowhead at each of its vertices.

Consider such a component on the set of vertices $\mathbf S$. Suppose an undirected edge of $H$ contains $Z\in\mathbf S$. Since $H$ is consistent, $Z$ cannot have an incoming arrowhead. By closure under $\mathcal R_{6}$, every remaining circle at $Z$ must then be a tail. Thus all endpoints at $Z$ are tails in $H$. This contradicts the incoming arrowhead at $Z$ in $\mathbb M'$ and \eqref{eq:tail-joint-no-opposite}.

For each edge $UV$ of $\mathbb M'[\mathbf S]$, we require the direction $U\to V$ if $H$ has a tail at $U$ on $UV$. If the tails in $H$ required both $U\to V$ and $V\to U$, then $UV$ would be undirected in $H$, which we have excluded for edges with an endpoint in $\mathbf S$. We leave all other edges without a specified direction in this partial orientation.

Each edge of $\mathbb M'[\mathbf S]$ is a circle edge of $\mathbb M_0$. Thus an unshielded collider within $\mathbf S$ cannot occur in $H$. The arrowheads of any such collider are invariant in the underlying MEC, so they are already fixed in $\mathbb M_0$. We now show that the required directions satisfy the conditions of Lemma~\ref{lem:tail-chordal-order}.

First suppose the required directions form $U\to V\leftarrow W$ with $U\not\sim W$. The two marks at $V$ cannot be tails in $H$, since no undirected edge has an endpoint in $\mathbf S$. If $V$ has an incoming arrowhead in $H$, both edges must point into $V$ in every consistent MAG. This forms the excluded unshielded collider. Thus the two marks at $V$ are circles. Rule $\mathcal R_{7}$ makes one of them a tail, making that edge of $H$ undirected with an endpoint in $\mathbf S$. This is a contradiction.

Next suppose the required directions include $U\to V$, the edge $VW$ has no specified direction, and $U\not\sim W$. Then there is a tail at $U$ on $UV$ in $H$, and neither endpoint of $VW$ is a tail. If there were an arrowhead at $V$ on $VW$, then $UV$ could not be undirected in any consistent MAG, so the tail at $U$ would imply $U\to V$ and form the excluded unshielded collider with the arrowhead on $WV$. Thus the mark at $V$ on $VW$ is a circle. Depending on whether the mark at $V$ on $UV$ is an arrowhead or a circle, either $\mathcal R_{1}$ or $\mathcal R_{7}$ fixes a tail at $V$ on $VW$, so the required direction is $V\to W$.

Finally, suppose the directions contain a directed cycle and choose a vertex $Z$ on it. Each source mark on the cycle is a fixed tail in $H$ and no target mark is a tail. An incoming arrowhead at $Z$ makes the cycle directed in every consistent MAG. Thus $H$ cannot have such an arrowhead. Suppose we assume an arrowhead at $Z$ on any edge $ZR$ with a remaining circle at $Z$, and let $\mathbf Q=\mathcal J_Z(\{R\})$. The cycle is a forward-forcing walk back to $Z$. Its first neighbor belongs to $\mathbf O_Z(\mathbf Q)$ because of the fixed tail, and to $\mathbf Q$ by~\eqref{eq:bk-saturated-reach} in App.~\ref{app:jointly-implied-arrowheads}. Hence condition~(ii) of Def.~\ref{def:r22r23-bad} holds. Since $\mathcal R_{16}\mathrm{(i)}$ has been applied to closure, each remaining circle at $Z$ must be a tail. All marks at $Z$ are then tails in $H$, contradicting \eqref{eq:tail-joint-no-opposite} and the incoming arrowhead in $\mathbb M'$. Thus the required directions are acyclic.

By Lemma~\ref{lem:tail-chordal-order}, we can orient $\mathbb M'[\mathbf S]$ into a DAG with no unshielded collider that satisfies all the required directions. We repeat this construction for every circle component of $\mathbb M'$ with a fixed incoming arrowhead. We orient each of the other circle components as a DAG with no unshielded collider and direct the circle-arrowhead and tail-circle edges in the canonical way. By the constructive condition, the resulting MAG is consistent with $\mathbb M'$.

\paragraph{The vertices without fixed incoming arrowheads.}
Let
\[
 \mathbf F_0(\mathbb M')
 =\{Z:\mathcal A_Z(\mathbb M')=\varnothing\}.
\]
For each skeleton component of $\mathbb M'[\mathbf F_0(\mathbb M')]$, we apply Lemma~\ref{bk:thm:component} to $\mathbb M'$, which is a PMG compatible with local transformations. We set the marks at vertices in the component to tails and keep the other endpoints as they are. The result stays in $\mathbf M(\mathbb M')$. Applying Lemma~\ref{bk:thm:component} to each component in turn places every tail of $H$ at the vertices in $\mathbf F_0(\mathbb M')$.

Consider now a tail of $H$ at a vertex with a fixed incoming arrowhead in $\mathbb M'$. If the mark is already a tail in $\mathbb M'$, the MAG retains it. It cannot be a fixed arrowhead by \eqref{eq:tail-joint-no-opposite}. If it is a source circle on a circle-arrowhead edge, the canonical orientation places the tail at this endpoint. If it is on a circle edge, the orientation of that component places the tail at this endpoint. By Lemma~\ref{bk:lem:tco} applied to $\mathbb M'$, the circle at the target of a tail-circle edge cannot occur at such a vertex. These are all the possible marks. Applying Lemma~\ref{bk:thm:component} to the vertices without fixed incoming arrowheads leaves every vertex with a fixed incoming arrowhead in $\mathbb M'$ unchanged. It also keeps the source tails of the canonical circle-arrowhead edges at the other vertices. Thus the final MAG has all the required tails.
\end{proof}

\subsection{Completeness for tail-only BK}\label{app:tail-completeness-proof}

\begin{proof}[Proof of Theorem~\ref{thm:general-tail-complete}]
Let $H$ be the output after applying the rules to closure. By soundness, there is still a nonempty class of MAGs consistent with the input and BK. Consider a remaining circle at $A$ on $AB$. This endpoint is also a circle in $\mathbb M_0$. We construct a MAG with an arrowhead there and another with a tail, both consistent with the BK.

\paragraph{An arrowhead at the circle.}
Since $\mathcal R_{16}\mathrm{(i)}$ has no application, the requested arrowhead on $AB$ leads to no local conflict at $A$. By Lemma~\ref{lem:bk-tail-compatible-head-branch} with $\mathbf{S}=\{B\}$ at $A$, we obtain a PMG $\mathbb M_{\mathbf D}$ compatible with local transformations. It has an arrowhead at $A$ on $AB$. At every endpoint where $H$ has a tail, the corresponding mark in $\mathbb M_{\mathbf D}$ is either a tail or a circle. By Lemma~\ref{lem:tail-joint-extension}, there is a MAG consistent with $\mathbb M_{\mathbf D}$ that contains every tail of $H$. It has the requested arrowhead and satisfies all BK.

\paragraph{A tail at the circle.}
Suppose $A$ has no fixed incoming arrowhead in $\mathbb M_0$. We choose any MAG consistent with the BK. By Lemma~\ref{bk:thm:component} applied to the connected component $\mathbf K$ of $A$ in the skeleton of $\mathbb M_0[\mathbf F_0]$ (where $\mathbf F_0=\{V:\mathcal A_V(\mathbb M_0)=\varnothing\}$), we can turn every endpoint at a vertex of $\mathbf K$ into a tail. Each mark that changes becomes a tail, so the MAG still satisfies all BK, including the tails given at other vertices. The queried endpoint is now a tail.

In the other case, $\mathcal A_A(H)\ne\varnothing$. Set $\mathbf Q=\mathcal{J}_A(\varnothing)$. Since soundness and consistency exclude a fixed tail at $A$ on the edge to any vertex in $\mathbf Q$, and no circle there can remain after closure under $\mathcal R_{15}\mathrm{(i)}$, we have $\mathbf Q=\mathcal A_A(H)$. Taking $\mathbf S=\varnothing$ leads to no local conflict because a consistent MAG contains all fixed arrowheads of $H$. Moreover, $\mathbf E_A=\varnothing$. $\mathcal R_{12}$ applies to any edge with a circle at $A$ and a tail at the other endpoint. Since $H$ is closed under $\mathcal R_{12}$, no such circle remains. We apply Lemma~\ref{lem:bk-tail-compatible-head-branch} with $\mathbf S=\varnothing$. Since the complete local arrowhead set is $\mathbf Q$, the resulting graph assigns a tail to every remaining circle at $A$, including the queried one. This graph is a PMG compatible with local transformations. Its mark at any endpoint where $H$ has a tail is either a tail or a circle. By Lemma~\ref{lem:tail-joint-extension}, there is a MAG that retains the queried tail and contains all BK tails.

For each remaining circle, one MAG consistent with BK has a tail there and another has an arrowhead. Thus applying $\mathbf R$ until no rule can orient another circle identifies every invariant mark in polynomial time.
\end{proof}

\subsection{Hardness for a single BK tail on a consistent refinement of a PAG}\label{app:general-tail-scope}
\begin{proof}[Proof of Remark~\ref{prop:general-pmg-tail-hard}]
Consider the PAG $\mathcal P_{\mathbf E}$ and the additional arrowhead in Lemma~\ref{pag:thm:reduction} in App.~\ref{app:exact-pag-hardness}. We specify the arrowhead in the initial graph and call the resulting refinement $H^+_{\mathbf E}$. For every input hypergraph, the MAG with the target tail from Lemma~\ref{pag:thm:reduction} is consistent with the refinement. We add a disjoint component $L\leftrightcircle R$ and call the union $H_0$. Its underlying PAG is the union of $\mathcal P_{\mathbf E}$ and the two-vertex PAG with a circle at both endpoints.

We specify a tail at $L$ on $LR$ as the new BK. Both $L\to R$ and $L-R$ realize this knowledge. The MAGs and Markov equivalence separate over the disjoint skeleton components. Hence an arrowhead at the original target is possible exactly when the input hypergraph has a two-coloring. A tail there is invariant exactly when no such coloring exists. We can construct the input in polynomial time and use only one new tail. This proves NP-hardness and coNP-hardness, respectively. Consequently, unless $\mathrm P=\mathrm{NP}$, no sound and complete procedure runs in polynomial time on all such inputs.
\end{proof}

\section{Proofs for Section~\ref{sec:singleton-completeness}}
\label{sec:bk-completeness}
For singleton BK, we first construct MAGs that realize the remaining marks away from the BK vertex (App.~\ref{sec:bk-setting}). We classify the four endpoint queries in App.~\ref{app:query-classification}. For BK at two vertices, we prove hardness by a separate reduction in App.~\ref{app:general-head-hardness}.

If $\mathbf{BK}_X=\varnothing$, completeness of $\mathbb M_0$ implies that it already contains every invariant mark. We therefore assume $\mathbf{BK}_X\ne\varnothing$ in the singleton-BK results below. We use the local transformation results in App.~\ref{app:local-transform} to prove Theorem~\ref{thm:compact-arrow-incident}. We assume that $H$ refines $\mathbb M_0$, contains the specified marks, and is closed under $\mathbf R$. We also assume that any additional non-circle mark is shared by every MAG in $\mathbf M(\mathbb M_0,\mathbf{BK}_X)$. Thus $\mathbf M(H)=\mathbf M(\mathbb M_0,\mathbf{BK}_X)$. These assumptions follow from the update in Theorem~\ref{thm:compact-arrow-incident}. For an auxiliary result applied at a vertex other than $X$, we require consistency and closure under the rules stated in that result. BK may still be specified entirely at $X$.

\subsection{Invariant arrowheads and marks on edges containing $X$}
\label{sec:bk-setting}
In Lemma~\ref{bk:thm:heads}, we show that there is a MAG consistent with BK with a tail at any specified remaining circle. For each remaining circle on an edge containing $X$, Corollary~\ref{bk:cor:incident} also yields a MAG consistent with BK with an arrowhead there.

Let $\mathbb M_0$, $\mathbf{BK}_X$ and $H$ satisfy the assumptions above, and set
\begin{equation}
 \mathbf{A}_0=\mathcal{A}_X(\mathbb M_0),\qquad \mathbf{C}_0=\mathcal{A}_X(H)\setminus \mathbf{A}_0,
 \qquad \mathbf{J}_{\mathbf{D}}=\mathbf{A}_0\cup \mathbf{D}.\label{eq:bk-notation}
\end{equation}
A valid complete local structure at $X$, represented by $\mathbf{D}$ and consistent with $\mathbf{BK}_X$, defines a branch $\mathbb M_{\mathbf D}$ with $\mathbf{M}(\mathbb M_{\mathbf D})\subseteq\mathbf{M}(H)$. Conversely each BK-consistent MAG defines such a branch. In particular, for each circle in one branch, there is a BK-consistent MAG with an arrowhead there and another with a tail. We use this fact to construct MAGs with the required marks, without enumerating all complete local structures.

Suppose $X$ has a fixed incoming arrowhead. We show that a MAG consistent with BK can realize all the requested arrowheads at $X$ whenever they lead to no local conflict.

\begin{lemma}
\label{bk:thm:extension}
If $\mathcal{A}_X(H)\ne\varnothing$, then for every set $\mathbf{S}$ of neighbors of $X$, the requested arrowheads lead to no local conflict at $X$ if and only if there is a MAG $\mathcal{M}\in\mathbf{M}(\mathbb M_0,\mathbf{BK}_X)$ with $\mathbf{S}\subseteq \mathcal{A}_X(\mathcal{M})$. When such a MAG exists, $\mathbf{Q}=\mathcal{J}_X(\mathbf{S})$ is the smallest possible set of neighbors whose edges to $X$ have arrowheads at $X$, and $\mathbf{D}=\mathbf{Q}\setminus \mathbf{A}_0$ represents a valid complete local structure consistent with the BK.
\end{lemma}
\begin{proof}
If a consistent MAG contains the requested arrowheads, they lead to no local conflict by Lemma~\ref{lem:bk-local-conditions-sound} in App.~\ref{app:jointly-implied-arrowheads}. Conversely, set $\mathbf{Q}=\mathcal{J}_X(\mathbf{S})$. Since $\mathbf{Q}\supseteq \mathcal{A}_X(H)$, the set $\mathbf{Q}$ is nonempty. Since there is a fixed incoming arrowhead at $X$ in $H$ and $H$ is closed under $\mathcal R_{12}$, we have $\mathbf{E}_X=\varnothing$. By Lemma~\ref{lem:bk-tail-compatible-head-branch} in App.~\ref{app:local-transform} with $A=X$, there is a valid complete local structure with complete arrowhead set $\mathbf{Q}$.

This local structure contains every fixed arrowhead at $X$. Since $\mathbf{Q}\cap \mathcal{T}_X=\varnothing$, it contains every fixed tail there as well, so it satisfies the BK. By soundness of the local arrowhead implications under the assumed arrowheads, for any MAG $\mathcal M\in\mathbf M(\mathbb M_0,\mathbf{BK}_X)$ with $\mathbf S\subseteq\mathcal A_X(\mathcal M)$, we must have $\mathbf Q\subseteq\mathcal A_X(\mathcal M)$. Thus $\mathbf{Q}$ is the least such complete arrowhead set.
\end{proof}

\begin{lemma}
\label{lem:bk-baseline}
The complete local structure that assigns an arrowhead at $X$ to precisely the original circles on edges $XV$ with $V\in\mathbf C_0$ is valid and satisfies BK. Every MAG in $\mathbf{M}(\mathbb M_{\mathbf C_0})$ belongs to $\mathbf{M}(H)$.
\end{lemma}
\begin{proof}
If $\mathcal A_X(H)=\varnothing$, the BK specifies only tails and $\mathbf C_0=\varnothing$. By Lemma~\ref{lem:bk-compatible-simultaneous-tails} in App.~\ref{app:local-transform}, we can assign tails to all original circles at $X$ in a single MAG consistent with $\mathbb M_0$. This local structure satisfies every BK tail.

If $\mathcal A_X(H)\ne\varnothing$, consider $\mathbf S=\varnothing$. It leads to no local conflict because every MAG in the nonempty class $\mathbf M(H)$ contains the fixed arrowheads at $X$. By soundness of the local implications, no vertex in $\mathcal J_X(\varnothing)$ can have a fixed tail at $X$. By closure under $\mathcal R_{15}\mathrm{(i)}$, no vertex in this set can have a circle there either. Hence $\mathcal J_X(\varnothing)=\mathcal A_X(H)$. By Lemma~\ref{bk:thm:extension}, we obtain a valid complete local structure consistent with the BK whose new arrowheads are indexed by $\mathbf C_0$.

In both cases, every MAG consistent with $\mathbb M_0$ and having this complete local structure satisfies the BK and thus belongs to $\mathbf M(H)$.
\end{proof}

Theorem~1 of \citet{conf/icml/WangDZ25} establishes local completeness at $X$ for their rules. For the closure under $\mathbf R$ used here, Lemma~\ref{lem:bk-baseline} gives a consistent MAG with a tail at every remaining circle at $X$. If $X$ has an incoming arrowhead in $H$, requesting an arrowhead at any such circle leads to no local conflict because $H$ is closed under $\mathcal R_{16}\mathrm{(i)}$. Lemma~\ref{bk:thm:extension} then gives a consistent MAG with that arrowhead. If $X$ has no incoming arrowhead in $H$, the BK specifies only tails, and the argument for an arrowhead in App.~\ref{app:tail-completeness-proof} applies.

We next prove that every circle remaining in $H$ can be a tail in a MAG consistent with the BK. We first consider a circle that is an arrowhead in $\mathbb M_{\mathbf C_0}$.
\begin{lemma}\label{bk:lem:return}
Suppose $\mathcal{A}_X(H)\ne\varnothing$, $A\ne X$, and the endpoint at $A$ on $AB$ is a circle in $H$ but an arrowhead in $\mathbb M_{\mathbf C_0}$. Then
\[
 \Mark_H(B,A)=\mathrm t
 \quad\text{or}\quad
 \mathbf{U}_A(B)\cap(\mathcal{A}_X(H)\cup\{X\})\ne\varnothing.
\]
\end{lemma}
\begin{proof}
Assume that the mark at $B$ on $AB$ is a circle or an arrowhead. If the initial phase introduces the arrowhead at $A$, then $B\in \mathbf{C}_0$, and the one-edge walk $A,B$ proves the claim.

In the remaining case, the final phase orients $B\mathbin{-\!\circ} A$ as $B\to A$. Since every MAG represented by $\mathbb M_{\mathbf C_0}$ also satisfies $H$, an arrowhead at $B$ in $H$ is impossible. Thus $AB$ is a circle edge in $H$. The tail at $B$ on $BA$ is added in an earlier phase. If it is added in phase~(1), then $B\in\mathbf Z_{\mathbf C_0}=\{X\}$, and the one-edge walk again proves the claim.

Suppose the tail at $B$ on $BA$ is added in the circle phase. By Lemma~\ref{lem:bk-circle-phase-path} in App.~\ref{app:local-transform}, there is a minimal original circle path
\[
 \langle F_m,\ldots,F_1=B,F_0=A\rangle
\]
in $\mathbf{W}_{\mathbf{C}_0}\setminus\{X\}$, with $\mathbf{F}_{F_m}\supsetneq\mathbf{F}_{F_{m-1}}=\cdots=\mathbf{F}_{F_0}$, where $\mathbf{F}_V=\{C\in \mathbf{C}_0\cup\{X\}:C\mathbin{\ast\!-\!\circ} V\text{ in }\mathbb M_0\}$. We choose $C\in\mathbf F_{F_m}\setminus\mathbf F_{F_{m-1}}$. Then $C$ is nonadjacent to every $F_j$ with $j<m$. A circle there in $\mathbb M_0$ gives $C\in\mathbf{F}_{F_j}$, contradicting the choice of $C$, and an original arrowhead propagates along the circle path by the balance condition. An original tail implies $F_j\to C$ in any MAG represented by $\mathbb M_{\mathbf C_0}$, contradicting $C=X$ or $C\mathbin{\ast\!\to} X$. Thus the extended path is minimal.

Every MAG represented by $\mathbb M_{\mathbf C_0}$ contains $C\mathbin{\ast\!\to} F_m\to\cdots\to B\to A$. Suppose some edge of the original circle path has a non-circle mark in $H$. Since $\varnothing\ne\mathbf M(\mathbb M_{\mathbf C_0})\subseteq\mathbf M(H)$, a non-circle mark on $F_{j+1}F_j$ must be a tail at $F_{j+1}$ or an arrowhead at $F_j$. We take the edge with such a mark nearest to $A$. It cannot be $BA$, which is a circle edge in $H$. At the next uncovered triple towards $A$, an arrowhead at $F_j$ implies the outgoing tail by $\mathcal R_1$, and a tail at $F_{j+1}$ with a circle at $F_j$ implies it by $\mathcal R_7$. Repeating along the path gives a tail at $B$ on $BA$, contrary to closure of $H$ and the circle there. The mark at $F_m$ on $CF_m$ is also a circle. A tail conflicts with the marks in MAGs represented by $\mathbb M_{\mathbf C_0}$. An arrowhead propagates the orientation by $\mathcal R_{1}$, and a tail at $C$ propagates it by $\mathcal R_{7}$. Thus the reversed extended path is a forward-forcing walk from $A,B$ to $C\in \mathbf{C}_0\cup\{X\}$.
\end{proof}

\begin{lemma}\label{bk:thm:heads}
For every circle remaining in $H$, there exists a MAG in $\mathbf{M}(\mathbb M_0,\mathbf{BK}_X)$ with a tail at that endpoint. Thus every invariant arrowhead has been identified.
\end{lemma}
\begin{proof}
The circles at $X$ are covered by local completeness. For a circle at another vertex, suppose $\mathcal{A}_X(H)=\varnothing$. Then $X$ has no original incoming arrowhead and the BK specifies only tails. We take a MAG consistent with $\mathbb M_0$ having a tail at that endpoint. The transformation in Lemma~\ref{bk:thm:component} in App.~\ref{app:local-transform} keeps this tail and satisfies the tail-only BK.

Now suppose $\mathcal{A}_X(H)\ne\varnothing$. Consider a remaining circle at $A\ne X$ on $AB$. If its mark in $\mathbb M_{\mathbf C_0}$ is a tail, every MAG consistent with $\mathbb M_{\mathbf C_0}$ has that tail. If the mark is a circle, completeness of $\mathbb M_{\mathbf C_0}$ ensures that there is a MAG with the required tail.

Suppose the mark is an arrowhead in $\mathbb M_{\mathbf C_0}$. By Lemma~\ref{bk:lem:return}, the additional premise of $\mathcal R_{15}\mathrm{(ii)}$ holds. Since the circle remains and $H$ is closed under $\mathcal R_{15}\mathrm{(ii)}$, the arrowheads requested by $\mathbf{F}_X(\{A\})$ lead to no local conflict at $X$. By Lemma~\ref{bk:thm:extension},
\[
 \mathbf{D}=\mathcal{J}_X(\mathbf{F}_X(\{A\}))\setminus \mathbf{A}_0
\]
represents a valid complete local structure consistent with the BK. By Lemma~\ref{bk:lem:nonancestry} (App.~\ref{app:remote-arrowheads}), $X$ is not an ancestor of $A$ in any MAG represented by $\mathbb M_{\mathbf D}$, so $A\notin \mathbf{W}_{\mathbf{D}}$ by Lemma~\ref{lem:bk-region} (App.~\ref{app:local-transform}). It then follows from \eqref{eq:bk-localization} that no new arrowhead is introduced at $A$ under the local transformation. Thus the mark at $A$ on $AB$ in $\mathbb M_{\mathbf D}$ is a tail or circle. By completeness, there is a MAG with the required tail.
\end{proof}

To realize an arrowhead at a remaining circle, we first show how to replace the induced subgraph on vertices without incoming arrowheads while preserving the marks at all other vertices.
\begin{lemma}\label{bk:lem:splice}
Let $\mathcal{M}\in\mathbf{M}(\mathbb M_0)$ and let $\mathcal{M}_{\rm can}$ be a canonical completion of $\mathbb M_0$. In this completion, the circle component of $\mathbb M_0$ is oriented as a DAG without new unshielded colliders and the $\mathbin{\circ\!\to}/\mathbin{-\!\circ}$ edges of $\mathbb M_0$ are made directed. Define
\[
 \mathbf{F}=\{V:\mathcal{A}_V(\mathcal{M})=\varnothing\}.
\]
Replace only the induced subgraph $\mathcal{M}[\mathbf{F}]$ by $\mathcal{M}_{\rm can}[\mathbf{F}]$, leaving every other endpoint unchanged. The resulting graph $\mathcal{M}'$ belongs to $\mathbf{M}(\mathbb M_0)$. If $\mathcal{M}$ satisfies $\mathbf{BK}_X$ and $X\notin \mathbf{F}$, then $\mathcal{M}'$ also satisfies $\mathbf{BK}_X$.
\end{lemma}
\begin{proof}
Every edge between $\mathbf{F}$ and $\mathbf V(\mathbb M_0)\setminus\mathbf F$ is directed out of $\mathbf{F}$ in $\mathcal{M}$, since its endpoint in $\mathbf{F}$ has no arrowhead while the vertex outside $\mathbf{F}$ has an incoming arrowhead and therefore cannot belong to an undirected edge. The same directions hold in $\mathcal{M}'$. The induced graph $\mathcal{M}_{\rm can}[\mathbf{F}]$ has no bi-directed edge, since $\mathbb M_0$ has no fixed arrowhead at a vertex of $\mathbf{F}$ and its canonical completion has only directed or undirected edges there.

We show that $\mathcal{M}'$ is ancestral. A directed or almost directed cycle cannot use vertices both in $\mathbf{F}$ and outside $\mathbf{F}$. Every edge between the two sets is directed out of $\mathbf{F}$. A cycle of either kind cannot lie within one of the sets because each induced graph is ancestral. Consider a vertex of $\mathbf{F}$ that belongs to an undirected edge in $\mathcal{M}_{\rm can}[\mathbf{F}]$. It has no incoming arrowhead in that part, and its marks on edges to vertices outside $\mathbf{F}$ are tails. Every edge between the sets is directed, and the graph outside $\mathbf{F}$ is unchanged. Thus no undirected edge contains a vertex with an incoming arrowhead.

Suppose there is an inducing path between two nonadjacent vertices in $\mathcal M'$, and suppose this path has at least two internal vertices. Consecutive internal vertices on this path are colliders and are therefore joined by bi-directed edges, so all internal vertices are outside $\mathbf{F}$. Their ancestral paths cannot reach a vertex in $\mathbf{F}$, so those paths also occur in $\mathcal{M}$. This contradicts the maximality of $\mathcal{M}$. An inducing path with one internal collider contradicts the ancestral property. Thus $\mathcal{M}'$ is maximal.

There is no new unshielded collider at a vertex in $\mathbf{F}$. Its marks on edges to vertices outside $\mathbf{F}$ are tails, and $\mathcal{M}_{\rm can}$ and $\mathcal{M}$ are in the same MEC. If a collider path has at least two internal vertices, all its internal vertices are outside $\mathbf{F}$. The relevant edges there are unchanged, so the minimal collider paths and skeleton are the same. By \citet{zhao2005markov}, $\mathcal{M}'$ is Markov equivalent to $\mathcal{M}$. Each part agrees with the non-circle marks of $\mathbb M_0$, which proves $\mathcal{M}'\in\mathbf{M}(\mathbb M_0)$. If $\mathcal M$ satisfies $\mathbf{BK}_X$ and $X\notin\mathbf F$, all marks at $X$ are unchanged, so $\mathcal M'$ also satisfies $\mathbf{BK}_X$.
\end{proof}

\begin{bkCorollary}\label{bk:cor:nonhead}
Assume $\mathcal{A}_X(H)\ne\varnothing$. For every circle at $A$ on an edge $A\circ\!-\!\circ B$ or $A\circ\!-B$ in $H$, there is a MAG in $\mathbf{M}(\mathbb M_0,\mathbf{BK}_X)$ with an arrowhead at $A$ on $AB$. Together with Lemma~\ref{bk:thm:heads}, this shows that both marks are possible at each such endpoint.
\end{bkCorollary}
\begin{proof}
For $A\mathbin{\circ\!-\!\circ} B$, we apply Lemma~\ref{bk:thm:heads} to obtain a MAG $\mathcal{M}$ with a tail at $B$. If the edge is $B\to A$, it has the required arrowhead. The other possibility is $A-B$. For $A\circ\!-B$, Lemma~\ref{bk:thm:heads} ensures that some consistent MAG has a tail at $A$, so again the edge is $A-B$.

Suppose the edge is undirected. Both $A$ and $B$ belong to $\mathbf{F}=\{V:\mathcal{A}_V(\mathcal{M})=\varnothing\}$, and $X\notin \mathbf{F}$. We choose a canonical completion $\mathcal{M}_{\rm can}$ of $\mathbb M_0$ containing $B\to A$ as follows. If the mark at $B$ on $AB$ in $\mathbb M_0$ is a tail, the canonical completion of the tail-circle edge already has the desired direction. If both marks in $\mathbb M_0$ are circles, we take a perfect elimination order for their chordal circle component ending with $A$ followed by $B$ (obtained by reversing a maximum cardinality search order starting with $B,A$), and orient each circle edge from the later to the earlier vertex in this order, giving $B\to A$. This orients the component as a DAG without introducing any unshielded collider. By the constructive property of $\mathbb M_0$, $\mathcal{M}_{\rm can}$ is a consistent canonical MAG. We apply Lemma~\ref{bk:lem:splice} to obtain a MAG with this direction that satisfies the BK.
\end{proof}

\begin{lemma}
\label{bk:thm:opposite}
Let $\mathbf{D}$ represent any valid complete local structure at $X$. If $A\ne X$ and the mark at $A$ on $AX$ is a circle in $\mathbb M_0$, it is not a tail in $\mathbb M_{\mathbf D}$. If this structure specifies an arrowhead at $X$ on $XA$, the mark at $A$ on $AX$ remains a circle.
\end{lemma}
\begin{proof}
Suppose $\mathbf{J}_{\mathbf{D}}=\varnothing$. Then every endpoint at $X$ is a tail. A new tail at $A$ on $AX$ makes the edge undirected. The final phase orients no edge as undirected, and the circle phase excludes $X\in \mathbf{Z}_{\mathbf{D}}$. Thus the initial phase requires $A\in \mathbf{Z}_{\mathbf{D}}$, so there is an original tail-circle path from $A$ to $X$. Every canonical completion directs this path from $A$ to $X$. The original edge $AX$ has a circle at $A$ and a circle or tail at $X$. In either case, the constructive condition ensures that there is a canonical completion with $X\to A$. If both marks are circles, we choose a perfect elimination order for their chordal circle component ending with $A$ followed by $X$ (by reversing a maximum cardinality search order starting with $X,A$). Orienting the circle edges from later to earlier then gives $X\to A$. This completion has a directed cycle, a contradiction.

Now let $\mathbf{J}_{\mathbf{D}}\ne\varnothing$, so $\mathbf{Z}_{\mathbf{D}}=\{X\}$. If $XA$ has a tail at $X$, the incoming arrowhead at $X$ excludes an opposite tail. In the remaining case, the arrowhead at $X$ implies $A\notin \mathbf{W}_{\mathbf{D}}$. By Lemma~\ref{lemma:new arrowheads} in App.~\ref{app:local-transform}, there is no new arrowhead at $A$, and no tail can be added there in phase~(1) or phase~(2). Suppose that a tail is added on some such $A\circ\!\to X$ in the final phase for the first time. Immediately before this step, every parent's source tail into $X$ is original. Since all parents of $X$ are outside $\mathbf{W}_{\mathbf{D}}$, Lemma~\ref{lemma:new arrowheads} implies that their incoming arrowheads are original, and that every directed edge between vertices outside $\mathbf{W}_{\mathbf{D}}$ is original.

If $\mathcal R_{1}$ adds the tail, the incoming arrowhead at $A$ is original, so $\mathcal R_{1}$ already applies in the complete input. If $\mathcal R_{6}$ adds it, the undirected edge is original because no edge is oriented as undirected when $\mathbf{J}_{\mathbf{D}}\ne\varnothing$. For $\mathcal R_{7}$, consider $V-\circ A\circ\!-\ast X$. If $V\in\mathbf{W}_{\mathbf{D}}$, then $V$ has an incoming arrowhead and hence $V\to A$. This gives $A\in\mathbf{W}_{\mathbf{D}}$, a contradiction. Thus the source tail is original by \eqref{eq:bk-localization} in App.~\ref{app:local-transform}, and $\mathcal R_{7}$ already applies.

For $\mathcal R_{4}$, the internal vertices on the discriminating path (which are colliders and parents of $X$) have original source tails and original collider arrowheads. By Lemma~\ref{bk:lem:tco} in App.~\ref{app:local-transform}, none of the parent edges is a tail-circle edge in $\mathbb M_0$. Thus the discriminating path satisfies the original premise of $\mathcal R_{4}$, which already fixes the target. For $\mathcal R_{8}$, we have $A\to V\to X$ or $A-\circ V\to X$, together with $A\circ\!\to X$. Both $A$ and $V$ are outside $\mathbf{W}_{\mathbf{D}}$. By \eqref{eq:bk-localization} in App.~\ref{app:local-transform}, the source tail on $AV$ is original. The source tail on $VX$ is original by the choice of the first new tail into $X$. Suppose $AX$ has an arrowhead at $X$ in $\mathbb M_0$. By Lemma~\ref{bk:lem:tco}, the original edge cannot be $V-\circ X$, so $V\to X$ is original. The mark at $V$ on $AV$ in $\mathbb M_0$ is a circle or arrowhead. Thus one of the two forms of $\mathcal R_{8}$ already applies to $\mathbb M_0$, contradicting the completeness condition. In the remaining case, $AX$ is an original circle edge. We choose a canonical completion with $X\to A$. Both source tails on $AV,VX$ are original, so this completion contains $A\to V\to X$. The three edges form a directed cycle, contradicting the constructive condition. Thus neither form of $\mathcal R_{8}$ can add the tail.

For $\mathcal R_{9}$, the uncovered possible directed path and the nonadjacency of its first neighbor to the target are original. If $A\circ\!\to X$ is in $\mathbb M_0$, $\mathcal R_{9}$ already applies. Otherwise, we choose a canonical completion with $X\to A$. To avoid a new collider, the first-neighbor nonadjacency implies that the path is directed away from $A$. This forms a directed cycle. For $\mathcal R_{10}$, both parent source tails into $X$ are original. If the target has an arrowhead at $X$ in $\mathbb M_0$, then both directed parent edges are original and $\mathcal R_{10}$ already applies. If the target is a circle edge in $\mathbb M_0$, we choose a canonical completion with $X\to A$. It contains both parent edges, so neither parent can be a descendant of $A$. Thus both original uncovered paths start with arrowheads at $A$. Their distinct nonadjacent first neighbors form a new unshielded collider, a contradiction.

$\mathcal R_{5}$ does not apply to a circle-arrowhead edge, and $\mathcal R_{2}$, $\mathcal R_{3}$, and $\mathcal R_{12}$ add only arrowheads. This rules out every possible first step that adds the tail. Hence the mark at $A$ on $AX$ remains a circle when the structure specifies an arrowhead at $X$ on $XA$.
\end{proof}

\begin{bkCorollary}\label{bk:cor:incident}
For every circle remaining on an edge containing $X$, there exist two MAGs in $\mathbf{M}(\mathbb M_0,\mathbf{BK}_X)$ with an arrowhead and a tail at that endpoint, respectively.
\end{bkCorollary}
\begin{proof}
The circles at $X$ are covered by local completeness. Consider the opposite endpoint $A$ of an edge containing $X$. By Lemma~\ref{bk:thm:heads}, a consistent MAG has a tail there.

We take any valid complete local structure at $X$ consistent with the BK, for example the one in Lemma~\ref{lem:bk-baseline}. By Lemma~\ref{bk:thm:opposite}, the original circle at $A$ is an arrowhead or circle in the resulting PMG compatible with local transformations. If it is an arrowhead, every MAG consistent with the output has that mark. If it is a circle, completeness ensures that such a MAG exists. Every MAG represented by the output satisfies $\mathbf{BK}_X$.
\end{proof}

\begin{proof}[Proof of Theorem~\ref{thm:compact-arrow-incident}]
Part~(i) follows from Lemma~\ref{bk:thm:heads}, and part~(ii) follows from Corollary~\ref{bk:cor:incident}. These proofs use only condition (i) of $\mathcal R_{16}$, along with the other rules in $\mathbf R$. They also apply after additional sound orientations if the resulting graph is closed under these rules.
\end{proof}

\subsection{Endpoint queries}\label{app:query-classification}
Since BK is consistent, the class of consistent MAGs is nonempty. A mark occurs at an endpoint in every consistent MAG if and only if the opposite mark occurs there in none.

\begin{proof}[Proof of Corollary~\ref{thm:bk-query-classification}]
To incorporate singleton BK, we first orient the circles it specifies and then apply $\mathbf R$ until no rule can orient another circle. By Proposition~\ref{prop:core-total-complexity} in App.~\ref{app:complexity-proofs}, this takes polynomial time. Consider the queried endpoint. If the output fixes an arrowhead, soundness ensures that the arrowhead is invariant. If the output fixes a tail, the endpoint cannot be an invariant arrowhead. If the output has a circle, Theorem~\ref{thm:compact-arrow-incident}(i) ensures that there is a consistent MAG with a tail there. Thus we can decide in polynomial time whether the endpoint is an invariant arrowhead. Since an endpoint is an invariant arrowhead if and only if no consistent MAG has a tail there, we can also decide in polynomial time whether a tail is possible.

To test whether an arrowhead is possible, we first construct a reference MAG from the input PMG before incorporating BK. We orient every tail-circle and circle-arrowhead edge in the direction consistent with its non-circle mark. In each connected component of the chordal circle graph, we reverse a maximum cardinality search order to obtain a perfect elimination order \citep{tarjan1984chordality}. We orient each circle edge from the later vertex to the earlier vertex in this order. The parents of each vertex within the component then form a clique, so this orientation gives a DAG with no unshielded collider in the component. A new collider involving a non-circle edge of the input can arise only from $A\rightarrowast B\leftcircleast C$ or $A\rightcircle B\leftcircleast C$, up to exchanging $A$ and $C$. In either case the balance condition implies $A\sim C$, so the collider is shielded. By the constructive condition of Def.~\ref{def: partial mixed graph adaptive}, the resulting canonical completion is a MAG in the underlying MEC. The construction takes polynomial time. This reference MAG serves only to specify the MEC and need not satisfy BK.

Given a candidate MAG as a certificate, we can verify in polynomial time that it has the required skeleton, is ancestral and maximal, satisfies all non-circle marks of the input and BK as well as the queried arrowhead, and is Markov equivalent to the reference MAG. The last check can be performed in polynomial time~\citep{ali2009markov,conf/uai/HuE20,conf/uai/WienobstBL22}. Hence the possible-arrowhead problem belongs to NP. Theorem~\ref{hard:thm:hardness} implies NP-hardness even for PAGs. Thus deciding whether an arrowhead is possible is NP-complete on this class of inputs, and deciding whether a tail is invariant is coNP-complete.
\end{proof}

\subsection{The reduction with BK at two vertices}\label{app:general-head-hardness}
For every input hypergraph $\mathbf E$, we construct a hypergraph $\mathbf H$ with a known coloring in which $I_A$ and $I_V$ have the same color. This guarantees consistent BK. We show that $\mathbf H$ admits a coloring in which their colors differ exactly when $\mathbf E$ is two-colorable.

\begin{lemma}[A two-coloring query with a known coloring]
\label{lem:always-colorable-selector}
Given a simple $3$-uniform hypergraph $\mathbf E$ on $r$ vertices, with no isolated vertices and $q\ge2$ hyperedges, one can construct in polynomial time a simple $3$-uniform hypergraph $\mathbf H$ and distinct vertices $I_A,I_V\in\mathbf V(\mathbf H)$ with the following properties:
\begin{enumerate}[label=\textnormal{(\roman*)}]
\item for every input $\mathbf E$, we can construct a valid two-coloring of $\mathbf H$ in which $I_A$ and $I_V$ have the same color.
\item $\mathbf H$ has a valid two-coloring with $I_A,I_V$ of different colors if and only if $\mathbf E$ is two-colorable.
\item $\mathbf H$ has $r+2+16q$ vertices, $18q$ hyperedges, and no isolated vertices.
\end{enumerate}
\end{lemma}
\begin{proof}
We first introduce two vertices $I_A,I_V$ and, for each $\{i,j,k\}\in\mathbf E$, impose two $4$-vertex constraints $\{i,j,k,I_A\}$ and $\{i,j,k,I_V\}$, each requiring that its four vertices do not all receive the same color.

When $I_A,I_V$ have different colors, the two requirements hold exactly when $i,j,k$ do not all receive the same color. A valid coloring of $\mathbf E$ satisfies both requirements for either choice of colors of $I_A,I_V$. When $I_A,I_V$ have the same color, assigning the opposite color to every original vertex satisfies all the requirements.

We express each four-vertex requirement by a simple $3$-uniform hypergraph with its own fresh vertices. Represent a two-coloring as a map $\chi:\mathbf V(\mathbf H)\to\{0,1\}$, where $\chi(V)$ is the color assigned to vertex $V$. First consider the requirement $\chi(Y)\ne\chi(Z)$. We introduce $Y',W,C_1,C_2,C_3,C_4$ and add the following seven hyperedges.
\[
\begin{gathered}
 \{Y,C_1,C_2\},\quad\{Y,C_3,C_4\},\quad
 \{Y',C_1,C_3\},\quad\{Y',C_2,C_4\},\\
 \{W,C_1,C_4\},\quad\{W,C_2,C_3\},\quad
 \{Y,Y',Z\}.
\end{gathered}
\]
The first six form a Fano plane with $\{Y,Y',W\}$ removed. Every valid coloring of the first six has $\chi(Y)=\chi(Y')=\chi(W)$, since otherwise it is also a valid two-coloring of the removed hyperedge and hence of the Fano plane. Each pair of vertices of the Fano plane belongs to exactly one hyperedge. If all seven hyperedges admit a valid two-coloring, each contains exactly one pair of vertices of the same color, so there are seven such pairs. For a color class of size $t$, the number of these pairs is $\binom t2+\binom{7-t}2\ge9$, a contradiction. Either common color of $Y,Y',W$ extends to these edges by assigning the opposite color to all four $C_i$. The last hyperedge therefore implies $\chi(Y)\ne\chi(Z)$, and any two different colors for the pair extend to the fresh vertices.

To enforce that four vertices $X_1,X_2,X_3,X_4$ do not all receive the same color, we take fresh vertices $Y,Z$, use the seven hyperedges above for $\chi(Y)\ne\chi(Z)$, and add
\[
 \{X_1,X_2,Y\},\qquad \{Z,X_3,X_4\}.
\]
If $\chi(X_1)=\chi(X_2)=t$, the first edge implies $\chi(Y)=1-t$ and hence $\chi(Z)=t$. The second excludes exactly $\chi(X_3)=\chi(X_4)=t$. If $\chi(X_1)\ne\chi(X_2)$, either color of $Y$ satisfies the first edge, and we can choose the color of $Z$ to satisfy the second. Thus these nine hyperedges express the four-vertex requirement. They add eight fresh vertices. Each hyperedge has three distinct vertices, and using fresh vertices for each requirement prevents repeated hyperedges.

For each of the $2q$ requirements, eight vertices and nine hyperedges are added. Thus $\mathbf H$ has $r+2+16q$ vertices and $18q$ hyperedges, with no isolated vertices. For (i), we assign $\chi(I_A)=\chi(I_V)=0$ and color $1$ to each original vertex, and for each requirement we set $\chi(Y)=\chi(Y')=\chi(W)=0$, $\chi(Z)=1$, and $\chi(C_1)=\chi(C_2)=\chi(C_3)=\chi(C_4)=1$. Here $(X_1,X_2,X_3,X_4)=(i,j,k,I)$ with $I\in\{I_A,I_V\}$. The last two hyperedges therefore have colors $(1,1,0)$ and $(1,1,0)$ in the displayed order.
\end{proof}

To avoid specifying a third BK arrowhead, we next augment the PAG construction in App.~\ref{app:exact-pag-hardness} with two new root vertices so that $X\to T_{I_A}$ becomes invariant in the PAG.

\begin{lemma}[Excluding one terminal arrowhead on side $X$]
\label{lem:exclude-one-terminal}
Let $\mathbf H$ be a simple $3$-uniform hypergraph with no isolated vertices and at least two hyperedges, and let $I_A\in\mathbf V(\mathbf H)$. In polynomial time we can construct a PAG $\mathcal P'_{\mathbf H,I_A}$ containing $X\rightarrowcircle C$, $A\rightarrowcircle B$, and $A\rightarrowcircle V_I$ ($I\in\mathbf V(\mathbf H)$) on distinct vertices, together with a DMAG $\mathcal M'_0$ in its MEC, such that the following hold:
\begin{enumerate}[label=\textnormal{(\roman*)}]
\item Every MAG in $\mathbf M(\mathcal P'_{\mathbf H,I_A})$ is a DMAG.
\item For every $\mathcal M\in\mathbf M(\mathcal P'_{\mathbf H,I_A})$ containing $X\leftrightarrow C$ and $A\leftrightarrow B$, the sets
\[
 \mathbf P=\{I\in\mathbf V(\mathbf H):A\leftrightarrow V_I\text{ in }\mathcal M\},\qquad \mathbf Q=\{I\in\mathbf V(\mathbf H):X\leftrightarrow T_I\text{ in }\mathcal M\}
\]
are independent in $\mathbf H$ (\emph{i.e.}, contain no hyperedge of $\mathbf H$) and satisfy $\mathbf P\cup\mathbf Q=\mathbf V(\mathbf H)$ and $I_A\in\mathbf P$.
\item Given any valid two-coloring of $\mathbf H$ with color classes $\mathbf P,\mathbf Q$ such that $I_A\in\mathbf P$, we can construct in polynomial time a DMAG $\mathcal M\in\mathbf M(\mathcal P'_{\mathbf H,I_A})$ containing $X\leftrightarrow C$ and $A\leftrightarrow B$ such that $A\leftrightarrow V_I$ occurs in $\mathcal M$ if and only if $I\in\mathbf P$.
\item The PAG $\mathcal P'_{\mathbf H,I_A}$ has $6+4|\mathbf V(\mathbf H)|+12|\mathbf E(\mathbf H)|$ vertices and polynomially many edges.
\end{enumerate}
\end{lemma}
\begin{proof}
Construct $\mathcal P_{\mathbf H}$ and its baseline DMAG $\mathcal M_0$ from $\mathbf H$ as in App.~\ref{app:exact-pag-hardness}, indexing the terminals $V_I,T_I$ and arm children $U_I,F_I$ by $I\in\mathbf V(\mathbf H)$. We obtain $\mathcal M'_0$ from $\mathcal M_0$ by adding two nonadjacent vertices $W_1,W_2$ and, for each $w\in\{W_1,W_2\}$, the directed edges
\[
 w\to X,\qquad w\to B,\qquad w\to C,\qquad w\to K_g^X\quad\text{for every $X$-side gate $g$},
\]
and $w\to T_I$ for every $I\in\mathbf V(\mathbf H)\setminus\{I_A\}$. No other edge contains $W_1$ or $W_2$. In particular, neither $W_1$ nor $W_2$ is adjacent to $T_{I_A}$, to any leaf, to any arm child, or to any vertex on side $A$. We define $\mathcal P'=\mathcal P'_{\mathbf H,I_A}$ from $\mathcal P_{\mathbf H}$ by replacing $X\rightarrowcircle T_{I_A}$ with $X\to T_{I_A}$, replacing $K_g^X\rightarrowcircle T_{I_A}$ with $K_g^X\to T_{I_A}$ for every $X$-side gate $g$, and adding $W_1,W_2$ together with $w\rightarrowcircle Z$ for each new edge $w\to Z$ of $\mathcal M'_0$. The vertex count follows directly from Lemma~\ref{pag:thm:reduction} in App.~\ref{app:exact-pag-hardness}, and the number of edges is polynomial.

\paragraph{The graph $\mathcal M'_0$ is a DMAG.}
Placing $W_1,W_2$ at the start of the topological order of $\mathcal M_0$ keeps all directed edges forward, and the bi-directed edges are unchanged from $\mathcal M_0$. Hence $\mathcal M'_0$ is ancestral and contains no undirected edge. Since $W_1$ and $W_2$ have no incoming arrowheads, neither can be an internal collider on an inducing path, and adding them creates no new directed path among vertices of $\mathcal M_0$. Thus no inducing path joins two nonadjacent vertices of $\mathcal M_0$, because $\mathcal M_0$ is maximal by Lemma~\ref{hard:lem:canonical} in App.~\ref{app:canonical-completions}. Suppose an inducing path $p=\langle w,Y_1,\ldots,Y_d,Z\rangle$ ($d\ge1$) joins $w\in\{W_1,W_2\}$ to a nonadjacent vertex $Z$. Every internal vertex $Y_i$ must be an ancestor of $w$ or $Z$. Because $w$ has no incoming edge, every $Y_i$ is an ancestor of $Z$. In particular, $Y_d$ is a proper ancestor of $Z$ and a collider on $p$, so $Y_d\leftarrowast Z$ in $\mathcal M'_0$. Together with a directed path from $Y_d$ to $Z$, this forms a directed or almost directed cycle, contradicting the ancestral property. Hence $\mathcal M'_0$ is maximal and is a DMAG.

\paragraph{Legitimate transformations for $\mathbf Q\subseteq\mathbf V(\mathbf H)\setminus\{I_A\}$.}
We verify that the side-preparation and sink transformations in Lemmas~\ref{hard:lem:prepare}, \ref{hard:lem:cseal}, and~\ref{hard:lem:bseal} (Apps.~\ref{app:canonical-completions} and~\ref{app:two-head-construction}) remain legitimate in $\mathcal M'_0$ whenever $\mathbf P\subseteq\mathbf V(\mathbf H)$ and $\mathbf Q\subseteq\mathbf V(\mathbf H)\setminus\{I_A\}$ are independent sets in $\mathbf H$.

Every reversal of a leaf edge $R_g^Y\to S_g^Y$ remains legitimate because $W_1,W_2$ are nonadjacent to all leaves, leaving the parent and spouse sets of each leaf pair unchanged. Since $W_1,W_2$ are nonadjacent to $A$ and to all $A$-side gates, leaves, and terminals, preparing $\mathbf P$ on side $A$ proceeds as in Lemma~\ref{hard:lem:prepare}. On side $X$, we check the four cases of Lemma~\ref{hard:lem:prepare} for $\mathbf Q\subseteq\mathbf V(\mathbf H)\setminus\{I_A\}$.
\begin{itemize}[leftmargin=*]
\item In step (1), for $[X,K_g^X]$ at a selected gate, $\Pa(X)=\{W_1,W_2\}\subseteq\Pa(K_g^X)$ and the spouses of $X$ are selected gates of other hyperedges, which are spouses of $K_g^X$. On $w\to X$ ($w\in\{W_1,W_2\}$), the mark at $w$ is a tail, so no discriminating path exists by Lemma~\ref{hard:lem:parent-test}.
\item In step (2), at an unselected gate $g$ with $d(g)=(u,v)$, we apply $[R_g^X,T_u]$ if $u\in\mathbf Q$ or $[S_g^X,T_v]$ if $v\in\mathbf Q$. Neither change is affected by $W_1$ or $W_2$, since both are nonadjacent to all leaves. For $[K_g^X,T_t]$ at an unselected gate with $t\in\mathbf Q$, we have $t\ne I_A$, so $W_1,W_2\in\Pa(T_t)$. Hence $\Pa(K_g^X)=\{W_1,W_2,X\}\subseteq\Pa(T_t)$. In Lemma~\ref{hard:lem:parent-test}, there is a tail at each $w\in\{W_1,W_2\}$ on $w\to K_g^X$ and $w\to X$, and neither $W_1$ nor $W_2$ belongs to a bi-directed edge. Thus the reachable bi-directed components in $\Pa(T_t)\setminus\{K_g^X\}$ still contain only gates and possibly $X$. Every vertex with an arrowhead into those vertices, including $W_1$ and $W_2$, is adjacent to $T_t$ because $t\ne I_A$, so no discriminating path exists.
\item In step (3), for $[X,T_t]$ with $t\in\mathbf Q$, we again have $t\ne I_A$ and hence $\Pa(X)=\{W_1,W_2\}\subseteq\Pa(T_t)$. The reachable bi-directed components in $\Pa(T_t)\setminus\{X\}$ still contain only selected gates, and every vertex with an arrowhead into a selected gate (including $W_1,W_2$) is adjacent to $T_t$. No discriminating path exists by Lemma~\ref{hard:lem:parent-test}.
\end{itemize}
Denote the resulting DMAG by $\mathcal M'(\mathbf P,\mathbf Q)$. Every edge containing $W_1$ or $W_2$ remains unchanged from $\mathcal M'_0$.

Next consider $\mathbf S_C=\Pa(C)\cap\De(X)$ in $\mathcal M'(\mathbf P,\mathbf Q)$, as in Lemma~\ref{hard:lem:cseal}. Because $W_1,W_2$ have no incoming edges, they lie outside $\De(X)$ and hence outside $\mathbf S_C$, while $W_1,W_2\in\Pa(C)$. For every $U\in\mathbf S_C$, the parent and spouse conditions $\Pa(U)\subseteq\Pa(C)$ and $\SP(U)\subseteq\Pa(C)\cup\SP(C)$ therefore still hold (with $T_{I_A}$ having no edge from $W_1$ or $W_2$). Neither $W_1$ nor $W_2$ can start a discriminating path ending at $C$, since both are adjacent to $C$. Neither can be an internal collider, since both have no incoming arrowheads, and neither belongs to $\mathbf S_C$. Thus any discriminating path for a vertex in $\mathbf S_C$ ending at $C$ would avoid both new vertices, contrary to Lemma~\ref{hard:lem:cseal}. By Lemma~\ref{hard:lem:simultaneous-seal}, performing $[U,C]$ for $U\in\mathbf S_C$ in reverse topological order yields a Markov equivalent DMAG $\mathcal M'_C(\mathbf P,\mathbf Q)$ containing $X\leftrightarrow C$ and preserving all edges containing $B$, $W_1$, or $W_2$.

Now suppose $\mathbf P\cup\mathbf Q=\mathbf V(\mathbf H)$ and consider $\mathbf S_B=\Pa(B)\cap\De(A)$ in $\mathcal M'_C(\mathbf P,\mathbf Q)$, as in Lemma~\ref{hard:lem:bseal}. The vertex $C$ is still the only vertex nonadjacent to $B$, and $C$ is neither a parent nor a spouse of any vertex in $\mathbf S_B$. Because $W_1\to C$ and $W_2\to C$ remain directed into $C$ and neither $W_1$ nor $W_2$ belongs to a bi-directed edge, the vertices reachable from $C$ by a bi-directed path among $\Pa(B)$ still stay inside the set in \eqref{hard:eq:bk-bseal-entry-region}. Both $W_1$ and $W_2$ are adjacent to $B$, have no incoming arrowheads, and lie outside $\mathbf S_B$. By the same argument and Lemma~\ref{hard:lem:bseal}, there is no discriminating path for any $U\in\mathbf S_B$ ending at $B$. Performing $[U,B]$ for $U\in\mathbf S_B$ in reverse topological order yields a DMAG in the MEC of $\mathcal M'_0$ containing $X\leftrightarrow C$ and $A\leftrightarrow B$. Since the changes into $C$ and $B$ do not modify edges $AV_I$, we have $A\leftrightarrow V_I$ in this DMAG if and only if $I\in\mathbf P$.

\paragraph{The graph $\mathcal P'$ is the PAG of $\mathcal M'_0$, and (i)-(iii) hold.}
All unshielded colliders of $\mathcal M_0$ in Table~\ref{tab:pag-fixed-heads} remain unshielded colliders in $\mathcal M'_0$, so their arrowheads are invariant. For each new neighbor $Z$ of $W_1$ and $W_2$, the triple $\langle W_1,Z,W_2\rangle$ is an unshielded collider in $\mathcal M'_0$, so the arrowhead at $Z$ on $W_1Z$ and $W_2Z$ is invariant. The invariance of the arrowhead at $K_g^Y$ on $YK_g^Y$ follows by the same argument as in Lemma~\ref{pag:lem:valid-pag}: if a MAG in the MEC had a tail at $K_g^Y$ on $YK_g^Y$, then for a different hyperedge $\mathbf f$ both edges $YK_{(\mathbf f,0)}^Y$ and $YK_{(\mathbf f,1)}^Y$ would require arrowheads at $Y$, forming an unshielded collider at $Y$ whereas both edges point away from $Y$ in $\mathcal M'_0$. All tails of $\mathcal P_{\mathbf H}$ remain invariant by $\mathcal R_1$ as in Lemma~\ref{pag:lem:valid-pag}. Moreover, since there are invariant arrowheads at $X$ on $W_1X$ and at $K_g^X$ on $W_1K_g^X$, and $W_1\not\sim T_{I_A}$, rule $\mathcal R_1$ implies that $X\to T_{I_A}$ and $K_g^X\to T_{I_A}$ are invariant for every $X$-side gate $g$.

We verify that every circle of $\mathcal P'$ takes both a tail and an arrowhead in DMAGs in the MEC of $\mathcal M'_0$. Every circle outside the leaf pairs has a tail in $\mathcal M'_0$, and reversing each leaf edge $R_g^Y\to S_g^Y$ realizes both marks on $R_g^Y\leftrightcircle S_g^Y$. For arrowheads at the remaining circles:
\begin{itemize}[leftmargin=*]
\item On side $A$, the changes $[A,K_g^A]$ and singleton preparations $\mathbf P=\{I\}$ realize arrowheads at all circles not into $B$ or $C$, as in Lemma~\ref{hard:lem:promises}.
\item On side $X$, for $w\in\{W_1,W_2\}$, $[w,X]$ is legitimate directly in $\mathcal M'_0$ (since $w$ has no parents, no spouses, no other directed path to $X$, and is nonadjacent to the other vertex in $\Pa(X)\setminus\{w\}$). The change $[X,K_g^X]$ is legitimate in $\mathcal M'_0$ by step (1) above, after which $[w,K_g^X]$ is also legitimate because no other directed path from $w$ to $K_g^X$ remains and $w$ is nonadjacent to the sole remaining parent of $K_g^X$ other than $w$.
\item For each $I\in\mathbf V(\mathbf H)\setminus\{I_A\}$, preparing the independent singleton $\mathbf Q=\{I\}$ on side $X$ realizes arrowheads at $X$, at every gate $K_g^X$, and at every adjacent leaf on their edges to $T_I$. In the resulting DMAG, $\Pa(T_I)=\{W_1,W_2\}$ and no other directed path from $w\in\{W_1,W_2\}$ to $T_I$ remains, so $[w,T_I]$ is also legitimate. For a leaf adjacent to $T_{I_A}$ at a gate $g$, choosing the direction of the leaf edge that makes this leaf its source allows the change $[R_g^X,T_{I_A}]$ or $[S_g^X,T_{I_A}]$ directly in that canonical DMAG, since the leaf's only parent is $K_g^X\in\Pa(T_{I_A})$ and there is a tail at $K_g^X$ on the gate-leaf edge.
\item For edges into $C$, the transformation $\mathcal M'_C(\varnothing,\varnothing)$ realizes arrowheads at all circles on edges from $\mathbf S_C$ to $C$. Since every child of $w\in\{W_1,W_2\}$ other than $B,C$ belongs to $\mathbf S_C$ and $w$ is nonadjacent to every vertex in $\Pa(C)\setminus\{w\}=\{w'\}\cup\{V_I,U_I:I\in\mathbf V(\mathbf H)\}$, the change $[w,C]$ is then legitimate in $\mathcal M'_C(\varnothing,\varnothing)$. For each $U_I\rightarrowcircle C$, $[U_I,C]$ is legitimate in $\mathcal M'_0$ as in Lemma~\ref{hard:lem:proper-refinement}, since $W_1,W_2$ are adjacent to $C$ and nonadjacent to $U_I,F_I$.
\item For edges into $B$, we apply Lemma~\ref{hard:lem:simultaneous-seal} in $\mathcal M'_0$ with $\mathbf S=\Pa_{\mathcal M'_0}(B)=\mathbf V(\mathcal M'_0)\setminus\{B,C\}$. The changes are legitimate because $C$ is the only vertex nonadjacent to $B$ and has no outgoing edge or spouse in $\mathcal M'_0$. This realizes arrowheads at every circle into $B$, including $w\rightarrowcircle B$ and $A\rightarrowcircle B$.
\end{itemize}
Thus $\mathcal P'$ is the PAG of $\mathcal M'_0$. Every edge of $\mathcal P'$ except the leaf pairs contains an invariant arrowhead, and every leaf has an invariant incoming arrowhead from its gate, which rules out undirected edges and proves~(i). Part~(iii) follows from the construction of $\mathcal M'_C(\mathbf P,\mathbf Q)$ and the subsequent changes into $B$ above (taking $\mathbf Q=\mathbf V(\mathbf H)\setminus\mathbf P$, so $I_A\notin\mathbf Q$).

Finally, to prove~(ii), consider any $\mathcal M\in\mathbf M(\mathcal P')$ containing $X\leftrightarrow C$ and $A\leftrightarrow B$. Applying the same reasoning as in Lemma~\ref{pag:thm:reduction} to each gate $K_g^Y$ and its leaves $R_g^Y,S_g^Y$ (noting that for each hyperedge $\mathbf e$ and $Y\in\{A,X\}$, the two edges $YK_{(\mathbf e,0)}^Y$ and $YK_{(\mathbf e,1)}^Y$ point away from $Y$ in $\mathcal M'_0$, so they cannot form an unshielded collider at $Y$ in $\mathcal M$), we obtain that both $\mathbf P$ and $\mathbf Q$ are independent in $\mathbf H$. In $\mathcal M'_0$, $B$ and $C$ are nonadjacent and every edge containing $C$ (including $W_1\to C$ and $W_2\to C$) points into $C$, so $B\perp_m C\mid\mathbf V(\mathcal M'_0)\setminus\{B,C\}$ holds in $\mathcal M'_0$ and hence in $\mathcal M$. As in Lemma~\ref{pag:thm:reduction}, considering the path $\langle B,U_I,F_I,C\rangle$ for each $I\in\mathbf V(\mathbf H)$ implies $\mathbf P\cup\mathbf Q=\mathbf V(\mathbf H)$. Because $X\to T_{I_A}$ is invariant in $\mathcal P'$, we have $I_A\notin\mathbf Q$, and therefore $I_A\in\mathbf P$.
\end{proof}

\begin{proof}[Proof of Theorem~\ref{thm:general-head-hardness}]
We take $\mathbf E$ satisfying Lemma~\ref{pag:lem:source-restriction} in App.~\ref{app:exact-pag-hardness}. We obtain $\mathbf H,I_A,I_V$ by Lemma~\ref{lem:always-colorable-selector} and apply Lemma~\ref{lem:exclude-one-terminal} to $\mathbf H$ and $I_A$ to obtain the PAG $\mathcal P'=\mathcal P'_{\mathbf H,I_A}$. We specify two BK arrowheads at the two vertices $X$ and $A$, one at each vertex:
\[
 \mathbf{BK}=\{X\leftarrowast C,\ A\leftarrowast B\}.
\]
Both marks are circles in $\mathcal P'$. We ask whether the circle at $A$ on $AV_{I_V}$ can be a tail.

We take the valid two-coloring of $\mathbf H$ constructed in Lemma~\ref{lem:always-colorable-selector}(i), in which $I_A$ and $I_V$ have the same color, and let $\mathbf P$ be the color class containing $I_A$ and $\mathbf Q=\mathbf V(\mathbf H)\setminus\mathbf P$. Then $I_A,I_V\in\mathbf P$. By Lemma~\ref{lem:exclude-one-terminal}(iii), we can construct in polynomial time a DMAG in $\mathbf M(\mathcal P',\mathbf{BK})$ containing $A\leftrightarrow V_{I_V}$ (an arrowhead at $A$ on $AV_{I_V}$) and include it as part of the input. Thus BK is consistent for every hypergraph $\mathbf{E}$, including non-two-colorable hypergraphs.

Suppose a MAG $\mathcal M\in\mathbf M(\mathcal P',\mathbf{BK})$ has a tail at $A$ on $AV_{I_V}$. Since the arrowheads at $C$ on $XC$ and at $B$ on $AB$ are invariant in $\mathcal P'$, $\mathcal M$ contains $X\leftrightarrow C$ and $A\leftrightarrow B$. Let $\mathbf P$ and $\mathbf Q$ be the sets in Lemma~\ref{lem:exclude-one-terminal}(ii). They are independent in $\mathbf H$ and satisfy $\mathbf P\cup\mathbf Q=\mathbf V(\mathbf H)$ and $I_A\in\mathbf P$, while the tail at $A$ on $AV_{I_V}$ gives $I_V\notin\mathbf P$. Coloring $\mathbf P$ red and $\mathbf V(\mathbf H)\setminus\mathbf P\subseteq\mathbf Q$ blue yields a valid two-coloring of $\mathbf H$ in which $I_A$ and $I_V$ have different colors, so $\mathbf E$ is two-colorable by Lemma~\ref{lem:always-colorable-selector}(ii).

Conversely, if $\mathbf E$ is two-colorable, Lemma~\ref{lem:always-colorable-selector}(ii) gives a valid two-coloring of $\mathbf H$ in which $I_A$ and $I_V$ have different colors. Let $\mathbf P$ be the color class containing $I_A$ and $\mathbf Q=\mathbf V(\mathbf H)\setminus\mathbf P$, so $I_V\notin\mathbf P$. By Lemma~\ref{lem:exclude-one-terminal}(iii), there is a DMAG in $\mathbf M(\mathcal P',\mathbf{BK})$ with a tail at $A$ on $AV_{I_V}$. Hence
\[
 \exists\mathcal M\in\mathbf M(\mathcal P',\mathbf{BK})
 \text{ with a tail at $A$ on $AV_{I_V}$}
 \quad\Longleftrightarrow\quad
 \mathbf E\text{ is two-colorable}.
\]
Since $\mathbf{BK}$ is consistent and every endpoint in a MAG is either a tail or an arrowhead, the target is an invariant arrowhead exactly when $\mathbf E$ is non-two-colorable. Substituting the parameters of $\mathbf H$ from Lemma~\ref{lem:always-colorable-selector}(iii) into Lemma~\ref{lem:exclude-one-terminal}(iv) gives $6+4(r+2+16q)+12(18q)=14+4r+280q$ vertices and polynomially many edges, and Lemma~\ref{lem:exclude-one-terminal}(i) shows that every MAG in the MEC is a DMAG. Hence the two decision problems remain coNP-hard and NP-hard, respectively, without selection variables. Finally, since every PAG is a PMG compatible with local transformations, any procedure that identifies all invariant arrowheads for this BK class would decide this coNP-hard query, and therefore cannot run in polynomial time on all such inputs unless $\mathrm P=\mathrm{NP}$.
\end{proof}
\section{Examples and Their Proofs}\label{app:rule-examples}
We verify the nine-vertex input in Fig.~\ref{fig:small-head-example} and the gain on the connected PAG family in Apps.~\ref{app:small-head-example} and~\ref{app:linear-r15-gain}, respectively. We describe a further singleton-BK example in App.~\ref{app:additional-strict-examples} and verify it in App.~\ref{app:verify-further-singleton}. 

\subsection{Verification of the nine-vertex arrowhead example}
\label{app:small-head-example}
Table~\ref{tab:small-head-edges} lists all edges of the input in Fig.~\ref{fig:small-head-example}. All omitted pairs are nonadjacent. In particular, $C$ is adjacent to every other vertex, whereas $K\not\sim T_3$. The table describes $\mathbb M_0$ before incorporating BK. There is a fixed arrowhead on every edge other than $RS$, and both $R$ and $S$ have a fixed incoming arrowhead from $K$. Thus no consistent MAG contains an undirected edge.

\begin{table}[!hb]
\centering\small
\begin{tabular}{ll}
\toprule
Edges & Indices\\
\midrule
$X\rightarrowcircle C,\ A\rightarrowcircle C $ & \\
$X\rightarrowcircle T_i,\ T_i\to A,\ T_i\rightarrowcircle C$, & $i=1,2,3$\\
$T_i\leftrightarrow T_j$ & $1\le i<j\le3$\\
$X\rightarrowcircle K,\ K\to R,\ K\to S,\ R\leftrightcircle S$ & \\
$K\rightarrowcircle T_1,\ K\rightarrowcircle T_2,\ R\rightarrowcircle T_1,\ S\rightarrowcircle T_2$ & \\
$K\rightarrowcircle C,\ R\rightarrowcircle C,\ S\rightarrowcircle C$ & \\
\bottomrule
\end{tabular}
\caption{The nine vertices and all 25 edges of the input in Fig.~\ref{fig:small-head-example}. The BK changes only the mark at $X$ on $XC$.}
\label{tab:small-head-edges}
\end{table}

\begin{lemma}\label{lem:small-head-input}
The PMG in Table~\ref{tab:small-head-edges} is compatible with local transformations. A MAG satisfying the singleton BK arrowhead at $X$ on $XC$ exists. Before incorporating BK, the mark at $A$ on $AC$ is an arrowhead in one consistent MAG and a tail in another.
\end{lemma}
\begin{proof}
The only edge of the circle component is $R\leftrightcircle S$, so the component is chordal. To verify the balance condition, first consider a terminal $T_i$. Its only circle is on $T_iC$, and every vertex with an arrowhead into $T_i$ also has an arrowhead into $C$. At $K$, the incoming source is $X$, which has the required arrowheads at $T_1,T_2,C$. For each $L\in\{R,S\}$, its parent $K$ has the required marks at the other vertex in $\{R,S\}$, at the terminal adjacent to $L$, and at $C$. At $A$, each incoming terminal is a parent of $A$ and has a circle-arrowhead edge into $C$. The additional condition for a fixed parent therefore holds in every case. Since there is no tail-circle edge, the balance condition holds.

We change every circle-arrowhead edge into a directed edge and orient the remaining circle edge as either $R\to S$ or $S\to R$. We call these two graphs canonical. Their directed part follows the order $X,K$, the ordered pair $R,S$, the terminals, $A,C$. Their only nontrivial bi-directed component is the clique $\{T_1,T_2,T_3\}$, and no terminal is an ancestor of another terminal. Both graphs are therefore ancestral. A collider path with two or more internal vertices must have consecutive internal vertices in this terminal clique. An endpoint with an edge into an internal terminal must be $X,K,R,S$, or another terminal. None is a proper descendant of an internal terminal. Hence there is no inducing path between nonadjacent vertices, and both graphs are maximal.

In the canonical graph with $R\to S$, the parent sets of $R,S$ are $\{K\}$ and $\{K,R\}$, respectively, and their spouse sets are empty. The reversal of $RS$ thus satisfies \citet[Lemma~2]{conf/uai/ZhangS05}. The canonical MAGs are Markov equivalent, verifying the constructive condition. They have a tail at every source circle of a circle-arrowhead edge, and both marks at each endpoint of $R\leftrightcircle S$.

We next construct MAGs with arrowheads at the remaining circles. We write $[U,V]$ for the change of $U\to V$ to $ U\leftrightarrow V$, start with the canonical graph having $R\to S$, and consider the ordered list
\[
 \bigl([A,C],\ [T_1,C],\ [T_2,C],\ [T_3,C],\
       [S,C],\ [R,C],\ [K,C],\ [X,C]\bigr).
\]
We consider the vertices in reverse topological order. When we change $U\to C$ to $U\leftrightarrow C$, there is no other directed path from $U$ to $C$. Each parent of $U$ remains a parent of $C$, and each spouse of $U$ is a parent or spouse of $C$. Since every other vertex is adjacent to $C$, no discriminating path can end at $C$. Thus every change is legitimate. Stopping after $[U,C]$ gives an arrowhead at $U$ on $UC$. The MAG after the last change satisfies BK.

The table below shows how to obtain an arrowhead at each remaining source circle: in each row, we start from the canonical MAG with the specified direction of $RS$ and apply the listed mark changes in order.
\[
\begin{array}{c|c|l}
\text{Desired arrowhead}&\text{Direction of }RS&\text{Mark changes}\\\hline
R\text{ on }RT_1&R\to S&[R,T_1]\\
S\text{ on }ST_2&S\to R&[S,T_2]\\
K\text{ on }KT_1&R\to S&[R,T_1],[K,T_1]\\
K\text{ on }KT_2&S\to R&[S,T_2],[K,T_2]\\
X\text{ on }XT_1&R\to S&[R,T_1],[K,T_1],[X,T_1]\\
X\text{ on }XT_2&S\to R&[S,T_2],[K,T_2],[X,T_2]\\
X\text{ on }XT_3&R\to S&[X,T_3]\\
X\text{ on }XK&R\to S&[X,K].
\end{array}
\]
For $[R,T_1]$ or $[S,T_2]$, the parent $K$ of the changed source is a parent of the terminal adjacent to that leaf. The changed source has no spouse or other directed path to that terminal. No other parent of the terminal has an arrowhead from the changed source with which to start a discriminating path. For a change at $K$, the earlier change at $R$ or $S$ removes the only other directed path to the terminal. The parent $X$ is still a parent of the terminal. At this step $K$ has no spouse, and a discriminating path cannot start through $X$. For a change at $X$, the earlier changes remove every other directed path to the target. The root $X$ has no parent or spouse and is the only remaining parent of that target, so there is no discriminating path. We can check $[X,T_3]$ and $[X,K]$ in the same way. All listed changes are therefore legitimate by \citet[Lemma~1]{conf/uai/ZhangS05}.

Every resulting MAG has the non-circle marks in $\mathbb M_0$ and is Markov equivalent to the canonical MAGs. Together they realize both marks at all 18 circles, establishing the completeness condition. If $\mathcal P$ is their PAG, the MAGs realizing an arrowhead and a tail at each circle and agreement with a canonical MAG also show that $\mathbb M_0$ is a refinement of $\mathcal P$. Thus $\mathbb M_0$ is a PMG compatible with local transformations. The canonical MAG has $A\to C$, while the first change in the displayed list replaces it with $A\leftrightarrow C$. Both target marks therefore occur before incorporating BK, and the complete list establishes that a consistent MAG satisfies BK.
\end{proof}

\begin{lemma}\label{lem:nine-base-closure}
After the BK arrowhead at $X$ on $XC$ is incorporated into the graph of Table~\ref{tab:small-head-edges}, no rule in $\mathbf R_{\mathrm{base}}$ can orient any of the remaining 17 circles.
\end{lemma}
\begin{proof}
We first show that 16 of the circles still admit both marks. We take either canonical MAG in the proof of Lemma~\ref{lem:small-head-input}, or any MAG obtained by one of the rows of mark changes in that proof. Every vertex other than $C$ is still a parent of $C$. For any set of these parents closed under descendants outside $C$, we may change $Y\to C$ to $Y\leftrightarrow C$ for all its elements $Y$ in reverse topological order, by Lemma~\ref{hard:lem:simultaneous-seal}, since all parents and spouses of $Y$ are parents of $C$ before the changes and no discriminating path can end at $C$ (which is adjacent to every other vertex). Taking all eight parents imposes the BK and preserves every mark on edges not containing $C$. Thus the two canonical MAGs and the rows of mark changes in Lemma~\ref{lem:small-head-input} still realize both marks at each of the ten remaining circles on those edges. This construction also realizes an arrowhead at every source on an edge into $C$.

To realize a tail at $Y$ on $YC$, it suffices to choose one of these starting MAGs in which $X$ is not an ancestor of $Y$. We apply the preceding construction only to $X$ and its proper descendants other than $C$. For $Y\in\{K,R,S\}$, we use the row ending in $[X,K]$, and for $Y=T_i$, we use the row ending in $[X,T_i]$. In the first case $X$ has no directed edge to $K$, the only entrance from $X$ to the group $K,R,S$. In the second case the directed edge from $X$ to $T_i$ has been removed, as have all other directed paths from $X$ to $T_i$ by the legitimacy of $[X,T_i]$. We thus retain $Y\to C$ in each of the six cases.

By soundness, the only possible first update is therefore an arrowhead at $A$ on $AC$. In the graph immediately after BK, all marks at $C$ are arrowheads. Rule $\mathcal R_2$ would need a two-edge path from $C$ to $A$ with an arrowhead at the intermediate vertex on the first edge. Only $X$ has such an arrowhead, and $X$ is nonadjacent to $A$. Rule $\mathcal R_3$ would require circles at $C$. The remaining numbered rules $\mathcal R_1$-$\mathcal R_{14}$ either introduce a tail or require a tail on the tested edge. In particular, none can change $A\rightarrowcircle C$ to $A\leftrightarrow C$.

For $\mathcal R_{11}^{0}$ and $\mathcal R_{12}^{0}$, a possible directed path starting with $\langle A,C\rangle$ stops at $C$. Moreover, $C$ is not an ancestor of $A$ or any of its incoming neighbors $T_1,T_2,T_3$. This excludes both rules and the return required by \citet[Theorem~13]{arxiv/emilijaexpertknowledge}. Their Theorem~14 requires two spouses at the tested vertex, whereas $A$ has none. For $\mathcal R_{18}^{0}$ the required spouse of $C$ is $X$. The first neighbors on uncovered possible directed paths from $X$ to $A$ are exactly $T_1,T_2,T_3$. A path starting through $K$ can continue to $R$ or $S$, but from either leaf any further forward step gives a triple shielded by $K$. An immediate step from $K$ to a terminal or to $C$ is shielded by $X$. The three possible first neighbors are pairwise adjacent. The alternative unbridged-path premise also fails. The only circle edge is $R\leftrightcircle S$, and neither leaf is adjacent to $X$. This excludes the remote rule for minimal as well as uncovered paths. The remaining rules $\mathcal R_1^0$-$\mathcal R_{17}^0$ either duplicate cases already excluded above or only orient tails. Thus there is no first orientation.
\end{proof}

\subsection{Proof for the connected PAG family in Sec.~\ref{sec:strengthened-rules}}
\label{app:linear-r15-gain}
We extend the example in Fig.~\ref{fig:r15-small-example} by using the same two vertices $X,F_1$ in several copies. We verify that the resulting graph is a PAG. When checking the earlier rules, we also consider paths that pass from one copy to another through $X$.

\begin{proof}[Proof of Proposition~\ref{prop:linear-r15-gain}]
Fix an integer $m\ge1$. Let $\mathcal P_m$ have vertex set
\[
 \mathbf V(\mathcal P_m)
 =\{X,F_1\}\cup
 \bigcup_{i=1}^{m}
 \{F_{2,i},F'_{2,i},F_{3,i},F'_{3,i},F_{4,i},F_{5,i}\}.
\]
All copies share the edge $X\rightarrowcircle F_1$. For each $1\le i\le m$, the other edges in copy $i$ are
\begin{equation}\label{eq:linear-r15-edges}
\begin{aligned}
 &X\leftrightcircle F_{2,i},\quad X\leftrightcircle F'_{2,i},\quad F_{2,i}\rightarrowcircle F_1,\quad F'_{2,i}\rightarrowcircle F_1,\\
 &F_{3,i}\rightarrowcircle F_1,\quad F'_{3,i}\rightarrowcircle F_1,\quad F_{4,i}\rightarrowcircle F_1,\quad F_{2,i}\rightarrowcircle F_{3,i},\\
 &F'_{2,i}\rightarrowcircle F'_{3,i},\quad
   F_{4,i}\rightarrowcircle F_{3,i},\quad F_{4,i}\rightarrowcircle F'_{3,i},\quad F_{2,i}\to F_{5,i},\\
 &F'_{2,i}\to F_{5,i},\quad
   F_{3,i}\rightarrowcircle F_{5,i},\quad F'_{3,i}\rightarrowcircle F_{5,i},\quad
   F_{4,i}\rightarrowcircle F_{5,i}.
\end{aligned}
\end{equation}
All other pairs are nonadjacent. Thus any two copies share only $X$ and $F_1$, with no edges between the remaining six vertices of different copies. The graph has $6m+2$ vertices, $16m+1$ edges, and $16m+1$ circles. To obtain $H_m$, we need to change the circle at $X$ on $XF_1$ to an arrowhead. This specifies one endpoint mark because the arrowhead at $F_1$ is already in $\mathcal P_m$.

\paragraph{The input is a PAG.}
We construct $\mathcal M_0$ by orienting each circle-arrowhead edge as a directed edge and each circle edge away from $X$, which gives a DAG. We write
\[
 \mathbf L=\{F_{2,i},F'_{2,i}:1\le i\le m\}.
\]
The circle component of $\mathcal P_m$ is a star centered at $X$ with leaf set $\mathbf L$ (consisting of the $2m$ circle edges $XL$, $L\in\mathbf L$). In $\mathcal M_0$ we have $\mathbf{Pa}(X)=\varnothing$ and $\mathbf{Pa}(L)=\{X\}$ for every $L\in\mathbf L$. Thus, by \citet[Lemma~2]{conf/uai/ZhangS05}, reversing any one edge $X\to L$ yields a Markov equivalent DAG $\mathcal M_L$. These DAGs and $\mathcal M_0$ realize both marks at each endpoint of every edge $XL$. If all edges $XL$ ($L\in\mathbf L$) are directed, at most one may point into $X$ without creating an unshielded collider. These are precisely the orientations given by $\mathcal M_0$ and the DAGs $\mathcal M_L$.

For the remaining circles, we construct further MAGs in the same equivalence class. We write $[U,V]$ for the change of $U\to V$ to $ U\leftrightarrow V$. Starting from $\mathcal M_0$, we make the changes in the following four stages.
\begin{enumerate}[label=(\roman*),leftmargin=*]
\item $[F_{3,i},F_1]$ and $[F'_{3,i},F_1]$ for every $i$.
\item $[F_{2,i},F_1]$ and $[F'_{2,i},F_1]$ for every $i$.
\item $[X,F_1]$.
\item $[F_{4,i},F_1]$ for every $i$.
\end{enumerate}
The order within each stage is arbitrary. Let $\mathcal M_{\rm BK}$ be the resulting graph.

To check that the changes are legitimate, we use \citet[Lemma~1]{conf/uai/ZhangS05}. The parents of $F_{3,i}$ are $F_{2,i},F_{4,i}$, and both are still parents of $F_1$ at the time of the change. The same holds for $F'_{3,i}$ by symmetry. For $F_{2,i}$ or $F'_{2,i}$, the only parent is $X$, which is still a parent of $F_1$. The vertices $X$ and $F_{4,i}$ have no parents. Hence $\mathbf{Pa}(U)\subseteq\mathbf{Pa}(F_1)$ holds for each change $[U,F_1]$. The order of the changes ensures that, at the time of each change, there is no other directed path from its source to $F_1$. In particular, we finish stage (ii) in every copy before starting stage (iii). Then no directed path from $X$ reaches $F_1$ through any copy.

At the time of each change $[U,V]$, the vertex $U$ has no spouse. Suppose a discriminating path for $U$ ends at $V$. The vertex $Q$ immediately before $U$ satisfies $Q\to V$ and $U\ast\!\to Q$. Since $U$ has no spouse, there is another directed path $U\to Q\to V$, a contradiction. Thus every change is legitimate. The vertex $F_1$ is a sink in the initial DAG, and the changes only remove directed edges. Hence the order excludes other directed paths within a copy and through other copies.

For each $i$, we also construct the following MAGs.
\begin{enumerate}[label=(\alph*),leftmargin=*]
\item start from $\mathcal M_{F_{2,i}}$ and make $[F_{2,i},F_{3,i}]$.
\item start from $\mathcal M_{F'_{2,i}}$ and make $[F'_{2,i},F'_{3,i}]$.
\item start from $\mathcal M_0$ and make $[F_{4,i},F_{3,i}]$.
\item start from $\mathcal M_0$ and make $[F_{4,i},F'_{3,i}]$.
\item start from $\mathcal M_0$ and make $[F_{3,i},F_{5,i}]$, $[F'_{3,i},F_{5,i}]$, and $[F_{4,i},F_{5,i}]$, in this order.
\end{enumerate}
For each change $[U,V]$ in (a)-(d), the vertex $U$ has no parents. In (a), after reversing $XF_{2,i}$, a directed path from $F_{2,i}$ through $X$ follows a different edge $XL$ ($L\in\mathbf L$). It cannot return to $F_{3,i}$. The only other parent of $F_{3,i}$ is the root $F_{4,i}$, which cannot be reached. Thus there is no other directed path in (a). We can check (b) in the same way. In (c) and (d), $F_{4,i}$ cannot reach the other parent of the target, which also excludes another directed path. In (e), the parents of $F_{3,i}$ and $F'_{3,i}$ are parents of $F_{5,i}$ when the corresponding changes are made. After these changes, there is no other directed path from $F_{4,i}$ to $F_{5,i}$. For each change $[U,V]$, the vertex $U$ again has no spouse at the time of the change, so we can rule out a discriminating path in the same way. All the changes are legitimate.

All the resulting MAGs belong to the MEC of $\mathcal M_0$ and agree with every non-circle mark of $\mathcal P_m$. The DAG $\mathcal M_0$ realizes the tail at each source circle of a circle-arrowhead edge. The MAG $\mathcal M_{\rm BK}$ realizes all source arrowheads on edges into $F_1$. The MAGs in (a)-(d) realize the source arrowheads on edges into $F_{3,i},F'_{3,i}$, and (e) realizes the three source arrowheads on edges into $F_{5,i}$. Together with the reversals of the edges $X\to L$ ($L\in\mathbf L$) above, these MAGs realize both marks at every circle of $\mathcal P_m$.

We now show that the non-circle marks of $\mathcal P_m$ are invariant. Every fixed arrowhead of $\mathcal P_m$ occurs in an unshielded collider of $\mathcal M_0$. At $F_1$, we use
\[
\begin{gathered}
 X\to F_1\leftarrow F_{4,i},\quad
 F_{2,i}\to F_1\leftarrow F_{4,i},\quad
 F'_{2,i}\to F_1\leftarrow F_{4,i},\\
 X\to F_1\leftarrow F_{3,i},\quad
 X\to F_1\leftarrow F'_{3,i}.
\end{gathered}
\]
At $F_{3,i}$ and $F'_{3,i}$, we use
\[
 F_{2,i}\to F_{3,i}\leftarrow F_{4,i},\quad
 F'_{2,i}\to F'_{3,i}\leftarrow F_{4,i}.
\]
At $F_{5,i}$, we use
\[
 F_{2,i}\to F_{5,i}\leftarrow F'_{2,i},\quad
 F_{3,i}\to F_{5,i}\leftarrow F'_{3,i},\quad
 F_{4,i}\to F_{5,i}\leftarrow F_{2,i}.
\]
The end vertices of each triple are nonadjacent. Hence all $14m+1$ fixed arrowheads are invariant.

Let $\mathcal P'_m$ be the PAG of $\mathcal M_0$. By the MAGs above, every circle in $\mathcal P_m$ is also a circle in $\mathcal P'_m$. It remains to check the $2m$ tails at $F_{2,i},F'_{2,i}$ on the edges to $F_{5,i}$. Suppose the mark at $F_{2,i}$ is a circle in $\mathcal P'_m$. Then $\mathcal R_9$ applies to the uncovered possible directed path
\[
 \langle F_{2,i},X,F'_{2,i},F_{5,i}\rangle.
\]
Both edges $F_{2,i}X$ and $XF'_{2,i}$ have circles at both endpoints. The edge into $F_{5,i}$ has an invariant arrowhead there and a tail or a circle at the other endpoint. Also, $F_{2,i}\not\sim F'_{2,i}$ and $X\not\sim F_{5,i}$. The rule identifies an invariant tail at the tested endpoint, a contradiction. By symmetry (swapping $F_{2,i}$ and $F'_{2,i}$), applying $\mathcal R_9$ to $\langle F'_{2,i},X,F_{2,i},F_{5,i}\rangle$ identifies the tail at $F'_{2,i}$ on $F'_{2,i}\to F_{5,i}$. Therefore $\mathcal P'_m=\mathcal P_m$, so the input is a PMG compatible with local transformations.

\paragraph{Consistency with BK and the remaining circles on edges containing $X$.}
The MAG $\mathcal M_{\rm BK}$ contains $X\leftrightarrow F_1$ and therefore satisfies BK. It also has
\[
 \mathbf{Pa}(X)=\varnothing,\qquad
 \mathbf{Pa}(L)=\{X\},\qquad
 \mathbf{SP}(X)=\mathbf{SP}(L)=\{F_1\}
 \quad(L\in\mathbf L).
\]
By \citet[Lemma~2]{conf/uai/ZhangS05}, reversing any one edge $X\to L$ yields a Markov equivalent MAG that still satisfies BK. These $2m$ MAGs and $\mathcal M_{\rm BK}$ realize both marks at all $2m$ circles at $X$ and at the $2m$ circles at the opposite endpoints. Thus all these local marks remain undetermined after incorporating BK. The MAG $\mathcal M_{\rm BK}$ has $F_{4,i}\to F_{5,i}$ for each $i$, and the MAG in (e) has $F_{4,i}\leftrightarrow F_{5,i}$. Hence each target mark is a circle in the PAG.

\paragraph{None of the earlier rules can orient a circle.}
We write $\mathcal R_j^{0}$ for the rules of \citet{conf/icml/WangDZ25} (App.~\ref{sec:published-listing-rules}) and group the rules in $\mathbf R_{\mathrm{base}}$ by their premises in $H_m$.

In $H_m$, the only directed edges are $F_{2,i}\to F_{5,i}$ and $F'_{2,i}\to F_{5,i}$ ($1\le i\le m$), the only bi-directed edge is $X\leftrightarrow F_1$, and there is no undirected or tail-circle edge. The vertices $F_{2,i},F'_{2,i},F_{4,i}$ have no incoming arrowheads, whereas every mark at $F_1$ and $F_{5,i}$ is an arrowhead. Thus neither $F_1$ nor any $F_{5,i}$ can be an internal vertex on a possible directed path, and any possible directed path between vertices in different copies (outside $\{X,F_1\}$) must pass through $X$. Moreover, an uncovered possible directed path from $X$ through $F_{2,i}$ can end only at
\begin{equation}\label{eq:linear-r15-first-neighbors}
 F_{2,i},\quad F_{3,i},\quad\text{or}\quad F_{5,i},
\end{equation}
and similarly through $F'_{2,i}$ only at $F'_{2,i},F'_{3,i},$ or $F_{5,i}$: a step from $F_{2,i}$ to $F_1$ is shielded by $XF_1$, a step from $F_{3,i}$ to $F_1$ or $F_{5,i}$ is shielded by $F_{2,i}F_1$ or $F_{2,i}F_{5,i}$, and the marks at $F_{3,i}$ preclude steps to $F_{2,i}$ or $F_{4,i}$. Likewise, a possible directed path starting with a circle at $F_{3,i}$ or $F'_{3,i}$ reaches only $F_1$ or $F_{5,i}$, and one from $F_{4,i}$ cannot reach $X$ or $\mathbf L$.

\begin{itemize}[leftmargin=*]
\item \emph{Rules requiring absent edge patterns ($\mathcal R_2^{0},\mathcal R_5^{0}$-$\mathcal R_8^{0},\mathcal R_{11},\mathcal R_{13}^{0},\mathcal R_{15}^{0}$-$\mathcal R_{17}^{0}$, and \citet[Theorem~14]{arxiv/emilijaexpertknowledge}).} The circle component is a star (hence contains no circle cycle), there is no undirected or tail-circle edge, there is only one bi-directed edge ($X\leftrightarrow F_1$), and the only directed edges $L\to F_{5,i}$ ($L\in\mathbf L$) have neither an incoming arrowhead nor an incoming tail at $L$ and no outgoing edge from $F_{5,i}$. This immediately excludes $\mathcal R_2^{0}$, $\mathcal R_5^{0}$-$\mathcal R_8^{0}$, $\mathcal R_{11}$, $\mathcal R_{13}^{0}$, $\mathcal R_{15}^{0}$-$\mathcal R_{17}^{0}$, and Theorem~14.

\item \emph{Local triple and discriminating-path rules ($\mathcal R_1^{0},\mathcal R_3^{0},\mathcal R_4^{0},\mathcal R_{14}$).} The only vertices with both an incoming arrowhead and a circle are $X$, $F_{3,i}$, and $F'_{3,i}$. For $\mathcal R_1^{0}$, $F_1$ is adjacent to every $L\in\mathbf L$, and at $F_{3,i}$ each incoming neighbor in $\{F_{2,i},F_{4,i}\}$ is adjacent to both $F_1$ and $F_{5,i}$ (and likewise for $F'_{3,i}$ by symmetry), so no required unshielded triple exists. For $\mathcal R_3^{0}$, at $F_{3,i}$ (with incoming neighbors $F_{2,i},F_{4,i}$), the only candidates for $D$ are $F_1$ and $F_{5,i}$, whose edges to $F_{2,i},F_{4,i}$ have arrowheads rather than circles at $F_1,F_{5,i}$ (and similarly for $F'_{3,i}$). For $\mathcal R_4^{0}$ and $\mathcal R_{14}$, any discriminating or almost discriminating path must end at some $F_{5,i}$, and its first internal vertex (a parent of $F_{5,i}$) must be $F_{2,i}$ or $F'_{2,i}$, neither of which has an incoming arrowhead.

\item \emph{Possible-path, return-path, and unbridged-path rules ($\mathcal R_9^{0},\mathcal R_{10}^{0},\mathcal R_{11}^{0},\mathcal R_{12}^{0},\mathcal R_{14}^{0}$, and \citet[Theorem~13]{arxiv/emilijaexpertknowledge}).} For $\mathcal R_9^{0}$, any possible directed path into $F_1$ other than a single edge has its final triple shielded by $X\sim F_1$, $L\sim F_1$, or $F_{4,j}\sim F_1$. For $F_{3,i}$, neither $F_{2,i}$ nor $F_{4,i}$ can reach the other (and similarly for $F'_{3,i}$). For $F_{5,i}$, neither $F_{3,i}$ nor $F'_{3,i}$ has another possible directed path to $F_{5,i}$, while any path from $F_{4,i}$ through $F_{3,i}$ or $F'_{3,i}$ is shielded by $F_{4,i}F_{5,i}$. For $\mathcal R_{10}^{0}$, none of $F_{3,i},F'_{3,i},F_{4,i}$ can reach the parents $F_{2,i},F'_{2,i}$ of $F_{5,i}$. For $\mathcal R_{11}^{0}$ and Theorem~13, by \eqref{eq:linear-r15-first-neighbors} no uncovered possible directed path from $X$ reaches $\{X,F_1\}$, no path from $F_{3,i}$ (or $F'_{3,i}$) reaches $\{F_{2,i},F_{3,i},F_{4,i}\}$ (or $\{F'_{2,i},F'_{3,i},F_{4,i}\}$), and no other vertex with a circle has an incoming arrowhead or a directed return to itself. Any unbridged path requires a bi-directed edge between its outer vertices, which would have to be $X\leftrightarrow F_1$, yet no other vertex has an arrowhead into $X$. This rules out $\mathcal R_{12}^{0}$ and all unbridged-path conditions. Similarly, no pair of vertices satisfies conditions~(a)-(c) of the prior-to relation in App.~\ref{sec:published-listing-rules}. For (a), the only common neighbor of $F_{2,i}$ and $F_{5,i}$ is $F_{3,i}$, which has an arrowhead on $F_{3,i}F_{2,i}$ (and likewise for $F'_{2,i},F'_{3,i},F_{5,i}$). For (b), no vertex with a circle on its edge to $F_{5,i}$ can reach $F_{2,i}$, $F'_{2,i}$, or $X$. Condition~(c) requires an unbridged path. Hence $\mathcal R_{14}^{0}$ cannot apply.

\item \emph{Remote-arrowhead rule ($\mathcal R_{18}^{0}$).} The required bi-directed edge must be $X\leftrightarrow F_1$. No edge with a circle at its other endpoint has an arrowhead at $X$, so the target edge must be $A\rightarrowcircle F_1$ with $A$ in some copy $i$. By \eqref{eq:linear-r15-first-neighbors}, the first neighbors on uncovered possible directed paths from $X$ to $A$ are at most a singleton ($\{F_{2,i}\}$ for $F_{2,i}$ and $F_{3,i}$, $\{F'_{2,i}\}$ for $F'_{2,i}$ and $F'_{3,i}$, and $\varnothing$ for $F_{4,i}$). This rules out $\mathcal R_{18}^{0}$ for both minimal and uncovered paths.
\end{itemize}
Thus none of the rules in $\mathbf R_{\mathrm{base}}$ can make a first update to $H_m$.

\paragraph{Rule $\mathcal R_{16}$ identifies $m$ remote tails.}
In copy $i$, the conditions of $\mathcal R_{16}\mathrm{(ii)}$ are satisfied for the circle at $F_{4,i}$ on $F_{4,i}\rightarrowcircle F_{5,i}$ with $U=F_{4,i}$, $V=F_{5,i}$, and the BK vertex $X$. Both $F_{3,i}$ and $F'_{3,i}$ belong to $\mathbf Y$ in Def.~\ref{def:simple-return} with $R=F_1$, using edges in that copy. Also, $F_1\not\sim F_{5,i}$ and there is an arrowhead at $X$ on $XF_1$. The walks $\langle X,F_{2,i},F_{3,i}\rangle$ and $\langle X,F'_{2,i},F'_{3,i}\rangle$ are forward-forcing. Their first neighbors, $F_{2,i}$ and $F'_{2,i}$, are nonadjacent, and there is a circle at $X$ on both $XF_{2,i}$ and $XF'_{2,i}$. Assuming both arrowheads therefore leads to local conflict (ii). Hence $\mathcal R_{16}\mathrm{(ii)}$ identifies $F_{4,i}\to F_{5,i}$.

The conditions for all $m$ applications hold before any target is oriented. An update in one copy does not change the required edges, circle marks, or nonadjacencies in the other copies. Neither endpoint of a target edge is adjacent to $X$, and the $2m$ circles at $X$ remain undetermined. Thus $\mathcal R_{16}$ identifies $m$ remote tails that $\mathbf R_{\mathrm{base}}$ leaves unresolved.
\end{proof}

\subsection{A further singleton-BK example}\label{app:additional-strict-examples}

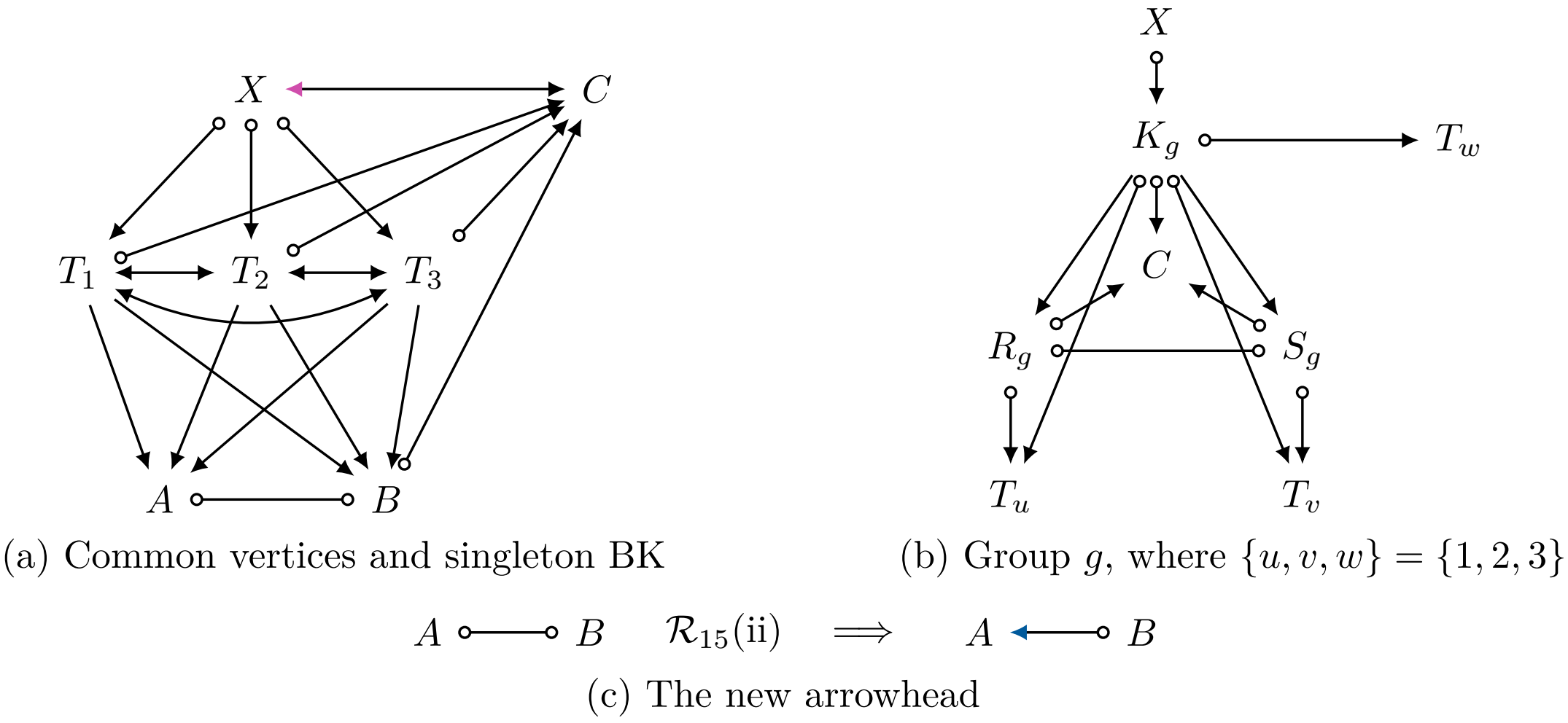
\begin{figure}[!hb]
\centering
\begin{minipage}[t]{.49\linewidth}\centering
\begin{tikzpicture}[scale=.98,every node/.style={magvertex,fill=white}]
\node (X) at (0,3.5) {$X$};
\node (C) at (3.2,3.5) {$C$};
\node (T1) at (-1.6,1.8) {$T_1$};
\node (T2) at (0,1.8) {$T_2$};
\node (T3) at (1.6,1.8) {$T_3$};
\node (A) at (-.85,-.3) {$A$};
\node (B) at (1.25,-.3) {$B$};
\draw[magedge,{Latex[length=4.4pt,width=4.1pt,color=bkpurple,fill=bkpurple]}-{Latex[length=4.4pt,width=4.1pt]}] (X)--(C);
\foreach \t in {T1,T2,T3}{\draw[ch] (X)--(\t);\draw[th] (\t)--(A);\draw[th] (\t)--(B);\draw[ch] (\t)--(C);}
\draw[hh] (T1)--(T2);\draw[hh] (T2)--(T3);\draw[hh] (T1) to[bend right=24] (T3);
\draw[cc] (A)--(B);\draw[ch] (B)--(C);
\end{tikzpicture}
\par\small (a) Common vertices and singleton BK
\end{minipage}\hfill
\begin{minipage}[t]{.49\linewidth}\centering
\begin{tikzpicture}[scale=.98,every node/.style={magvertex,fill=white}]
\node (X) at (0,3.7) {$X$};
\node (K) at (0,2.6) {$K_g$};
\node (R) at (-1.35,.65) {$R_g$};
\node (S) at (1.35,.65) {$S_g$};
\node (Tu) at (-1.35,-.7) {$T_u$};
\node (Tv) at (1.35,-.7) {$T_v$};
\node (Tw) at (2.8,2.6) {$T_w$};
\node (C) at (0,1.45) {$C$};
\draw[ch] (X)--(K);\draw[th] (K)--(R);\draw[th] (K)--(S);\draw[cc] (R)--(S);
\draw[ch] (K)--(Tu);\draw[ch] (K)--(Tv);\draw[ch] (K)--(Tw);
\draw[ch] (R)--(Tu);\draw[ch] (S)--(Tv);
\draw[ch] (K)--(C);\draw[ch] (R)--(C);\draw[ch] (S)--(C);
\end{tikzpicture}
\par\small (b) Group $g$, where $\{u,v,w\}=\{1,2,3\}$
\end{minipage}
\par\medskip
\begin{tikzpicture}[scale=.82,every node/.style={magvertex,fill=white}]
\node (A0) at (0,0) {$A$};\node (B0) at (1.8,0) {$B$};\draw[cc] (A0)--(B0);
\node[font=\small] at (3.9,0) {$\mathcal R_{15}\mathrm{(ii)}\quad\Longrightarrow$};
\node (A1) at (6.1,0) {$A$};\node (B1) at (7.9,0) {$B$};
\draw[magedge,{Latex[length=4.4pt,width=4.1pt,color=ruleblue,fill=ruleblue]}-{Circle[open,length=3.4pt,width=3.4pt]}] (A1)--(B1);
\end{tikzpicture}
\par\small (c) The new arrowhead
\caption{An arrowhead identified by $\mathcal R_{15}\mathrm{(ii)}$ after incorporating singleton BK. The graph is the union of Fig.~\ref{fig:new-head-strict}(a) and two copies of Fig.~\ref{fig:new-head-strict}(b), with the same named vertices identified. Table~\ref{tab:new-head-strict-edges} lists all edges. The input $\mathbb M_0$ is obtained by replacing the purple arrowhead with a circle. After orienting the one circle specified by BK, no rule in $\mathbf R_{\mathrm{base}}$ can orient a circle, whereas $\mathcal R_{15}\mathrm{(ii)}$ identifies the blue arrowhead in Fig.~\ref{fig:new-head-strict}(c). The input conditions and the comparison with $\mathbf R_{\mathrm{base}}$ are verified in App.~\ref{app:verify-further-singleton}.}
\label{fig:new-head-strict}
\end{figure}

\paragraph{Identifying an arrowhead beyond the earlier rules.}
We present an example in which none of the rules in $\mathbf R_{\mathrm{base}}$ can orient a circle after incorporating singleton BK. The input $\mathbb M_0$ has the vertices $X,A,B,C,T_1,T_2,T_3$ and two groups $K_g,R_g,S_g$, $g=1,2$. The leaves in groups 1 and 2 are connected to the terminal pairs $(T_1,T_2)$ and $(T_2,T_3)$, respectively. Table~\ref{tab:new-head-strict-edges} lists all edges. A pair not listed in the table is nonadjacent. The singleton BK specifies an arrowhead at $X$ on $XC$. Figure~\ref{fig:new-head-strict} shows this mark in purple.

\begin{table}[!hb]
\centering\small
\begin{tabularx}{\linewidth}{@{}lX@{}}
\toprule
Part & Edges in $\mathbb M_0$\\
\midrule
Common vertices & $X\rightarrowcircle C$, $A\leftrightcircle B$, $B\rightarrowcircle C$; $X\rightarrowcircle T_i$, $T_i\to A$, $T_i\to B$, $T_i\rightarrowcircle C$ for $i=1,2,3$; $T_i\leftrightarrow T_j$ for $i<j$.\\[3pt]
Group $g$ & $X\rightarrowcircle K_g$, $K_g\to R_g$, $K_g\to S_g$, $R_g\leftrightcircle S_g$; $K_g\rightarrowcircle T_i$ for $i=1,2,3$; $R_g\rightarrowcircle T_u$, $S_g\rightarrowcircle T_v$; $K_g\rightarrowcircle C$, $R_g\rightarrowcircle C$, $S_g\rightarrowcircle C$. Here $(u,v)=(1,2)$ for $g=1$ and $(u,v)=(2,3)$ for $g=2$.\\
\bottomrule
\end{tabularx}
\caption{The complete edge list for Figs.~\ref{fig:new-head-strict} and~\ref{fig:new-head-full}. The input has 13 vertices and 42 edges. In particular, $K_1$ and $K_2$ are nonadjacent, and neither $A$ nor $B$ is adjacent to $X$.}
\label{tab:new-head-strict-edges}
\end{table}

The forward-forcing walks from $X$ to $A$ start through $T_1,T_2,T_3$. For $g=1,2$, the path $\langle R_g,S_g\rangle$ is unbridged relative to $\{T_g,T_{g+1}\}$, and both vertices belong to $\mathbf U_X(K_g)$ via $K_g\to R_g$ and $K_g\to S_g$. Thus, under the three assumed arrowheads at $X$, condition (c) gives an arrowhead at $X$ on each of $XK_1$ and $XK_2$. Since $K_1$ and $K_2$ are nonadjacent, these arrowheads form a new unshielded collider at $X$. Thus the three requested arrowheads lead to a local conflict at $X$. Requesting the arrowheads for any two of $\{T_1,T_2,T_3\}$ leads to no local conflict. Moreover, $C\in\mathbf{U}_A(B)$ through the uncovered walk $\langle A,B,C\rangle$, and $C\in \mathcal{A}_X(H)$. Rule $\mathcal R_{15}\mathrm{(ii)}$ therefore identifies the arrowhead at $A$ on $AB$.

At least one of $XT_1,XT_2,XT_3$ must point out of $X$, forming $X\to T_i\to A$. A tail at $A$ on $AB$ then implies $A\to B\to C$, which contradicts the BK arrowhead on $XC$. The earlier rule for remote arrowheads cannot detect this conflict: its first neighbors $T_1,T_2,T_3$ are pairwise adjacent, and the vertices $R_g,S_g$ on the unbridged paths are not neighbors of $X$. We check the other rules in $\mathbf R_{\mathrm{base}}$ in App.~\ref{app:verify-further-singleton}.

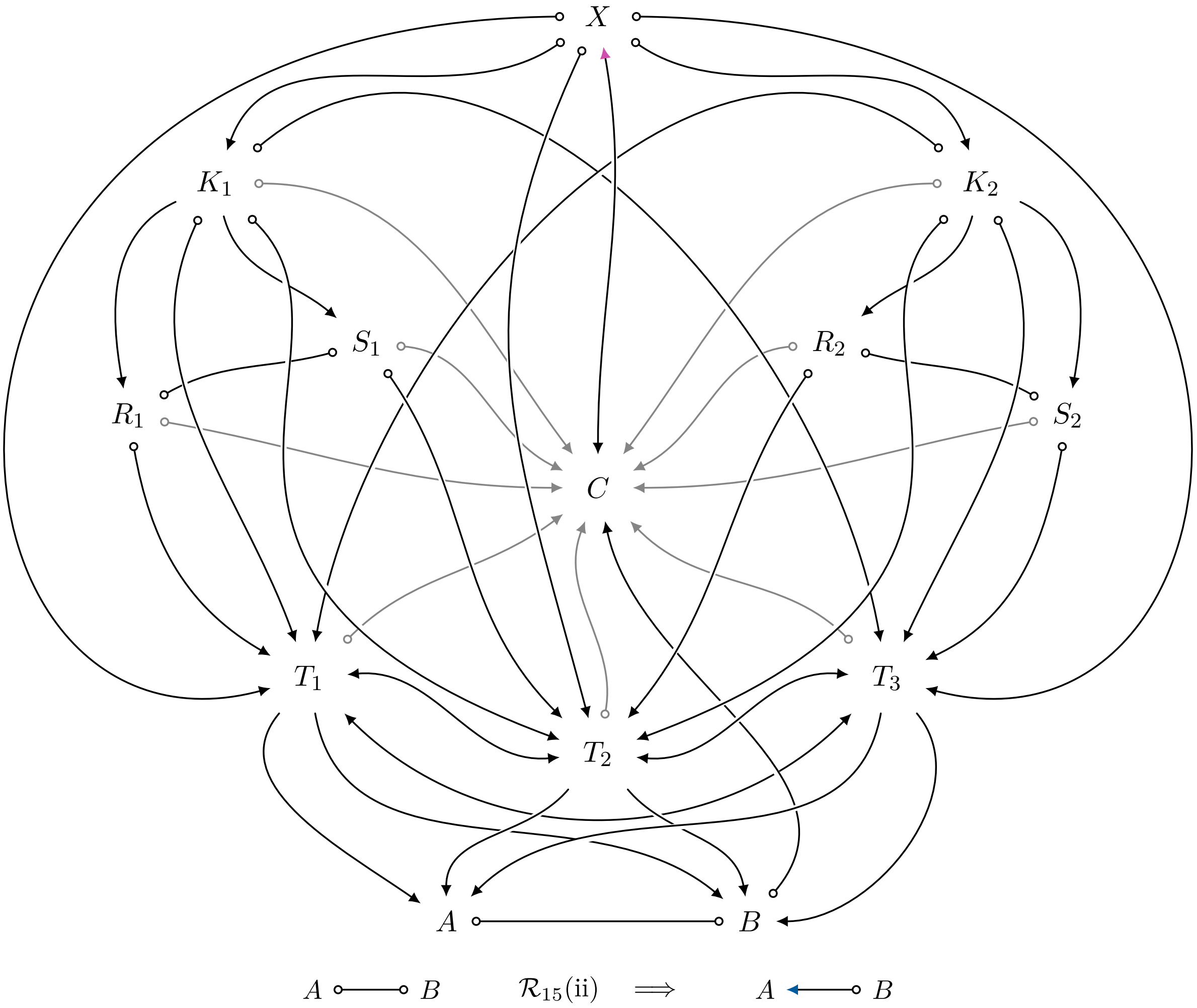
\begin{figure}[!hb]
\centering
\begin{tikzpicture}[x=.95cm,y=1cm,
  every node/.style={magvertex,fill=white,font=\normalsize,inner sep=3pt,outer sep=2.4pt},
  every path/.style={line cap=round},
  full edge/.style={preaction={draw=white,line width=2.25pt,arrows=-}}]
\node[inner sep=5.3pt] (X) at (0,6.7) {$X$};
\node[inner sep=5.3pt] (K1) at (-5.3,4.5) {$K_{1}$};
\node[inner sep=5.3pt] (K2) at (5.3,4.5) {$K_{2}$};
\node[inner sep=3pt] (R1) at (-6.5,1.45) {$R_{1}$};
\node[inner sep=3pt] (S1) at (-3.2,2.4) {$S_{1}$};
\node[inner sep=3pt] (R2) at (3.2,2.4) {$R_{2}$};
\node[inner sep=3pt] (S2) at (6.5,1.45) {$S_{2}$};
\node[inner sep=6.3pt] (C) at (0,0.5) {$C$};
\node[inner sep=6.3pt] (T1) at (-4,-2) {$T_{1}$};
\node[inner sep=6.3pt] (T2) at (0,-3.0) {$T_{2}$};
\node[inner sep=6.3pt] (T3) at (4,-2) {$T_{3}$};
\node[inner sep=3pt] (A) at (-2.1,-5.2) {$A$};
\node[inner sep=3pt] (B) at (2.1,-5.2) {$B$};
\draw[full edge,ch,black!48] (T1) to[out=45,in=-143] (C); 
\draw[full edge,ch,black!48] (T2) to[out=80,in=-111] (C); 
\draw[full edge,ch,black!48] (T3) to[out=135,in=-46] (C); 
\draw[full edge,ch,black!48] (K1) to[out=0,in=127] (C);
\draw[full edge,ch,black!48] (R1) to[out=-10,in=180] (C); 
\draw[full edge,ch,black!48] (S1) to[out=-5,in=154] (C); 
\draw[full edge,ch,black!48] (K2) to[out=180,in=53] (C); 
\draw[full edge,ch,black!48] (R2) to[out=185,in=26] (C); 
\draw[full edge,ch,black!48] (S2) to[out=190,in=0] (C); 
\draw[full edge,hh] (T1) to[out=-45,in=225] (T3); 
\draw[full edge,ch] (K1) to[out=40,in=100] (T3); 
\draw[full edge,ch] (K2) to[out=140,in=80] (T1); 
\draw[full edge,magedge,{Latex[length=4.4pt,width=4.1pt,color=bkpurple,fill=bkpurple]}-{Latex[length=4.4pt,width=4.1pt]}] (X) to[out=-80,in=90] (C); 
\draw[full edge,cc] (A) -- (B); 
\draw[full edge,ch] (B) to[out=50,in=-78] (C); 
\draw[full edge,ch] (X) .. controls (-10.5,6.6) and (-9.5,-3.4) .. (T1); 
\draw[full edge,ch] (X) to[out=-115,in=105,looseness=1.12] (T2); 
\draw[full edge,ch] (X) .. controls (10.5,6.6) and (9.5,-3.4) .. (T3); 
\draw[full edge,th] (T1) to[out=-130,in=145] (A); 
\draw[full edge,th] (T1) to[out=-80,in=140] (B); 
\draw[full edge,th] (T2) to[out=-130,in=90] (A); 
\draw[full edge,th] (T2) to[out=-50,in=100] (B); 
\draw[full edge,th] (T3) to[out=-100,in=45] (A); 
\draw[full edge,th] (T3) to[out=-50,in=0] (B); 
\draw[full edge,hh] (T1) to[out=5,in=185] (T2); 
\draw[full edge,hh] (T2) to[out=-5,in=175] (T3); 
\draw[full edge,ch] (X) to[out=-145,in=70] (K1); 
\draw[full edge,th] (K1) to[out=-155,in=100] (R1); 
\draw[full edge,th] (K1) to[out=-75,in=140] (S1); 
\draw[full edge,cc] (R1) to[out=30,in=195] (S1); 
\draw[full edge,ch] (K1) to[out=-115,in=110] (T1); 
\draw[full edge,ch] (K1) .. controls (-3.0,2.4) and (-6.8,-0.6) .. (T2); 
\draw[full edge,ch] (R1) to[out=-80,in=150] (T1); 
\draw[full edge,ch] (S1) to[out=-55,in=135] (T2); 
\draw[full edge,ch] (X) to[out=-35,in=110] (K2); 
\draw[full edge,th] (K2) to[out=-105,in=40] (R2); 
\draw[full edge,th] (K2) to[out=-25,in=80] (S2); 
\draw[full edge,cc] (R2) to[out=-15,in=150] (S2); 
\draw[full edge,ch] (K2) .. controls (3.0,2.4) and (6.8,-0.6) .. (T2); 
\draw[full edge,ch] (K2) to[out=-65,in=65] (T3); 
\draw[full edge,ch] (R2) to[out=-125,in=50] (T2); 
\draw[full edge,ch] (S2) to[out=-100,in=25] (T3); 
\pgfresetboundingbox
\path[use as bounding box] (-8.35,-5.6) rectangle (8.35,7.1);
\end{tikzpicture}
\par\medskip
\begin{tikzpicture}[every node/.style={magvertex,fill=white}]
\node (A0) at (0,0) {$A$}; \node (B0) at (1.55,0) {$B$};
\draw[cc] (A0)--(B0);
\node[font=\small] at (3.75,0) {$\mathcal R_{15}\mathrm{(ii)}\quad\Longrightarrow$};
\node (A1) at (5.95,0) {$A$}; \node (B1) at (7.5,0) {$B$};
\draw[magedge,{Latex[length=4.4pt,width=4.1pt,color=ruleblue,fill=ruleblue]}-{Circle[open,length=3.4pt,width=3.4pt]}] (A1)--(B1);
\end{tikzpicture}
\caption{All 13 vertices and 42 edges listed in Table~\ref{tab:new-head-strict-edges} are shown. The graph combines Fig.~\ref{fig:new-head-strict}(a) and two copies of Fig.~\ref{fig:new-head-strict}(b). The purple arrowhead is the singleton BK at $X$ on $XC$. Replacing it with a circle recovers $\mathbb M_0$. Every other mark is shown before applying the orientation rules. Gray edges connect $K_g,R_g,S_g$ and $T_i$ to $C$. In particular, $AB$ remains a circle edge in the full graph. The diagram at the bottom shows the blue arrowhead obtained by $\mathcal R_{15}\mathrm{(ii)}$.}
\label{fig:new-head-full}
\end{figure}

Figure~\ref{fig:new-head-full} shows both groups of Fig.~\ref{fig:new-head-strict} after incorporating singleton BK and before applying any orientation rule. The diagram at the bottom shows the orientation obtained on $AB$.

\subsection{Verification of the further singleton-BK example}
\label{app:verify-further-singleton}
We briefly verify that the 13-vertex PMG $\mathbb M_0$ in Table~\ref{tab:new-head-strict-edges} (App.~\ref{app:additional-strict-examples}) is compatible with local transformations, that the singleton BK arrowhead at $X$ on $XC$ is consistent, and that no rule in $\mathbf R_{\mathrm{base}}$ applies after incorporating BK, whereas $\mathcal R_{15}\mathrm{(ii)}$ orients $A\leftarrow\!\circ B$.

\paragraph{Input validity and BK consistency.}
The circle component consists of the three disjoint edges $AB$, $R_1S_1$, and $R_2S_2$, so it is chordal. There is no tail-circle edge, and direct inspection of Table~\ref{tab:new-head-strict-edges} verifies the balance condition at every vertex with an incoming arrowhead and a circle (namely $A,B,T_i,K_g,R_g,S_g$). Turning every circle-arrowhead edge into a directed edge and choosing the direction of $AB$, $R_1S_1$, and $R_2S_2$ independently yields eight canonical graphs with directed topological order $X$, groups, terminals, $\{A,B\}$, $C$ and unique nontrivial bi-directed component $\{T_1,T_2,T_3\}$. As in Lemma~\ref{lem:small-head-input}, each canonical graph is a DMAG, and reversing any of the three circle edges preserves Markov equivalence by \citet[Lemma~2]{conf/uai/ZhangS05}; this verifies the constructive condition and realizes both marks on all three circle edges.

To realize an arrowhead at every remaining circle, we write $[U,V]$ for replacing $U\to V$ with $U\leftrightarrow V$ and verify legitimacy by \citet[Lemma~1]{conf/uai/ZhangS05} as in Lemma~\ref{lem:small-head-input}. Here $A$ is the only vertex nonadjacent to $C$. When $B\to A$, all edges containing $A$ point into $A$ throughout the changes into $C$. Hence a path starting at $A$ cannot have a collider at its first internal vertex and cannot be a discriminating path ending at $C$. Starting from the canonical DMAG with $B\to A$ and $R_g\to S_g$, applying the ordered sequence
\[
\mathcal L = \bigl([B,C],\ [T_1,C],\ [T_2,C],\ [T_3,C],\ [S_1,C],\ [R_1,C],\ [K_1,C],\ [S_2,C],\ [R_2,C],\ [K_2,C]\bigr)
\]
followed by $[X,C]$ removes every other directed path into $C$ before each change and realizes an arrowhead at every source circle into $C$; the final DMAG satisfies the BK arrowhead at $X$ on $XC$. For circles not into $C$, the same sequences as in Lemma~\ref{lem:small-head-input} apply in each group $g\in\{1,2\}$: $[R_g,T_u]$ (from $R_g\to S_g$), $[S_g,T_v]$ (from $S_g\to R_g$), $[K_g,T_i]$ (after the corresponding leaf change if adjacent), $[X,T_i]$ (after all leaf and group changes to $T_i$ in both groups), and $[X,K_g]$ directly in a canonical DMAG. Together these DMAGs establish completeness, so $\mathbb M_0$ is a PMG compatible with local transformations.

\paragraph{Closure under $\mathbf R_{\mathrm{base}}$ and gain of $\mathcal R_{15}\mathrm{(ii)}$.}
By completeness of $\mathbb M_0$, no sound rule applies before BK. After adding the arrowhead at $X$ on $XC$, we check the premises enabled by this new arrowhead:
\begin{itemize}[leftmargin=*]
\item \emph{Local and discriminating-path rules ($\mathcal R_1$-$\mathcal R_{14}$).} At $X$, the only incoming arrowhead is from $C$, which is adjacent to every other neighbor of $X$ with a circle at $X$. Hence neither $\mathcal R_1$ nor $\mathcal R_3$ applies. Since $X$ has no tail or child, $C$ has no parent, and there is no undirected or tail-circle edge, none of $\mathcal R_2$ or $\mathcal R_5$-$\mathcal R_{13}$ can be triggered. For $\mathcal R_4$ and $\mathcal R_{14}$, $X$ has no child and therefore cannot be an internal vertex (before the penultimate vertex) on a discriminating or almost discriminating path, while no new parent or collider arrowhead is added elsewhere.
\item \emph{Earlier BK path rules ($\mathcal R_{11}^{0}$, $\mathcal R_{12}^{0}$, $\mathcal R_{14}^{0}$, $\mathcal R_{18}^{0}$, and \citet[Theorems~13-14]{arxiv/emilijaexpertknowledge}).} At $X$, any uncovered possible directed path through $T_i$ stops within $\{T_i,A,B\}$, and any such path through $K_g$ stops within $\{K_g,R_g,S_g\}$, because extending such a path to $C$ would create a triple shielded by $XC$, $T_iC$, or $K_gC$. No such path reaches $\{X,C\}$, so neither $\mathcal R_{11}^{0}$ nor Theorem~13 applies. The only candidate unbridged circle paths are $\langle R_g,S_g\rangle$ with outer vertices $T_u,T_v$. For $\mathcal R_{12}^{0}$ at $X$, the reference set is $\{X,C\}$, which contains neither $T_u$ nor $T_v$. In condition (c) of the prior-to relation at $X$, the set $\{C,F_{i+1}\}$ contains at most one of $T_u,T_v$. Hence neither reference set contains both outer vertices as required by Def.~\ref{def:unbridged path}. Conditions (a) and (b) also fail, since no vertex in $\mathcal C_X(H)$ has a parent in $H$. Thus $\mathcal R_{12}^{0}$ does not apply at $X$, and the prior-to relation at $X$ is empty, ruling out $\mathcal R_{14}^{0}$ there. Because BK adds only the single bi-directed edge $X\leftrightarrow C$, neither $X$ nor $C$ acquires two spouses and no other vertex gains a spouse. Thus Theorem~14 cannot be newly triggered. For $\mathcal R_{18}^{0}$ with $X\leftrightarrow C$, every target $V\rightarrowcircle C$ other than $B\rightarrowcircle C$ has only one first neighbor on minimal or uncovered possible directed paths from $X$. For $B\rightarrowcircle C$, the first neighbors $\{T_1,T_2,T_3\}$ are pairwise adjacent and $R_g,S_g\notin\mathcal C_X(H)$. Hence $\mathcal R_{18}^{0}$ also fails.
\end{itemize}
Thus no rule in $\mathbf R_{\mathrm{base}}$ can orient any circle after BK. As shown in App.~\ref{app:additional-strict-examples}, however, $\mathcal R_{15}\mathrm{(ii)}$ applies at $A$ on $AB$ using $\mathbf F_X(\{A\})=\{T_1,T_2,T_3\}$ and $C\in\mathbf U_A(B)\cap\mathcal A_X(H)$. Assuming arrowheads at $X$ on the edges to $\{T_1,T_2,T_3\}$ implies $X\leftrightarrow K_1$ and $X\leftrightarrow K_2$ by Def.~\ref{def:joint-prior-simple}(c), which creates a forbidden unshielded collider at $X$. Rule $\mathcal R_{15}\mathrm{(ii)}$ therefore orients $A\leftarrow\!\circ B$. (All invariant marks on the corresponding 13-vertex PAG are also verified by complete enumeration in App.~\ref{app:experimental-controls}.)

\section{Computational Details and Supplementary Results}\label{app:experimental-details}
\setlength{\intextsep}{6pt plus 2pt minus 2pt}
\setlength{\textfloatsep}{10pt plus 2pt minus 2pt}

We describe how we generate the PAGs and choose BK in App.~\ref{app:experimental-inputs}, and present the results for one BK mark, multiple BK marks, and the constructed examples in Apps.~\ref{app:experimental-cells}-\ref{app:experimental-controls}. In App.~\ref{app:experimental-omissions}, we report the whole-graph checks and the endpoint checks on the hypergraph pairs, including the pair constructed from the Fano hypergraph (Sec.~\ref{sec:fano-omission}). Running times are given in App.~\ref{app:experimental-cost}.

\subsection{Graph generation and BK selection}\label{app:experimental-inputs}

The random sample in the tables consists of the ER and modular PAGs. As described in Sec.~\ref{sec:rule-gains}, we draw the partition into observed and latent vertices independently of the topological order (and, for the modular model, draw the group partition independently of both), and sample forward edges independently with the probabilities given there. From each DAG, we obtain the induced MAG on the observed vertices and construct its PAG by orienting all unshielded colliders and applying the complete observational rules until closure, using the MAG to determine collider status on discriminating paths. Finally, we draw the BK arrowhead uniformly from the circle endpoints of the PAG that are arrowheads in the induced MAG.

To generate larger PAGs from the tail examples, we use the graphs for $m=1$ and $m=4$ in Proposition~\ref{prop:linear-r15-gain}, denoted by G1 and G4 (the two \emph{cores}) in the tables below. They have 8 observed vertices and 17 edges, and 26 observed vertices and 65 edges, respectively. Equation~\eqref{eq:linear-r15-edges} in App.~\ref{app:linear-r15-gain} specifies their edges. For each core, we take a fixed MAG consistent with its BK, retain its directed edges, and replace each bi-directed edge with a separate latent root pointing to both endpoints, yielding 6 latent roots for G1 and 21 for G4. Using $\lceil 0.2n_{\rm obs}\rceil$ latent vertices for a background with $n_{\rm obs}$ observed vertices, we add a background of 42 observed and 9 latent vertices to G1, and 24 observed and 5 latent vertices to G4.

For each background, we choose ER or modular generation with probability $1/2$. For a background with $N$ vertices, including the latent vertices, the forward edge probability is $6/(N-1)$ in the ER case. In the modular case the probabilities are $4.8/11$ within modules and $1.2/(N-12)$ between modules. We use modules of size 12, with a final smaller module when needed. We merge the topological orders of the core and background at random into a single topological order while preserving the internal order of each. We then add four forward edges between observed core and background vertices, excluding $X$. The four edges initially involve at least two observed core vertices.

For each core, we generate 100 instances that retain all core edges and 100 in which we replace one internal core edge and one connecting edge. For the instances with edge changes, we delete one internal core edge (chosen from the whole core DAG, including edges out of latent roots) and add a forward edge within the core pointing to an observed core vertex, while making an analogous replacement among the four connecting edges. Every added edge respects the combined topological order and was absent before deletion, and the requirement of involving at least two observed core vertices applies to the initial four connecting edges.

We obtain the induced MAG and its PAG again after adding the background or changing the edges. We retain an instance if the resulting PAG is connected, using at most ten attempts per instance. Adding the background can change which marks are invariant, and replacing an edge can break a path used in the original example. We therefore compare the methods on each resulting PAG and check the identified marks independently.

As in the random sample, we select BK from the circle endpoints that are arrowheads in the induced MAG (called \emph{eligible} candidates). For the G1 and G4 instances, we sample at most 32 eligible candidates (including the original BK at $X$ whenever eligible) and rank them by short return paths and local conflicts. We keep the original BK at $X$ together with the highest-ranked alternative when it is eligible, and otherwise keep the top two candidates. After applying the local initialization and the earlier rules of \citet{conf/icml/WangDZ25} to each retained candidate, we re-rank the resulting graphs by the same features and select the highest-ranked candidate, breaking ties at random. All input PAGs and BK are fixed before the final rule comparison.

\subsection{Results for one BK mark}\label{app:experimental-cells}

\begin{table}[!hb]
\centering\small
\setlength{\tabcolsep}{4pt}
\begin{tabularx}{\linewidth}{@{}Xrrrrr@{}}
\toprule
Cell & Instances & \shortstack{Instances with\\additional tails} & \shortstack{Extra\\tails} & \shortstack{Complete\\enumeration} & \shortstack{Both marks\\verified} \\
\midrule
Random ER & 100 & 0 & 0 & 42 & 58 \\
Random modular & 100 & 0 & 0 & 49 & 51 \\
G1 background only & 100 & 4 & 4 & 98 & 2 \\
G1 background and edge changes & 100 & 0 & 0 & 94 & 6 \\
G4 background only & 100 & 46 & 121 & 100 & 0 \\
G4 background and edge changes & 100 & 37 & 65 & 99 & 1 \\
Total & 600 & 87 & 190 & 482 & 118 \\
\bottomrule
\end{tabularx}
\caption{Results on the 600 primary instances. We check that \textsc{Both} misses no invariant mark by complete enumeration or by finding a consistent MAG with an arrowhead and another with a tail at each remaining circle. On every instance with additional tails, we determine all invariant marks by enumeration.}
\label{tab:detailed-one-bk}
\end{table}

Table~\ref{tab:detailed-one-bk} reports the results on the 600 primary instances. Overall, we determine all invariant marks by complete enumeration on 482 instances, and on the remaining 118 instances we construct two BK-consistent MAGs (one with a tail and one with an arrowhead) at every remaining circle. All marks oriented by the rules agree with the marks obtained by enumeration on the 482 fully enumerated instances.

Immediately after orienting the circles specified by BK on the 600 primary PAGs, 33 circle endpoints on 27 PAGs satisfy the premise of $\mathcal R_{15}\mathrm{(i)}$, and 231 circle endpoints on 134 PAGs satisfy the premise of $\mathcal R_{16}\mathrm{(i)}$. The shared initialization orients all of these endpoints before we compare the rule sets. In the comparison, all 190 additional marks are identified by $\mathcal R_{16}\mathrm{(ii)}$.

\subsection{Results for multiple BK marks}\label{app:experimental-multiple-bk}

\paragraph{Comparison on 62 instances.}
We compare the methods on 62 instances with multiple BK marks and 50 observed vertices, taken from the additional multi-mark sample below (referred to as the \emph{discovery sample}) together with new BK choices on the same PAGs. We restrict this comparison to instances containing candidate structures for additional orientations on which complete enumeration finishes and identifies all invariant marks. The comparison combines eight (PAG, BK) pairs from the discovery sample below with 54 instances using new BK choices; for the latter, we reuse the enumeration at the same BK vertices and retain the branches whose complete local structures satisfy the new marks. We check the rule applications for each instance. BK is given at one vertex in 25 instances and at two vertices in 37 instances. As shown in Table~\ref{tab:multi-bk-gains}, \textsc{Both} identifies 13 additional tails in the one-vertex group and four in the two-vertex group. Among the 19 instances with at least two BK marks at each of two vertices, there are two instances on which \textsc{Both} identifies one additional tail each.

\begin{table}[!hb]
\centering\small
\setlength{\tabcolsep}{4pt}
\begin{tabularx}{\linewidth}{@{}Xrrr@{}}
\toprule
BK distribution & Instances & \shortstack{Instances with\\additional tails} & Extra tails \\
\midrule
Multiple marks at one vertex & 25 & 11 & 13 \\
Marks at two vertices & 37 & 3 & 4 \\
Total & 62 & 14 & 17 \\
\bottomrule
\end{tabularx}
\caption{All 17 additional marks identified by \textsc{Both} on the 62 instances with multiple BK marks are tails. The 19 instances with at least two marks at each of two vertices are included in the second row.}
\label{tab:multi-bk-gains}
\end{table}

The 17 additional marks are remote tails identified by $\mathcal R_{16}\mathrm{(ii)}$. They occur at six endpoint positions on four PAGs generated from two source graphs based on the 26-vertex core. The instances use different BK, including mixtures of arrowheads and tails at one vertex. We report this comparison separately from the 600 primary instances.

\paragraph{Combined results for the discovery sample.}
Combining the 446 distinct (PAG, BK) pairs from the initial discovery sample with the 54 new instances yields 500 distinct (PAG, BK) pairs in Table~\ref{tab:pooled-multi-bk}, which include the 62 pairs in Table~\ref{tab:multi-bk-gains}. Both methods finish on all 377 pairs with multiple BK marks, and we check their rule applications on every pair. By complete enumeration or by realizing both marks at every remaining circle, we verify that \textsc{Both} recovers every invariant mark on 366 pairs. The whole-graph checks remain unfinished on the other 11. Of the 123 pairs with one BK mark, 36 have unfinished whole-graph checks.

\begin{table}[!hb]
\centering\small
\setlength{\tabcolsep}{4pt}
\begin{tabularx}{\linewidth}{@{}Xrrrrrr@{}}
\toprule
BK distribution & Instances & \shortstack{Complete\\enumeration} & \shortstack{Both marks\\verified} & \shortstack{Pending\\checks} & \shortstack{Instances\\with gains} & \shortstack{Additional\\tails} \\
\midrule
One vertex, one mark & 123 & 86 & 1 & 36 & 3 & 4 \\
One vertex, multiple marks & 110 & 93 & 17 & 0 & 11 & 13 \\
Two vertices, multiple marks & 267 & 126 & 130 & 11 & 4 & 5 \\
All instances & 500 & 305 & 148 & 47 & 18 & 22 \\
All with multiple BK marks & 377 & 219 & 147 & 11 & 15 & 18 \\
\bottomrule
\end{tabularx}
\caption{Results on the combined discovery sample. We verify every additional mark by enumeration. \textsc{Both} misses no invariant mark on the instances with complete enumeration or both an arrowhead and a tail verified at every remaining circle. Several BK choices may use the same PAG.}
\label{tab:pooled-multi-bk}
\end{table}

\begin{table}[!hb]
\centering\small
\setlength{\tabcolsep}{4pt}
\begin{tabularx}{\linewidth}{@{}rXr@{}}
\toprule
\shortstack{BK\\vertices} & BK marks & Instances \\
\midrule
1 & 3 arrowheads & 85 \\
1 & 1 arrowhead + 1 tail & 23 \\
1 & 3 arrowheads + 1 tail & 2 \\
2 & 3 arrowheads & 238 \\
2 & 4 arrowheads & 2 \\
2 & 3 arrowheads + 1 tail & 26 \\
2 & 4 arrowheads + 1 tail & 1 \\
\bottomrule
\end{tabularx}
\caption{BK used in the 377 instances with multiple marks. The sample covers BK at one or two vertices with at least one arrowhead.}
\label{tab:multiple-bk-composition}
\end{table}

The 377 instances with multiple BK marks use 85 PAGs obtained from 47 source graphs. As shown in Table~\ref{tab:pooled-multi-bk}, \textsc{Both} identifies 18 additional remote tails on 15 instances. These tails occupy six positions on four PAGs from two source graphs. When BK is given at one vertex, all gains occur with mixed BK. With BK at two vertices, gains occur with both arrowhead-only and mixed BK. For the 267 instances with BK at two vertices, the numbers of marks at the two vertices are $2+1$ in 238 instances, $3+1$ in ten instances, $2+2$ in 18 instances, and $3+2$ in one instance. We determine all invariant marks by enumeration and finish the rule checks for all 19 instances in the last two groups. \textsc{Both} identifies one additional tail on each of two $2+2$ instances. Table~\ref{tab:pooled-multi-bk} includes these instances in the totals.

\subsection{Constructed examples}\label{app:experimental-controls}

\begin{table}[!hb]
\centering\small
\setlength{\tabcolsep}{4pt}
\begin{tabularx}{\linewidth}{@{}Xrrrr@{}}
\toprule
Input & Vertices & Targets & \textsc{Base} & \textsc{Both} \\
\midrule
G1 core PAG/Tail example/Linear $m=1$ & 8 & 1 & 0 & 1 \\
G4 core PAG/Linear $m=4$ & 26 & 4 & 0 & 4 \\
Arrowhead example & 9 & 1 & 0 & 1 \\
Joint-arrowhead example & 13 & 1 & 0 & 1 \\
Linear $m=16$ & 98 & 16 & 0 & 16 \\
\bottomrule
\end{tabularx}
\caption{Numbers of specified targets identified on five constructed examples. We determine all invariant marks by enumerating valid local transformations for the first two examples (and also prove their target marks and uncertain circles in Proposition 2); for the other three, we use the proofs in App. F. Both methods and the associated checks finish on all five examples.}
\label{tab:all-controls}
\end{table}

Table~\ref{tab:all-controls} compares the methods on five constructed examples. The two arrowhead examples are PMGs compatible with local transformations, with 9 and 13 vertices, respectively. Each has one BK arrowhead and one target arrowhead established by the proof. On the 13-vertex PMG, $\mathcal R_{15}\mathrm{(ii)}$ identifies two additional arrowheads, and an earlier rule then identifies one tail. The table counts only the specified target, the independently verified arrowhead at $A$ on $AB$. The 8-vertex tail example and the connected tail family use PAGs. We verify consistency with BK by constructing a consistent MAG in these examples, and we check that the circles proved uncertain remain circles in the outputs.

To see why the two arrowhead examples are strict refinements of their underlying PAGs, we take the MAG obtained in each case by directing all circle-arrowhead edges and choosing a direction for each circle edge before incorporating BK. In these MAGs $X$ has no parents or spouses, and $K$ in the 9-vertex example and $K_1$ in the 13-vertex example have only $X$ as a parent and no spouses. Reversing $X\to K$ or $X\to K_1$ preserves Markov equivalence by \citet[Lemma~2]{conf/uai/ZhangS05}. Thus the arrowheads at $K$ and $K_1$ on these edges in these two input PMGs are circles in the respective PAGs.

We construct each PAG from its MAG using the procedure in App.~\ref{app:experimental-inputs}. Relative to the input in Fig.~\ref{fig:small-head-example} before BK, the 9-vertex PAG has $X\leftrightcircle K$, $K\leftrightcircle R$, $K\leftrightcircle S$, $X\leftrightcircle T_3$, $T_3\rightarrowcircle T_1$, and $T_3\rightarrowcircle T_2$ in place of the marks shown on those edges. For the 13-vertex PAG, the changes to Table~\ref{tab:new-head-strict-edges} in App.~\ref{app:additional-strict-examples} are $X\leftrightcircle K_g$, $K_g\leftrightcircle R_g$, and $K_g\leftrightcircle S_g$ for $g=1,2$.

We add the same arrowhead at $X$ on $XC$ and repeat the comparison on these PAGs. On the 9-vertex PAG, \textsc{Both} adds the arrowhead at $A$ on $AC$ to the output of \textsc{Base}. On the 13-vertex PAG, it adds the arrowheads at $A$ on $AB$ and at $B$ on $BC$, followed by a tail at $B$ on $AB$ from $\mathcal R_1$. We independently enumerate all valid complete local structures at $X$ consistent with BK, obtaining 10 for the 9-vertex PAG and 17 for the 13-vertex PAG. The invariant marks obtained by enumeration agree with the final output of \textsc{Both} on each PAG.

\subsection{Checks for missed invariant marks}\label{app:experimental-omissions}

\subsubsection{Whole-graph checks in the comparison samples}\label{app:experimental-pending}

The checks cover the full MEC restricted by BK, including MAGs with undirected edges whenever possible. We apply the method of Proposition~\ref{thm:general-fpt} to the instances whose checks remain unfinished. At each vertex with BK, we test the complete local structures consistent with all given BK marks, apply each valid transformation, and continue recursively at the next vertex. Examining all branches determines every invariant mark. We can also finish the check earlier if the MAGs obtained realize an arrowhead and a tail at each circle left by \textsc{Both}.

\begin{table}[!hb]
\centering\small
\setlength{\tabcolsep}{4pt}
\begin{tabularx}{\linewidth}{@{}Xrrrr@{}}
\toprule
BK distribution & Instances & \shortstack{Complete\\enumeration} & \shortstack{Both marks\\verified} & Pending \\
\midrule
One vertex, one mark (primary comparison) & 600 & 482 & 118 & 0 \\
One vertex, multiple marks & 110 & 93 & 17 & 0 \\
Two vertices, multiple marks & 267 & 126 & 130 & 11 \\
\bottomrule
\end{tabularx}
\caption{Checks for missed marks in the primary sample and the instances with multiple BK marks. \textsc{Both} misses no invariant mark on the instances with complete enumeration or with both an arrowhead and a tail verified at every remaining circle. Table~\ref{tab:pooled-multi-bk} in App.~\ref{app:experimental-multiple-bk} reports the results for the 123 additional one-mark instances.}
\label{tab:omission-coverage}
\end{table}

Table~\ref{tab:omission-coverage} summarizes the whole-graph checks. \textsc{Both} misses no invariant mark on any of the 600 primary instances or the 110 instances with multiple BK marks at one vertex. For BK at two vertices, we obtain this result on 256 of the 267 instances. The recursive search leaves 13 two-vertex instances unfinished; additional verified local transformations realize both marks at every remaining circle on two of them, leaving 11 unresolved.

Each of these 11 instances has three BK arrowheads at two vertices. While we verify all orientations made by the rules on these instances, it remains unknown whether any of their remaining circles is invariant. Among the 123 one-mark instances in the discovery sample, 36 checks also remain unfinished (Table~\ref{tab:pooled-multi-bk} in App.~\ref{app:experimental-multiple-bk}).

\subsubsection{Target checks on the Fano and other hypergraph pairs}\label{app:experimental-fano}

\paragraph{Input hypergraphs.}
We use simple 3-uniform hypergraphs without isolated vertices. For each vertex count from 5 to 12, we make 160 attempts to generate an input hypergraph by adding randomly ordered triples until no two-coloring exists, then deleting redundant hyperedges while preserving non-two-colorability. We retain input hypergraphs whose associated PAGs have at most 250 vertices. To remove duplicates, we first compare degree sequences and then test isomorphism of their vertex-hyperedge incidence graphs (with distinct colors for vertices and hyperedges).

Our benchmark includes the Fano hypergraph, the complete 3-uniform hypergraph on five vertices, the first nonisomorphic input hypergraph generated for each size from 6 to 12 vertices, and one additional class on six vertices. Every input hypergraph is edge-critical: it has no valid two-coloring, and removing any single hyperedge makes it two-colorable. To form the second hypergraph in each pair, we delete the lexicographically first hyperedge and construct its PAG separately. All edge sets and BK are fixed before we compare the orientation rules.

The Fano hypergraph has hyperedges $\{123,145,167,246,257,347,356\}$, where $ijk$ denotes $\{i,j,k\}$. We remove $123$. The original and reduced PAGs have 794 and 676 edges, respectively.

\begin{table}[!hb]
\centering\small
\setlength{\tabcolsep}{4pt}
\begin{tabularx}{\linewidth}{@{}Xrrrrr@{}}
\toprule
Hypergraph & $r$ & $q$ & \shortstack{Original\\PAG vertices} & \shortstack{PAG vertices\\after deletion} & \shortstack{Valid colorings\\after deletion} \\
\midrule
$H_{1}$ (Fano) & 7 & 7 & 116 & 104 & 10 \\
$H_{2}$ (complete hypergraph) & 5 & 10 & 144 & 132 & 2 \\
$H_{3}$ & 6 & 10 & 148 & 136 & 4 \\
$H_{4}$ & 7 & 10 & 152 & 140 & 6 \\
$H_{5}$ & 8 & 13 & 192 & 180 & 12 \\
$H_{6}$ & 9 & 12 & 184 & 172 & 2 \\
$H_{7}$ & 10 & 11 & 176 & 164 & 36 \\
$H_{8}$ & 11 & 14 & 216 & 204 & 8 \\
$H_{9}$ & 12 & 14 & 220 & 208 & 2 \\
$H_{10}$ & 6 & 10 & 148 & 136 & 6 \\
\bottomrule
\end{tabularx}
\caption{The ten pairs of input hypergraphs and their PAGs. Each original hypergraph has $r$ vertices, $q$ hyperedges, and zero valid colorings. The coloring counts after deleting one hyperedge use all $2^r$ choices of colors, including complementary colorings. We verify all twenty PAGs before incorporating BK.}
\label{tab:constructed-sources}
\end{table}

Table~\ref{tab:constructed-sources} gives the number of valid colorings for each reduced hypergraph. We check all $2^r$ color assignments before and after deleting one hyperedge. None of the ten original hypergraphs has a valid coloring, and each reduced hypergraph has at least one. The ten original PAGs are pairwise nonisomorphic. All vertex counts differ except for the PAGs from $H_3$ and $H_{10}$, whose skeleton degree sequences differ. We verify that the ten PAGs from the reduced hypergraphs are also pairwise nonisomorphic.

\paragraph{Verification of the input PAGs.}
For each original and reduced hypergraph, we construct $\mathcal P_{\mathbf E}$ as in Lemma~\ref{lem:coloring-bidirected}, retaining the circle at $U_i$ on $U_iC$. For each input, $\mathcal M_0$ is ancestral and has no inducing path between nonadjacent vertices. We check that every fixed mark in $\mathcal P_{\mathbf E}$ is invariant in the MEC of $\mathcal M_0$. For each circle, we verify sequences of legitimate mark changes from $\mathcal M_0$ to two MAGs, one with a tail and the other with an arrowhead at that endpoint. Thus $\mathcal P_{\mathbf E}$ is the PAG of this MEC. Reconstructing the PAG independently from the collider information in $\mathcal M_0$ yields the same graph.

We perform these checks on all twenty inputs before incorporating BK. By Lemma~\ref{pag:lem:valid-pag} in App.~\ref{app:exact-pag-hardness}, the invariant incoming arrowheads exclude undirected edges throughout each MEC.

\paragraph{BK and the target mark.}
We first specify an arrowhead at $X$ on $XC$. For two marks at one vertex, we add an arrowhead at $X$ on $XT_k$. For BK at two vertices, we also specify arrowheads at $Y=K_g^A$ on $YV_i$ and $YV_j$. Thus the last case has two BK marks at each of two vertices. The edge $AB$ contains neither BK vertex.

We choose these marks using the input hypergraph and the first valid coloring of the reduced hypergraph. In every valid coloring of the reduced hypergraph, the three vertices of the removed hyperedge share the same color (since otherwise the coloring would also be valid for the original hypergraph). Letting $\mathbf P$ denote their color class and $\mathbf Q$ the other class, we take $i,j$ to be the first two vertices in $\mathbf P$, $k$ to be the first vertex in $\mathbf Q$, and $g$ to be the first retained gate with at least one terminal in $\mathbf Q$ (matched across the two PAGs by its hyperedge and terminal pair).

For each BK setting, we construct and verify a MAG in the input MEC that satisfies all specified marks and contains $A\to B$, which confirms that the BK is consistent. For each specified arrowhead (including the one on $XC$), we likewise construct a MAG with a tail at that endpoint that satisfies all other BK marks. This shows that each arrowhead strictly restricts the class. On each original input, non-two-colorability implies that the tail at $A$ on $AB$ is already invariant under $X\leftrightarrow C$ and therefore remains invariant under the full BK. On each reduced input, constructing BK-consistent MAGs with $A\to B$ and $A\leftrightarrow B$ confirms that the target endpoint remains uncertain.

\paragraph{Checking the orientation results.}
Independently of the rule outputs, we determine which marks are possible at the target endpoint from the hypergraph colorings and the verified MAGs. We then run \textsc{Base} and \textsc{Both} to closure, verify every orientation, and check that no rule applies to the final graph. For every missed target, we independently reconstruct the input PAG and BK from the input hypergraph, re-verify the possible target marks, and repeat the closure checks for both methods.

Table~\ref{tab:constructed-omissions} summarizes the results at $A$ on $A\rightarrowcircle B$ across all 60 instances. Both rule sets miss the invariant tail on all 30 original instances (as confirmed by the independent check) and correctly leave a circle on all 30 reduced instances. Although \textsc{Base} orients other marks when BK is given at two vertices, the two rule sets produce the exact same final graph on every instance.

\begin{table}[!t]
\centering\small
\setlength{\tabcolsep}{4pt}
\begin{tabularx}{\linewidth}{@{}Xrrr@{}}
\toprule
BK setting & \shortstack{Original\\instances} & \shortstack{Tails missed\\by \textsc{Both}} & \shortstack{Circles retained\\after deletion} \\
\midrule
One vertex, one arrowhead & 10 & 10 & 10 \\
One vertex, two arrowheads & 10 & 10 & 10 \\
Two vertices, two arrowheads each & 10 & 10 & 10 \\
\bottomrule
\end{tabularx}
\caption{Results at $A$ on $A\rightarrowcircle B$ under three BK settings. Each setting has ten instances from the original hypergraphs and ten from the reduced hypergraphs. The mark at $A$ is an invariant tail on the original instances and can be either a tail or an arrowhead on the reduced ones. We complete the checks for this endpoint in all instances.}
\label{tab:constructed-omissions}
\end{table}

With one BK arrowhead, after initialization we have 477 circles on the original Fano input, including 21 at $X$, and 417 circles on the reduced input, including 19 at $X$. Neither \textsc{Base} nor \textsc{Both} adds a mark on either input. The remaining circles at $X$ prevent us from specifying a complete local structure there using the output of the rules.

\subsection{Running times}\label{app:experimental-cost}

On the 600 PAGs with 50 observed vertices, the mean total running time of \textsc{Both} is 18.22 CPU seconds, including 7.27 seconds for the stage that applies the new rules after \textsc{Base} (Table~\ref{tab:current-timing}). In a separate timing comparison using the rules of \citet{conf/icml/WangDZ25} as the baseline, \textsc{Both} identifies all specified tails in the connected family through $m=64$ (386 vertices). For $m=128$ (770 vertices), the baseline reaches the 600-second limit before the new rules are applied.

\begin{table}[!htbp]
\centering\small
\setlength{\tabcolsep}{4pt}
\begin{tabularx}{\linewidth}{@{}Xrrrrr@{}}
\toprule
Group & Instances & Initialization & \textsc{Base} & \shortstack{Additional\\\textsc{Both} stage} & \shortstack{Full\\\textsc{Both}} \\
\midrule
Random & 200 & 5.50 & 6.27 & 7.75 & 19.52 \\
Structured (G1/G4) & 400 & 4.63 & 5.92 & 7.03 & 17.57 \\
All primary & 600 & 4.92 & 6.03 & 7.27 & 18.22 \\
\bottomrule
\end{tabularx}
\caption{Mean CPU seconds per instance for the 600 primary instances, including startup overhead. The total for \textsc{Both} sums initialization, \textsc{Base}, and the additional stage of \textsc{Both} before rounding.}
\label{tab:current-timing}
\end{table}

\end{document}